\documentclass[11pt,a4paper]{article}

\usepackage[utf8]{inputenc}
\usepackage[T1]{fontenc}
\usepackage{lmodern}
\usepackage[margin=1in]{geometry}
\usepackage{amsmath,amssymb,amsthm,mathtools,bm}
\usepackage{mathrsfs}
\usepackage{booktabs,array,multirow}
\usepackage{graphicx}
\usepackage{enumitem}
\usepackage{hyperref}
\usepackage{algorithm}
\usepackage{algpseudocode}
\usepackage[authoryear, round]{natbib}
\usepackage[capitalize,noabbrev]{cleveref}

\hypersetup{
  colorlinks=true,
  linkcolor=red,
  citecolor=blue,
  urlcolor=blue
}

\newtheorem{theorem}{Theorem}
\newtheorem{corollary}[theorem]{Corollary}
\newtheorem{lemma}[theorem]{Lemma}
\newtheorem{proposition}[theorem]{Proposition}

\theoremstyle{definition}
\newtheorem{definition}{Definition}
\newtheorem{remark}{Remark}

\title{Autoencoders with Learnable Activation Achieve Optimal Reconstruction on Nonlinear Manifolds}

\author{
    \begin{tabular}{c}
        Hyunjong Lee \\ Seoul National University
    \end{tabular}
    \and
    \begin{tabular}{c}
        Guillaume Braun \\ RIKEN AIP
    \end{tabular}
    \and
    \begin{tabular}{c}
    Masaaki Imaizumi \\ The University of Tokyo, RIKEN AIP, Kyoto University
    \end{tabular}
}

\date{}

\begin{document}

\maketitle

\begin{abstract}
Autoencoders serve as a foundational framework for nonlinear representation learning, yet rigorous analyses often show that shallow architectures with fixed activations remain strongly PCA-like. We study whether a deterministic bottleneck autoencoder can instead learn the required nonlinearity from samples and achieve Bayes-optimal %
denoising on low-rank nonlinear data.
We consider denoising on a polynomial curve generated by a Gaussian latent variable and on a sphere%
, both embedded in low-dimensional linear subspaces,
analyzing an autoencoder $f_{B,\theta}(x)=B^\top g_{\theta}(B x)$ whose latent link $g_{\theta}$ is a two-layer neural network acting as a learnable activation family. 
For both models, we establish high-probability excess-risk bounds relative to the ambient Bayes denoiser.
This is achieved via a layer-wise training procedure: %
a single encoder gradient step %
approximately recovers the signal subspace, followed by random-feature regression of the latent link on an independent sample.
These bounds establish high-probability Bayes consistency without prescribing a distribution-matched activation.
Experiments illustrate the predicted alignment and denoising behavior %
and demonstrate the benefit of nonlinear latent regression beyond subspace recovery.
\end{abstract}

\section{Introduction}\label{sec:intro}

Autoencoders are classical tools for unsupervised representation learning and nonlinear dimensionality reduction \citep{vincent2008extracting}. Since the empirical success of deep autoencoders, they have been widely viewed as flexible nonlinear alternatives to principal component analysis \citep[PCA,][]{hinton2006reducing}. At the same time, classical theory shows that linear autoencoders recover the principal subspace, making PCA the natural baseline for any rigorous account of what nonlinear autoencoders can and cannot learn \citep{bourlard1988auto,baldi1989neural}.

Recent theoretical literature has sharpened the advantages of autoencoders relative to PCA.
Early analyses studied gradient descent, shared weights, and mean-field limits in shallow autoencoders \citep{nguyen2019dynamics,nguyen2021meanfield}. Subsequent work derived exact or asymptotically exact descriptions of representation learning in high-dimensional nonlinear autoencoders \citep{refinetti2022dynamics,shevchenko2023fundamental}. A nuanced picture has emerged. In many solvable shallow settings, nonlinear autoencoders remain strongly PCA-like: they learn leading principal directions sequentially, and in Gaussian proportional regimes their population minimizers admit explicit spectral descriptions. %
Yet several recent results also identify concrete mechanisms by which autoencoders can go beyond PCA, including skip connections in denoising autoencoders \citep{cui2023high}, depth and denoising for structured sparse data \citep{koglercompression}, and nonlinearities that recover latent factors encoded in higher-order statistics invisible to covariance-based methods \citep{conde2026solvable}.

One challenge in demonstrating the advantages of autoencoders is to %
establish Bayes-optimal reconstruction in the denoising task.
Recent statistical analyses provide finite-sample guarantees for score estimation on low-dimensional subspaces \citep{chen2023score} and denoising with chart autoencoders \citep{liu2024deep}.
To be more specific, once an encoder is fixed under squared loss, the optimal decoder is the conditional mean of the data given the learned code.
Hence, the real challenge is whether a low-dimensional representation learned by the autoencoder %
retains the information needed for optimal reconstruction %
and whether the associated conditional mean can be learned from finite samples.

In many rigorous models, fixed nonlinearities lead to PCA-like behavior \citep{refinetti2022dynamics,shevchenko2023fundamental,koglercompression}, 
while the explicit form of the Bayes denoiser can motivate the choice of architecture, as in the Gaussian-mixture model studied by \citet{cui2024flow}. Since the Bayes denoiser depends on the underlying data distribution, this raises the question of whether a
deterministic bottleneck autoencoder can learn the Bayes-optimal denoiser from samples without prescribing a distribution-matched activation.

In this study, we answer this question positively under data from a polynomial curve generated by a Gaussian latent variable and a uniform sphere embedded in a low-dimensional subspace.
Specifically, we analyze an autoencoder with a linear bottleneck encoder, a learnable %
multivariate latent activation function,
and a decoder formed by the transpose of the encoder.
In the first training phase, a single gradient step on the encoder matrix approximately recovers the signal subspace. In the second phase, fresh random features and projected SGD fit the latent link using an independent sample. 
Across both data models, our non-asymptotic excess-risk bounds explicitly decouple the total error into four transparent components: Phase~1 subspace alignment, Phase~2 random-feature approximation, finite-sample statistical estimation, and projected-SGD optimization. %
Under an explicit joint scaling regime of the sample sizes, network width, initialization scale, and optimization budget, the excess risk vanishes with high probability.

Our contributions are threefold and compared with prior analyses in \Cref{tab:theory-comparison}.
\begin{enumerate}
    \item %
    \textbf{Bayes optimality without a prescribed activation}:
    We identify a deterministic bottleneck autoencoder architecture with a learnable %
    multivariate activation that achieves Bayes-optimal denoising on low-rank nonlinear data without prescribing the functional form of the latent Bayes denoiser.
    \item \textbf{Finite sample guarantees}: We derive high-probability excess-risk bounds for the sample-trained autoencoder and identify scalings of the initialization, width, ambient dimension, sample sizes, and iteration count %
    under which the excess risk vanishes.
    \item \textbf{Dynamics-based learnability}: Under our assumptions, gradient-based training %
    provably recovers the signal subspace up to a finite-sample error and learns the associated nonlinear latent map, approaching the ambient Bayes risk.
\end{enumerate}

These results complement the recent \textit{beyond-PCA} theory of autoencoders in two ways. 
First, they extend the notion of going beyond PCA from simply improving upon linear reconstruction to approaching the Bayes-optimal reconstruction error in the denoising task. Second, they demonstrate that surpassing PCA in denoising does not necessarily require learning a representation beyond the reach of covariance-based methods. Even within a linear signal subspace, the intrinsic geometry of the data induces a nonlinear conditional mean. Our analysis shows how a learnable activation can bridge the resulting gap between linear reconstruction and Bayes-optimal denoising.
Our guarantees concern reconstruction optimality, which need not coincide with latent recovery \citep{conde2026solvable}.

\paragraph{Notation.} 
Let $\|v\|$ and $\|A\|_F$ denote the Euclidean $\ell_2$-norm of a vector $v$ and the Frobenius norm of a matrix $A$, respectively.
We denote by $\mathbb{S}^{d-1} = \{x \in \mathbb{R}^d: \|x\|=1 \}$ the unit sphere in $\mathbb{R}^d$. The $d$-dimensional isotropic Gaussian distribution is written as $\mathcal{N}(0, I_d)$. For two sequences of positive real numbers $\{a_n\}$ and $\{b_n\}$, we write $a_n = \mathcal{O}(b_n)$ or $a_n \lesssim b_n$ if $a_n \leq C b_n$ for a constant $C$, $a_n = \Omega(b_n)$ if $b_n = \mathcal{O}(a_n)$, and $a_n = \Theta(b_n)$ if both hold. The notation $a_n = \tilde{\mathcal{O}}(b_n)$ represents $a_n = \mathcal{O}(b_n (\log n)^k)$ for some $k > 0$. %

\begin{table*}[t]
    \centering
    \caption{Comparison with prior analyses of shallow nonlinear autoencoders. $\triangle$ denotes a related but non-equivalent result, or a result derived by non-rigorous methods. Rec.\ and Den.\ refer to noiseless reconstruction and denoising, respectively. Detailed settings are in Appendix~\ref{sec:app-related}.}
    \label{tab:theory-comparison}
    \setlength{\tabcolsep}{3.2pt}
    \renewcommand{\arraystretch}{1.15}
    \resizebox{\textwidth}{!}{%
    \begin{tabular}{ll>{\raggedright\arraybackslash}p{3.4cm}>{\raggedright\arraybackslash}p{4.6cm}ccc}
        \toprule
        \textbf{Work}
        & \textbf{Task}
        & \textbf{Data}
        & \textbf{Nonlinearity}
        & \shortstack{\textbf{Bayes-optimal}\\\textbf{reconstruction}}
        & \shortstack{\textbf{Finite-sample}\\\textbf{bound}}
        & \shortstack{\textbf{Gradient-based}\\\textbf{learnability}} \\
        \midrule
        \citet{refinetti2022dynamics}
            & Rec.
            & Spiked Wishart
            & Fixed
            & -- & -- & $\triangle$ \\
        \citet{cui2023high}
            & Den.
            & Gaussian mixture
            & Fixed, plus a skip layer
            & -- & -- & -- \\
        \citet{shevchenko2023fundamental}
            & Rec.
            & Gaussian
            & Fixed odd activation
            & $\triangle$ & -- & $\checkmark$ \\
        \citet{koglercompression}
            & Rec.
            & Sparse Gaussian
            & Fixed sign encoder
            & -- & -- & $\triangle$ \\
        \citet{conde2026solvable}
            & Rec.
            & Spiked cumulant
            & Fixed, various activations
            & -- & -- & $\checkmark$ \\
        \midrule
        \textbf{Ours}
            & Den.
            & Curved manifold, sphere in a subspace
            & \textbf{Learned two-layer ReLU link}
            & $\checkmark$ & $\checkmark$ & $\checkmark$ \\
        \bottomrule
    \end{tabular}%
    }
\end{table*}

\section{Problem Setup}\label{sec:setup}

In this section, we formalize the denoising task on nonlinear manifolds and introduce the proposed autoencoder architecture. 
To achieve Bayes-optimal reconstruction, we design the architecture to learn both a representation sufficient for denoising and the corresponding nonlinear reconstruction map.

\subsection{Learning Problem}

We assume that the data distribution $P$ is supported on a nonlinear manifold embedded in a $k$-dimensional signal subspace of the ambient space $\mathbb{R}^d$, where $k \ll d$. 
Let $V \in \mathbb{R}^{d \times k}$ have orthonormal columns spanning this subspace.
This low-dimensional structure %
is a special case of the manifold hypothesis
and aligns with recent studies on autoencoder representation learning \citep{refinetti2022dynamics, cui2023high, conde2026solvable}. 

We focus on the denoising autoencoder \citep{vincent2008extracting} whose input is given by \[
    \tilde{x} = x + \xi, \quad x \sim P,
\] %
where $\xi \sim \mathcal{N}(0, \sigma_{\xi}^2 I_d)$ with $\sigma_\xi > 0$ is isotropic Gaussian noise independent of $x$.
The goal is to learn a function $h$ that minimizes the ``denoising risk'', \[
    \mathcal{L}(h) = \mathbb{E}_{x, \xi}[ \|x - h(\tilde{x})\|^2].
\] The global minimizer of $\mathcal L$ is the Bayes-optimal denoiser, given by the conditional expectation $\mathbb{E}[x \mid \tilde{x}]$.
We denote the Bayes risk by $\mathcal R^\ast := \mathbb E_{x,\xi}[\|x-\mathbb E[x\mid\tilde{x}]\|^2]$.

Since the noise component $(I_d-VV^\top)\xi$ orthogonal to the signal space is independent of $(x,V^\top\tilde x)$, the Bayes denoiser satisfies \[
    \mathbb E[x\mid\tilde x] = V\mathbb E[V^\top x\mid V^\top\tilde x].
\] Thus, a $k$-dimensional linear bottleneck aligned with the signal subspace retains all information needed for Bayes-optimal denoising.

Conversely, when $S_x:=\mathbb E[xx^\top]$ has rank $k$, any autoencoder $h$ with a tied linear decoder and bottleneck dimension $r<k$ incurs a strictly positive excess risk,
\begin{equation}\label{eqn:risk-underspecified}
    \mathcal L(h) - \mathcal R^\ast \ge \sum_{j=r+1}^{k} \frac{\lambda_j(S_x)^2}{\lambda_j(S_x)+\sigma_\xi^2}>0,
\end{equation}
where $\lambda_j(S_x)$ denotes the $j$-th largest eigenvalue of $S_x$; see Appendix~\ref{sec:bottleneck-lower-bound} for the proof. These results motivate our choice of the bottleneck dimension $k$. Once the signal subspace is identified, the remaining task is to learn the conditional expectation in these $k$ latent coordinates.

\subsubsection{Curved Manifold Setup}\label{sec:manifold-setup}

For the curved-manifold model, we specialize to $k=2$ and consider a one-dimensional nonlinear curve embedded in the signal subspace.
We take \[
    z \sim \mathcal N(0,1), \qquad \bar z := ( z, f^\ast(z) )^\top, \qquad x := V\bar{z},
\] where $V \in \mathbb{R}^{d \times 2}$ has orthonormal columns and $f^\ast$ is a polynomial of degree $p \ge 2$. %
Define the second moments as $\Lambda := \mathbb{E}[\bar{z} \bar{z}^\top]$ and $S_x = \mathbb{E}[xx^\top] = V \Lambda V^\top$.

Since $p\ge2$, $\Lambda$ is positive definite, and hence the signal subspace is identifiable from $S_x$. The Bayes denoiser, however, must account for the nonlinear dependence between $z$ and $f^\ast(z)$. This setup therefore provides a simple yet challenging benchmark for studying nonlinear denoising beyond subspace recovery.

\subsection{Models and Algorithms}\label{sec:model-algorithm}

\subsubsection{Autoencoder with trainable activation function}\label{sec:model}

To capture the non-linear structure of data distributions, an autoencoder comprises three parts: (i) linear encoding into a low-dimensional space, %
(ii) a parameterized non-linear link function $g_{\theta}$, and (iii) linear decoding back to the ambient space. %
This autoencoder model is written as
\begin{equation}\label{eqn:ae-model}
    f_{B, \theta}(\tilde{x}) = B^\top g_{\theta} (B \tilde{x}),
\end{equation}
where $B \in \mathbb{R}^{k \times d}$ serves as the encoder weight matrix, mapping the input into a low-dimensional space. %
The core of our architecture is the link function $g_{\theta}: \mathbb{R}^k \to \mathbb{R}^k$, which is parameterized as a two-layer neural network
\begin{equation}\label{eqn:train-act-ftn}
    g_{\theta}(z) = A^\top \sigma(Wz + b)
\end{equation}
with $\theta = (A, W) \in (\mathbb{R}^{m \times k})^2$ and $b \in \mathbb{R}^m$, where $m$ denotes the hidden width.
The ReLU, $\sigma(x) := \max\{x,0\}$, is applied coordinate-wise.
Unlike conventional weight-tied autoencoders of the form $B^\top\phi(B\tilde x)$, where $\phi$ acts coordinate-wise, our model replaces $\phi$ with a learnable multivariate map $g_\theta$. The scalar activation $\sigma$ itself remains fixed. In contrast to trainable scalar activations \citep{apicella2021survey}, this formulation allows the learned map to capture nonlinear dependencies across latent coordinates. In our training procedure, the map adapts to the data distribution through its output weights $A$.

\begin{remark}[Four-layer interpretation]
    Our architecture can be equivalently interpreted as a four-layer neural network. In this view, the first and third activation functions are the identity mapping, while the second layer incorporates the nonlinearity $\sigma$. The first layer ($d \to k$) performs the principal dimensionality reduction. The subsequent link function ($k \to m \to k$) operates within this latent space, where the intermediate expansion ($m \gg k$) %
    provides the approximation capacity needed to learn the latent Bayes denoiser before mapping the output back to the ambient space.
\end{remark}

\subsubsection{Setup and Training algorithms}\label{sec:training-algorithm}

We consider a layer-wise gradient descent algorithm, for a general bottleneck dimension $2\le k\le d$, which has the following two phases. In \textit{Phase 1}, the encoder matrix $B$ is updated via a single gradient step to align its row space with the signal subspace of the data. In \textit{Phase 2}, with the aligned $B$ fixed, the link function $g_{\theta}$ is trained in the random features regime to approximate the conditional mean in the learned latent coordinates. %
Specifically, the inner weights $W$ and biases $b$ are randomly initialized and frozen, while the outer weights $A$ are optimized via gradient descent. %
This separation, related to the two-stage training strategies of \citet{damian2022neural,ba2022high}, allows us to analyze the encoder gradient update and the subsequent convex regression problem separately.

Let $\mathcal D_1$ and $\mathcal D_2$ be independent sets of clean observations with sizes $n_1$ and $n_2$. For each observed $x_i$, draw independent noise $\xi_i$ and form $\tilde x_i = x_i + \xi_i$ as in \Cref{sec:setup}. For either sample of size $n$, with its fixed choice of $(W,b)$, define the regularized ambient denoising loss \[
    \mathcal L_n(A, B; \lambda) = \frac1n \sum_{i=1}^{n} \|x_i - f_{B,(A,W)}(\tilde x_i)\|^2 + \frac\lambda2 \|A\|_F^2.
\]
This loss is used in both phases, with different data, fixed inner layers, and optimized variables.
We take $\lambda>0$ for the Phase~2 updates.

\paragraph{Initialization.}
For Phase~1, we set $A=W$, freeze $(W,b)$, and use $g_\theta(z) = W^\top \sigma(Wz+b)$ under symmetric initialization.
For an even width $m$, the first $m/2$ neurons are drawn as $w_i \overset{\mathrm{i.i.d.}}{\sim} \mathcal{N}(0, I_k/k)$ and $b_i \overset{\mathrm{i.i.d.}}{\sim} \operatorname{Unif}([-B_b, B_b])$ with $B_b>0$, for $i \in \{1, \dots, m/2\}$. The remaining neurons are paired according to $w_{i+m/2} = -w_{i}$ and $b_{i+m/2} = b_{i}$, yielding exactly $g_{\theta}(0)=0$. 
Since the biases are drawn from a continuous distribution, $b_i \neq 0$ almost surely,  hence $g_\theta$ is differentiable at the origin almost surely.

At the origin, its Jacobian is \[
    \mathcal J = \nabla g_\theta(0) = W^\top \mathrm{diag}(\sigma^\prime(b)) W \succeq 0.
\] Thus, weight tying makes the local Jacobian a positive semidefinite Gram matrix. Combined with the symmetric initialization, this structure enables us to establish %
a strictly positive lower bound on $\lambda_{\min}(\mathcal J)$ with high probability for sufficiently large $m$,
which governs the subspace alignment rate in Phase~1. In contrast, untied weights generally yield an asymmetric Jacobian that lacks such positive semidefiniteness, %
making the same spectral argument inapplicable.

For the encoder weight matrix $B$, we consider the Gaussian encoder initialization $B^{(0)}$ defined as \[
    B^{(0)} = \varepsilon\frac{B_d}{\|B_d\|_F}, \qquad (B_d)_{ij}\overset{\mathrm{i.i.d.}}{\sim} \mathcal N(0,1),
\] with some $\varepsilon > 0$. Here $B_d\in\mathbb R^{k\times d}$ is drawn independently of $(W,b)$ and the training data.

\paragraph{Phase 1 (one-step update for $B$).}

The one-step empirical encoder update is given by \[
    \hat{B}^{(1)} = B^{(0)} - \eta \nabla_B \mathcal L_{n_1}(W, B^{(0)}; \lambda),
    \quad \eta=\eta_0\varepsilon^{-1/2},
\] where $\eta_0>0$ is fixed and the loss is evaluated on $\mathcal D_1$. Because the regularization term does not depend on $B$, this update reduces to the gradient step on the empirical denoising loss for any fixed $\lambda \ge 0$.

\paragraph{Phase 2 (training of $A$).}

If $\hat{B}^{(1)}$ has full row rank, its row-orthonormalization is well defined. Set
\begin{equation}\label{eqn:manifold-row-orth}
    \hat Q := \big(\hat{B}^{(1)} (\hat{B}^{(1)})^\top\big)^{-1/2} \hat{B}^{(1)} \in \mathbb{R}^{k \times d}.
\end{equation}
Then $\hat Q$ has the same row space as $\hat{B}^{(1)}$. This removes the encoder's scale while preserving its learned subspace.
Phase~2 fixes $B=\hat Q$ and draws fresh %
random features $(w_j,b_j)_{j=1}^m$ independently from $\mathcal N(0,I_k/k)\otimes\operatorname{Unif}([-B_b,B_b])$, independently of the Phase~1 outcome and $\mathcal D_2$, without symmetric pairing or weight tying.

On $\mathcal D_2$, set $\hat u_i = \hat Q\tilde x_i$, $\hat y_i = \hat Qx_i$, and $\phi(t) = \sigma(Wt + b)$. Since $\hat Q\hat Q^\top = I_k$,
\begin{equation}\label{eqn:manifold-rf-objective}
    \mathcal L_{n_2}(A, \hat Q; \lambda) = \frac1{n_2} \sum_{i=1}^{n_2} \|(I_d - \hat Q^\top \hat Q)x_i\|^2
    + \frac1{n_2} \sum_{i=1}^{n_2} \|\hat y_i - A^\top \phi(\hat u_i)\|^2 + \frac\lambda2 \|A\|_F^2. \notag
\end{equation}
The first term is independent of $A$, so minimizing ambient denoising loss in Phase~2 is equivalent to the latent ridge regression problem. For a radius $B_A > 0$, let $\mathbb B_A = \{A \in \mathbb R^{m\times k}: \|A\|_F \le B_A\}$.
Starting from $A_0 = 0$, projected SGD draws $i_t$ uniformly from $\{1,\dots,n_2\}$ and updates the output weights at $t=1,\dots,T$ as
\begin{equation}\label{eqn:manifold-rf-sgd}
\begin{split}
    &\hat{g}_t := 2\phi(\hat u_{i_t})(A_{t-1}^\top \phi(\hat u_{i_t}) - \hat y_{i_t})^\top + \lambda A_{t-1}, \\
    & A_t:=\Pi_{\mathbb B_A}\!\left(A_{t-1} - \hat g_t/(\lambda t)\right).
\end{split}
\end{equation}
The resulting end-to-end denoiser is \[
    h_T(\tilde{x}) := \hat Q^\top A_T^\top \phi(\hat Q\tilde{x}).
\]
\Cref{alg:layerwise} summarizes the training procedure.

\begin{algorithm}[t]
\caption{Layer-wise training}
\label{alg:layerwise}
\small
\begin{algorithmic}
\Require Independent clean samples $\mathcal D_1,\mathcal D_2$, $\varepsilon,\eta,\lambda,B_A,T$, $k,m,B_b,\sigma_\xi$
\Ensure $h_T$
\State $\tilde x_i\!\gets x_i+\xi_i$, $\xi_i\!\overset{\mathrm{i.i.d.}}{\sim}\mathcal N(0,\sigma_\xi^2I_d)$ for all $x_i\in\mathcal D_1\cup\mathcal D_2$
\State \textbf{Phase I.} $B^{(0)}\!\gets\varepsilon B_d/\|B_d\|_F$, $B_d\sim\mathcal N(0,1)^{k \times d}$
\State Draw $(w_i,b_i)_{i\le m/2}\overset{\mathrm{i.i.d.}}{\sim}\mathcal N(0, I_k/k)\otimes\mathrm{Unif}[-B_b,B_b]$
\State Set $(w_{i+m/2},b_{i+m/2})\!=\!(-w_i,b_i)$, $A\!=\!W$
\State $\hat B^{(1)}\!\gets B^{(0)}-\eta\nabla_B\mathcal L_{n_1}(W,B^{(0)};\lambda)$ on $\mathcal D_1$
\State \textbf{Phase II.} $\hat Q \gets(\hat B^{(1)}\hat B^{(1)\top})^{-1/2}\hat B^{(1)}$
\State Independently redraw $(w_j,b_j)_{j\le m}$ i.i.d., $A_0\!\gets0$
\State Set $\hat u_i\gets \hat Q\tilde x_i$, $\hat y_i\gets \hat Qx_i$ for $x_i\in\mathcal D_2$, and $\phi(u)\gets\sigma(Wu+b)$
\For{$t=1,\dots,T$}
  \State Sample $i_t\sim\operatorname{Unif}(\{1,\ldots,n_2\})$ %
  \State $\hat g_t\!\gets 2\phi(\hat u_{i_t})(A_{t-1}^\top\phi(\hat u_{i_t}) - \hat y_{i_t})^\top+\lambda A_{t-1}$
  \State $A_t\!\gets\Pi_{\mathbb B_A}\big(A_{t-1}-\hat g_t/(\lambda t)\big)$
\EndFor
\State \Return $h_T(\tilde x)=\hat Q^\top A_T^\top\sigma(W\hat Q\tilde x+b)$
\end{algorithmic}
\end{algorithm}

\section{Theory: Curved Manifold Analysis}\label{sec:theory}

\subsection{Learning the Latent Bayes Denoiser}\label{sec:learning-curve}

We now state the main results for the two-phase procedure in \Cref{sec:training-algorithm}. The theorem gives an end-to-end excess-risk bound, and the corollary identifies a scaling under which the trained autoencoder reaches the Bayes risk with high probability.

\begin{theorem}
\label{thm:manifold}

    Fix $0 < \sigma_\xi \le 1$, $\eta_0>0$, and confidence levels $\delta_1, \delta_2 \in (0,1/2)$. Suppose $d \ge 8\log(9/\delta_1)$.
    Choose a sufficiently large even width $m$ and the corresponding bias range $B_b$ as specified in Appendix~\ref{sec:proof-manifold}. For these choices, let $\varepsilon>0$ be sufficiently small and set $\eta=\eta_0\varepsilon^{-1/2}$. Then, for sufficiently large $n_1,n_2,T$, there exist suitable $B_A$ and $\lambda$ such that,
    with probability at least $1-\delta_1 - \delta_2$ over the samples, weight initializations, and SGD iterates,
    \begin{equation}\label{eqn:manifold-rate}
        \mathbb E_{x,\xi}\big[\|x-h_T(\tilde x)\|^2\big] - \mathcal R^\ast
        \lesssim \underbrace{\frac{\varepsilon d}{\sigma_\xi^2 m^2} + \frac{d}{n_1}}_{\mathrm{Phase~1~error}} 
        + \underbrace{\frac{1}{\delta_2\,\sigma_\xi^{12}}\, \tilde{\mathcal O}\Big(\frac{1}{m} + \frac{m}{n_2} + \frac{1}{\sqrt T}\Big).}_{\mathrm{Phase~2~error}} \notag
    \end{equation}
    Here $\lesssim$ hides factors depending only on $(f^\ast,\delta_1,\eta_0)$, and $\tilde{\mathcal O}$ hides factors polylogarithmic in $(m,n_2,T,1/\delta_2)$.
\end{theorem}

The first two terms arise from the discrepancy between the row space of $\hat Q$ in \eqref{eqn:manifold-row-orth} and the true signal subspace spanned by $V$. Conditional on $\hat Q$, the independent Phase~2 sample yields the latent random-feature regression problem in \eqref{eqn:manifold-rf-objective}. The remaining components account for Phase~2 function approximation, empirical estimation, and projected-SGD optimization, respectively.
The benchmark here is the ambient Bayes risk rather than the risk of a linear autoencoder or PCA. Thus the bound controls the approximation of the non-linear conditional mean $\mathbb E[x \mid \tilde x]$ from finite samples. %
The algorithm does not require the explicit formula for $f^\ast$ or a distribution-matched activation, although the theoretical hyperparameter choices and hidden constants depend on the analytical properties of $f^\ast$.
The detailed decomposition appears in \Cref{sec:app-curved-phase1,sec:app-curved-phase2}.

The following corollary establishes a joint scaling of the ambient dimension, feature width, sample size, and optimization steps under which the excess risk in \eqref{eqn:manifold-rate} vanishes asymptotically at the prescribed confidence level.

\begin{corollary}%
[High-probability Bayes consistency]\label{cor:manifold-bayes}
    Fix $0<\sigma_\xi\le1$, $\eta_0>0$, and $\delta_1,\delta_2\in(0,1/2)$. Set $n_1=n_2=T=n$. Let $m_n$ be even with $m_n=\Theta(n^\alpha)$, let $d_n=O(n^\gamma)$ with $d_n\ge8\log(9/\delta_1)$, and let $\varepsilon_n=\Theta(n^{-\beta})$. Suppose $\alpha \in (0,1)$, $\gamma \in [0,1)$, and $\beta > \max\{(4\alpha+2\gamma)/3,\gamma-2\alpha\}$.
    Then, there exist deterministic sequences of hyperparameters $B_b=B_{b,n}$, $B_A=B_{A,n}$, and $\lambda=\lambda_n$, chosen as in Appendix~\ref{sec:manifold-consistency},
    such that, for all sufficiently large $n$, with probability at least $1-\delta_1-\delta_2$, \[
        \mathbb E_{x,\xi}\big[\|x-h_T(\tilde x)\|^2\big] - \mathcal R^\ast = o(1).
    \]
    In particular, for fixed $d_n=d$ satisfying the dimension bound, any $0<\alpha<1$ is admissible with $\varepsilon_n=m_n^{-2}$.
\end{corollary}

The range $0<\alpha<1$ makes the Phase~2 approximation and estimation errors vanish. The bound on $\beta$ controls the Phase~1 nonlinear remainder and the initial encoder term as $d_n$ grows. The proof in \Cref{sec:manifold-consistency} verifies these conditions jointly.

\subsection{Proof Outline: Dynamical Analysis}\label{sec:manifold-proof-outline}

\paragraph{For the Phase 1.}
We study the effect of the update at Phase 1. 
To evaluate the subspace alignment, consider two-dimensional subspaces with orthonormal bases $V, \hat{V} \in \mathbb{R}^{d \times 2}$ and define
\begin{equation}\label{eqn:subspace-distance}
    d_{\mathrm{sub}}(\hat{V}, V) := \|V^\top \hat{V}_\perp\|_F = \frac{1}{\sqrt{2}} \|V V^\top - \hat{V} \hat{V}^\top\|_F,
\end{equation}
where the orthonormal columns of $\hat{V}_\perp$ span the orthogonal complement of the column space of $\hat{V}$.
This distance is invariant to the choice of bases and vanishes exactly when the two subspaces coincide.

The next lemma quantifies how accurately a single encoder gradient step recovers the true signal subspace from $\mathcal D_1$.

\begin{lemma}[Finite-sample subspace alignment]\label{lem:sample-sub-align}
    Fix $\delta_1\in(0,1/2)$, $\eta_0>0$, $\sigma_\xi>0$, and suppose $d\ge 8\log(9/\delta_1)$. Choose a sufficiently large even width $m$ and, for these fixed parameters, a sufficiently small $\varepsilon>0$. Set $\eta=\eta_0\varepsilon^{-1/2}$. Then, for sufficiently large $n_1$,
    with probability at least $1-\delta_1$ over the Phase~1 sample and weight initialization, $\hat B^{(1)}$ has full row rank and the matrix $\hat Q$ in \eqref{eqn:manifold-row-orth} satisfies
    \[
        d_{\mathrm{sub}}(\hat Q^\top, V) \lesssim \frac{\sqrt{\varepsilon d}}{m} + \sigma_\xi\sqrt{\frac{d}{n_1}} .
    \]
    Here $\lesssim$ hides factors depending only on $f^\ast$, $p$, $\delta_1$, and $\eta_0$.
\end{lemma}

The alignment mechanism follows from $S_x = V \Lambda V^\top$. At a sufficiently small initialization scale $\varepsilon$, $g_\theta$ is locally linear with Jacobian $\mathcal J$, so the leading component of the encoder update is \[
    B^{(0)} + 4\eta \mathcal J B^{(0)} S_x = B^{(0)} + 4\eta \mathcal J B^{(0)}V \Lambda V^\top.
\] The rows of the gradient-induced component therefore lie in the true subspace spanned by $V$. Since $f^\ast$ has degree $p\ge2$, the coordinates $z$ and $f^\ast(z)$ are linearly independent, so $\Lambda$ is positive definite with $c_1:=\lambda_{\min}(\Lambda)>0$. Combined with eigenvalues of $\mathcal J$ of order $m$, the aligned component attains a singular value of order $c_1m\sqrt{\varepsilon/d}$. Meanwhile, the component of $B^{(0)}$ orthogonal to $V$ remains bounded at order $\varepsilon$, which yields the first ratio $\sqrt{\varepsilon d}/m$. Replacing $S_x$ with its empirical counterpart introduces an empirical fluctuation scaling as $m \sqrt{\varepsilon/d} \cdot \sigma_\xi \sqrt{d/n_1}$. Since $\bar z$ is a polynomial of a Gaussian variable, $\|\bar z\|^2$ is sub-Weibull of order $1/p$, and the truncation remainders of this replacement are controlled by sub-Weibull concentration \citep{kuchibhotla2022moving}. Normalized against the aligned signal scale, this fluctuation produces the second rate $\sigma_\xi\sqrt{d/n_1}$.

The small initialization scale is used twice. It %
ensures that $B^{(0)}\tilde x$ lies in the locally linear regime of $g_\theta$ with high probability,
and it suppresses the orthogonal residual and higher-order nonlinear terms relative to the aligned gradient signal. 
The empirical results in \Cref{fig:align-full} are consistent with the predicted dependence on $\varepsilon$ and $m$.
Finally, because the signal singular values strictly dominate the residual perturbation, $\hat B^{(1)}$ has full row rank, , ensuring that the row-orthonormalization in \eqref{eqn:manifold-row-orth} is well defined. The explicit thresholds and proof are referred to \Cref{sec:app-curved-phase1}.

\paragraph{For the Phase 2.}
Conditional on $\hat Q$, \eqref{eqn:manifold-rf-objective} reduces training the output weights of $g_\theta$ to regression in the learned two-dimensional coordinates. 
Define the conditional-expectation target and its random-feature approximation error by
    $r_{\hat Q}(u) := \mathbb E[\hat Qx\mid \hat Q\tilde x=u]$,
and
\begin{equation}\label{eqn:manifold-Am}
    \mathcal A_m(\hat Q, \! W, \! b; \!B_A)
    \!:=\!\!\! \inf_{A\in\mathbb B_A} \!\mathbb E\big[\|r_{\hat Q}(\hat Q\tilde x)-A^\top\phi(\hat Q\tilde x)\|^2\big].
\end{equation}
Conditional-expectation orthogonality gives the exact decomposition
\begin{equation}\label{eqn:manifold-main-decomposition}
    \mathbb E\big[\|x-h_T(\tilde x)\|^2\big]-\mathcal R^\ast
    = \underbrace{\mathbb E \|x \!-\! \hat Q^\top r_{\hat Q}(\hat Q\tilde x)\|^2 \!-\! \mathcal R^\ast}_{\text{representation gap}} 
    + \underbrace{\mathbb E\|r_{\hat Q}(\hat Q\tilde x) \!-\! A_T^\top\phi(\hat Q\tilde x)\|^2}_{\text{latent regression error}}.
\end{equation}
The learned code is the Gaussian observation $\hat Q\tilde x = \hat QV\bar z + \sigma_\xi g$ with $g \sim \mathcal N(0,I_2)$. Comparing this projected observation with the ideal latent observation $\bar z+\sigma_\xi g$ shows that the representation gap is bounded by a fixed moment factor times $\sigma_\xi^{-2}d_{\mathrm{sub}}(\hat Q^\top,V)^2$.
Substituting the squared alignment bound in \Cref{lem:sample-sub-align} and using $\sigma_\xi\le1$ gives the two Phase~1 terms $\varepsilon d/(\sigma_\xi^2m^2)$ and $d/n_1$ in \eqref{eqn:manifold-rate}, up to fixed constants.

To control the latent regression error, we decouple it into function approximation, statistical estimation, regularization and optimization errors.
We bound the approximation error $\mathcal A_m$ using the Fourier-to-ReLU identity in \citet{klusowski2018approximation}. This identity represents a localized Bayes map as a continuous superposition of ReLU ridge functions, which we approximate by Monte Carlo sampling of random features. The approximation error depends on the second moment of the representing coefficients, which is controlled by a third-order Sobolev norm. 

To bound this norm, we localize each coordinate of $r_Q$ by a smooth cutoff supported on the ball $B_{2R}$ and equal to one on $B_R$. The $\ell$-th derivative of $r_Q$ are given by an $(\ell+1)$-th posterior cumulant, scaled by $\sigma_\xi^{-2\ell}$. Bounding these cumulants yields derivative bounds of order $\sigma_\xi^{-2\ell}(1+\|u\|)^{\ell+1}$ (\Cref{lem:bayes-map-derivatives}). Consequently, derivatives up to order three of the localized map are bounded by $\mathcal O(\sigma_\xi^{-6}R^4)$. Squaring this bound and integrating over the two-dimensional localization domain yields a squared Sobolev norm of order $\sigma_\xi^{-12}R^{10}$.

The bias range and the squared ReLU feature magnitude introduce additional factors of $R$ and $R^2$, respectively. Monte Carlo sampling of $m$ random features thus yields an approximation error of order $R^{13}/(\delta_2\sigma_\xi^{12}m)$ on $B_R$. Outside this ball, the approximation error is controlled by the weighted tail bound in \Cref{lem:manifold-tail}, which has an exponential factor $e^{-c_0R^{2/p}}$. Choosing $R=R_m\asymp(\log m)^{p/2}$ makes this factor at most $1/m$ and gives $\mathcal A_m = \mathcal O\left((\log m)^{13p/2}/(\delta_2\sigma_\xi^{12}m)\right)$ under the parameter choices in \Cref{cor:manifold-Am-rate}.

Conditioned on the realized features, ridge regression over $2m$ parameters incurs an estimation error of order $\tilde{\mathcal O}(m/n_2)$ via uniform empirical process concentration over $\mathbb B_A$. %
Choosing $\lambda$ to balance the regularization and optimization terms yields a combined bound of order $\widetilde{\mathcal O}(T^{-1/2})$. With the prescribed choices of $B_A$ and $\lambda$, the latent regression error is bounded by
\[
    \frac{1}{\delta_2\sigma_\xi^{12}}\, \widetilde{\mathcal O}\!\left(\frac1m + \frac{m}{n_2} + \frac{1}{\sqrt T}\right).
\]
Combining this bound with the representation gap in \eqref{eqn:manifold-main-decomposition} completes the proof sketch of \Cref{thm:manifold}. The detailed proof is provided in \Cref{sec:app-curved-phase2}.

\section{Application to Sphere Case}\label{sec:sphere}

\subsection{Setup}

We next consider a second example in which the data is supported on a low-dimensional sphere. Let $V\in\mathbb R^{d\times k}$ have orthonormal columns, where $2 \le k \ll d$, and assume \[
    z\sim\operatorname{Unif}(\mathbb S^{k-1}),
    \qquad x = Vz.
\] As in the \Cref{sec:manifold-setup}, the noisy input is $\tilde x = x + \xi$ where $\xi \sim \mathcal N(0,\sigma_\xi^2 I_d)$. 
We use the architecture and training procedure introduced in \Cref{sec:model,sec:training-algorithm} with bottleneck dimension $k$.
Phase~1 yields the row-orthonormalized encoder $\hat Q\in\mathbb R^{k\times d}$, and Phase~2 learns the output weights $A$ on an independent sample with fresh random features.

Two properties separate this model from the curved manifold. 
First, $\mathbb E[xx^\top] = V V^\top/k$ is isotropic within the signal subspace. %
The second moment identifies the signal subspace but does not characterize the nonlinear support. The
best linear denoiser is the scalar shrinkage $\tilde x \mapsto VV^\top \tilde x / (1+k\sigma_\xi^2)$, which leaves the norm of the reconstruction unconstrained.
Second, the Bayes denoiser of the exactly aligned code is explicit. 
When $Q=RV^\top$ for some $R\in O(k)$, the code is $Q\tilde x = Rz + \zeta$ with $\zeta \sim \mathcal N(0, \sigma_\xi^2 I_k)$, the posterior of $Rz$ is a von Mises--Fisher law, and its Bayes denoiser is given by \[
    f_k^\ast(u) = \frac{I_{k/2}(\|u\|/\sigma_\xi^2)} {I_{k/2-1}(\|u\|/\sigma_\xi^2)} \frac{u}{\|u\|}
\] where $I_{\nu}$ denotes the modified Bessel function of the first kind.
This radial contraction expresses the ambient Bayes risk as $\mathcal R^\ast=\mathbb E\|z-f_k^\ast(z+V^\top\xi)\|^2$, which serves as the exact benchmark in our experiments.
For a learned encoder, $\hat QV$ need not be orthogonal, and the target $r_{\hat Q}$ is generally not radial.
The analysis therefore does not use the form of $f_k^\ast$ and controls $r_{\hat Q}$ directly, as in the curved-manifold case.

\subsection{Analysis}

\begin{theorem}[Two-phase learning on a low-dimensional sphere]\label{thm:sphere} 
    Fix $0 < \sigma_\xi \le 1$, $\eta_0>0$, and confidence levels $\delta_1,\delta_2 \in (0,1/2)$. Suppose $d \ge \max\{k, 8\log(9/\delta_1)\}$. 
    Choose a sufficiently large even width $m$ and a corresponding bias range $B_b$ as specified in Appendix~\ref{sec:proof-sphere}. For these choices, let $\varepsilon>0$ be sufficiently small and set $\eta=\eta_0\varepsilon^{-1/2}$. Then, for sufficiently large $n_1,n_2,T$, there exist suitable $B_A$ and $\lambda$ such that,
    with probability at least $1-\delta_1 - \delta_2$ over the samples, weight initializations, and SGD iterates,
    \begin{equation}\label{eqn:sphere-rate}
        \mathbb E_{x,\xi}\big[\|x-h_T(\tilde x)\|^2\big] - \mathcal R^\ast
        \lesssim \underbrace{\frac{\varepsilon d}{\sigma_\xi^2 m^2} + \frac{d}{n_1}}_{\text{Phase 1 error}} 
        + \underbrace{\frac{1}{\delta_2\,\sigma_\xi^{4s_k}}\, \tilde{\mathcal O}\Big(\frac{1}{m} + \frac{m}{n_2} + \frac{1}{\sqrt T}\Big),}_{\text{Phase 2 error}} \notag
    \end{equation}
    where $s_k = \lceil (k+3)/2 \rceil$.
    Here $\lesssim$ hides factors depending only on $(k,\delta_1,\eta_0)$, %
    while $\widetilde{\mathcal O}$ hides factors polylogarithmic in $(m,n_2,T,1/\delta_2)$.
\end{theorem}

The bound has the form of \eqref{eqn:manifold-rate}, so Bayes consistency holds under the scaling of \Cref{cor:manifold-bayes}. 
All explicit thresholds and the proofs are referred to \Cref{sec:app-sphere}.

\paragraph{Comparison with the Curved Manifold.}
 
The Phase~1 analysis follows the same alignment mechanism as in \Cref{sec:manifold-proof-outline}, with $S_x=V\Lambda V^\top$ and $\Lambda=I_k/k$ for the sphere. Since $\|z\|=1$, the empirical latent second moment concentrates as an average of bounded matrices, while the terms involving Gaussian corruption are controlled using sub-exponential concentration (\Cref{lem:sph-sample-align}). As in the curved-manifold case, comparing the projected noisy observation with the ideal latent observation yields a representation-gap bound quadratic in the subspace error.

The main difference in Phase~2 lies in the random-feature approximation. In dimension $k$, the squared $L^2$ norm of the Fourier--ReLU representing coefficients is controlled by a Fourier integral weighted by $\|\xi\|^{k+3}$. This motivates the Sobolev order $s_k=\lceil(k+3)/2\rceil$, for which $s_k=3$ when $k\le3$. The bounded support of the clean latent code yields uniformly bounded posterior moments and hence derivative bounds of order $\sigma_\xi^{-2\ell}$ (\Cref{lem:sphere-bayes-map}). Consequently, derivatives up to order $s_k$ of the localized Bayes map are bounded by $\mathcal O(\sigma_\xi^{-2s_k})$. Squaring this bound and integrating over the $k$-dimensional localization domain $B_{2R}$ yields a squared Sobolev norm of order $\sigma_\xi^{-4s_k}R^k$. The bias range and squared feature envelope contribute the same additional factor of $R^3$ as in the curved-manifold case, resulting in a radius dependence of $R^{k+3}$. The sub-Gaussian tails of the noisy latent code also allow a localization radius of $R_m\asymp1+\sigma_\xi\sqrt{\log m}$. Together, these properties yield the dependence $(\log m)^{(k+3)/2}\sigma_\xi^{-4s_k}$ in the approximation bound.

The two models share a common analytical structure: subspace recovery through the second-moment structure of the clean signal, followed by latent approximation under suitable tail and derivative bounds. For the sphere, these properties follow from isotropy and bounded support.

\section{Experiments}\label{sec:exp}

We empirically evaluate whether our denoising autoencoder (DAE) reliably recovers the underlying signal subspace and approaches the Bayes-optimal denoiser. %
Implementation details are deferred to \Cref{sec:additional-exp}.

\subsection{Synthetic Experiments}\label{sec:exp-synthetic}

We set $d=100$ and $k=2$ and consider four target geometries: a linear Gaussian model, a circle, and two polynomial curves given by $\bar z=(z, \mathrm{He}_2(z)/\sqrt2)$ and $\bar z=(z, \mathrm{He}_5(z)/\sqrt{120})$ with $z\sim\mathcal N(0,1)$, where $\mathrm{He}_j$ denotes the probabilists' Hermite polynomial of degree $j$. 
By construction, both polynomial curves and the linear model possess identity latent second-moment matrices. %
To compare denoising performance with different signal strengths, we parameterize the noise level by the noise-to-signal ratio $\tau:=k\sigma_\xi^2/\mathbb E\|x\|^2$.
For the comparison across geometries, our %
estimator executes a single encoder gradient step on $n_1=2\cdot10^4$ samples, followed by projected SGD on an independent sample of size $n_2=2\cdot10^4$ using $m=512$ random features. We assess denoising performance via excess test mean squared error (MSE) relative to the Bayes denoiser, which is evaluated analytically for the linear and circular models and via numerical quadrature for the polynomial curves. We compare our autoencoder against several baselines: PCA, the optimal least-squares linear denoiser, bottleneck autoencoders with fixed ReLU or $\tanh$ activations, and the weight-tied skip-connection autoencoder of \citet{cui2023high}. %

\begin{figure*}[t]
  \centering
  \includegraphics[width=0.93\textwidth]{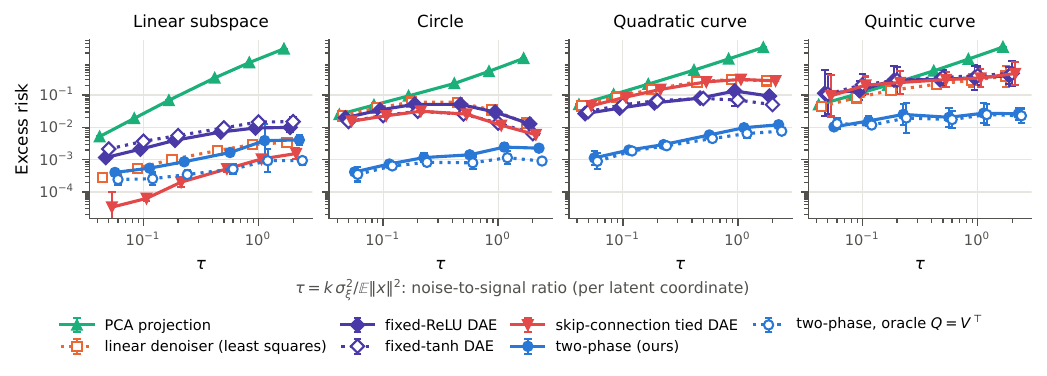}

  \vspace{-4mm}
  \caption{Excess denoising risk across four signal geometries. Points indicate geometric means across five independent runs, and error bars represent 95\% confidence intervals on a logarithmic scale.}
  \label{fig:geometry}
\end{figure*}

As shown in \Cref{fig:geometry}, our learned-link estimator consistently achieves the lowest excess risk across all nonlinear geometries and noise levels. %
The relative performance of the fixed-activation DAEs varies with the underlying geometry and noise level, whereas our estimator learns the latent denoising map without prescribing a geometry-specific nonlinearity. On linear Gaussian data, it also closely tracks the optimal linear denoiser.

Further encoder ablations in \Cref{fig:encoder-ablation} show that clean-data PCA followed by Phase~2 attains nearly oracle-level performance, whereas our encoder outperforms noisy-data PCA across most settings. Adding Phase~2 latent denoising to noisy-data PCA reduces the excess risk of linear PCA projection by a geometric-mean factor of approximately $16$ across $240$ paired runs. These results identify latent denoising, rather than subspace recovery alone, as a key component of the improvement over PCA. Our analysis explains how both components can be learned through gradient-based autoencoder training.

\begin{figure}[!t]
  \centering
  \includegraphics[width=0.5\linewidth]{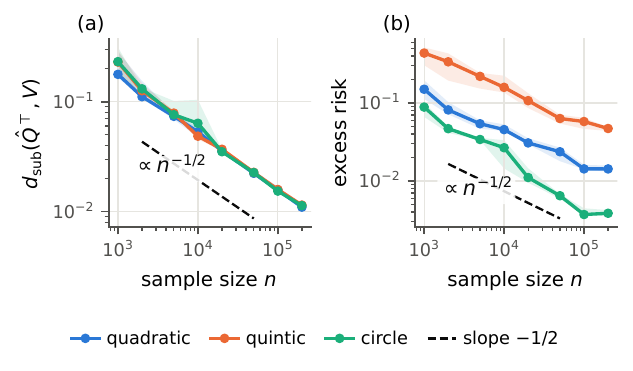}

  \vspace{-4mm}
  \caption{End-to-end convergence under joint scaling of $(n,m,\varepsilon,T)$ with $n_1=n_2=T=n$, $m\approx2\sqrt{n}$, and $\varepsilon=20/n$ ($d=100$, $k=2$, $\tau=0.5$). (a)~Subspace estimation error $d_{\mathrm{sub}}(\hat Q^\top,V)$. (b)~Excess denoising risk $\mathcal L(h_T)-\mathcal R^\ast$. Lines denote medians over ten independent runs, shaded bands represent interquartile ranges, and dashed lines indicate the reference scaling $n^{-1/2}$.}
  \label{fig:joint-scaling}
\end{figure}

Whereas \Cref{fig:geometry} compares denoising performance across different geometries and noise levels under a fixed training configuration, \Cref{fig:joint-scaling} examines the end-to-end convergence of the two-phase estimator under joint scaling of $(n,m,\varepsilon,T)$. Specifically, we set $n_1=n_2=T=n$, $m\approx 2\sqrt n$, and $\varepsilon=20/n$, with $\tau=0.5$, and evaluate the estimator across the nonlinear geometries. The fitted log--log slopes of the subspace error range from $-0.57$ to $-0.55$, while those of the total excess risk range from $-0.63$ to $-0.44$. These results are consistent with the leading $n^{-1/2}$ scaling of our bounds, up to logarithmic factors. The representation gap accounts for at most $1.6\%$ of the total excess risk at the largest sample size, indicating that latent regression becomes the dominant source of error. The separate dependence of subspace alignment on $\varepsilon$, $m$, $n_1$, and $\sigma_\xi$ is examined in \Cref{fig:align-full}, with further experiments on latent regression, joint training, and higher-dimensional geometries provided in \Cref{sec:additional-synthetic}.

We further examine the effect of misspecifying the bottleneck dimension. An underspecified bottleneck incurs a substantial excess risk, as predicted by \eqref{eqn:risk-underspecified}, whereas overspecification can increase the error of the subsequent regression despite a small representation gap. Detailed results across geometries and noise levels are provided in \Cref{fig:bottleneck-all-tau}.

\subsection{MNIST Denoising}\label{sec:exp-mnist}

Following the setup of \citet{cui2023high}, we evaluate MNIST digits 1 and 7 \citep{lecun1998gradient} under the corruption model $y = \sqrt{1-\Delta}\,x + \sqrt\Delta\,\xi$ parameterized by the noise level $\Delta$. The skip-connection DAE receives $y$ as in the original protocol, while the other estimators use $\tilde x=y/\sqrt{1-\Delta}$ to match our additive noise model. 

\begin{figure}[!t]
    \centering
    \includegraphics[width=0.7\linewidth]{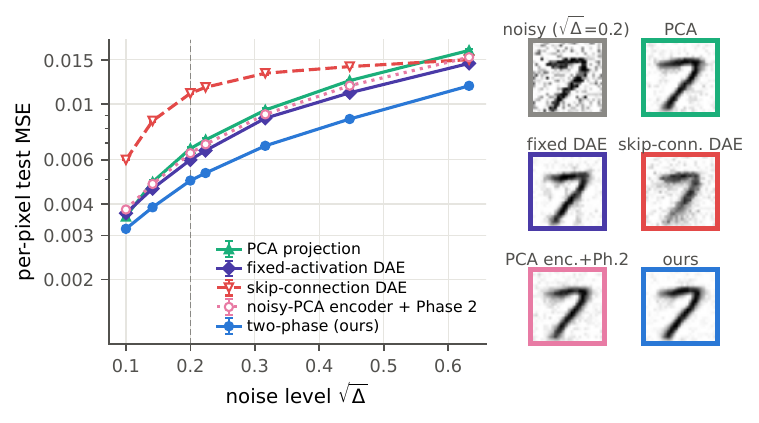}
    
    \vspace{-4mm}
    \caption{Denoising performance on MNIST digits 1 and 7 with $n=784$ training images. (Left) Per-pixel test MSE. Points denote means over five independent runs, and error bars indicate 95\% confidence intervals. Our two-phase estimator uses $m=2048$ in both phases. (Right) Denoising reconstructions of a representative test image at corruption level $\Delta=0.04$.}
    \label{fig:mnist}
\end{figure}

For our two-phase estimator, we split the 784 training samples equally between the two phases.
For comparison with a theoretically characterized denoising architecture, we follow the original width-one skip-connection DAE setting of \citet{cui2023high}, whose asymptotic denoising risk derived under a Gaussian-mixture model also exhibits empirical agreement on MNIST.
As shown in \Cref{fig:mnist}, our DAE %
achieves lower test MSE across the evaluated noise levels than PCA, fixed-activation autoencoders, and the original width-one skip-connection DAE. Under identical Phase~2 training, our one-step encoder also outperforms the noisy-data PCA encoder. Further comparisons with capacity-tuned skip-connection DAEs and an analysis of feature width selection are provided in \Cref{sec:additional-mnist}.

\section{Conclusion}

We studied a denoising bottleneck autoencoder of the form $B^\top g_\theta(B\tilde x)$, where $g_\theta$ is a two-layer ReLU link learned in the latent space across two canonical geometries: a polynomial curve embedded in a two-dimensional signal subspace and a uniform sphere in a $k$-dimensional signal subspace. Under both models, a single encoder update approximately recovers the signal subspace, after which row-orthonormalization and fresh random-feature regression via projected SGD fit the conditional expectation in the learned latent coordinates. %
Our finite-sample bounds establish convergence to the ambient Bayes risk, while a complementary lower bound shows that an underspecified bottleneck incurs strictly positive excess risk under a tied linear decoder.

Experiments demonstrate that the learned latent map adapts to different signal geometries without prescribing a geometry-specific activation. Encoder ablations further show that learning the latent denoising map substantially improves upon PCA projection, and the joint-scaling experiment exhibits end-to-end convergence consistent with the predicted scaling. The MNIST results provide an empirical assessment beyond the analyzed models. The guarantees rely on two-phase training with independent samples and %
structural assumptions on the data distribution that permit quantitative control of the Bayes denoiser. Developing finite-sample guarantees for joint training setting and extending the analysis to broader data distributions remain open.

\bibliography{main}

\begin{thebibliography}{40}
\providecommand{\natexlab}[1]{#1}
\providecommand{\url}[1]{\texttt{#1}}
\expandafter\ifx\csname urlstyle\endcsname\relax
  \providecommand{\doi}[1]{doi: #1}\else
  \providecommand{\doi}{doi: \begingroup \urlstyle{rm}\Url}\fi

\bibitem[Agostinelli et~al.(2014)Agostinelli, Hoffman, Sadowski, and
  Baldi]{agostinelli2014apl}
Forest Agostinelli, Matthew Hoffman, Peter Sadowski, and Pierre Baldi.
\newblock Learning activation functions to improve deep neural networks.
\newblock \emph{arXiv preprint arXiv:1412.6830}, 2014.

\bibitem[Apicella et~al.(2021)Apicella, Donnarumma, Isgr{\`o}, and
  Prevete]{apicella2021survey}
Andrea Apicella, Francesco Donnarumma, Francesco Isgr{\`o}, and Roberto
  Prevete.
\newblock A survey on modern trainable activation functions.
\newblock \emph{Neural Networks}, 138:\penalty0 14--32, 2021.

\bibitem[Ba et~al.(2022)Ba, Erdogdu, Suzuki, Wang, Wu, and Yang]{ba2022high}
Jimmy Ba, Murat~A Erdogdu, Taiji Suzuki, Zhichao Wang, Denny Wu, and Greg Yang.
\newblock High-dimensional asymptotics of feature learning: How one gradient
  step improves the representation.
\newblock In \emph{Advances in Neural Information Processing Systems},
  volume~35, pages 37932--37946, 2022.

\bibitem[Baldi and Hornik(1989)]{baldi1989neural}
Pierre Baldi and Kurt Hornik.
\newblock Neural networks and principal component analysis: Learning from
  examples without local minima.
\newblock \emph{Neural Networks}, 2\penalty0 (1):\penalty0 53--58, 1989.

\bibitem[Bao et~al.(2020)Bao, Lucas, Sachdeva, and Grosse]{bao2020regularized}
Xuchan Bao, James Lucas, Sushant Sachdeva, and Roger~B. Grosse.
\newblock Regularized linear autoencoders recover the principal components,
  eventually.
\newblock In \emph{Advances in Neural Information Processing Systems},
  volume~33, pages 6971--6981, 2020.

\bibitem[Bardone and Goldt(2024)]{bardone2024stairs}
Lorenzo Bardone and Sebastian Goldt.
\newblock Sliding down the stairs: How correlated latent variables accelerate
  learning with neural networks.
\newblock In \emph{International Conference on Machine Learning}, volume 235,
  pages 3024--3045. PMLR, 2024.

\bibitem[Bourlard and Kamp(1988)]{bourlard1988auto}
Herv{\'e} Bourlard and Yves Kamp.
\newblock Auto-association by multilayer perceptrons and singular value
  decomposition.
\newblock \emph{Biological Cybernetics}, 59:\penalty0 291--294, 1988.

\bibitem[Chen et~al.(2023)Chen, Huang, Zhao, and Wang]{chen2023score}
Minshuo Chen, Kaixuan Huang, Tuo Zhao, and Mengdi Wang.
\newblock Score approximation, estimation and distribution recovery of
  diffusion models on low-dimensional data.
\newblock In \emph{International Conference on Machine Learning}, volume 202,
  pages 4672--4712. PMLR, 2023.

\bibitem[Cui and Zdeborov{\'a}(2023)]{cui2023high}
Hugo Cui and Lenka Zdeborov{\'a}.
\newblock High-dimensional asymptotics of denoising autoencoders.
\newblock In \emph{Advances in Neural Information Processing Systems},
  volume~36, pages 11850--11890, 2023.

\bibitem[Cui et~al.(2024)Cui, Krzakala, Vanden-Eijnden, and
  Zdeborov{\'a}]{cui2024flow}
Hugo Cui, Florent Krzakala, Eric Vanden-Eijnden, and Lenka Zdeborov{\'a}.
\newblock Analysis of learning a flow-based generative model from limited
  sample complexity.
\newblock In \emph{International Conference on Learning Representations}, 2024.

\bibitem[Cui et~al.(2025)Cui, Pehlevan, and Lu]{cui2025solvable}
Hugo Cui, Cengiz Pehlevan, and Yue Lu.
\newblock A solvable model of learning generative diffusion: Theory and
  insights.
\newblock In \emph{Advances in Neural Information Processing Systems},
  volume~38, pages 5253--5296, 2025.

\bibitem[Damian et~al.(2022)Damian, Lee, and Soltanolkotabi]{damian2022neural}
Alexandru Damian, Jason Lee, and Mahdi Soltanolkotabi.
\newblock Neural networks can learn representations with gradient descent.
\newblock In \emph{Conference on Learning Theory}, volume 178, pages
  5413--5452. PMLR, 2022.

\bibitem[Edelman(1988)]{edelman1988eigenvalues}
Alan Edelman.
\newblock Eigenvalues and condition numbers of random matrices.
\newblock \emph{SIAM Journal on Matrix Analysis and Applications}, 9\penalty0
  (4):\penalty0 543--560, 1988.

\bibitem[Epstein and Meir(2019)]{epstein2019generalization}
Baruch Epstein and Ron Meir.
\newblock Generalization bounds for unsupervised and semi-supervised learning
  with autoencoders.
\newblock \emph{arXiv preprint arXiv:1902.01449}, 2019.

\bibitem[Guo et~al.(2011)Guo, Wu, Shitz, and Verdú]{guo2011estimation}
Dongning Guo, Yihong Wu, Shlomo~S. Shitz, and Sergio Verdú.
\newblock Estimation in {G}aussian noise: Properties of the minimum mean-square
  error.
\newblock \emph{IEEE Transactions on Information Theory}, 57\penalty0
  (4):\penalty0 2371--2385, 2011.

\bibitem[Harvey et~al.(2019)Harvey, Liaw, Plan, and Randhawa]{harvey2019tight}
Nicholas J.~A. Harvey, Christopher Liaw, Yaniv Plan, and Sikander Randhawa.
\newblock Tight analyses for non-smooth stochastic gradient descent.
\newblock In \emph{Conference on Learning Theory}, volume~99, pages 1579--1613.
  PMLR, 2019.

\bibitem[He et~al.(2015)He, Zhang, Ren, and Sun]{he2015prelu}
Kaiming He, Xiangyu Zhang, Shaoqing Ren, and Jian Sun.
\newblock Delving deep into rectifiers: Surpassing human-level performance on
  imagenet classification.
\newblock In \emph{IEEE International Conference on Computer Vision (ICCV)},
  pages 1026--1034, 2015.

\bibitem[Hinton and Salakhutdinov(2006)]{hinton2006reducing}
Geoffrey~E. Hinton and Ruslan~R. Salakhutdinov.
\newblock Reducing the dimensionality of data with neural networks.
\newblock \emph{Science}, 313\penalty0 (5786):\penalty0 504--507, 2006.

\bibitem[Klusowski and Barron(2018)]{klusowski2018approximation}
Jason~M. Klusowski and Andrew~R. Barron.
\newblock Approximation by combinations of {ReLU} and squared {ReLU} ridge
  functions with $\ell^1$ and $\ell^0$ controls.
\newblock \emph{IEEE Transactions on Information Theory}, 64\penalty0
  (12):\penalty0 7649--7656, 2018.

\bibitem[K{\"o}gler et~al.(2024)K{\"o}gler, Shevchenko, Hassani, and
  Mondelli]{koglercompression}
Kevin K{\"o}gler, Aleksandr Shevchenko, Hamed Hassani, and Marco Mondelli.
\newblock Compression of structured data with autoencoders: Provable benefit of
  nonlinearities and depth.
\newblock In \emph{International Conference on Machine Learning}, volume 235,
  pages 24964--25015. PMLR, 2024.

\bibitem[Kuchibhotla and Chakrabortty(2022)]{kuchibhotla2022moving}
Arun~Kumar Kuchibhotla and Abhishek Chakrabortty.
\newblock Moving beyond sub-{G}aussianity in high-dimensional statistics:
  Applications in covariance estimation and linear regression.
\newblock \emph{Information and Inference: A Journal of the IMA}, 11\penalty0
  (4):\penalty0 1389--1456, 2022.

\bibitem[Laurent and Massart(2000)]{laurent2000adaptive}
Beatrice Laurent and Pascal Massart.
\newblock Adaptive estimation of a quadratic functional by model selection.
\newblock \emph{The Annals of Statistics}, 28\penalty0 (5):\penalty0
  1302--1338, 2000.

\bibitem[Leban(2025)]{leban2025score}
Andrej Leban.
\newblock Distributional autoencoders know the score.
\newblock In \emph{Advances in Neural Information Processing Systems},
  volume~38, pages 113051--113086, 2025.

\bibitem[LeCun et~al.(1998)LeCun, Bottou, Bengio, and
  Haffner]{lecun1998gradient}
Yann LeCun, Léon Bottou, Yoshua Bengio, and Patrick Haffner.
\newblock Gradient-based learning applied to document recognition.
\newblock \emph{Proceedings of the IEEE}, 86\penalty0 (11):\penalty0
  2278--2234, 1998.

\bibitem[Lee et~al.(2021)Lee, Kwon, and Park]{lee2021nrae}
Yonghyeon Lee, Hyeokjun Kwon, and Frank Park.
\newblock Neighborhood reconstructing autoencoders.
\newblock In \emph{Advances in Neural Information Processing Systems},
  volume~34, pages 536--546, 2021.

\bibitem[Liu et~al.(2024)Liu, Havrilla, Lai, and Liao]{liu2024deep}
Hao Liu, Alex Havrilla, Rongjie Lai, and Wenjing Liao.
\newblock Deep nonparametric estimation of intrinsic data structures by chart
  autoencoders: Generalization error and robustness.
\newblock \emph{Applied and Computational Harmonic Analysis}, 68:\penalty0
  101602, 2024.

\bibitem[Mendes et~al.(2026)Mendes, Bardone, Koller, Moreira, Erba, Troiani,
  and Zdeborov{\'a}]{conde2026solvable}
Vicente~Conde Mendes, Lorenzo Bardone, C{\'e}dric Koller, Jorge~Medina Moreira,
  Vittorio Erba, Emanuele Troiani, and Lenka Zdeborov{\'a}.
\newblock A solvable high-dimensional model where nonlinear autoencoders learn
  structure invisible to {PCA} while test loss misaligns with generalization.
\newblock In \emph{International Conference on Machine Learning}, 2026.

\bibitem[Nguyen(2021)]{nguyen2021meanfield}
Phan-Minh Nguyen.
\newblock Analysis of feature learning in weight-tied autoencoders via the mean
  field lens.
\newblock \emph{arXiv preprint arXiv:2102.08373}, 2021.

\bibitem[Nguyen et~al.(2019)Nguyen, Wong, and Hegde]{nguyen2019dynamics}
Thanh~V. Nguyen, Raymond K.~W. Wong, and Chinmay Hegde.
\newblock On the dynamics of gradient descent for autoencoders.
\newblock In \emph{International Conference on Artificial Intelligence and
  Statistics}, volume~89, pages 2858--2867. PMLR, 2019.

\bibitem[Payaro and Palomar(2009)]{payaro2009hessian}
Miquel Payaro and Daniel~P. Palomar.
\newblock Hessian and concavity of mutual information, differential entropy,
  and entropy power in linear vector {G}aussian channels.
\newblock \emph{IEEE Transactions on Information Theory}, 55\penalty0
  (8):\penalty0 3613--3628, 2009.

\bibitem[Refinetti and Goldt(2022)]{refinetti2022dynamics}
Maria Refinetti and Sebastian Goldt.
\newblock The dynamics of representation learning in shallow, non-linear
  autoencoders.
\newblock In \emph{International Conference on Machine Learning}, pages
  18499--18519. PMLR, 2022.

\bibitem[Ricci et~al.(2025)Ricci, Bardone, and Goldt]{ricci2025ica}
Fabiola Ricci, Lorenzo Bardone, and Sebastian Goldt.
\newblock Feature learning from non-gaussian inputs: The case of independent
  component analysis in high dimensions.
\newblock In \emph{International Conference on Machine Learning}, volume 267,
  pages 51614--51639. PMLR, 2025.

\bibitem[Rifai et~al.(2011)Rifai, Vincent, Muller, Glorot, and
  Bengio]{rifai2011contractive}
Salah Rifai, Pascal Vincent, Xavier Muller, Xavier Glorot, and Yoshua Bengio.
\newblock Contractive auto-encoders: Explicit invariance during feature
  extraction.
\newblock In \emph{International Conference on Machine Learning}, pages
  833--840, 2011.

\bibitem[Shen and Meinshausen(2024)]{shen2024dpa}
Xinwei Shen and Nicolai Meinshausen.
\newblock Distributional principal autoencoders.
\newblock \emph{arXiv preprint arXiv:2404.13649}, 2024.

\bibitem[Shevchenko et~al.(2023)Shevchenko, K{\"o}gler, Hassani, and
  Mondelli]{shevchenko2023fundamental}
Aleksandr Shevchenko, Kevin K{\"o}gler, Hamed Hassani, and Marco Mondelli.
\newblock Fundamental limits of two-layer autoencoders, and achieving them with
  gradient methods.
\newblock In \emph{International Conference on Machine Learning}, volume 202,
  pages 31151--31209. PMLR, 2023.

\bibitem[Sz{\'e}kely et~al.(2024)Sz{\'e}kely, Bardone, Gerace, and
  Goldt]{szekely2024higherorder}
Eszter Sz{\'e}kely, Lorenzo Bardone, Federica Gerace, and Sebastian Goldt.
\newblock Learning from higher-order correlations, efficiently: Hypothesis
  tests, random features, and neural networks.
\newblock In \emph{Advances in Neural Information Processing Systems},
  volume~37, pages 78479--78522, 2024.

\bibitem[Tropp(2015)]{tropp2015introduction}
Joel~A Tropp.
\newblock An introduction to matrix concentration inequalities.
\newblock \emph{Foundations and Trends in Machine Learning}, 8\penalty0
  (1-2):\penalty0 1--230, 2015.

\bibitem[Vershynin(2026)]{vershynin2018high}
Roman Vershynin.
\newblock \emph{High-Dimensional Probability: An Introduction with Applications
  in Data Science}.
\newblock Cambridge Series in Statistical and Probabilistic Mathematics.
  Cambridge University Press, Cambridge, 2 edition, 2026.

\bibitem[Vincent et~al.(2008)Vincent, Larochelle, Bengio, and
  Manzagol]{vincent2008extracting}
Pascal Vincent, Hugo Larochelle, Yoshua Bengio, and Pierre-Antoine Manzagol.
\newblock Extracting and composing robust features with denoising autoencoders.
\newblock In \emph{International Conference on Machine Learning}, pages
  1096--1103, 2008.

\bibitem[Vincent et~al.(2010)Vincent, Larochelle, Lajoie, Bengio, and
  Manzagol]{vincent2010stacked}
Pascal Vincent, Hugo Larochelle, Isabelle Lajoie, Yoshua Bengio, and
  Pierre-Antoine Manzagol.
\newblock Stacked denoising autoencoders: Learning useful representations in a
  deep network with a local denoising criterion.
\newblock \emph{Journal of Machine Learning Research}, 11:\penalty0 3371--3408,
  2010.

\end{thebibliography}
\bibliographystyle{plainnat}

\clearpage
\appendix
\thispagestyle{empty}

\setcounter{equation}{0}
\setcounter{theorem}{0}
\renewcommand{\theequation}{S\arabic{equation}}
\renewcommand{\theHequation}{S.\arabic{equation}}
\renewcommand{\thetheorem}{S\arabic{theorem}}
\renewcommand{\thedefinition}{S\arabic{definition}}
\renewcommand{\thefigure}{S\arabic{figure}}
\renewcommand{\thetable}{S\arabic{table}}

\section{Proof Outline and Notation}\label{sec:app-outline}

This supplement provides the detailed arguments for the two-phase learning guarantees in \Cref{thm:manifold,thm:sphere}. The proofs follow the training procedure in \Cref{alg:layerwise}. Phase~1 establishes that a single encoder update identifies the signal subspace up to a finite-sample error. Phase~2 conditions on the resulting representation and learns the corresponding latent Bayes denoiser by random-feature regression.

\paragraph{Phase~1 and Phase~2 notation.}
For a matrix $A$, we write $\|A\|$ for its operator norm and $\|A\|_F$ for its Frobenius norm.
Both phases use the same width $m$ and the same bottleneck architecture. Phase~1 uses the symmetrically initialized, weight-tied link to update the encoder matrix. In Phase~2, the encoder is fixed after row orthonormalization, fresh width-$m$ random features are drawn, and the output weights are trained. We write $n_1$ and $n_2$ for the sizes of the independent samples used in the two phases. Within a result concerning only one phase, $n$ denotes that phase's sample size. For the joint scalings in \Cref{sec:manifold-consistency,sec:sphere-consistency}, $m_n$, $d_n$, and $\varepsilon_n$ denote the width, ambient dimension, and encoder initialization scale at sample size $n$. Their power-law exponents are $\alpha$, $\gamma$, and $\beta$, respectively.

Let $Q$ denote an arbitrary fixed row-orthonormal matrix with two rows in the curved-manifold model and $k$ rows in the spherical model. Write $P_Q:=Q^\top Q$, $Y:=Qx$, and $U:=Q\tilde x$, and let $\mathsf P_Y$ denote the law of $Y$. On the Phase~1 full-row-rank event, the trained encoder in \eqref{eqn:manifold-row-orth} is $\hat Q$. Its projected pair is $\hat Y:=\hat Qx$ and $\hat U:=\hat Q\tilde x$. For either fixed $Q$ or the realized $\hat Q$, the population regression target is
\[
    r_Q(u):=\mathbb E[Y\mid U=u].
\]
We use $\mathcal R^\ast = \mathbb E\|x-\mathbb E[x\mid\tilde x]\|^2$ for the ambient Bayes risk and define
\[
    \mathcal R_Q :=\mathbb E\big[\|(I_d-P_Q)x\|^2\big] + \mathbb E\big[\|Y-r_Q(U)\|^2\big].
\]
For any measurable latent predictor $a$, orthogonality of conditional
expectation gives the exact decomposition
\begin{equation}\label{eqn:appendix-risk-roadmap}
    \mathbb E\big[\|x-Q^\top a(U)\|^2\big]-\mathcal R^\ast
    = \big(\mathcal R_Q-\mathcal R^\ast\big) +\mathbb E\big[\|r_Q(U)-a(U)\|^2\big].
\end{equation}
For $Q=\hat Q$, the first term measures the excess risk induced by restricting the denoiser to the learned representation. %
The second is the error of learning the optimal predictor within that subspace. In both models, we bound the latter by separating random-feature approximation, finite-sample estimation, regularization, and optimization errors.

\paragraph{Organization of the proofs.}
\Cref{sec:app-curved-phase1} proves the one-step alignment results for the curved manifold model, deriving the finite-sample bound of \Cref{lem:sample-sub-align}.
\Cref{sec:app-curved-phase2} controls the representation error and the latent regression problem, bounds the random-feature approximation term, and assembles the proof of \Cref{thm:manifold}.
\Cref{sec:app-sphere} gives the corresponding spherical analysis: the explicit Bayes denoiser, subspace alignment, random-feature approximation, and the proofs of \Cref{thm:sphere}.
The concentration and random-feature results shared by these arguments are collected in \Cref{sec:app-tools}. 
\Cref{sec:bottleneck-lower-bound} establishes a positive Bayes excess-risk lower bound when the bottleneck dimension is smaller than the signal subspace dimension.
A detailed comparison with prior work appears in \Cref{sec:app-related}.

\paragraph{Conditioning and probability statements.}
Phase~2 results are stated for a fixed row-orthonormal $Q$ and applied at $Q=\hat Q$ conditionally on a Phase~1 outcome. The independence of the second sample and the fresh random features then permits their conditional guarantees to be combined with the Phase~1 success probability. Whenever the random-feature approximation bound is invoked in addition to a regression bound, its failure probability is accounted for separately.

\section{Curved Manifold: Phase 1}\label{sec:app-curved-phase1}

We prove that an one-step encoder update identifies the two-dimensional subspace containing the polynomial curve. The argument consists of two steps: first, the symmetrically initialized link renders the link linear near the origin, which exposes an aligned component of the population gradient; second, this component remains dominant when replacing the population gradient with its empirical counterpart. Throughout this section, $m$ and $n$ denote the width and sample size in Phase~1, respectively.

\subsection{Local linearity of the initialized link}\label{sec:proof_Eloc}

Fix a failure probability $\delta_{\mathrm{init}}\in(0,1)$. We begin by constructing an initialization event that holds with probability at least $1-\delta_{\mathrm{init}}$, on which the activation pattern is constant in a neighborhood of the origin. This event will serve as a common conditioning event for both the population and empirical gradient analyses.

Recall that the \(m/2\) distinct neuron parameters satisfy \[
    w_i\overset{\mathrm{i.i.d.}}{\sim} \mathcal{N}(0,I_2/2),
    \qquad
    b_i\overset{\mathrm{i.i.d.}}{\sim} \operatorname{Unif}([-B_b,B_b]),
    \qquad
    i=1,\dots,m/2,
\] and the remaining neurons are defined by $w_{i+m/2}=-w_i$ and $b_{i+m/2}=b_i$. Because the hidden biases $b_i$ are drawn from a continuous distribution, we have $b_i \neq 0$ for all $i$ almost surely. Define \[
    \gamma_b:=\min_{1\le i\le m/2}|b_i|,
    \qquad
    \gamma_W:=\max_{1\le i\le m/2}\|w_i\|,
    \qquad
    r:=\frac{\gamma_b}{2\gamma_W}.
\] 
Since $\mathbb P(|b_i|<t)=t/B_b$ for $t \in [0, B_b]$, a union bound over the $m/2$ distinct biases gives $\mathbb P(\gamma_b<t) \le mt/(2B_b)$. Taking $t=2\delta_{\mathrm{init}}B_b/(3m)$ yields
\begin{equation}\label{eqn:local-bias-event}
    \mathbb P\left( \gamma_b \ge \frac{2\delta_{\mathrm{init}}B_b}{3m} \right) \ge 1-\frac{\delta_{\mathrm{init}}}{3}.
\end{equation}
Furthermore, because $\|w_i\|^2\sim\chi_2^2/2$, $\mathbb P(\|w_i\|>\rho)=\exp(-\rho^2)$ for $\rho \ge 0$. Another union bound gives $\mathbb P(\gamma_W>\rho) \le (m/2)\exp(-\rho^2)$. Taking $\rho = \sqrt{\log({3m}/\delta_{\mathrm{init}})}$ gives
\begin{equation}\label{eqn:local-row-event}
    \mathbb P\left( \gamma_W \le \sqrt{\log\frac{3m}{\delta_{\mathrm{init}}}} \right) \ge 1-\frac{\delta_{\mathrm{init}}}{6}.
\end{equation}

We define the localization event $\mathcal E_{\mathrm{loc}}$ by
\[
    \mathcal E_{\mathrm{loc}} := \left\{ \gamma_b \ge \frac{2\delta_{\mathrm{init}}B_b}{3m} \right\} \cap \left\{ \gamma_W \le \sqrt{\log\frac{3m}{\delta_{\mathrm{init}}}} \right\}.
\]
A union bound over the complements of \eqref{eqn:local-bias-event} and \eqref{eqn:local-row-event} immediately gives \[
    \mathbb P(\mathcal E_{\mathrm{loc}}) \ge 1-\frac{\delta_{\mathrm{init}}}{2},
\] and, on $\mathcal E_{\mathrm{loc}}$,
\begin{equation}\label{eqn:rmin}
    r \ge r_{\min} := \frac{\delta_{\mathrm{init}}B_b}{3m\sqrt{\log(3m/\delta_{\mathrm{init}})}}.
\end{equation}

For every $\|y\|\le r$ and every neuron, \[
    |w_i^\top y| \le \gamma_Wr = \frac{\gamma_b}{2} \le \frac{|b_i|}{2}.
\] Thus $w_i^\top y+b_i$ has the same sign as $b_i$, and the activation pattern is constant throughout $\{y:\|y\|\le r\}$. 
Adopting the convention $\sigma'(u)=\mathbb I_{\{u>0\}}$, the weight-tied structure gives \[
    \quad
    \mathcal{J} := \nabla g_\theta(0) = 2\sum_{i=1}^{m/2} \sigma^\prime(b_i)w_i w_i^\top \succeq 0
\] almost surely. We therefore obtain, for any $y$ satisfying $\|y\| \le r$ \[
    g_\theta(y) = g_\theta(0)+\mathcal Jy = \mathcal Jy
\] where \(g_\theta(0)=0\) follows from the symmetric initialization.
Furthermore, let we denote $\|\mathcal J\| \le L_g := \|W\|^2$.

\subsection{One-step population decomposition} \label{sec:proof_pop_dynamics}

We next characterize the signal component of a population gradient step. The local-linearity event permits an exact calculation on a high-probability region of the noisy input space. The complementary region contributes a tail remainder.

Define the population loss by $\tilde{\mathcal{L}}(B) := \mathbb{E}_{x,\xi}[\|x - B^\top g_\theta(B\tilde{x})\|^2]$, and consider a single population gradient step
\begin{equation}\label{eqn:pop-update}
    B^{(1)} = B^{(0)} - \eta \, \nabla_B \tilde{\mathcal L}(B^{(0)}), 
    \qquad \eta > 0.
\end{equation}
We choose a sufficiently small initialization scale $\|B^{(0)}\|=\varepsilon$ so that the latent representation $B^{(0)}\tilde x$ concentrates in the locally linear region of $g_\theta$ near the origin.

Let $q_\varepsilon$ denote the explicit tail bound satisfying
\begin{equation}\label{eqn:pop-tail-asymptotic}
    \mathbb{P}\!\left( \|\tilde{x}\| > \frac{r}{2\varepsilon} \right) \le q_\varepsilon,
    \qquad q_\varepsilon = \mathcal{O}\!\left( e^{-c\varepsilon^{-2/p}}\right)
    \quad \text{as } \varepsilon \downarrow 0,
\end{equation}
for some $c>0$ and fixed $m$, $d$, and $\sigma_\xi$.

\begin{lemma}[One-step population decomposition]\label{lem:pop_dynamics}
    Condition on $\mathcal E_{\mathrm{loc}}$, and let $B^{(0)}\in\mathbb R^{2\times d}$ satisfy $\|B^{(0)}\|_{F} = \varepsilon$. For every $\varepsilon > 0$ and every $\eta\ge0$, the update \eqref{eqn:pop-update} admits the decomposition
    \begin{equation}\label{eqn:pop-decomp}
        B^{(1)} = MV^\top+E, \quad M := B^{(0)}V + 4\eta\mathcal J B^{(0)}V\Lambda \in \mathbb{R}^{2 \times 2}.
    \end{equation}
    The residual $E \in \mathbb{R}^{2 \times d}$ satisfies, for a constant $C > 0$ depending only on $f^\ast$
    \[
        \|E\|_F \le \varepsilon + C \, \eta \, L_g^2 (1+d\sigma_\xi^2)\varepsilon^3
        + C \eta \left[ L_g(1+d\sigma_\xi^2)^{1/2}\varepsilon + L_g^2(1+d\sigma_\xi^2)\varepsilon^3 \right]
        q_\varepsilon^{1/2}.
    \]
\end{lemma}

The decomposition identifies the source of one-step alignment. The leading gradient term depends on the data only through $S_x = V\Lambda V^\top$ and therefore lies in the row space of $V^\top$. The dominant misaligned term is the orthogonal component inherited from $B^{(0)}$. The remaining tail term is exponentially small in $\varepsilon^{-2/p}$.

\begin{proof}
Throughout the proof, we condition on a realization of $(W,b)$ in $\mathcal E_{\mathrm{loc}}$. Consequently, $\mathcal J$, $r$, and $L_g$ are fixed, and all expectations are taken only over the data and noise.

\textbf{Step 1: Local linearity on the truncated data region.}
Let $B^{(0)} \in \mathbb{R}^{2 \times d}$ satisfy $\|B^{(0)}\|_F = \varepsilon$. Define the neighborhood $\mathcal{N}_{\varepsilon} := \{B \in \mathbb{R}^{2 \times d}: \|B - B^{(0)}\|_{F} \leq \varepsilon/2 \}$, and the event $\Omega_{0} = \{\|\tilde{x}\| \leq r/(2\varepsilon) \}$. For every $B \in \mathcal{N}_{\varepsilon}$ and every $\tilde{x} \in \Omega_0$, we have $\|B \tilde{x}\| \le \|B\|_F \|\tilde{x}\| \le 3 r/4 < r$. The local linear representation established in \Cref{sec:proof_Eloc} therefore gives \[
    g_{\theta}(B\tilde{x}) = g_{\theta}(0) + \mathcal{J} B \tilde{x}
    = \mathcal{J} B \tilde{x},
    \qquad B \in \mathcal{N}_\varepsilon \text{ and } \tilde{x} \in \Omega_0.
\]

Since $r\ge r_{\min}$ on $\mathcal E_{\mathrm{loc}}$, $\Omega_0^c \subseteq \{ \|\tilde x\| > r_{\min}/(2\varepsilon) \}$. Consequently, the definition of $q_\varepsilon$ in \eqref{eqn:pop-tail-asymptotic} gives $\mathbb P(\Omega_0^c) \le q_\varepsilon$. After conditioning on $\mathcal E_{\mathrm{loc}}$, the event $\Omega_0$ is fixed and does not depend on $B$.

\textbf{Step 2: Differentiability of the Population Loss and its Truncations.} 
We continue to condition on the fixed realization of $(W,b)$ in $\mathcal E_{\mathrm{loc}}$. In particular, $\mathcal J$, $r$, and $\Omega_0$ are fixed.

Write $\Phi_B(x,\tilde{x}) := \|x - B^\top g_{\theta}(B\tilde{x})\|^2$ and $U := \mathrm{int}(\mathcal{N}_{\varepsilon})$. Using the event $\Omega_0$, decompose the population loss as $\tilde{\mathcal{L}} = \tilde{\mathcal{L}}_0 + \tilde{\mathcal{L}}_{\mathrm{tail}}$, where \[
    \tilde{\mathcal{L}}_0(B) := \mathbb{E}\big[ \Phi_B \, \mathbb{I}_{\Omega_0} \big] = \mathbb{E}\big[ \|x - B^\top \mathcal{J} B \tilde{x}\|^2 \, \mathbb{I}_{\Omega_0} \big], \qquad 
    \tilde{\mathcal{L}}_{\mathrm{tail}}(B) := \mathbb{E}\big[ \Phi_B \, \mathbb{I}_{\Omega_0^c} \big],
\] the second expression for $\tilde{\mathcal{L}}_0$ valid on $\mathcal{N}_{\varepsilon}$ by Step~1. 

We show more generally that $\tilde{\mathcal{L}}_A(B) := \mathbb{E}[\Phi_B \mathbb{I}_A]$ belongs to $C^1(U)$ whenever $A$ is a measurable event that does not depend on $B$. The desired conclusions then follow by taking $A$ to be the whole sample space, $\Omega_0$, and $\Omega_0^c$.

Adopt the convention $\sigma^\prime(u) = \mathbb{I}_{u>0}$ and define $Jg_{\theta}(y) := W^\top \mathrm{diag}\big(\sigma^\prime(w_i^\top y + b_i)\big)W$. This matrix is symmetric for every $y$. At every $y$ for which all preactivations $w_i^\top y+b_i$ are nonzero, it coincides with the classical Jacobian of $g_\theta$.
Define
\begin{equation}\label{eqn:gradPhi}
    G_B(x,\tilde{x}) := -2\Big( g_{\theta}(B\tilde{x}) (x - B^\top g_{\theta}(B\tilde{x}))^\top + Jg_{\theta}(B\tilde{x}) B (x - B^\top g_{\theta}(B\tilde{x})) \tilde{x}^\top \Big).
\end{equation}
The map $(B,x,\tilde x)\mapsto G_B(x,\tilde x)$ is Borel measurable.
For each fixed $B$, define the corresponding kink set \[
    \mathcal{K}_B := \bigcup_{i=1}^{m}\{\tilde{x} : w_i^\top B\tilde{x} + b_i = 0\}.
\] If $B^\top w_i \neq 0$, the $i$-th set in this union is an affine hyperplane in $\mathbb R^d$. If $B^\top w_i=0$, it is empty because $b_i \neq 0$ on the initialization event of Step~1. Since $\tilde x=x+\xi$ has a smooth Lebesgue density, it follows that
\[
    \mathbb P(\tilde x\in \mathcal K_{B})=0.    
\] For every fixed $(x,\tilde x)$ with $\tilde x \notin \mathcal K_{B}$, all preactivations are nonzero at $B$. Hence their signs remain fixed on a sufficiently small neighborhood of $B$. On this neighborhood, $B^\prime \mapsto \Phi_{B^\prime}(x, \tilde x)$ is a polynomial, $B^\prime \mapsto G_{B^\prime}(x,\tilde x)$ is continuous, and $G_{B^\prime}(x,\tilde{x}) = \nabla_{B^\prime} \Phi_{B^\prime}(x,\tilde{x})$. Consequently, for every fixed $B \in U$, \[
    G_B(x,\tilde{x}) = \nabla_B \Phi_B(x,\tilde{x}) \qquad \text{almost surely}.
\]

We next construct an integrable envelope that is uniform over $\mathcal N_\varepsilon$. 
Since ReLU is $1$-Lipschitz and the network is weight-tied, $g_\theta$ is $L_g$-Lipschitz with $L_g := \|W\|^2$. Moreover, $g_{\theta}(0)=0$ gives $\|g_{\theta}(z)\| \le L_g\|z\|$ and $\|Jg_{\theta}(y)\| \le L_g$. Then, for every $B$ and every $(x,\tilde{x})$, %
\[
    \|G_B(x,\tilde{x})\|_F \le 4L_g \|B\|_F \|\tilde{x}\| \big( \|x\| + L_g\|B\|_F^2 \|\tilde{x}\| \big).
\]
Using $\|B\|_F \le 3\varepsilon/2$ on $\mathcal{N}_{\varepsilon}$ and $\|x-B^\top g_{\theta}(B\tilde{x})\|^2 \le 2\|x\|^2 + 2\|B^\top g_{\theta}(B\tilde{x})\|^2$, we therefore have, for every $B \in \mathcal N_\varepsilon$ and every $B$-independent event $A$,
\begin{equation}\label{eqn:Psi}
    \|G_B \, \mathbb{I}_A\|_F \le \Psi(x,\tilde{x}) := 6L_g\varepsilon\|x\|\|\tilde{x}\| + \tfrac{27}{2}L_g^2\varepsilon^3\|\tilde{x}\|^2,
    \quad \Phi_B \le 2\|x\|^2 + 2L_g^2 \big( \tfrac{3\varepsilon}{2} \big)^4 \|\tilde{x}\|^2 .
\end{equation}
As $x$ is a polynomial transformation of a standard Gaussian and $\xi$ is Gaussian, all polynomial moments of $x$ and $\tilde{x} = x + \xi$ are finite. Therefore, Cauchy--Schwarz gives $\mathbb{E}[\Psi] < \infty$ and $\mathbb{E}[\Psi^2] < \infty$ (used in Step~5). The preceding envelope for $\Phi_B$ also implies $\tilde{\mathcal{L}}_A(B) < \infty$ on $\mathcal{N}_{\varepsilon}$.

Fix $B \in U$ and $H \in \mathbb{R}^{2\times d}$, and take $t \neq 0$ sufficiently small that $B+stH \in \mathcal{N}_{\varepsilon}$ for every $s \in [0,1]$. For fixed $(x,\tilde{x})$, define $\psi(s) := \Phi_{B+stH}$ and $\ell_i(s) := w_i^\top(B+stH)\tilde{x} + b_i$, affine in $s$. If $\ell_i \equiv 0$, then $t\,w_i^\top H\tilde{x} = 0$, and, under the convention $\sigma(0) = \sigma^\prime(0) = 0$, neuron $i$ contributes to neither $\psi$ nor $\langle G_{B+stH}, tH\rangle_F$ along the segment. Otherwise $\ell_i$ vanishes at one $s \in [0,1]$ at most. Let $S \subseteq [0,1]$ be the union of these zeros over all neurons for which $\ell_i\not\equiv0$. Then $S$ is finite and $|S|\le m$. On each connected component of $[0,1]\setminus S$, the activation pattern is constant, so $\psi$ is polynomial and $\psi^\prime(s) = \langle G_{B+stH}, tH \rangle_F$. Because $\sigma$ is continuous, $\psi$ is continuous on $[0,1]$. Therefore, it is continuous, finite piecewise polynomial function and hence absolutely continuous. The fundamental theorem of calculus now gives \[
    \frac{\Phi_{B+tH} - \Phi_B}{t}\,\mathbb{I}_A = \int_0^1 \big\langle G_{B+stH}\,\mathbb{I}_A, \, H \big\rangle_F \, \mathrm{d}s,
    \qquad \Big| \frac{\Phi_{B+tH} - \Phi_B}{t}\,\mathbb{I}_A \Big| \le \|H\|_F \, \Psi(x,\tilde{x}),
\] where the dominating function is independent of $t$ and $A$.

For every sample satisfying $\tilde{x} \notin \mathcal{K}_B$, the continuity of $B^\prime \mapsto G_{B^\prime}(x,\tilde{x})$ at $B$, together with $\sup_{s\in[0,1]}\| B+stH - B\|_F \le |t| \|H\|_F$ implies $G_{B+stH}(x,\tilde{x}) \to G_B(x,\tilde{x})$ uniformly in $s \in [0,1]$ as $t \to 0$. Since $\mathbb P(\tilde x\in\mathcal K_{B})=0$, this convergence holds almost surely. 
Using $\tilde{\mathcal{L}}_A(B+tH) - \tilde{\mathcal{L}}_A(B) = \mathbb{E}[(\Phi_{B+tH} - \Phi_B)\mathbb{I}_A]$, dominated convergence with dominating function $\|H\|_F \Psi$, yields \[
    \lim_{t \to 0} \frac{\tilde{\mathcal{L}}_A(B+tH) - \tilde{\mathcal{L}}_A(B)}{t}
    = \big\langle \mathbb{E}[G_B \mathbb{I}_A], \, H \big\rangle_F
\] for every $H \in \mathbb{R}^{2 \times d}$.
Thus $\tilde{\mathcal{L}}_A$ is G\^{a}teaux differentiable on $U$, with derivative $D\tilde{\mathcal L}_A(B)[H] = \left\langle \mathbb E[G_B\mathbb I_A], H \right\rangle_F$.

That same continuity and envelope give $\mathbb{E}[G_{B_n} \mathbb{I}_A] \to \mathbb{E}[G_B \mathbb{I}_A]$ whenever $B_n \to B$ in $U$, so the derivative is continuous. Since the domain is finite-dimensional, a G\^{a}teaux differentiable function with continuous derivative on an open set is Fr\'echet differentiable. We conclude that $\tilde{\mathcal{L}}_A \in C^1(U)$ and \[
    \nabla_B \tilde{\mathcal{L}}_A(B) = \mathbb{E}[G_B \mathbb{I}_A] = \mathbb{E}[\nabla_B \Phi_B \, \mathbb{I}_A],
\] where the final equality follows from $G_B = \nabla_B\Phi_B$ almost surely. 

Taking $A$ to be the whole sample space, $\Omega_0$, and $\Omega_0^c$, respectively, gives
\begin{equation}\label{eqn:threegrads}
    \nabla_B \tilde{\mathcal{L}}(B) = \mathbb{E}\big[ \nabla_B \Phi_B \big], \quad
    \nabla_B \tilde{\mathcal{L}}_0(B) = \mathbb{E}\big[ \nabla_B \Phi_B \, \mathbb{I}_{\Omega_0} \big], \quad
    \nabla_B \tilde{\mathcal{L}}_{\mathrm{tail}}(B) = \mathbb{E}\big[ \nabla_B \Phi_B \, \mathbb{I}_{\Omega_0^c} \big]
\end{equation}
on $U$. All three functions belong to $C^1(U)$, and the decomposition may be differentiated term by term. In particular, since $B^{(0)} \in U$, the gradient step $B^{(1)} = B^{(0)} - \eta\nabla_B\tilde{\mathcal{L}}(B^{(0)})$ is well defined.

\textbf{Step 3: Gradient Decomposition and the Locally Linear Part.} 
By Step~2 the decomposition $\tilde{\mathcal{L}} = \tilde{\mathcal{L}}_0 + \tilde{\mathcal{L}}_{\mathrm{tail}}$ differentiates term by term on $U$. Evaluating \eqref{eqn:threegrads} at $B^{(0)}$ gives \[
    \nabla_B \tilde{\mathcal{L}}(B^{(0)}) = \nabla_B \tilde{\mathcal{L}}_0(B^{(0)}) + E_{\mathrm{tail}},
    \qquad E_{\mathrm{tail}} := \nabla_B \tilde{\mathcal{L}}_{\mathrm{tail}}(B^{(0)}) = \mathbb{E}\big[ \nabla_B \Phi_{B^{(0)}} \, \mathbb{I}_{\Omega_0^c} \big].
\] The tail term is bounded in Step~5 directly from the envelope \eqref{eqn:Psi}. We first evaluate $\nabla_B \tilde{\mathcal{L}}_0(B^{(0)}) = \mathbb{E}[\nabla_B \Phi_{B^{(0)}} \mathbb{I}_{\Omega_0}]$.

Since $\|B^{(0)}\|_F = \varepsilon$, for every $\tilde{x} \in \Omega_0$, $\|B^{(0)}\tilde{x}\| \le r/2 < r$. Hence, for every neuron $i$, \[
    |w_i^\top B^{(0)}\tilde x| \le |w_i||B^{(0)}\tilde x|\ \le \gamma_W \frac{r}{2} = \frac{\gamma_b}{4} \le \frac{|b_i|}{4}.
\] It follows that $|w_i^\top B^{(0)}\tilde{x} + b_i| \ge 3|b_i|/4 > 0$. Thus, $\Omega_0 \subseteq \mathcal{K}_{B^{(0)}}^c$, so $\nabla_B \Phi_{B}\!\mid_{B=B^{(0)}}$ exists at every point of $\Omega_0$. Moreover, all preactivations have the same signs as their corresponding biases. Therefore, \[
    g_{\theta}(B^{(0)}\tilde{x}) = \mathcal{J}B^{(0)}\tilde{x}, 
    \qquad
    Jg_{\theta}(B^{(0)}\tilde{x}) = W^\top \mathrm{diag}\big(\mathbb{I}(b_i>0)\big) W = \mathcal{J}.
\] Define $u := x - B^{(0)\top}\mathcal{J}B^{(0)}\tilde{x}$. Substituting the preceding identities into \eqref{eqn:gradPhi} and using the symmetry of $\mathcal{J}$, we obtain, for every $\tilde{x} \in \Omega_0$, \[
    \nabla_B \Phi_{B^{(0)}}
    = -2 \big( \mathcal{J}B^{(0)}\tilde{x} \, u^\top + \mathcal{J}B^{(0)} u \, \tilde{x}^\top \big)
    = -2\,\mathcal{J}B^{(0)} \big( \tilde{x}x^\top + x\tilde{x}^\top \big) + Q(\tilde{x}),
\] where $Q$, the gradient of the quartic term $\|B^\top \mathcal{J} B \tilde{x}\|^2$ of $\Phi_B$ evaluated at $B^{(0)}$, is \[
    Q(\tilde{x}) := 2\mathcal{J}B^{(0)}B^{(0)\top}\mathcal{J}B^{(0)}\tilde{x}\tilde{x}^\top
    + 2\mathcal{J}B^{(0)}\tilde{x}\tilde{x}^\top B^{(0)\top}\mathcal{J}B^{(0)}.
\] Taking expectations over $\Omega_0$, \[
    \mathbb{E}\big[ \nabla_B \Phi_{B^{(0)}} \, \mathbb{I}_{\Omega_0} \big]
    = -2\,\mathcal{J}B^{(0)} \, \mathbb{E}\big[ (\tilde{x}x^\top + x\tilde{x}^\top) \mathbb{I}_{\Omega_0} \big] + E_{\mathrm{quad}},
    \qquad E_{\mathrm{quad}} := \mathbb{E}\big[ Q(\tilde{x}) \, \mathbb{I}_{\Omega_0} \big].
\] Recall that $S_x = \mathbb{E}[x x^\top]$. Since $\tilde{x} = x+\xi$, with $\xi$ independent of $x$ and $\mathbb{E}[\xi]=0$, $\mathbb{E}[x \tilde{x}^\top] = \mathbb{E}[x x^\top] + \mathbb{E}[x \xi^\top] = S_x$. Consequently, $\mathbb{E}[\tilde{x}x^\top + x\tilde{x}^\top] = 2 S_x$. Using $\mathbb I_{\Omega_0}=1-\mathbb I_{\Omega_0^c}$, we therefore obtain \[
    \mathbb{E}\big[ (\tilde{x}x^\top + x\tilde{x}^\top) \mathbb{I}_{\Omega_0} \big]
    = 2 S_x - \mathbb{E}\big[ (\tilde{x}x^\top + x\tilde{x}^\top) \mathbb{I}_{\Omega_0^c} \big].
\] It follows that \[
    \nabla_B \tilde{\mathcal{L}}(B^{(0)}) = -4\,\mathcal{J} B^{(0)} S_x + E_{S} + E_{\mathrm{quad}} + E_{\mathrm{tail}},
\] where \[
    E_{S} := 2\,\mathcal{J}B^{(0)} \, \mathbb{E}\big[ (\tilde{x}x^\top + x\tilde{x}^\top) \mathbb{I}_{\Omega_0^c} \big].
\]

We next bound $E_{\mathrm{quad}}$. Let $Q_1(\tilde{x})$ and $Q_2(\tilde{x})$ denote the first and second terms in $Q(\tilde{x})$, respectively. Since each is rank one and $\|ab^\top\|_F = \|a\|\,\|b\|$, using $\|B^{(0)}\|_F = \varepsilon$, and $\|\mathcal{J}\| \le L_g$, we obtain \[
    \|Q_1(\tilde{x})\|_F \le 2L_g^2 \varepsilon^3 \|\tilde{x}\|^2,
    \quad
    \|Q_2(\tilde{x})\|_F \le 2L_g^2 \varepsilon^3 \|\tilde{x}\|^2,
\] Hence \[
    \|Q(\tilde{x})\|_F \le 4 L_g^2 \, \varepsilon^3 \, \|\tilde{x}\|^2 .
\] It follows that \[
    \| E_{\mathrm{quad}} \|_F
    \le \mathbb E\!\left[ \| Q(\tilde x) \|_F \mathbb I_{\Omega_0} \right]
    \le 4L_g^2\varepsilon^3 \mathbb E\!\left[ \|\tilde x\|^2 \mathbb I_{\Omega_0} \right]
    \le 4L_g^2\varepsilon^3 \mathbb E\|\tilde x\|^2.
\]
Since $\tilde{x} = x+\xi$, $\mathbb{E}\|\tilde{x}\|^2 = \mathbb{E}\|x\|^2 + d\sigma_{\xi}^2$.
Define $\mu_2 = \mathbb{E}\|x\|^2$. Because $x = V\bar{z}$, \[
    \mu_2 = \mathbb{E}[z^2] + \mathbb{E}[f^{\ast}(z)^2] < \infty.
\] Therefore, %
\begin{equation}\label{eqn:Equad}
    \|E_{\mathrm{quad}}\|_F \le 4 L_g^2 \, \varepsilon^3 \, \big( \mu_2 + d\sigma_{\xi}^2 \big).
\end{equation}

\textbf{Step 4: Tail Probability} 
The terms $E_{S}$ and $E_{\mathrm{tail}}$ are supported on the event $\Omega_0^c$. Together with the moment bounds established in Step~2, they will be controlled in Step~5 through the tail probability $\mathbb P(\Omega_0^c)$.

Since $r \ge r_{\min}$ on $\mathcal E_{\mathrm{loc}}$, we have $\Omega_0^c \subseteq \{\|\tilde{x}\| > r_{\min}/(2\varepsilon)\}$.
By the triangle inequality,
\begin{equation}\label{eqn:tailsplit}
    \mathbb P(\Omega_0^c) \le \mathbb{P}\left( \|x\| > \frac{r_{\min}}{4\varepsilon} \right) + \mathbb{P}\left( \|\xi\| > \frac{r_{\min}}{4\varepsilon} \right).
\end{equation}
We bound the two terms separately.

\emph{Noise contribution.} Write $g:= \xi/\sigma_\xi \sim \mathcal N(0, I_d)$. The map $g \mapsto \|g\|$ is 1-Lipschitz and $\mathbb{E}\|g\| \le \sqrt{\mathbb{E}\|g\|^2} = \sqrt{d}$. Therefore, Gaussian concentration gives, for every $u \ge 0$, $\mathbb{P}\!\left( \|g\| \ge \mathbb{E}\|g\| + u\right) \le e^{-u^2/2}$. Consequently, for every $\varepsilon > 0$,
\begin{equation}\label{eqn:noisetail}
    \mathbb{P}\left( \|\xi\| > \frac{r_{\min}}{4\varepsilon} \right) = \mathbb{P}\!\left( \|g\| > \frac{r_{\min}}{4\sigma_\xi \varepsilon} \right) \le \exp\!\left[ -\frac12 \left( \frac{r_{\min}}{4\sigma_\xi\varepsilon} - \sqrt{d} \right)_{+}^2 \right],
\end{equation}
where $u_{+} = \max\{u,0\}$. In particular, for fixed $d$, $\sigma_\xi$, and $r_{\min}$, this term decays as \[
    \exp\!\left( -\frac{r_{\min}^2}{32\sigma_\xi^2\varepsilon^2} (1+o(1)) \right)
    \quad \text{as } \varepsilon \to 0.
\]

\emph{Manifold contribution.} Write $f^{\ast}(z) = \sum_{j=0}^{p} a_j z^j$ and set $C_{f^{\ast}} := 1 + \sum_{j=0}^{p}|a_j|$. Since $x = V\bar{z}$ and $V^\top V = I_2$, $\|x\| = \|\bar{z}\|$, and using $|z|^j \le (1+|z|)^p$ for $0 \le j \le p$, \[
    \|x\|=\|\bar{z}\| \le |z| + |f^{\ast}(z)| \le C_{f^{\ast}}\,(1+|z|)^p .
\] It follows that, for every $s > 0$, $\{\|x\| > s\} \subseteq \{ |z| > (s/C_{f^{\ast}})^{1/p} - 1 \}$. Define $a := (s/C_{f^{\ast}})^{1/p}$. By the inequality $(a-1)_{+}^2 \ge a^2/2-1$ and the standard Gaussian tail bound $\mathbb{P}(|z|>s) \le 2e^{-s^2/2}$, \[
    \mathbb{P}(\|x\| > s) \le 2\exp\!\left( -\frac{(a-1)_{+}^2}2 \right) \le 2 \sqrt{e} \exp\!\left( -\frac{a^2}4 \right) = 2 \sqrt{e}\exp( -c_{f^{\ast}}\, s^{2/p}),
\] where $c_{f^{\ast}} := 1/(4\,C_{f^{\ast}}^{2/p})$.
We apply this bound with $s = R/2 = r_{\min}/(4\varepsilon)$. Then,
\begin{equation}\label{eqn:manifoldtail}
    \mathbb{P}\left( \|x\| > \frac{r_{\min}}{4\varepsilon} \right) \le 2 \sqrt{e} \exp\!\Big( -c_{f^{\ast}} \Big( \frac{r_{\min}}{4\varepsilon} \Big)^{2/p} \Big)
    = 2 \sqrt{e} \exp\!\big( -c_\star\, \varepsilon^{-2/p} \big),
\end{equation}
where $c_\star := c_{f^{\ast}} ( r_{\min}/4 )^{2/p}$.

\emph{Combining the two contributions.} Substituting \eqref{eqn:noisetail} and \eqref{eqn:manifoldtail} into \eqref{eqn:tailsplit}, we obtain the non-asymptotic bound 
\begin{equation}\label{eqn:ptail}
    \mathbb P(\Omega_0^c) \le 1\wedge \Bigg\{ \exp\!\left[ -\frac12 \left( \frac{r_{\min}} {4\sigma_\xi\varepsilon} - \sqrt{d} \right)_{+}^2 \right]
    + 2\sqrt{e} \, \exp\!\left( -c_\star \varepsilon^{-2/p} \right) \Bigg\} =: q_\varepsilon
\end{equation}
For fixed $d$, $\sigma_\xi$, $r_{\min}$, and $f^\ast$, the first term decays on the scale $e^{-c\varepsilon^{-2}}$, whereas the second decays on the scale $e^{-c_\star \varepsilon^{-2/p}}$. Since $p \ge 2$, the first term is asymptotically smaller. 
Hence \[
    q_\varepsilon = \mathcal O\left( \exp(-c_\star \varepsilon^{-2/p}) \right) 
    \qquad \text{as }\varepsilon\downarrow 0.
\]

\textbf{Step 5: Bounds on the Second-Moment Tail Term and the Tail Gradient.} 
Write $\mu_4 = \mathbb{E}\|x\|^4$, which is finite because $x$ is a polynomial transformation of a standard Gaussian variable. We use the fourth-moment quantities
\begin{equation}\label{eqn:M12}
    M_1 := \mathbb{E}\big[ \|x\|^2 \|\tilde{x}\|^2 \big] = \mu_4 + \mu_2\, d\sigma_{\xi}^2,
    \quad
    M_2 := \mathbb{E}\|\tilde{x}\|^4 = \mu_4 + 4\sigma_{\xi}^2 \mu_2 + 2\mu_2\, d\sigma_{\xi}^2 + d(d+2)\sigma_{\xi}^4 .
\end{equation}
In particular $M_1 = \mathcal{O}(1+d\sigma_{\xi}^2)$ and $M_2 = \mathcal{O}\big((1+d\sigma_{\xi}^2)^2\big)$, with constants depending only on $f^{\ast}$.

\emph{The second-moment tail term.} Recall from Step~3 that $E_{S} = 2\,\mathcal{J}B^{(0)} \mathbb{E}[(\tilde{x}x^\top + x\tilde{x}^\top)\mathbb{I}_{\Omega_0^c}]$. Since $\|\mathcal{J}B^{(0)}\| \le \|\mathcal{J}\| \|B^{(0)}\| \le L_g \, \varepsilon$, we obtain \[
    \|E_{S}\|_F \le 4\, L_g\, \varepsilon\, \mathbb{E}\!\left[ \|x\| \|\tilde{x}\| \, \mathbb{I}_{\Omega_0^c} \right].
\] By Cauchy--Schwarz and \eqref{eqn:ptail}, $\mathbb{E}[\|x\|\|\tilde{x}\|\mathbb{I}_{\Omega_0^c}] \le M_1^{1/2} q_\varepsilon^{1/2}$, so that
\begin{equation}\label{eqn:ES}
    \|E_{S}\|_F \le 4\, L_g\, \varepsilon\, M_1^{1/2}\, q_\varepsilon^{1/2}.
\end{equation}

\emph{The tail gradient.} By the envelope \eqref{eqn:Psi} of Step~2 applied at $B = B^{(0)} \in \mathcal N_\varepsilon$ with $A = \Omega_0^c$, \[
    \|E_{\mathrm{tail}}\|_F \le \mathbb{E}\big[ \Psi(x,\tilde{x})\, \mathbb{I}_{\Omega_0^c} \big].
\] The first term of $\Psi$ is controlled by $M_1$ as above, while $\mathbb{E}[\|\tilde{x}\|^2\mathbb{I}_{\Omega_0^c}] \le M_2^{1/2}q_\varepsilon^{1/2}$. It follows that
\begin{equation}\label{eqn:Etail}
    \|E_{\mathrm{tail}}\|_F \le \left( 6 L_g \varepsilon\, M_1^{1/2} + \tfrac{27}{2} L_g^2 \varepsilon^3 M_2^{1/2} \right) q_\varepsilon^{1/2}.
\end{equation}

\emph{Combining the two terms.} Equations \eqref{eqn:ES} and \eqref{eqn:Etail} give
\begin{equation}\label{eqn:tailtotal}
    \|E_{S}\|_F + \|E_{\mathrm{tail}}\|_F \le \left( 10 L_g \varepsilon M_1^{1/2} + \frac{27}{2} L_g^2\varepsilon^3M_2^{1/2} \right) q_\varepsilon^{1/2}.
\end{equation} 
By \eqref{eqn:M12}, the polynomial prefactor is \[
    \mathcal O \! \left( L_g \varepsilon(1+d\sigma_\xi^2)^{1/2} + L_g^2\varepsilon^3(1+d\sigma_\xi^2) \right).
\]

\textbf{Step 6: The One-Step Decomposition.} 
Let $V_{\perp} \in \mathbb{R}^{d \times (d-2)}$ have orthonormal columns spanning the orthogonal complement of the column space of $V$. Then $I_d = V V^\top + V_{\perp} V_{\perp}^\top$. Applying a single population gradient step with learning rate $\eta \ge 0$ and using the gradient decomposition from Step~3, we obtain
\begin{align*}
    B^{(1)} &= B^{(0)} - \eta \nabla_B \tilde{\mathcal{L}}(B^{(0)}) \\
    &= B^{(0)} (V V^\top + V_{\perp} V_{\perp}^{\top}) 
    + 4 \eta \, \mathcal{J} B^{(0)} S_x - \eta \, E_\varepsilon,
\end{align*}
where $E_\varepsilon := E_{\mathrm{quad}} + E_{S} + E_{\mathrm{tail}}$. Combining \eqref{eqn:Equad} from Step~3 with \eqref{eqn:tailtotal} from Step~5 gives
\begin{equation}\label{eqn:Eeps}
    \|E_\varepsilon\|_F \le
    4 L_g^2 \varepsilon^3 \big( \mu_2 + d\sigma_{\xi}^2 \big)
    + \Big( 10 L_g \varepsilon M_1^{1/2} + \tfrac{27}{2} L_g^2 \varepsilon^3 M_2^{1/2} \Big) q_\varepsilon^{1/2}.
\end{equation}
The first term is only \emph{polynomially} small and must therefore be retained explicitly rather than absorbed into the exponential remainder $q_\varepsilon^{1/2}$. 

Since $S_x = V \Lambda V^\top$, we isolate the component aligned with the data manifold from the orthogonal projection, \[
    B^{(1)} = \big( B^{(0)}V + 4\eta \, \mathcal{J} B^{(0)} V \Lambda \big) V^\top + B^{(0)}V_{\perp} V_{\perp}^\top - \eta E_{\varepsilon} .
\] Define \[
    M := B^{(0)}V + 4 \eta\, \mathcal{J} B^{(0)}V \Lambda \in \mathbb{R}^{2 \times 2}, \quad
    E := B^{(0)} V_{\perp} V_{\perp}^\top - \eta E_{\varepsilon} \in \mathbb{R}^{2 \times d}.
\] Then $B^{(1)}=MV^\top+E$. Because $V_\perp V_\perp^\top$ is an orthogonal projection, $\|B^{(0)}V_\perp V_\perp^\top\|_F \le \|B^{(0)}\|_F = \varepsilon$. Consequently, \eqref{eqn:Eeps} yields
\[
    \|E\|_F \le \varepsilon
    + 4\eta L_g^2 \big( \mu_2 + d\sigma_{\xi}^2 \big)\, \varepsilon^{3} 
    + \eta \left( 10 L_g \varepsilon M_1^{1/2}  + \tfrac{27}{2} L_g^2 \varepsilon^3 M_2^{1/2} \right) q_\varepsilon^{1/2}.
\]
It separates the structural orthogonal component inherited from $B^{(0)}V_\perp V_\perp^\top$, the polynomial contribution of the quartic reconstruction term, and the super-polynomially small tail contribution of order $\exp(-c\varepsilon^{-2/p})$ arising from $\Omega_0^c$.

\end{proof}

\subsection{Population subspace alignment}\label{sec:proof_pop_align}

This decomposition alone, however, does not ensure subspace alignment. We therefore establish a lower bound on the smallest singular value of the signal matrix against the residual error. Crucially, the weight-tied initialization renders the local Jacobian positive semidefinite, providing the necessary spectral separation for this comparison.

Fix a confidence parameter $\delta_B \in (0,1)$ and suppose that $m$ is even and
\begin{equation}\label{eqn:alignment-cond}
    m \ge 128 \left( 1 + \log (6/\delta_{\mathrm{init}}) \right),
    \qquad
    d \ge 8\log(3/\delta_B).
\end{equation}
Then there exists an event $\mathcal E_{\mathrm{init}}\subseteq\mathcal E_{\mathrm{loc}}$ such that $\mathbb P(\mathcal E_{\mathrm{init}}) \ge 1-\delta_{\mathrm{init}}$, and, on this event, \[
    \sigma_{\min}(\mathcal J)\ge\frac{m}{32}, \qquad L_g\le \frac{25m}{32} =: C_L \, m.
\] The first inequality provides a well-conditioned signal component, while the second controls the higher-order and tail remainders in \Cref{lem:pop_dynamics}.

Initialize the encoder weight as $B^{(0)} = \varepsilon B_d/\|B_d\|_F$, where $B_d \in \mathbb R^{2\times d}$ has i.i.d.\ $\mathcal N(0,1)$ entries and is independent of $(W,b)$.
The step size in \eqref{eqn:pop-update} is chosen as $\eta = \eta_0\varepsilon^{-1/2}$ for a fixed constant $\eta_0 > 0$. Let $c_1 := \sigma_{\min}(\Lambda)$, which satisfies $c_1 > 0$.

\begin{proposition}[One-step population subspace alignment]\label{thm:pop_alignment-full}
    There exist a universal constant $c_Z > 0$ and an explicit threshold $\varepsilon_{\mathrm{align}} > 0$ such that for every scale $0 < \varepsilon \le \varepsilon_{\mathrm{align}}$, with probability at least $1-\delta_{\mathrm{init}}-\delta_B$ over $(W,b,B_d)$, the population gradient update \eqref{eqn:pop-update} decomposes as $B^{(1)} = MV^\top + E$, where $M$ and $E$ are defined as in \Cref{lem:pop_dynamics} and satisfy
    \[
        \sigma_{\min}(M) \ge \frac{\eta_0 m c_1 c_Z \delta_B}{32}\sqrt{\frac{\varepsilon}{d}}, 
        \qquad \|E\|_F \le \frac12\,\sigma_{\min}(M).
    \]
    Consequently, $B^{(1)}$ has full row rank. Moreover, if $\widehat V \in \mathbb R^{d\times 2}$ denotes any matrix with orthonormal columns spanning the row space of $B^{(1)}$, then
    \[
        d_{\mathrm{sub}}(\widehat V, V) \le \frac{64\sqrt{\varepsilon d}}{\eta_0 m c_1 c_Z \delta_B}.
    \]
\end{proposition}

\begin{proof}

\textbf{Step 1: Positive definiteness of the signal covariance.} 
We first verify that $\Lambda$ is positive definite. For every $u = (u_1,u_2)^\top \in \mathbb{R}^{2}$, $u^\top \Lambda u = \mathbb{E} [ ( u_1 z + u_2 f^\ast(z))^2 ]$. If this quantity is zero, then $u_1 z + u_2 f^\ast(z) = 0$ almost surely. The left-hand side is polynomial. It must therefore vanish identically. Since $f^\ast$ has degree $p \ge 2$, $u_1 = u_2 = 0$. Thus \[
    \Lambda \succ 0, \qquad c_1 = \sigma_{\min}(\Lambda) > 0.
\]

\textbf{Step 2: Construction of the initialization event.} 
Recall the local-linearity event $\mathcal E_{\mathrm{loc}}$ constructed in \Cref{sec:proof_Eloc}, which satisfies $\mathbb P(\mathcal E_{\mathrm{loc}}) \ge 1- \delta_{\mathrm{init}}/2$. On this event, \[
    g_{\theta}(y) = \mathcal J y, \quad \text{for all } \|y\|\le r, \quad r \ge r_{\min}=\frac{\delta_{\mathrm{init}}B_b}{3m\sqrt{\log(3m/\delta_{\mathrm{init}})}}. 
\] Furthermore, $\mathcal J \succeq 0$ and $\| \mathcal J\| \le L_g = \|W\|^2$.

We strengthen $\mathcal E_{\mathrm{loc}}$ by controlling both $L_g$ and the smallest eigenvalue of $\mathcal J$. 
For $i=1,\dots,m/2$, write $w_i = g_i/\sqrt{2}$ with $g_i \sim \mathcal N(0, I_2)$, and let $G_0 \in \mathbb{R}^{(m/2) \times 2}$ have rows $g_i^\top$. The symmetric pairing gives \[
    W^\top W = 2 \sum_{i=1}^{m/2} w_i w_i^\top = \sum_{i=1}^{m/2} g_i g_i^\top = G_0^\top G_0,
\] and hence $L_g = \|G_0\|^2$.
The Gaussian operator-norm bound gives \[
    \mathbb P\!\left( \|G_0\| > \sqrt{\frac m2} + \sqrt2 + \sqrt{2\log\frac6{\delta_{\mathrm{init}}}} \right)
    \le \frac{\delta_{\mathrm{init}}}{6}.
\] Under the stated width condition in \eqref{eqn:alignment-cond}, $m \ge 128\left(1+\log (6/\delta_{\mathrm{init}})\right)$, we have $\sqrt2+\sqrt{2\log(6/\delta_{\mathrm{init}})} \le \sqrt{m/{32}}$. It follows that, on an event $\mathcal E_{\mathrm{op}}$ of probability at least $1-\delta_{\mathrm{init}}/6$,
\begin{equation}\label{eqn:Lg}
    L_g = \|G_0\|^2 \le \left(5\sqrt{\frac m{32}}\right)^2 = \frac{25m}{32} =: C_L m.
\end{equation}

It remains to lower-bound the spectrum of $\mathcal J$. Define $\mathcal A := \{i \le m/2: b_i > 0\}$, $N = |\mathcal A|$, and $\mathcal{E}_N := \{N \ge m/8\}$. Since $N\sim\mathrm{Bin}(m/2,1/2)$, Hoeffding's inequality yields $\mathbb P(\mathcal E_N^c) = \mathbb P(N < m/8) = e^{-m/16}$.
Let $\mathscr F_b := \sigma(b_1, \dots, b_{m/2})$, so that $\mathcal A$, $N$, and $\mathcal E_N$ are $\mathscr F_b$-measurable. Conditional on $\mathscr F_b$, the active weight vectors $\{g_i: i \in \mathcal A\}$ remain independent standard Gaussian vectors, since the weights and biases are independent.

In addition, for every realization of $\mathscr F_b$ satisfying $\mathcal E_N$, \[
    \mathcal J = 2\sum_{i=1}^{m/2} \mathbb I_{\{b_i>0\}}w_iw_i^\top = \sum_{i\in\mathcal A}g_ig_i^\top = \tilde{G}^\top \tilde{G},
\] where the matrix $\tilde{G} \in \mathbb R^{N \times 2}$ have rows $g_i^\top$, $i \in \mathcal A$. 
Define $\mathcal E_G := \{ \sigma_{\min}(\tilde{G}) \ge \sqrt{N} - \sqrt{2} - \sqrt{2\log(6/\delta_{\mathrm{init}})}\}$.
The Gaussian least-singular-value bound gives, almost surely on $\mathcal E_N$, \[
    \mathbb P\!\left( \mathcal E_G^c \, \middle| \, \mathscr F_b \right)
    \le \frac{\delta_{\mathrm{init}}}{6}.
\] Consequently, by the tower property, \[
    \mathbb P( \mathcal E_N\cap\mathcal E_G^c ) 
    = \mathbb E\!\left[ \mathbb I_{\mathcal E_N} \mathbb P\!\left( \mathcal E_G^c \,\middle|\, \mathscr F_b \right) \right]
    \le \frac{\delta_{\mathrm{init}}}{6} \mathbb P(\mathcal E_N) 
    \le \frac{\delta_{\mathrm{init}}}{6}.
\]
Using again $\sqrt{2} + \sqrt{2\log(6/\delta_{\mathrm{init}})} \le \sqrt{m/32}$, we obtain, on $\mathcal E_N \cap \mathcal E_G$, \[
    \sigma_{\min}(\tilde G) \ge \sqrt{\frac m8}-\sqrt{\frac m{32}} = \sqrt{\frac m{32}}, \qquad \sigma_{\min}(\mathcal J) = \sigma_{\min}(\tilde G)^2 \ge \frac{m}{32}.
\] Then, defining $\mathcal E_J := \mathcal E_N \cap \mathcal E_G$, we obtain \[
    \mathbb P(\mathcal E_J^c) = \mathbb P(\mathcal E_N^c \cup \mathcal E_G^c) = \mathbb P(\mathcal E_N^c) + \mathbb P(\mathcal E_N \cap \mathcal E_G^c) \le e^{-m/16} + \frac{\delta_{\mathrm{init}}}{6} \le \frac{\delta_{\mathrm{init}}}{3}
\] The last inequality holds since the width condition also implies $e^{-m/16} \le \delta_{\mathrm{init}}/6$.

Define $\mathcal E_{\mathrm{init}} := \mathcal E_{\mathrm{loc}} \cap \mathcal E_{\mathrm{op}} \cap \mathcal E_J$. A union bound gives $\mathbb P(\mathcal E_{\mathrm{init}}) \ge 1-\delta_{\mathrm{init}}$. On $\mathcal E_{\mathrm{init}}$,
\begin{equation}\label{eqn:Einit}
    c_0 := \sigma_{\min}(\mathcal J)\ge\frac m{32}, \qquad L_g\le C_L \, m.
\end{equation}
In the remainder of the proof, we condition on a realization of $(W,b)\in\mathcal E_{\mathrm{init}}$.

\textbf{Step 3: A high probability encoder event.} 
Recall that the aligned signal matrix is \[
    M = B^{(0)}V + 4\eta \mathcal J B^{(0)} V \Lambda,
\] and that the encoder is initialized as $B^{(0)} = \varepsilon B_d / \|B_d\|_F$, where $B_d \in \mathbb{R}^{2 \times d}$ has i.i.d.\ $\mathcal N(0,1)$ entries. Because $V^\top V = I_2$, the projected matrix $Z := B_dV \in \mathbb{R}^{2 \times 2}$ also has i.i.d.\ $\mathcal N(0,1)$ entries, and \[
    B^{(0)}V = \frac{\varepsilon}{\|B_d\|_F} Z,
    \qquad M = \frac{\varepsilon}{\|B_d\|_F} \Phi(Z),
    \qquad \Phi(Z) := Z + 4\eta \mathcal J Z \Lambda.
\]
We record three standard Gaussian estimates. First, there exists a constant $C_{\mathrm{sb}} > 0$ such that $\mathbb{P}(\sigma_{\min}(Z) \le s) \le C_{\mathrm{sb}} \, s$ for all $s > 0$ \citep{edelman1988eigenvalues}. Taking $s = \delta_B/(3C_{\mathrm{sb}})$ and setting $c_Z := (3C_{\mathrm{sb}})^{-1}$, we obtain
\[
    \mathbb P\!\left( \sigma_{\min}(Z)\ge c_Z\delta_B \right) \ge 1-\frac{\delta_B}{3}.
\] Second, the Gaussian operator-norm bound gives $\mathbb{P}\big(\sigma_{\max}(Z) \ge 2\sqrt{2} + t \big) \le e^{-t^2/2}$ \citep{vershynin2018high}. Choosing $t = \sqrt{2\log(3/\delta_B)}$ shows that, for a universal constant $C_Z > 0$, \[
    \mathbb P\!\left( \sigma_{\max}(Z) \le C_Z\sqrt{\log \frac{3e}{\delta_B}} \right) \ge 1 - \frac{\delta_B}3.
\] Finally, $\|B_d\|_F^2 \sim \chi_{2d}^2$. Set $t = \log(6/\delta_B)$. %
Since $\delta_B\in(0,1)$, \[
    t=\log(3/\delta_B)+\log 2 \le 2\log(3/\delta_B) \le d/4.
\]
Consequently, \[
    2d-2\sqrt{2dt} \ge (2-\sqrt2)d \ge d/2,
    \qquad
    2d+2\sqrt{2dt}+2t \le (5/2+\sqrt2)d \le 4d.
\]
Applying Fact~\ref{fact:chisq-concentration} to both tails with
$\lambda=0$ therefore gives
\[
    \mathbb P\bigl(d/2\le\|B_d\|_F^2\le4d\bigr) \ge 1-2e^{-t} = 1-\frac{\delta_B}{3}.
\] Define
\begin{equation}\label{eqn:EB}
    \mathcal{E}_B := \Big\{ \sigma_{\min}(Z) \ge c_Z\,\delta_B,\ \ \sigma_{\max}(Z) \le C_Z\sqrt{\log(3e/\delta_B)},\ \ \sqrt{d/2} \le \|B_d\|_F \le 2\sqrt{d} \Big\}.
\end{equation}
A union bound over these three estimates gives $\mathbb P(\mathcal E_B) \ge 1-\delta_B$. Without loss of generality $C_Z \ge 1$. (The lower bound on $\|B_d\|_F$ is not used in this proof. It is used in the proof of \Cref{lem:sample-sub-align-full}.)

\textbf{Step 4: Lower bound on the signal singular value.} 
We now lower-bound $\sigma_{\min}(M)$. Since $B^{(0)}V=\frac{\varepsilon}{\|B_d\|_F} Z$, the singular-value perturbation inequality gives \[
    \sigma_{\min}(M) = \frac{\varepsilon}{\|B_d\|_F} \sigma_{\min}(Z + 4\eta \mathcal J Z \Lambda) \ge \frac{\varepsilon}{\|B_d\|_F} \left( \sigma_{\min}\!\left( 4\eta \mathcal J Z \Lambda \right) - \sigma_{\max}(Z) \right).
\] Using the super-multiplicativity of the smallest singular value for the square factors $\mathcal J$, $Z$, and $\Lambda$, we further obtain \[
    \sigma_{\min}(M) \ge \frac{\varepsilon}{\|B_d\|_F} \big( 4\eta \, c_0c_1 \sigma_{\min}(Z) - \sigma_{\max}(Z) \big).
\] Substituting the learning rate $\eta = \eta_0 \varepsilon^{-1/2}$ gives \[
    \sigma_{\min}(M)
    \ge \frac{\varepsilon^{1/2}}{\|B_d\|_F}\Big( 4\eta_0 c_0 c_1 \sigma_{\min}(Z) - \varepsilon^{1/2} \sigma_{\max}(Z) \Big).
\] On $\mathcal{E}_B$, the parenthesized term is bounded below by \[
    4\eta_0 c_0c_1 \sigma_{\min}(Z) - \varepsilon^{1/2}\sigma_{\max}(Z) 
    \ge 4\eta_0 c_0c_1c_Z\delta_B - \varepsilon^{1/2} C_Z\sqrt{\log(3e/\delta_B)}.
\] Since $c_0 \ge m/32$, it is sufficient to impose
\begin{equation}\label{eqn:Econd}
    \varepsilon \le \varepsilon_{\mathrm{cond}} := \left( \frac{\eta_0 m c_1 c_Z \delta_B}{16 C_Z \sqrt{\log(3e/\delta_B)}} \right)^2.
\end{equation}
Indeed, under this condition, the quantity in parentheses is at least $\eta_0mc_1c_Z\delta_B/16$. Since $\|B_d\|_F \le 2\sqrt{d}$ on $\mathcal E_B$, we conclude that
\begin{equation}\label{eqn:Msingular}
    \sigma_{\min}(M) \ge \frac{\eta_0m c_1c_Z\delta_B}{32} \frac{\varepsilon^{1/2}}{\sqrt d}.
\end{equation}
Thus, provided that $d \ge 8\log(3/\delta_B)$ and $\varepsilon\le\varepsilon_{\mathrm{cond}}$, the bound \eqref{eqn:Msingular} holds with probability at least $1-\delta_B$ over the encoder initialization.

\textbf{Step 5: Control of the remainder.} 
It remains to compare the signal gap with the remainder $E$ in the decomposition \eqref{eqn:pop-decomp}. 
Since $\mathcal E_{\mathrm{init}}\subseteq\mathcal E_{\mathrm{loc}}$, \Cref{lem:pop_dynamics} applies. Substituting $\eta = \eta_0\varepsilon^{-1/2}$ into its remainder bound gives
\[
    \|E\|_F \le \varepsilon +4\eta_0L_g^2 \bigl(\mu_2+d\sigma_\xi^2\bigr)\varepsilon^{5/2}
    + \eta_0 \left( 10L_gM_1^{1/2}\varepsilon^{1/2} +\frac{27}{2}L_g^2M_2^{1/2}\varepsilon^{5/2} \right)
    q_\varepsilon^{1/2}.
\]
Using $L_g \le C_L m$ from \eqref{eqn:Lg}, this becomes
\[
    \|E\|_F \le \varepsilon +4\eta_0C_L^2m^2 \bigl(\mu_2+d\sigma_\xi^2\bigr)\varepsilon^{5/2}
    + \eta_0 \left( 10C_L mM_1^{1/2}\varepsilon^{1/2} +\frac{27}{2}C_L^2 m^2 M_2^{1/2}\varepsilon^{5/2} \right)
    q_\varepsilon^{1/2}.
\]
By the explicit definition of $q_\varepsilon$ in \eqref{eqn:ptail}, for fixed $m,d,\sigma_\xi,\delta_{\mathrm{init}},B_b$, and
$f^\ast$, there exist constants $c_q, C_q>0$ such that \[
    q_\varepsilon \le C_q\exp\!\left(-c_q\varepsilon^{-2/p}\right)
\] for all sufficiently small $\varepsilon$. Consequently, as $\varepsilon\downarrow0$,
\[
    q_\varepsilon^{1/2} = o(\varepsilon^a) \qquad \text{for every fixed }a>0
\]
Therefore, there exists a deterministic constant $\varepsilon_{\mathrm{rem}} > 0$, depending on the model and initialization constants, such that
\begin{equation}\label{eqn:Eepsilon}
    \| E \|_F \le 2\varepsilon \qquad \text{whenever } 0 < \varepsilon \le \varepsilon_{\mathrm{rem}}.
\end{equation}

\textbf{Step 6: Signal-to-remainder comparison.} 
For brevity, write \[
    \kappa_B := \frac{\eta_0 m c_1 c_Z \delta_B}{32}.
\] Then \eqref{eqn:Msingular} reads $\sigma_{\min}(M) \ge \kappa_B \sqrt{\varepsilon/d}$. Define the additional initialization threshold
\[
    \varepsilon_{\mathrm{gap}} := \frac{\kappa_B^2}{16d} = \left( \frac{\eta_0m c_1c_Z\delta_B}{128\sqrt d} \right)^2.
\]
If $\varepsilon \le \varepsilon_{\mathrm{gap}}$, then $4\varepsilon \le \kappa_B \sqrt{\varepsilon/d}$.
Consequently, if \[
    \varepsilon \le \varepsilon_{\mathrm{align}} := \min\{ \varepsilon_{\mathrm{cond}}, \varepsilon_{\mathrm{rem}}, \varepsilon_{\mathrm{gap}}\},
\]
then
\begin{equation}\label{eqn:E_singM}
    \|E\| \le \|E\|_F \le 2 \varepsilon \le \frac12 \sigma_{\min}(M)
\end{equation}
Notice that $\varepsilon_{\mathrm{align}}$ is deterministic but may depend on all fixed theorem parameters, including $m,d,\delta_{\mathrm{init}},\delta_B$, and $\eta_0$.

\textbf{Step 7: Subspace alignment.} 
We next translate \eqref{eqn:E_singM} into a subspace alignment bound. Since $V^\top V=I_2$, the two nonzero singular values of $MV^\top$ are exactly those of $M$. Weyl's inequality and \eqref{eqn:E_singM} therefore give \[
    \sigma_{\min}(B^{(1)}) \ge \sigma_{\min}(MV^\top) - \|E\| = \sigma_{\min}(M) - \|E\| \ge \frac12 \sigma_{\min}(M) > 0,
\] which implies that $B^{(1)}$ has full row rank.

Let $\hat{V} \in \mathbb{R}^{d \times 2}$ have orthonormal columns spanning the row space of $B^{(1)}$, and let $\hat{V}_\perp \in \mathbb{R}^{d \times (d-2)}$ span its orthogonal complement. Since $B^{(1)}$ has full row rank, $B^{(1)} \hat{V}_\perp = 0$. Using $B^{(1)} = MV^\top + E$, we obtain $MV^\top \hat{V}_\perp = -E \hat{V}_\perp$. The signal matrix $M$ is invertible by \eqref{eqn:Msingular}, and hence $V^\top \hat V_\perp = -M^{-1} E \, \hat V_\perp$. It follows that
\begin{equation}\label{eqn:Vcross}
    d_{\mathrm{sub}}(V, \hat{V}) = \|V^\top \hat V_\perp\|_F \le \|M^{-1}\| \|E\|_F = \frac{\|E\|_F}{\sigma_{\min}(M)}.
\end{equation}
Substituting \eqref{eqn:Msingular} and \eqref{eqn:Eepsilon} into \eqref{eqn:Vcross} yields
\begin{equation}\label{eqn:alignment}
    d_{\mathrm{sub}}(\widehat V,V) \le \frac{64 \sqrt{d}}{\eta_0 m c_1 c_Z \delta_B} \varepsilon^{1/2}.
\end{equation}

Therefore, on the event $\mathcal E_{\mathrm{init}}\cap\mathcal E_B$ with $\mathbb P(\mathcal E_{\mathrm{init}}\cap\mathcal E_B) \ge 1-\delta_{\mathrm{init}} - \delta_B$, and under $d \ge 8\log(3/\delta_B)$ and $\varepsilon\le\varepsilon_{\mathrm{align}}$, the one-step encoder $B^{(1)}$ has full row rank and its row space converges to the manifold subspace at rate $\mathcal O( \sqrt{d\varepsilon} / \delta_B)$, with all remaining model-dependent quantities absorbed into the implied constant.

\end{proof}

\begin{remark}[Role of the Phase~1 step size]
On the initialization event, $\lambda_{\min}(\mathcal J)$ is of order $m$ and $\|B^{(0)}\|_F=\varepsilon$. The aligned part of the population update therefore has singular-value scale $\eta m\varepsilon/\sqrt d$. Choosing $\eta=\eta_0\varepsilon^{-1/2}$ gives the scale $\eta_0m\sqrt{\varepsilon/d}$ in \eqref{eqn:Msingular}, while the initial off-subspace component is of order $\varepsilon$. Their ratio has order $\sqrt{\varepsilon d}/(\eta_0m)$, which is the initialization term in \eqref{eqn:alignment}. The same step size multiplies the leading empirical fluctuation, so it cancels when that fluctuation is divided by the aligned signal. The small-$\varepsilon$ thresholds control the remaining nonlinear and truncation terms.
\end{remark}

\subsection{Finite-sample subspace alignment} \label{sec:proof_sample_align}

Finally, we replace the population gradient by the empirical gradient computed from the Phase~1 sample. We control the empirical signal matrix and its off-subspace perturbation separately, then compare their scales to obtain the finite-sample alignment bound in \Cref{lem:sample-sub-align}.

\begin{lemma}[Explicit form of \Cref{lem:sample-sub-align}]\label{lem:sample-sub-align-full}
    Assume the setting of Proposition~\ref{thm:pop_alignment-full} and fix $\delta_{\mathrm{data}} \in (0,1)$. There exist a constant $C>0$ depending only on $f^\ast$ and $p$, and thresholds $\varepsilon_{\mathrm{fs}}>0$ and $n_{\mathrm{fs}}(\varepsilon,\delta_{\mathrm{data}})<\infty$, such that the following holds whenever $\varepsilon \le \min\{\varepsilon_{\mathrm{align}}, \varepsilon_{\mathrm{fs}}\}$, $n \ge n_{\mathrm{fs}}(\varepsilon,\delta_{\mathrm{data}})$, and
    \begin{equation}\label{eqn:sample-n-cond}
        n \ge \frac{C\sigma_\xi^2 d}{\delta_B^2}\,\log\frac{e}{\delta_B}\,\log\frac{e}{\delta_{\mathrm{data}}}.
    \end{equation}
    With probability at least $1-\delta_{\mathrm{init}}-\delta_B-\delta_{\mathrm{data}}$, the empirical update $\hat B^{(1)} := B^{(0)} - \eta\nabla_B\tilde{\mathcal L}_n(B^{(0)})$ has full row rank and satisfies $\hat B^{(1)} = MV^\top + \hat E$, where $M$ is the signal matrix of \Cref{lem:pop_dynamics} and
    \begin{equation}\label{eqn:Ehat-stmt}
        \|\hat E\|_F \le 2\varepsilon + C\eta_0 m (1+\sigma_\xi) 
        \sqrt{\frac{\varepsilon\log(e/\delta_B)\log(e/\delta_{\mathrm{data}})}{n}} .
    \end{equation}
    For $\hat Q$ defined by \eqref{eqn:manifold-row-orth},
    \begin{equation}\label{eqn:sample-alignment-stmt}
        d_{\mathrm{sub}}(\hat Q^\top, V) \le \frac{C}{\delta_B}\left[ \frac{\sqrt{\varepsilon d}}{\eta_0 m} + \sigma_\xi\sqrt{\frac{\log(e/\delta_B)\big(d + \log(e/\delta_{\mathrm{data}})\big)}{n}} \right].
    \end{equation}
\end{lemma}

\begin{proof}

The data budget $\delta_{\mathrm{data}} \in (0,1)$ is divided among the four groups of concentration estimates used in Steps~2--3. We set \[
    \delta_1 = \delta_2 = \delta_3 = \delta_4 = \delta_{\mathrm{data}}/4.
\] Within this proof, $\delta_1,\ldots,\delta_4$ denote the four data-event budgets. For each group, the error budget $\delta_k$ is partitioned across the corresponding elementary concentration events. A union bound over all constituent events then guarantees that the total failure probability does not exceed $\delta_{\mathrm{data}}$.

\textbf{Step 1: Initialization conditioning and empirical loss decomposition.} 
Let $\mathcal E_0 := \mathcal E_{\mathrm{init}} \cap \mathcal E_B$, where the two events are constructed in \Cref{sec:proof_pop_align}.
By \eqref{eqn:Einit} and \eqref{eqn:EB}, \[
    \mathbb P(\mathcal E_0) \ge 1-\delta_{\mathrm{init}}-\delta_B.
\] 
On this event, the local-linearity and Jacobian bounds of \Cref{sec:proof_Eloc} hold, as do the Gaussian encoder bounds in \eqref{eqn:EB}.
In particular, with \[
    \vartheta_B :=\sqrt{2}\,C_Z\sqrt{\log(3e/\delta_B)},
\] the identity $B^{(0)}V=\varepsilon Z/\|B_d\|_F$ gives
\begin{equation}\label{eqn:B0V}
    \|B^{(0)}V\| \le \frac{\varepsilon\vartheta_B}{\sqrt d},
    \qquad
    \|B^{(0)}\|\le\|B^{(0)}\|_F=\varepsilon.
\end{equation}
Because $x = V\bar z$, the initial encoder acts on the clean signal only through $B^{(0)}V$.
For the remainder of the proof, we condition on a realization of $(W,b,B_d)$ in $\mathcal E_0$. Then $\mathcal J$, $B^{(0)}$, $M$ and $r$ are deterministic. The Phase~1 observations $\{(x_i,\xi_i)\}_{i=1}^n$ remain i.i.d.\ and independent of this fixed initialization.

Let $\mathcal N_\varepsilon :=\{B:\|B-B^{(0)}\|_F\le\varepsilon/2\}$ and, for each observation, define
\[
    \Omega_{0,i} :=\left\{\|\tilde x_i\| \le\frac{r_{\min}}{2\varepsilon}\right\}.
\]
Since $r\ge r_{\min}$ on $\mathcal E_0$, the local-linearity argument in Step~1 of the proof of \Cref{lem:pop_dynamics} gives
\[
    g_\theta(B\tilde x_i)=\mathcal J B\tilde x_i
    \qquad
    \text{for every } B\in\mathcal N_\varepsilon, \ \tilde x_i \in \Omega_{0,i}.
\]
Consequently, on $\mathcal N_\varepsilon$ the empirical loss decomposes as \[
    \tilde{\mathcal L}_n(B) =\tilde{\mathcal L}_{n,0}(B) +\tilde{\mathcal L}_{n,\mathrm{tail}}(B),
\]
where \[
    \tilde{\mathcal L}_{n,0}(B) :=\frac1n\sum_{i=1}^n \|x_i-B^\top\mathcal J B\tilde x_i\|^2 \mathbb I_{\Omega_{0,i}},
    \qquad
    \tilde{\mathcal L}_{n,\mathrm{tail}}(B) :=\frac1n\sum_{i=1}^n \|x_i-B^\top g_\theta(B\tilde x_i)\|^2 \mathbb I_{\Omega_{0,i}^c}.
\]
The first term is polynomial in $B$. The kink-set argument in the proof of \Cref{lem:pop_dynamics} shows that each tail summand is differentiable at $B^{(0)}$ almost surely. Thus, the gradient decomposes additively at $B^{(0)}$ as $\nabla_B \tilde{\mathcal L}_n(B^{(0)}) = \nabla_B \tilde{\mathcal L}_{n,0}(B^{(0)}) + \nabla_B \tilde{\mathcal L}_{n,\mathrm{tail}}(B^{(0)})$.

By \eqref{eqn:ptail}, $\mathbb P(\Omega_{0,i}^c)\le q_\varepsilon$. Set $\pi_\varepsilon:=q_\varepsilon^{1/4}$ and abbreviate the sub-Weibull remainder used below by
\[
    \tau_n(\delta,\alpha) :=\frac{(\log(n+1))^{1/\alpha} (\log(2/\delta))^{1/\alpha}}{n}.
\]
Finally, with $P_\perp:=I_d-VV^\top$, decompose the empirical update as
\begin{equation}\label{eqn:proj-decomp}
    M_n:=\widehat B^{(1)}V,\qquad E_{\perp,n}:=\widehat B^{(1)}P_\perp,\qquad \widehat B^{(1)}=M_nV^\top+E_{\perp,n}.
\end{equation}

\textbf{Step 2: Gradient of the locally affine part at initialization.} 
Differentiating $\tilde{\mathcal L}_{n,0}$ at $B = B^{(0)}$ and using $\mathcal J^\top = \mathcal J$ yields \[
    \nabla_B \tilde{\mathcal L}_{n,0}(B^{(0)}) = - 2 \mathcal J B^{(0)} \left( \frac1n \sum_{i=1}^{n} (\tilde{x}_i x_i^\top + x_i \tilde{x}_i^\top) \mathbb{I}_{\Omega_{0,i}} \right) + Q_n,
\] where \[
    Q_n := \frac{1}{n} \sum_{i=1}^{n} \nabla_B \| B^\top \mathcal{J} B \tilde{x}_i \|^2 \Big|_{B = B^{(0)}} \mathbb{I}_{\Omega_{0,i}}.
\] Since $\tilde{x}_i = x_i + \xi_i$, the identity $\tilde{x}_i x_i^\top + x_i \tilde{x}_i^\top = 2 x_i x_i^\top + \xi_i x_i^\top + x_i \xi_i^\top$ separates the signal and noise cross-product terms:
\begin{equation}\label{eqn:grad-affine}
    \nabla_B \tilde{\mathcal{L}}_{n,0}(B^{(0)})
    = -4\mathcal{J}B^{(0)} \bigg( \frac1n \sum_{i=1}^n x_i x_i^\top \mathbb{I}_{\Omega_{0,i}} \bigg)
    - 2\mathcal{J}B^{(0)} \Big( \hat{\Sigma}_{x\xi}^0 + \big(\hat{\Sigma}_{x\xi}^0\big)^{\!\top} \Big) + Q_n ,
\end{equation}
where \[
    \hat{\Sigma}_{x\xi}^0 := \frac1n\sum_i x_i \xi_i^\top \mathbb{I}_{\Omega_{0,i}}.
\] We bound the three contributions in turn. Throughout, $\operatorname{tr}\Lambda = \mathbb{E}\|\bar{z}\|^2$.

\emph{The local quadratic remainder.} 
As in \Cref{sec:proof_pop_align}, $\|\nabla_B\|B^\top \mathcal{J}B\tilde{x}\|^2|_{B=B^{(0)}}\|_F \le 4 L_g^2 \varepsilon^3 \|\tilde{x}\|^2$ pointwise, so \[
    \|Q_n\|_F \le 4L_g^2 \varepsilon^3 \cdot \frac1n\sum_i \|\tilde{x}_i\|^2,
\] and $\|\tilde{x}_i\|^2 \le 2\|\bar{z}_i\|^2 + 2\|\xi_i\|^2$. Because $f^\ast$ has degree $p$, the random variable $\|\bar{z}\|^2$ is sub-Weibull$(1/p)$. Applying \Cref{thm:scalar-bernstein} at level $\delta_1/2$ yields
\[
    \frac1n \sum_{i=1}^n \|\bar{z}_i\|^2 \le \operatorname{tr}\Lambda + \rho_n(\delta_1),
    \quad
    \rho_n(\delta) := C_{f^\ast,p}\!\left( \sqrt{\frac{\log(4/\delta)}{n}} + \frac{(\log(n+1))^p (\log(4/\delta))^p}{n} \right).
\]
On the other hand, $\sigma_\xi^{-2}\sum_i \|\xi_i\|^2 \sim \chi^2_{nd}$. Thus Fact~\ref{fact:chisq-concentration}, with $t = \log(2/\delta_1)$, $\lambda = 0$, gives with probability at least $1-\delta_1/2$, \[
    \frac1n \sum_{i=1}^n \|\xi_i\|^2
    \le \sigma_\xi^2 \left( d + 2\sqrt{\frac{d\,t}{n}} + \frac{2t}{n} \right)
    \le \sigma_\xi^2 \left( 2d + \frac{3t}{n} \right).
\] The last inequality holds since $2\sqrt{dt/n} \le d + t/n$.
A union bound over the two events gives, with probability at least $1-\delta_1$, \[
    \frac1n \sum_{i=1}^{n} \|\tilde{x}_i\|^2 \le 2 \operatorname{tr}\Lambda + 2\rho_n(\delta_1) + 4\sigma_\xi^2 d + \frac{6\sigma_\xi^2 \log(2/\delta_1)}{n}.
\] Using $\sigma_\xi^2 \le (1+d\sigma_\xi^2)/d$ and \eqref{eqn:Lg}, we obtain, with probability at least $1-\delta_1$,
\begin{equation}\label{eqn:Qn}
    \|Q_n\|_F \le C\,C_L^2m^2 \varepsilon^3 \left[ (1+d\sigma_\xi^2) \left( 1 + \frac{\log(2/\delta_1)}{nd} \right) + \rho_n(\delta_1) \right],
\end{equation}
where $C = 4\max\{2\operatorname{tr}\Lambda+4, 6\}$.

\emph{The empirical signal second moment.}
Since $x_i = V \bar{z}_i$ and $V^\top V = I_2$, \[
    \frac{1}{n} \sum_{i=1}^{n} x_i x_i^\top \mathbb{I}_{\Omega_{0,i}} = V \hat{\Lambda}_0 V^\top,
    \qquad \hat{\Lambda}_0 := \frac{1}{n} \sum_{i=1}^{n} \bar{z}_i \bar{z}_i^\top \mathbb{I}_{\Omega_{0,i}}.
\] Writing \[
    \hat{\Lambda}_n := \frac1n \sum_{i=1}^{n} \bar{z}_i \bar{z}_i^\top,
    \qquad T_n = \frac1n \sum_{i=1}^{n} \bar{z}_i\bar{z}_i^\top \mathbb{I}_{\Omega_{0,i}^c},
\] we have $\hat{\Lambda}_0 - \Lambda = (\hat{\Lambda}_n - \Lambda) - T_n$.

The coordinate $z$ is sub-Weibull$(2)$ and $f^*(z)$ is sub-Weibull$(2/p)$. Since $2/p\le 1$, \Cref{lem:orlicz-basic}(ii) lowers the order of the first coordinate to $2/p$, so $\|\bar z\|_{M,\psi_\alpha}<\infty$ with $\alpha=2/p \le 1$.
Applying \Cref{thm:kc-cov} with $q=2$ at $t=\log(6/\delta_2)$, and using $\|A\| \le 2|\!\| A |\!\|_\infty$ for symmetric $2 \times 2$ matrices, gives, with probability at least $1-\delta_2/2$,
\begin{equation}\label{eqn:Lambda-n}
    \big\| \hat{\Lambda}_n - \Lambda \big\| \le \Delta_n(\delta_2),
\end{equation}
where \[
    \Delta_n(\delta) := C_\Lambda\!\left( \sqrt{\frac{\log(24/\delta)}{n}} + \frac{(\log 2n)^p (\log(24/\delta))^p}{n} \right).
\]
For the truncation bias, since $T_n \succeq 0$, $\|T_n\| \le \operatorname{tr}(T_n) = \frac1n \sum_{i=1}^{n} \|\bar{z}_i\|^2\mathbb{I}_{\Omega_{0,i}^c}$. %
Since $\|\bar z\|\le|z|+|f^*(z)|$ and $2/p\le1$ for $p\ge2$, monotonicity of $\|\cdot\|_{\psi_{2/p}}$ and Lemma~12(iv) give $\big\|\|\bar z\|\big\|_{\psi_{2/p}}<\infty$. \Cref{lem:orlicz-product} with $\alpha_1=\alpha_2=2/p$ then shows that $\|\bar z\|^2$ is sub-Weibull$(1/p)$.
Therefore, \Cref{lem:trunc-avg}, applied at level $\delta_2/2$, yields \[
    \|T_n\| \le C_{f^\ast,p} \big( \pi_\varepsilon + \tau_n(\delta_2/2, 1/p) \big).
\]
Combining the two bounds, we obtain, with probability at least $1-\delta_2$,
\begin{equation}\label{eqn:lambda-conc}
    \big\| \hat{\Lambda}_0 - \Lambda \big\| \le \Delta_n(\delta_2) + C_{f^\ast,p}\big( \pi_\varepsilon + \tau_n(\delta_2/2, 1/p) \big)
    =: \Delta_n^{0}(\delta_2).
\end{equation}

\emph{Projections of the affine gradient.}
Since $V^\top P_\perp = 0$ and $(\hat\Sigma^0_{x\xi})^\top P_\perp = \frac1n\sum_i \xi_i x_i^\top P_\perp \mathbb I_{\Omega_{0,i}} = 0$, \eqref{eqn:grad-affine} gives
\begin{equation}\label{eqn:proj-grad}
\begin{split}
    \nabla_B \tilde{\mathcal L}_{n,0}(B^{(0)})\, V
    &= -4\mathcal J B^{(0)} V \hat\Lambda_0
    - 2\mathcal J B^{(0)} \hat\Sigma^0_{x\xi} V
    - 2\mathcal J B^{(0)} (\hat\Sigma^0_{x\xi})^\top V
    + Q_n V, \\
    \nabla_B \tilde{\mathcal L}_{n,0}(B^{(0)})\, P_\perp
    &= - 2\mathcal J B^{(0)} \hat\Sigma^0_{x\xi} P_\perp + Q_n P_\perp .
\end{split}
\end{equation}
Let $\bar{Z}:=[\bar{z}_1, \dots, \bar{z}_n] \in \mathbb{R}^{2 \times n}$ and $\Xi := [\xi_1, \dots, \xi_n]^\top \in \mathbb{R}^{n \times d}$, and define the truncated remainders
\[
    R_n := \frac1n \sum_{i=1}^{n} \bar{z}_i \xi_i^\top \mathbb{I}_{\Omega_{0,i}^c},
    \qquad
    R_n' := \frac1n \sum_{i=1}^{n} B^{(0)}\xi_i \bar{z}_i^\top \mathbb{I}_{\Omega_{0,i}^c}.
\]
Then $\hat{\Sigma}_{x\xi}^0 = V (\frac1n \bar{Z} \Xi - R_n)$, and therefore
\[
    \mathcal J B^{(0)} \hat{\Sigma}_{x\xi}^0 = \mathcal J\, (B^{(0)}V) \Big( \frac1n \bar{Z} \Xi - R_n \Big),
    \qquad
    \mathcal J B^{(0)} (\hat{\Sigma}_{x\xi}^0)^\top V = \mathcal J \Big( \frac1n B^{(0)} \Xi^\top \bar Z^\top - R_n' \Big).
\]
The first matrix carries the off-subspace noise and enters both projections in \eqref{eqn:proj-grad} through the factor $B^{(0)}V$. The second matrix enters only the aligned projection and depends on the noise only through the two-dimensional vectors $B^{(0)}\xi_i$.

\emph{Untruncated cross terms.}
Write $\xi_i = \sigma_\xi g_i$ with $g_i \sim \mathcal N(0, I_d)$. Conditionally on $\bar Z$, the columns $\frac1n \bar Z \Xi e_j = \frac{\sigma_\xi}{n}\sum_i g_{ij}\bar z_i$, $j = 1,\dots,d$, are i.i.d.\ $\mathcal N(0, \sigma_\xi^2 \hat\Lambda_n/n)$. Hence, conditionally on $\bar Z$,
\begin{equation}\label{eqn:gaussian-cross-repr}
    \frac1n \bar Z \Xi \overset{d}{=} \frac{\sigma_\xi}{\sqrt n}\, \hat\Lambda_n^{1/2} H,
\end{equation}
where $H \in \mathbb R^{2\times d}$ has i.i.d.\ $\mathcal N(0,1)$ entries and is independent of $\bar Z$. Consequently, \[
    \left\| \frac1n \bar Z \Xi \right\|_F \le \sigma_\xi \sqrt{\frac{\|\hat\Lambda_n\|}{n}} \, \|H\|_F.
\] Since $\|H\|_F^2 \sim \chi^2_{2d}$, Fact~\ref{fact:chisq-concentration} with $\lambda = 0$ and $t = \log(4/\delta_3)$, together with $2\sqrt{2dt} \le d + 2t$, gives $\|H\|_F^2 \le 3d + 4t$ with conditional probability at least $1 - \delta_3/4$. Therefore
\begin{equation}\label{eqn:cross-A}
    \Big\| \frac1n \bar Z \Xi \Big\|_F \le \sigma_\xi \sqrt{\frac{\|\hat\Lambda_n\|\,\big(3d + 4\log(4/\delta_3)\big)}{n}}.
\end{equation}
Let $\mathcal E_A$ denote the above event. For every fixed realization of $\bar Z$, $\mathbb P(\mathcal E_A^c \mid \bar Z) \le \delta_3/4$. Although the threshold defining $\mathcal E_A$ depends on $\bar Z$ through $\|\hat\Lambda_n\|$, it is fixed after conditioning on $\bar Z$. Therefore, by the tower property, $\mathbb P(\mathcal E_A^c)= \mathbb E[\mathbb P(\mathcal E_A^c \mid \bar Z)] \le \delta_3/4$.

For the aligned cross term, write the thin singular value decomposition $B^{(0)} = U_0 S_0 W_0^\top$ with $W_0 \in \mathbb R^{d\times 2}$ having orthonormal columns and $\|S_0\| = \|B^{(0)}\| \le \varepsilon$. By \eqref{eqn:gaussian-cross-repr},
\[
    \frac1n B^{(0)} \Xi^\top \bar Z^\top = \Big( \frac1n \bar Z \Xi\, B^{(0)\top} \Big)^{\!\top}
    \overset{d}{=} \frac{\sigma_\xi}{\sqrt n} \big( \hat\Lambda_n^{1/2} (H W_0) S_0 U_0^\top \big)^{\!\top}.
\]
Conditional on $\bar Z$ and the initialization, $W_0$ is fixed and has orthonormal columns. Since the rows of $H$ are independent standard Gaussian vectors, $H W_0 \in \mathbb R^{2\times2}$ has i.i.d.\ $\mathcal N(0,1)$ entries. Then $\|HW_0\|_F^2 \sim \chi^2_4$ and \[
    \left\|\frac1n B^{(0)}\Xi^\top\bar Z^\top \right\|_F
    \le \sigma_\xi\varepsilon \sqrt{\frac{\|\hat\Lambda_n\|}{n}} \, \|HW_0\|_F.
\] Applying Fact~\ref{fact:chisq-concentration} again with $t = \log(4/\delta_3)$, $\|HW_0\|_F^2 \le 4 +4\sqrt t+2t \le 6+4t$ with probability at least $1-\delta_3/4$. Hence
\begin{equation}\label{eqn:cross-B}
    \Big\| \frac1n B^{(0)} \Xi^\top \bar Z^\top \Big\|_F \le \sigma_\xi \varepsilon \sqrt{\frac{\|\hat\Lambda_n\|\,\big(6 + 4\log(4/\delta_3)\big)}{n}} .
\end{equation}
Each of \eqref{eqn:cross-A} and \eqref{eqn:cross-B} concerns a single function of $(\bar Z, \Xi)$, so the distributional identities suffice.

\emph{Truncated cross terms.}
To control $R_n$, note that $\|\bar z\|$ is sub-Weibull($2/p$) and $\|\xi\|$ is sub-Weibull($2$), with $\|\|\xi\|\|_{\psi_2} = \mathcal{O}(\sigma_\xi\sqrt{d})$ by \Cref{lem:orlicz-basic}(iii). \Cref{lem:orlicz-product} then implies that $\|\bar z\|\|\xi\|$ is sub-Weibull($\alpha^\prime$) with $\alpha^\prime = 2/(p+1) \le 1$. Applying \Cref{lem:trunc-avg} at level $\delta_3/4$ gives, with probability at least $1-\delta_3/4$,
\begin{equation}\label{eqn:cross-trunc}
    \|R_n\|_F \le \frac1n\sum_{i=1}^{n} \|\bar{z}_i\| \|\xi_i\| \mathbb{I}_{\Omega_{0,i}^c} \le C_{f^\ast,p} \, \sigma_\xi \sqrt{d} \left[ \pi_\varepsilon + \tau_n(\delta_3/4, \alpha^\prime) \right] .
\end{equation}
For $R_n'$, set \[
    S_3 := \frac1n \sum_{i=1}^{n} \|B^{(0)}\xi_i\| \|\bar z_i\| \mathbb{I}_{\Omega_{0,i}^c} \ge \|R_n'\|_F .
\]
Since $B^{(0)}\xi = \sigma_\xi U_0 S_0 (W_0^\top g)$ with $W_0^\top g \sim \mathcal N(0, I_2)$, we have $\|B^{(0)}\xi\| \le \sigma_\xi \varepsilon \|W_0^\top g\|$. \Cref{lem:orlicz-basic}(iii) with dimension $2$ gives $\|\|B^{(0)}\xi\|\|_{\psi_2} \le C\sigma_\xi\varepsilon$, and $\mathbb E\|W_0^\top g\|^4 = 8$ gives $(\mathbb E\|B^{(0)}\xi\|^4)^{1/4} \le 8^{1/4}\sigma_\xi\varepsilon$. Hence \Cref{lem:orlicz-product} shows that $\|B^{(0)}\xi\|\|\bar z\|$ is sub-Weibull($\alpha^\prime$) with Orlicz norm at most $C_{f^\ast,p}\sigma_\xi\varepsilon$. Since $\xi$ and $\bar z$ are independent, its fourth moment factors and is at most $(C_{f^\ast,p}\,\sigma_\xi\varepsilon)^4$. \Cref{lem:trunc-avg} at level $\delta_3/4$ gives, with probability at least $1-\delta_3/4$,
\begin{equation}\label{eqn:S3}
    \|R_n'\|_F \le S_3 \le C_{f^\ast,p}\, \sigma_\xi \varepsilon \left[ \pi_\varepsilon + \tau_n(\delta_3/4, \alpha^\prime) \right].
\end{equation}

\emph{Combined cross terms.}
Let $\mathcal E_{\bar{Z}} := \{\|\hat{\Lambda}_n\| \le \|\Lambda\| + \Delta_n(\delta_2)\}$, which, by \eqref{eqn:Lambda-n}, has probability at least $1-\delta_2/2$, and write $K_{\Lambda,n} := \|\Lambda\| + \Delta_n(\delta_2)$. Combining \eqref{eqn:B0V}, \eqref{eqn:cross-A}, and \eqref{eqn:cross-trunc}, we obtain on $\mathcal E_{\bar Z}$, with probability at least $1-\delta_2/2-\delta_3/2$,
\begin{equation}\label{eqn:cross-perp}
    \big\| \mathcal J B^{(0)} \hat{\Sigma}_{x\xi}^0 \big\|_F
    \le C_L \vartheta_B m \varepsilon \sigma_\xi \left[ \sqrt{\frac{K_{\Lambda,n}\big(3 + 4\log(4/\delta_3)/d\big)}{n}} + C_{f^\ast,p}\big(\pi_\varepsilon + \tau_n(\delta_3/4,\alpha^\prime)\big) \right].
\end{equation}
Both $\|\mathcal J B^{(0)} \hat{\Sigma}_{x\xi}^0 V\|_F$ and $\|\mathcal J B^{(0)} \hat{\Sigma}_{x\xi}^0 P_\perp\|_F$ are bounded by the left-hand side of \eqref{eqn:cross-perp}. Combining \eqref{eqn:cross-B} and \eqref{eqn:S3} gives, on the same event and with probability at least $1-\delta_2/2-\delta_3$ in total,
\begin{equation}\label{eqn:cross-par}
    \big\| \mathcal J B^{(0)} (\hat{\Sigma}_{x\xi}^0)^\top V \big\|_F
    \le C_L m \varepsilon \sigma_\xi \left[ \sqrt{\frac{K_{\Lambda,n}\big(6 + 4\log(4/\delta_3)\big)}{n}} + C_{f^\ast,p}\big(\pi_\varepsilon + \tau_n(\delta_3/4,\alpha^\prime)\big) \right].
\end{equation}
Neither bound depends on $d$ except through $\log(4/\delta_3)/d \le \log(4/\delta_3)$.

\textbf{Step 3: Control of the tail gradient.} 
We now bound the empirical tail gradient $\nabla_B \tilde{\mathcal L}_{n, \mathrm{tail}}(B^{(0)})$.
On the almost sure differentiability event established in Step~1, \[
    \nabla_B \tilde{\mathcal L}_{n, \mathrm{tail}}(B^{(0)}) = \frac1n \sum_{i=1}^{n} G_{B^{(0)}}(x_i, \tilde{x}_i) \mathbb{I}_{\Omega_{0,i}^c}
\] where $G_B(x,\tilde{x}_i)$ is defined in \eqref{eqn:gradPhi}.
For the projected analysis, we use separate envelopes for the signal and orthogonal components at $B=B^{(0)}$.

Fix $(x, \tilde x)$ and write $g := g_\theta(B^{(0)}\tilde x)$, $\tilde{\mathcal J} := Jg_\theta(B^{(0)}\tilde x)$, and $r := x - B^{(0)\top} g$, so that $G_{B^{(0)}}(x,\tilde x) = -2\big( g r^\top + \tilde{\mathcal J} B^{(0)} r \tilde x^\top \big)$. Recall $\|g\| \le L_g\|B^{(0)}\tilde x\|$ and $\|\tilde{\mathcal J}\| \le L_g$. By \eqref{eqn:B0V}, $\|B^{(0)}\tilde x\| \le \varepsilon\|\tilde x\|$. Since $B^{(0)}x = B^{(0)}V\bar z$,
\[
    \|B^{(0)}\tilde x\| \le \|B^{(0)}V\|\,\|\bar z\| + \|B^{(0)}\xi\|,
    \qquad
    \|B^{(0)} r\| \le \|B^{(0)}V\|\,\|\bar z\| + \varepsilon^2 L_g \|B^{(0)}\tilde x\| \le \|B^{(0)}V\|\,\|\bar z\| + L_g\varepsilon^3\|\tilde x\| .
\]
Since $x^\top P_\perp = 0$, we have $r^\top P_\perp = -g^\top B^{(0)} P_\perp$. Therefore
\begin{equation}\label{eqn:envelope-perp}
    \big\| G_{B^{(0)}}(x,\tilde x) P_\perp \big\|_F
    \le 2\varepsilon\|g\|^2 + 2L_g \|B^{(0)} r\|\,\|\tilde x\|
    \le \Psi_\perp(x,\tilde x) := 2L_g\|B^{(0)}V\|\,\|\bar z\|\,\|\tilde x\| + 4L_g^2\varepsilon^3\|\tilde x\|^2 .
\end{equation}
Using $\|r^\top V\| \le \|\bar z\| + \varepsilon L_g\|B^{(0)}\tilde x\|$ and $\|V^\top \tilde x\| \le \|\tilde x\|$,
\begin{equation}\label{eqn:envelope-par}
    \big\| G_{B^{(0)}}(x,\tilde x) V \big\|_F
    \le \Psi_\parallel(x,\tilde x) := 2L_g\|B^{(0)}V\|\,\|\bar z\|\big(\|\bar z\| + \|\tilde x\|\big) + 2L_g\|B^{(0)}\xi\|\,\|\bar z\| + 4L_g^2\varepsilon^3\|\tilde x\|^2 .
\end{equation}
Averaging over the truncated indices, define \[
    S_1 := \frac1n\sum_{i=1}^n \|\bar z_i\|\,\|\tilde x_i\|\,\mathbb I_{\Omega_{0,i}^c},
    \qquad
    S_2 := \frac1n\sum_{i=1}^n \|\tilde x_i\|^2\mathbb I_{\Omega_{0,i}^c},
\] let $S_3$ be as in \eqref{eqn:S3}, and set \[
    S_0 := \frac1n\sum_{i=1}^n \|\bar z_i\|^2\mathbb I_{\Omega_{0,i}^c} = \operatorname{tr}(T_n).
\] Then, we obtain
\begin{align*}
    \big\| \nabla_B \tilde{\mathcal L}_{n, \mathrm{tail}}(B^{(0)}) P_\perp \big\|_F &\le 2L_g\|B^{(0)}V\| S_1 + 4L_g^2\varepsilon^3 S_2,
    \\
    \big\| \nabla_B \tilde{\mathcal L}_{n, \mathrm{tail}}(B^{(0)}) V \big\|_F &\le 2L_g\|B^{(0)}V\| (S_0 + S_1) + 2L_g S_3 + 4L_g^2\varepsilon^3 S_2 .
\end{align*}

Both terms $S_1$ and $S_2$ are of the form covered by \Cref{lem:trunc-avg}, and it remains to determine the constants $K$ and $M$ associated with $\Upsilon = \|\bar{z}\|\|\tilde{x}\|$ and $\Upsilon = \|\tilde{x}\|^2$. The proof strategy parallels that of \eqref{eqn:cross-trunc}, with $\|\tilde{x}\|$ playing the role of $\|\xi\|$. 
By \Cref{lem:orlicz-basic}(ii), we weaken the Orlicz norm bound on $\|\xi\|$ from $\psi_2$ to $\psi_{2/p}$. Applying the quasi-triangle inequality of \Cref{lem:orlicz-basic}(iv) along with the inequality $\max\{1, \sigma_\xi\sqrt{d}\} \le \sqrt{1+d\sigma_\xi^2}$, we obtain
\[
    \big\| \|\tilde{x}\| \big\|_{\psi_{2/p}}
    \le 2^{p/2} \max\Big\{ \big\| \|\bar{z}\| \big\|_{\psi_{2/p}},\, \big\| \|\xi\| \big\|_{\psi_{2/p}} \Big\}
    \le C\sqrt{1+d\sigma_\xi^2}.
\]
Applying \Cref{lem:orlicz-product} with $\alpha_1 = \alpha_2 = 2/p$ then yields $\alpha = 1/p$, which leads to $K = C\sqrt{1+d\sigma_\xi^2}$ for $S_1$ and $K = C(1+d\sigma_\xi^2)$ for $S_2$. 
Furthermore, all moments of $\|\bar{z}\|$ and $\|\tilde{x}\|$ are finite. In particular, since $\mathbb{E}\|\xi\|^{2k} = \mathcal{O}(d^k\sigma_\xi^{2k})$, we have $\mathbb{E}\|\tilde{x}\|^{2k} = \mathcal{O}((1+d\sigma_\xi^2)^k)$ for each fixed $k$. The Cauchy--Schwarz inequality then implies that the moment constants are of the same order, yielding $M = C\sqrt{1+d\sigma_\xi^2}$ and $M = C(1+d\sigma_\xi^2)$, respectively.

Applying \Cref{lem:trunc-avg} at level $\delta_4/2$ to each of $S_1, S_2$ and taking a union bound, with probability at least $1-\delta_4$, \[
    S_1 \le C\sqrt{1+d\sigma_\xi^2} \, \bigl( \pi_\varepsilon + \tau_n(\delta_4/2, 1/p) \bigr),
    \quad
    S_2 \le C(1+d\sigma_\xi^2) \, \bigl( \pi_\varepsilon + \tau_n(\delta_4/2, 1/p) \bigr).
\] 
The bound on $\|T_n\|$ in Step~2 is obtained through $\operatorname{tr}(T_n)$, so $S_0 \le C_{f^\ast,p}\big(\pi_\varepsilon + \tau_n(\delta_2/2, 1/p)\big)$ on the corresponding event. By \eqref{eqn:B0V} and $\sqrt{(1+d\sigma_\xi^2)/d} \le 1 + \sigma_\xi$ for $d \ge 1$, \[
    \|B^{(0)}V\| S_1 \le C \vartheta_B \varepsilon (1 + \sigma_\xi) \big(\pi_\varepsilon + \tau_n(\delta_4/2,1/p)\big).
\]
Substituting this, \eqref{eqn:S3}, and $\vartheta_B \ge 1$, we obtain, on the intersection of the events of Steps~2--3,
\begin{align}
    \big\| \nabla_B \tilde{\mathcal L}_{n, \mathrm{tail}}(B^{(0)}) P_\perp \big\|_F
    &\le C_{f^\ast,p}\Big[ C_L\vartheta_B m\varepsilon(1+\sigma_\xi) + C_L^2m^2\varepsilon^3(1+d\sigma_\xi^2) \Big] \big(\pi_\varepsilon + \tau_n^\star\big), \label{eqn:tail-perp}\\
    \big\| \nabla_B \tilde{\mathcal L}_{n, \mathrm{tail}}(B^{(0)}) V \big\|_F
    &\le C_{f^\ast,p}\Big[ C_L\vartheta_B m\varepsilon(1+\sigma_\xi) + C_L^2m^2\varepsilon^3(1+d\sigma_\xi^2) \Big] \big(\pi_\varepsilon + \tau_n^\star\big), \label{eqn:tail-par}
\end{align}
where \[
    \tau_n^\star := \frac{ (\log(2n))^p \bigl(\log(96/\delta_{\mathrm{data}})\bigr)^p }{n}
\] dominates, up to a universal constant, every instance of $\tau_n$ appearing in Steps~2--3.

\textbf{Step 4: Assembly of the empirical update and subspace alignment.} 
Let $\mathcal A_{\mathrm{data}}$ denote the intersection of all concentration events constructed in Steps~2--3. The event $\mathcal E_{\bar{Z}}$ is shared by the covariance and signal--noise bounds and is counted only once. 
For every fixed initialization in $\mathcal E_0$, the conditional concentration bounds established above, together with the allocation $\delta_k = \delta_{\mathrm{data}}/4$ and a union bound, imply \[
    \mathbb P\!\left(\mathcal A_{\mathrm{data}} \mid W,b,B_d\right) \ge 1-\delta_{\mathrm{data}}.
\] Therefore, by the tower property,
\begin{align*}
    \mathbb P(\mathcal A_{\mathrm{data}} \cap \mathcal E_0) 
    = \mathbb E\!\left[\mathbb I_{\mathcal E_0} \mathbb P\!\left(\mathcal A_{\mathrm{data}}\mid W,b,B_d\right)\right] 
    \ge (1-\delta_{\mathrm{data}})\,\mathbb P(\mathcal E_0)
    \ge 1-\delta_{\mathrm{data}}-\delta_{\mathrm{init}}-\delta_B.
\end{align*}
We work on this intersection and use $\eta = \eta_0 \varepsilon^{-1/2}$.

\emph{Projected update.}
Applying \eqref{eqn:proj-decomp} to $\hat B^{(1)} = B^{(0)} - \eta\nabla_B\tilde{\mathcal L}_n(B^{(0)})$ and using \eqref{eqn:proj-grad},
\begin{equation}\label{eqn:Mn-decomp}
\begin{split}
    M_n &= S_n + \eta D_n,
    \qquad
    S_n := B^{(0)}V + 4\eta\mathcal J B^{(0)} V \hat\Lambda_0, \\
    D_n &:= 2\mathcal J B^{(0)} \hat\Sigma^0_{x\xi} V + 2\mathcal J B^{(0)} (\hat\Sigma^0_{x\xi})^\top V - Q_n V - \nabla_B \tilde{\mathcal L}_{n,\mathrm{tail}}(B^{(0)}) V, \\
    E_{\perp,n} &= B^{(0)}P_\perp + \eta\Big( 2\mathcal J B^{(0)} \hat\Sigma^0_{x\xi} P_\perp - Q_n P_\perp - \nabla_B \tilde{\mathcal L}_{n,\mathrm{tail}}(B^{(0)}) P_\perp \Big).
\end{split}
\end{equation}

\emph{Full row rank.}
Since $V^\top P_\perp = 0$, \eqref{eqn:proj-decomp} gives $\hat B^{(1)} \hat B^{(1)\top} = M_n M_n^\top + E_{\perp,n}E_{\perp,n}^\top \succeq M_n M_n^\top$. Hence $\sigma_2(\hat B^{(1)}) \ge \sigma_{\min}(M_n)$, and $\hat B^{(1)}$ has full row rank as soon as $M_n$ is invertible. No comparison between $E_{\perp,n}$ and $M_n$ is needed for this conclusion.

\emph{Nondegeneracy of the empirical signal.}
The first substantive finite-sample requirement is
\begin{equation}\label{eqn:sample-moment-reg}
    \Delta_n^0(\delta_{\mathrm{data}}/4) \le \frac{c_1}{4},
\end{equation}
where $c_1 := \lambda_{\min}(\Lambda)$. By \eqref{eqn:lambda-conc}, Weyl's inequality gives
\begin{equation}\label{eqn:hatLambda-lower}
    \lambda_{\min}(\hat\Lambda_0) \ge \frac{3c_1}{4},
\end{equation}
and $K_{\Lambda,n} \le K_\Lambda := \|\Lambda\| + c_1/4$.
Recall that $B^{(0)}V = (\varepsilon/\|B_d\|_F)Z$. Using \eqref{eqn:hatLambda-lower} and the initialization bounds,
\begin{align*}
    \sigma_{\min}(S_n)
    &\ge 
    \frac{\sqrt\varepsilon}{\|B_d\|_F} \left[ 4\eta_0 \lambda_{\min}(\mathcal J) \sigma_{\min}(Z) \lambda_{\min}(\hat\Lambda_0) - \sqrt\varepsilon\,\sigma_{\max}(Z) \right] \\
    &\ge
    \frac{\sqrt\varepsilon}{\|B_d\|_F} \left[\frac{3\eta_0mc_1c_Z\delta_B}{32}-\sqrt\varepsilon\,C_Z\sqrt{\log\frac{3e}{\delta_B}}\right].
\end{align*}
Since $\varepsilon\le\varepsilon_{\mathrm{align}}$, \[
    \sqrt\varepsilon\,C_Z\sqrt{\log\frac{3e}{\delta_B}} \le \frac{\eta_0mc_1c_Z\delta_B}{16}
\] by \eqref{eqn:Econd}. Together with $\|B_d\|_F \le 2\sqrt d$,
\begin{equation}\label{eqn:Sn-lower}
    \sigma_{\min}(S_n) \ge \frac{\eta_0mc_1c_Z\delta_B}{64}\sqrt{\frac{\varepsilon}{d}}.
\end{equation}

\emph{Lower-order terms.}
For compactness, let
\begin{equation}\label{eqn:rn}
\begin{split}
    \mathfrak r_n := C\eta_0\sqrt\varepsilon
    \Big[ & C_L\vartheta_B m(1+\sigma_\xi)\bigl(\pi_\varepsilon+\tau_n^\star\bigr) \\
    & + C_L^2m^2\varepsilon^2 \Big\{ (1+d\sigma_\xi^2) \Big(1 + \frac{\log(8/\delta_{\mathrm{data}})}{nd} + \pi_\varepsilon+\tau_n^\star\Big) + \rho_n(\delta_{\mathrm{data}}/4) \Big\} \Big],
\end{split}
\end{equation}
where $C$ depends only on $f^\ast$ and $p$ and is chosen so that each of the following is at most $\mathfrak r_n$. The first is $\eta$ times the sum of the truncation parts of \eqref{eqn:cross-perp} and \eqref{eqn:cross-par}, the bound \eqref{eqn:Qn}, and either of \eqref{eqn:tail-perp} or \eqref{eqn:tail-par}. The second is the $\pi_\varepsilon$ and $\tau_n^\star$ part of $4\sqrt2\,\eta_0 C_L\vartheta_B m\sqrt\varepsilon\,\Delta_n^0(\delta_{\mathrm{data}}/4)/\sqrt d$. The leading truncation contribution in the first line of \eqref{eqn:rn} has no factor $\sqrt{1+d\sigma_\xi^2}$; the factor $1+d\sigma_\xi^2$ appears only in the higher-order $\varepsilon^2$ term.

\emph{Aligned perturbation.}
By \eqref{eqn:cross-perp}, \eqref{eqn:cross-par}, \eqref{eqn:Qn}, \eqref{eqn:tail-par}, $K_{\Lambda,n} \le K_\Lambda$, and $\log(4/\delta_3) \le C\log(e/\delta_{\mathrm{data}})$,
\begin{equation}\label{eqn:aligned-pert}
    \eta\|D_n\|_F \le C_1 \eta_0 C_L \vartheta_B m \sqrt\varepsilon\, \sigma_\xi \sqrt{\frac{\log(e/\delta_{\mathrm{data}})}{n}} + \mathfrak r_n,
\end{equation}
where $C_1$ depends only on $\|\Lambda\|$, $c_1$, and universal constants. The second finite-sample requirement is
\begin{equation}\label{eqn:aligned-reg}
    \eta\|D_n\|_F \le \frac{\eta_0mc_1c_Z\delta_B}{128}\sqrt{\frac{\varepsilon}{d}} .
\end{equation}
Since $\log(e/\delta_B)\ge 1$, \[
    \vartheta_B^2
    =2C_Z^2\log(3e/\delta_B)
    \le 2(1+\log 3)C_Z^2\log(e/\delta_B)
    \le 6C_Z^2\log(e/\delta_B).
\]
Furthermore, since $c_1$, $c_Z$, $C_Z$, $C_L$ depend only on $f^\ast$ or are universal, condition \eqref{eqn:sample-n-cond} with $C$ large enough bounds the first term of \eqref{eqn:aligned-pert} by $(\eta_0mc_1c_Z\delta_B/256) \sqrt{\varepsilon/d}$. The thresholds below ensure $\mathfrak r_n \le \varepsilon/2$ and $256\sqrt{\varepsilon d} \le \eta_0 m c_1 c_Z\delta_B$, which bound the second term by the same quantity. Hence \eqref{eqn:aligned-reg} holds, and Weyl's inequality for singular values with \eqref{eqn:Sn-lower} gives
\begin{equation}\label{eqn:Mn-lower}
    \sigma_{\min}(M_n) \ge \sigma_{\min}(S_n) - \eta\|D_n\| \ge \frac{\eta_0mc_1c_Z\delta_B}{128}\sqrt{\frac{\varepsilon}{d}} .
\end{equation}
In particular $M_n$ is invertible and $\hat B^{(1)}$ has full row rank.

\emph{Off-subspace perturbation.}
By \eqref{eqn:Mn-decomp}, $\|B^{(0)}P_\perp\|_F \le \varepsilon$, \eqref{eqn:cross-perp}, \eqref{eqn:Qn}, and \eqref{eqn:tail-perp},
\begin{equation}\label{eqn:Eperp-bound}
    \|E_{\perp,n}\|_F \le \varepsilon + C_2 \eta_0 C_L\vartheta_B m\sqrt\varepsilon\,\sigma_\xi \sqrt{\frac{d + \log(e/\delta_{\mathrm{data}})}{d\,n}} + \mathfrak r_n,
\end{equation}
where $C_2$ depends only on $\|\Lambda\|$, $c_1$, and universal constants.

\emph{Thresholds.}
From \eqref{eqn:rn},
\[
    \frac{\mathfrak r_n}{\varepsilon}
    \le C\eta_0 \left[ \frac{C_L\vartheta_B m(1+\sigma_\xi)}{\sqrt\varepsilon}\bigl(\pi_\varepsilon + \tau_n^\star\bigr) + C_L^2 m^2\varepsilon^{3/2} \Big\{ (1+d\sigma_\xi^2)\Big(1 + \frac{\log(8/\delta_{\mathrm{data}})}{nd} + \pi_\varepsilon + \tau_n^\star\Big) + \rho_n(\delta_{\mathrm{data}}/4) \Big\} \right].
\]
For fixed $m$, $d$, $\sigma_\xi$, and confidence parameters, the second term vanishes as $\varepsilon\downarrow0$, and $\pi_\varepsilon/\sqrt\varepsilon = q_\varepsilon^{1/4}/\sqrt\varepsilon \to 0$ because $q_\varepsilon$ decays faster than every polynomial in $\varepsilon$. We therefore first choose $\varepsilon_{\mathrm{fs}} > 0$ so that, for every $\varepsilon \le \varepsilon_{\mathrm{fs}}$, $256\sqrt{\varepsilon d} \le \eta_0 m c_1 c_Z\delta_B$ and the $\varepsilon$-dependent parts of $\mathfrak r_n/\varepsilon$ and of $\Delta_n^0(\delta_{\mathrm{data}}/4)$ are small. We then choose $n_{\mathrm{fs}}(\varepsilon,\delta_{\mathrm{data}})$ so that the remaining $\tau_n^\star$, $\rho_n$, and covariance-concentration terms are sufficiently small. This yields \eqref{eqn:sample-moment-reg} and $\mathfrak r_n \le \varepsilon/2$. Comparing the leading term of \eqref{eqn:aligned-pert} with the signal bound \eqref{eqn:Sn-lower} gives the explicit sample condition \eqref{eqn:sample-n-cond}, whose leading dependence on $d$ is linear for fixed confidence levels. The threshold $n_{\mathrm{fs}}$ separately absorbs the lower-order terms and may impose additional sample requirements.

\emph{Subspace comparison.}
Let $\hat V_{n,\perp}$ have orthonormal columns spanning the orthogonal complement of the row space of $\hat B^{(1)}$. Then $\hat B^{(1)}\hat V_{n,\perp}=0$, and \eqref{eqn:proj-decomp} implies $M_nV^\top\hat V_{n,\perp} = -E_{\perp,n}\hat V_{n,\perp}$. Since $M_n$ is invertible and $\|\hat V_{n,\perp}\| = 1$,
\begin{equation}\label{eqn:dsub-direct}
    d_{\mathrm{sub}}(\hat Q^\top,V) = \|V^\top\hat V_{n,\perp}\|_F
    \le \|M_n^{-1}\| \, \|E_{\perp,n}\hat V_{n, \perp}\|_F
    \le \frac{\|E_{\perp,n}\|_F}{\sigma_{\min}(M_n)}.
\end{equation}
Substituting \eqref{eqn:Eperp-bound} with $\mathfrak r_n \le \varepsilon/2$ and \eqref{eqn:Mn-lower},
\[
    d_{\mathrm{sub}}(\hat Q^\top,V)
    \le \frac{192\sqrt{\varepsilon d}}{\eta_0 m c_1c_Z\delta_B} + \frac{128 C_2 C_L\vartheta_B}{c_1c_Z\delta_B}\, \sigma_\xi \sqrt{\frac{d + \log(e/\delta_{\mathrm{data}})}{n}} .
\]
Using $\vartheta_B \le \sqrt6\,C_Z\sqrt{\log(e/\delta_B)}$ and absorbing $c_1$, $c_Z$, $C_Z$, $C_L$, $C_2$ into $C$, this proves \eqref{eqn:sample-alignment-stmt}.

\emph{Comparison with the population signal matrix.}
For the population signal matrix $M$ of \Cref{lem:pop_dynamics}, \eqref{eqn:Mn-decomp} gives \[
    M_n - M = 4\eta\mathcal J B^{(0)}V (\hat\Lambda_0-\Lambda) + \eta D_n .
\] By \eqref{eqn:B0V}, $\|B^{(0)}V\|_F \le \sqrt2\,\|B^{(0)}V\|$, and \eqref{eqn:lambda-conc}, \[
    \big\| 4\eta\mathcal J B^{(0)}V (\hat\Lambda_0-\Lambda) \big\|_F \le 4\sqrt2\,\eta_0 C_L \vartheta_B m\sqrt\varepsilon\, \frac{\Delta_n^0(\delta_{\mathrm{data}}/4)}{\sqrt d} .
\]
Define $\hat E := (M_n-M)V^\top + E_{\perp,n}$, so that $\hat B^{(1)} = MV^\top + \hat E$. By the definition of $\mathfrak r_n$, the $\pi_\varepsilon$ and $\tau_n^\star$ parts of the last display are at most $\mathfrak r_n$. Combining the last display with \eqref{eqn:aligned-pert}, \eqref{eqn:Eperp-bound}, $\mathfrak r_n \le \varepsilon/2$ counted once for each of $D_n$ and $E_{\perp,n}$, and $\sqrt{(d + \log(e/\delta_{\mathrm{data}}))/d} \le \sqrt{2\log(e/\delta_{\mathrm{data}})}$, \[
    \|\hat E\|_F
    \le 2\varepsilon + C \eta_0 C_L \vartheta_B m\sqrt\varepsilon\, (1 + \sigma_\xi) \sqrt{\frac{\log(e/\delta_{\mathrm{data}})}{n}} .
\] Using $\vartheta_B \le \sqrt6\,C_Z\sqrt{\log(e/\delta_B)}$ and absorbing $C_L$ and $C_Z$ into $C$, this proves \eqref{eqn:Ehat-stmt} and completes the proof.

\end{proof}

\paragraph{Parameter selection.}
The thresholds in \Cref{thm:pop_alignment-full,lem:sample-sub-align-full} are imposed sequentially. For fixed model and confidence parameters, we choose a sufficiently large even width $m$ and a bias range $B_b>0$, followed by $\varepsilon\le\min\{\varepsilon_{\mathrm{align}},\varepsilon_{\mathrm{fs}}\}$. The sample size $n$ is then chosen to satisfy \eqref{eqn:sample-n-cond} and $n\ge n_{\mathrm{fs}}(\varepsilon,\delta_{\mathrm{data}})$.

For the main-text alignment lemma, take $\delta_{\mathrm{init}}=\delta_B=\delta_{\mathrm{data}}=\delta_1/3$ in Proposition~\ref{thm:pop_alignment-full} and \Cref{lem:sample-sub-align-full}.
Then the dimension condition is $d\ge8\log(9/\delta_1)$, the three failure probabilities sum to $\delta_1$, and \eqref{eqn:sample-alignment-stmt} gives the rate in \Cref{lem:sample-sub-align}, with constants depending on $(f^\ast,p,\delta_1,\eta_0)$.

\section{Curved Manifold: Phase 2 and Main Theorem}\label{sec:app-curved-phase2}

We condition on the Phase~1 alignment event of \Cref{lem:sample-sub-align-full}. Let $r_1$ denote the right-hand side of \eqref{eqn:sample-alignment-stmt}, evaluated with the Phase~1 sample size $n_1$ and the width $m$. On this event, $\hat Q$ is well defined and $d_{\mathrm{sub}}(\hat Q^\top, V) \le r_1 < 1$. The results below are stated for a fixed row-orthonormal $Q$ and later applied at $Q=\hat Q$.
Throughout this section, $n$ denotes the independent Phase~2 sample size. The fresh width-$m$ random features and the Phase~2 sample are independent of the Phase~1 outcome.

\subsection{Latent reduction and representation gap}\label{sec:manifold-representation-gap}

The risk decomposition in \eqref{eqn:appendix-risk-roadmap} reduces the effect of any row-orthonormal $Q$ to $\mathcal R_Q - \mathcal R^\ast$. We first bound this term using the Gaussian-channel comparison.

\begin{lemma}[Representation gap for the learned code]\label{lem:manifold-representation-gap}
Let $QQ^\top=I_2$ and $\rho := d_{\mathrm{sub}}(Q^\top,V)<1$. Then \[
    0 \le \mathcal R_Q-\mathcal R^\ast
    \le\left(\mu_2+\frac{\mu_4}{\sigma_\xi^2}\right)\rho^2.
\]
\end{lemma}

\begin{proof}

Write $H=QV$ and $\zeta = Q\xi$. With the notation of \Cref{sec:app-outline}, $Y=H\bar{z}$ and $U=H\bar{z} + \zeta$, where $\zeta \sim \mathcal N(0, \sigma_\xi^2 I_2)$ is independent of $\bar{z}$.
The sufficient statistic for the unrestricted ambient Bayes denoiser is \[
    V^\top\tilde{x}=\bar z + V^\top\xi.
\] To see this, let $V_\perp$ be an orthonormal complement of $V$. Then \[
    \tilde{x}=V(\bar z+V^\top\xi)+V_\perp V_\perp^\top\xi.
\] Since $\xi$ is isotropic Gaussian, $V^\top\xi$ and $V_\perp^\top\xi$ are independent, and $V_\perp^\top\xi$ is also independent of $\bar z$. Thus the orthogonal component contains no additional information about $x=V\bar z$ when $V^\top\tilde{x}$ is known.

For random vectors $A$ and $B$, write \[
    \operatorname{mmse}(A\mid B):=\mathbb E\|A-\mathbb E[A\mid B]\|^2.
\] Since $V$ has orthonormal columns,
\begin{align*}
    \mathcal R^\ast = \mathbb{E}\!\left[ \|\bar{z} - \mathbb E[\bar{z}|\tilde{x}]\|^2 \right] = \mathbb{E}\!\left[ \|\bar{z} - \mathbb E[\bar{z}|V^\top \tilde{x}]\|^2 \right] = \operatorname{mmse}(\bar z\mid\bar z+\sigma_\xi g),
    \quad g\sim\mathcal N(0,I_2).
\end{align*}
Let $c:=\sigma_{\min}(H)$. The singular values of $H=QV$ are the cosines of the two principal angles between the learned and true subspaces. Therefore \[
    \rho^2=\operatorname{tr}(I_2-H^\top H),\qquad 0\le1-c^2\le\rho^2<1,
\] so $H$ is invertible. 

We first control the signal lost by projecting onto the learned row space. Since $x=V\bar z$, \[
    \mathbb E\|(I_d-P_Q)x\|^2
    =\mathbb E\big[\bar z^\top V^\top(I_d-P_Q)V\bar z\big]
    =\operatorname{tr}\big[(I_2-H^\top H)\Lambda\big],
\] where $\Lambda := \mathbb E[\bar z\bar z^\top]$. Since $I_2-H^\top H\preceq(1-c^2)I_2$, \[
    \mathbb E\|(I_d-P_Q)x\|^2\le(1-c^2)\operatorname{tr}(\Lambda)=\mu_2(1-c^2).
\]

We next compare the Bayes error based on the learned code $U$ with that based on the true latent observation. Since $y=H\bar z$, \[
    \operatorname{mmse}(Y\mid U)
    =\mathbb E \big\|H\left( \bar z-\mathbb E[\bar z\mid U]\right) \big\|^2
    \le\operatorname{mmse}(\bar z\mid U),
\] where we used $\|H\|\le1$.

To compare $\operatorname{mmse}(\bar z\mid U)$ with the original Gaussian channel, introduce an independent Gaussian vector \[
    \zeta' \sim \mathcal N\left(0,\sigma_\xi^2[I_2-c^2(H^\top H)^{-1}]\right).
\]
The covariance is positive semidefinite because all eigenvalues of $H^\top H$ are at least $c^2$. Define \[
    U_c:=cH^{-1}U+\zeta'.
\] Since $U=H\bar z+\zeta$ with $\zeta\sim\mathcal N(0,\sigma_\xi^2I_2)$, \[
    cH^{-1}U = c\bar z + cH^{-1}\zeta.
\] The covariance of $cH^{-1}\zeta+\zeta'$ is \[
    c^2\sigma_\xi^2(H^\top H)^{-1}+\sigma_\xi^2[I_2-c^2(H^\top H)^{-1}]=\sigma_\xi^2I_2.
\] Hence \[
    U_c\stackrel{d}{=}c\bar z+\sigma_\xi g.
\] Moreover, $\bar z\to U\to U_c$ forms a Markov chain. In particular, \[
    \mathbb E[\bar z\mid U_c] = \mathbb E[\mathbb E[\bar z\mid U]\mid U_c].
\] Therefore the conditional-variance decomposition gives
\begin{align*}
    \operatorname{mmse}(\bar z\mid U_c) = \operatorname{mmse}(\bar z\mid U) + \mathbb E\!\left[ \|\mathbb E[\bar z\mid U] -\mathbb E[\bar z\mid U_c]\|^2 \right],
\end{align*}
so that \[
    \operatorname{mmse}(\bar z\mid U) \le \operatorname{mmse}(\bar z\mid U_c).
\]
Since $U_c\stackrel{d}{=}c\bar z+\sigma_\xi g$, it follows that \[
    \operatorname{mmse}(\bar z\mid U)
    \le
    \operatorname{mmse}(\bar z\mid c\bar z+\sigma_\xi g).
\]

It remains to quantify the effect of attenuating the signal from $\bar z$ to $c\bar z$. For $t>0$, define \[
    m_{\bar z}(t):=\mathbb E \big\|\bar z-\mathbb E[\bar z\mid\sqrt t\bar z+g] \big\|^2.
\] By \Cref{lem:gaussian-mmse-sensitivity}, \[
    0 \le -m_{\bar z}'(t) \le \mu_4.
\] Since \[
    \operatorname{mmse}(\bar z\mid c\bar z+\sigma_\xi g)=m_{\bar z}(c^2/\sigma_\xi^2),
    \qquad \mathcal R^\ast=m_{\bar z}(1/\sigma_\xi^2),
\] we obtain \[
    \operatorname{mmse}(\bar z\mid c\bar z+\sigma_\xi g) -\mathcal R^\ast 
    = \int_{c^2/\sigma_\xi^2}^{1/\sigma_\xi^2} (-m_{\bar z}'(t))\,dt \le \frac{\mu_4}{\sigma_\xi^2}(1-c^2).
\]
Combining the projection leakage and the Gaussian-channel comparison gives \[
    \mathcal R_Q-\mathcal R^\ast\le\left(\mu_2+\frac{\mu_4}{\sigma_\xi^2}\right)(1-c^2)\le\left(\mu_2+\frac{\mu_4}{\sigma_\xi^2}\right)\rho^2.
\]
The reverse inequality $\mathcal R_Q\ge\mathcal R^\ast$ follows because the predictors based on $Q\tilde x$ form a subclass of all predictors based on $\tilde x$. This completes the proof.

\end{proof}

\subsection{Random-feature approximation of the latent Bayes map}\label{sec:rf-approx}

We bound $\mathcal A_m(Q,W,b;B_A)$ from \eqref{eqn:manifold-Am} for the curved-manifold model. Condition on a Phase~1 outcome with $QQ^\top=I_2$ and write $P:=QV$ and $\zeta:=Q\xi$. Then $\|P\|\le1$, $\zeta\sim\mathcal N(0,\sigma_\xi^2I_2)$, and $\zeta$ is independent of $\bar z$. The bounds below are uniform over $Q$ and the ambient dimension $d$. For the tail and derivative estimates, set
\[
\begin{aligned}
    a_f &:= \sup_{z\in\mathbb R}\frac{\|\bar z\|}{1+|z|^p}, \\
    c_f &:= \max_{|z|\le1}\|\bar z\|.
\end{aligned}
\]
Both constants are finite and depend only on $f^\ast$. Define
\[
\begin{aligned}
    \Upsilon(u) &:= \sigma_\xi^2 + c_f^2 + \|u\|^2, \\
    \Upsilon_R &:= \sigma_\xi^2 + c_f^2 + 4R^2 \quad (R \ge 1).
\end{aligned}
\]
Write $B_R:=\{u\in\mathbb R^2\mid\|u\|\le R\}$, and let $\mu_Q$ be the law of $Q\tilde x$. The circle $S^1$ carries arc-length measure $d\theta$, with $\int_{S^1}d\theta=2\pi$, $\int_{S^1}\theta\,d\theta=0$, and $\int_{S^1}\theta\theta^\top d\theta=\pi I_2$. We use standard multi-index notation, write $e_j$ for the $j$th coordinate vector, and use the Fourier transform $\hat g(\xi):=\int_{\mathbb R^2}g(u)e^{-i\langle\xi,u\rangle}du$.

The identities used below are collected as (E1)--(E5) in \Cref{sec:app-tools}.

\paragraph{Tails of the latent pair.}
The first lemma bounds the weighted tail of the codes $Y$ and $U$ from \Cref{sec:app-outline}. Because $\bar z$ is a polynomial of degree $p$ in a Gaussian variable, the tail decays like $e^{-c s^{2/p}}$ rather than $e^{-cs^2}$.

\begin{lemma}[Weighted tail of the latent pair]\label{lem:manifold-tail}
    Let $Q$ satisfy $QQ^\top = I_2$ and let $E_s := \{\|Qx\| > s \text{ or } \|Q\tilde x\| > s\}$. Then for every $s \ge 1$,
    \[
        \mathbb E\big[(1+\|Qx\|^2+\|Q\tilde x\|^2)\,\mathbb I_{E_s}\big] \le C_0\, e^{-c_0 s^{2/p}},
    \]
    with
    \[
    \begin{aligned}
        C_0 &:= \big\{(2\sqrt e + 1)(3 + 27\mu_4 + 96\sigma_\xi^4)\big\}^{1/2}, \\
        c_0 &:= \min\Big\{\frac{(4a_f)^{-2/p}}{4},\ \frac{1}{16\sigma_\xi^2}\Big\}.
    \end{aligned}
    \]
    In particular, if $\sigma_\xi \le 1$, then \eqref{eqn:manifold-rf-tail} holds with $C_0$ and $c_0$ replaced by $\{(2\sqrt e+1)(99+27\mu_4)\}^{1/2}$ and $\min\{(4a_f)^{-2/p}/4,\,1/16\}$, which depend only on $f^\ast$.
\end{lemma}

\begin{proof}
For the curved-manifold channel, $Y=P\bar z$ and $U=Y+\zeta$. Let $W_s := 1 + \|Y\|^2 + \|U\|^2$. The proof bounds $\mathbb P(E_s)$ and $\mathbb E[W_s^2]$ separately and combines them by the Cauchy--Schwarz inequality,
\begin{equation}\label{eqn:tail-cs}
    \mathbb E[W_s\,\mathbb I_{E_s}] \le \big(\mathbb E[W_s^2]\big)^{1/2}\,\mathbb P(E_s)^{1/2}.
\end{equation}

\paragraph{Step 1: Reduction to $\bar z$ and $\zeta$.} If $\|\bar z\| \le s/2$ and $\|\zeta\| \le s/2$, then $\|Y\| \le \|P\|\|\bar z\| \le s/2$ and $\|U\| \le \|Y\| + \|\zeta\| \le s$. Taking complements,
\[
    \mathbb P(E_s) \le \mathbb P(\|\bar z\| > s/2) + \mathbb P(\|\zeta\| > s/2).
\]

\paragraph{Step 2: Tail of $\bar z$.} We show that for every $t \ge 0$,
\begin{equation}\label{eqn:zbar-tail}
    \mathbb P(\|\bar z\| > t) \le 2\sqrt e\,\exp\Big\{-\frac12\Big(\frac{t}{2a_f}\Big)^{2/p}\Big\}.
\end{equation}
If $t < 2a_f$, the exponent is larger than $-1/2$, so the right-hand side exceeds $1$. If $t \ge 2a_f$, the definition of $a_f$ gives $\{\|\bar z\| > t\} \subseteq \{|z|^p > t/a_f - 1\}$, and $t/a_f - 1 \ge t/(2a_f)$. By (E5) with $v = (t/(2a_f))^{1/p}$,
\[
    \mathbb P(\|\bar z\| > t) \le \mathbb P\big(|z| > (t/(2a_f))^{1/p}\big) \le 2\exp\Big\{-\frac12\Big(\frac{t}{2a_f}\Big)^{2/p}\Big\}.
\]

\paragraph{Step 3: Bound on $\mathbb P(E_s)$.} By \eqref{eqn:zbar-tail} with $t = s/2$,
\[
    \mathbb P(\|\bar z\| > s/2) \le 2\sqrt e\,\exp\Big\{-\frac12(4a_f)^{-2/p}s^{2/p}\Big\}.
\]
By (E5), $\mathbb P(\|\zeta\| > s/2) = e^{-s^2/(8\sigma_\xi^2)}$, and $s^2 \ge s^{2/p}$ because $s \ge 1$ and $p \ge 1$. Both exponents are therefore at most $-2c_0s^{2/p}$, since
\[
    2c_0 = \min\Big\{\frac{(4a_f)^{-2/p}}{2},\ \frac{1}{8\sigma_\xi^2}\Big\}.
\]
Step~1 gives
\[
    \mathbb P(E_s) \le (2\sqrt e + 1)\,e^{-2c_0 s^{2/p}} .
\]

\paragraph{Step 4: Second moment of the weight.} Since $\|Y\| \le \|\bar z\|$ and $\|U\|^2 \le 2\|Y\|^2 + 2\|\zeta\|^2$, we have $W_s \le 1 + 3\|\bar z\|^2 + 2\|\zeta\|^2$. The inequality $(a+b+c)^2 \le 3(a^2+b^2+c^2)$ and (E5) give
\[
    \mathbb E[W_s^2] \le 3\big(1 + 9\,\mathbb E\|\bar z\|^4 + 4\,\mathbb E\|\zeta\|^4\big) = 3 + 27\mu_4 + 96\sigma_\xi^4 .
\]

\paragraph{Step 5: Conclusion.} Substituting Steps~3 and~4 into \eqref{eqn:tail-cs} gives $\mathbb E[W_s\mathbb I_{E_s}] \le \{(3+27\mu_4+96\sigma_\xi^4)(2\sqrt e+1)\}^{1/2}e^{-c_0s^{2/p}}$, which is \eqref{eqn:manifold-rf-tail}. For $\sigma_\xi \le 1$, $C_0$ is increasing in $\sigma_\xi$ and $c_0$ is decreasing in $\sigma_\xi$, so their values at $\sigma_\xi = 1$ remain valid. None of the constants depends on $P$, and hence none depends on $Q$ or $d$.
\end{proof}

\paragraph{Smoothness of the latent Bayes map.}
The second lemma bounds the derivatives of the posterior mean of the two-dimensional channel. The idea is that, for Gaussian noise, the posterior law of $X$ given $u$ is an exponential tilt of a fixed measure, with natural parameter $u/\sigma_\xi^2$. Derivatives of the posterior mean in $u$ are then cumulants of the posterior law, and cumulants are bounded by posterior moments. The posterior moments are in turn controlled by how much prior mass lies near the observation $u$.

For a random vector $Y \in \mathbb R^2$ with all moments finite and indices $i_1,\dots,i_n \in \{1,2\}$, the joint cumulant $\kappa(Y_{i_1},\dots,Y_{i_n})$ is the coefficient defined by the cumulant generating function $K_Y(s) := \log\mathbb E e^{\langle s,Y\rangle}$, namely $\kappa(Y_{i_1},\dots,Y_{i_n}) = \partial_{s_{i_1}}\cdots\partial_{s_{i_n}}K_Y(0)$. For $n = 1$ it is the mean, and for $n = 2$ the covariance. For a multi-index $\beta$ with $|\beta| = n$ we write $\kappa_\beta(Y) := \partial^\beta K_Y(0)$. We use the moment--cumulant formula
\begin{equation}\label{eqn:moment-cumulant}
    \kappa(Y_{i_1},\dots,Y_{i_n}) = \sum_{\mathcal P} (-1)^{|\mathcal P|-1}(|\mathcal P|-1)! \prod_{B \in \mathcal P} \mathbb E\Big[\prod_{l \in B} Y_{i_l}\Big],
\end{equation}
where the sum runs over all partitions $\mathcal P$ of $\{1,\dots,n\}$ and $|\mathcal P|$ is the number of blocks.

\begin{lemma}[Regularity of the latent Bayes map]\label{lem:bayes-map-derivatives}
    Let $P \in \mathbb R^{2\times2}$ satisfy $\|P\|\le1$, let $X:=P\bar z$, and let $U:=X+\zeta$ with $\sigma_\xi>0$ and $\zeta\sim\mathcal N(0,\sigma_\xi^2I_2)$ independent of $X$. Define $r(u):=\mathbb E[X\mid U=u]$. Then $r \in C^\infty(\mathbb R^2; \mathbb R^2)$, and for every $u \in \mathbb R^2$,
    \begin{equation}\label{eqn:bayes-map-growth}
        \|r(u)\| \le \|u\| + \sqrt2\, \gamma_1 \Upsilon(u)^{1/2}.
    \end{equation}
    Moreover, for every multi-index $\alpha$ with $|\alpha| = k \ge 1$ and every $j \in \{1,2\}$,
    \begin{equation}\label{eqn:bayes-map-derivatives}
        \big|\partial^\alpha r_j(u)\big|
        \le 2^{(k+1)/2}\,\varpi_{k+1}\gamma_{k+1}\,\sigma_\xi^{-2k}\Upsilon(u)^{(k+1)/2}.
    \end{equation}
    Here
    \[
    \begin{aligned}
        \gamma_n &:= 1 + n\,2^{(n-2)_+}\Big(\sqrt{\pi/2} + 2^{n/2-1}\Gamma(n/2)\Big), \\
        \varpi_n &:= \sum_{\mathcal P} (|\mathcal P|-1)!.
    \end{aligned}
    \]
    with the sum over all partitions $\mathcal P$ of $\{1,\dots,n\}$. The bounds depend on $f^\ast$ only through $c_f$, and do not depend on $P$ or $d$.
\end{lemma}

For later use we record the numerical values. $\varpi_2 = 2$, $\varpi_3 = 6$, $\varpi_4 = 26$, and $\gamma_1 = 1+\sqrt{2\pi} \le 3.51$. The constant in \eqref{eqn:bayes-map-growth} is $\sqrt2\gamma_1 \le 4.96$, and the constants in \eqref{eqn:bayes-map-derivatives} for $k = 1,2,3$ are at most $22.1$, $272.3$, and $5517.6$.

\begin{proof}
Let $\mathsf P_X$ denote the law of $X$. For $\lambda \in \mathbb R^2$ define the finite measure $\mathsf H(dx) := e^{-\|x\|^2/(2\sigma_\xi^2)}\mathsf P_X(dx)$ and
\[
    \Psi(\lambda) := \log \int e^{\langle \lambda, x\rangle}\, \mathsf H(dx).
\]
Since $\langle\lambda,x\rangle - \|x\|^2/(2\sigma_\xi^2) \le \sigma_\xi^2\|\lambda\|^2/2$ by completing the square, $\Psi$ is finite on $\mathbb R^2$. Let $\mathsf P_\lambda(dx) := e^{\langle\lambda,x\rangle - \Psi(\lambda)}\mathsf H(dx)$, a probability measure.

\paragraph{Step 1: The posterior is an exponential tilt.}
By Bayes' formula with the Gaussian density of $\zeta$, the conditional law of $X$ given $U=u$ has density proportional to $e^{-\|u-x\|^2/(2\sigma_\xi^2)}$ with respect to $\mathsf P_X$. Expanding $\|u-x\|^2 = \|u\|^2 - 2\langle u,x\rangle + \|x\|^2$ and dropping the factor $e^{-\|u\|^2/(2\sigma_\xi^2)}$, which does not depend on $x$, shows that this conditional law is $\mathsf P_{u/\sigma_\xi^2}$.

\paragraph{Step 2: Derivatives of $r$ are posterior cumulants.}
For every $k \ge 0$ and $L > 0$,
\[
    \sup_{\|\lambda\| \le L} \int \|x\|^k e^{\langle\lambda,x\rangle}\,\mathsf H(dx)
    \le \sup_{x}\Big(\|x\|^k e^{-\|x\|^2/(4\sigma_\xi^2)}\Big)\, e^{\sigma_\xi^2L^2} < \infty,
\]
because completing the square gives $\langle\lambda,x\rangle-\|x\|^2/(4\sigma_\xi^2) \le \sigma_\xi^2\|\lambda\|^2$. The displayed envelope is uniform on every compact set of $\lambda$ and integrable with respect to $\mathsf P_X$, so dominated differentiation is valid to every order and $\Psi \in C^\infty(\mathbb R^2)$. For fixed $\lambda$, the identity $\Psi(\lambda+s)-\Psi(\lambda)=\log\int e^{\langle s,x\rangle}\mathsf P_\lambda(dx)$ shows that this difference is the cumulant generating function under $\mathsf P_\lambda$. Hence $\partial^\beta\Psi(\lambda)=\kappa_\beta(\mathsf P_\lambda)$ for every multi-index $\beta$ with $|\beta|\ge1$. Step~1 also gives $r_j(u)=\partial_j\Psi(u/\sigma_\xi^2)$. Applying the multivariate chain rule to $u\mapsto u/\sigma_\xi^2$ contributes one factor $\sigma_\xi^{-2}$ for each derivative in $u$, which gives
\begin{equation}\label{eqn:bayes-map-cumulant}
    \partial^\alpha r_j(u) = \sigma_\xi^{-2|\alpha|}\, \kappa_{\alpha + e_j}\big(\mathsf P_{u/\sigma_\xi^2}\big).
\end{equation}
Thus a derivative of order $k$ of $r$ is a posterior cumulant of order $k+1$, divided by $\sigma_\xi^{2k}$.

\paragraph{Step 3: Cumulants are bounded by one centered moment.}
Let $Y$ be a random vector in $\mathbb R^2$ with all moments finite, let $n \ge 2$, and let $c \in \mathbb R^2$ be deterministic. Cumulants of order $n \ge 2$ do not change when $Y$ is shifted by a constant, because $K_{Y-c}(s) = K_Y(s) - \langle s, c\rangle$ differs from $K_Y$ by a linear function. Applying \eqref{eqn:moment-cumulant} to $Y - c$ and using $|Y_{i_l} - c_{i_l}| \le \|Y-c\|$, each block satisfies
\[
    \Big|\mathbb E\prod_{l\in B}(Y_{i_l} - c_{i_l})\Big| \le \mathbb E\|Y-c\|^{|B|} \le \big(\mathbb E\|Y-c\|^n\big)^{|B|/n},
\]
by Lyapunov's inequality $(\mathbb E|V|^a)^{1/a} \le (\mathbb E|V|^n)^{1/n}$ for $a \le n$. The block sizes of a partition sum to $n$, so the product over blocks is at most $\mathbb E\|Y-c\|^n$, and
\begin{equation}\label{eqn:cumulant-moment}
    |\kappa(Y_{i_1},\dots,Y_{i_n})| \le \varpi_n\, \mathbb E\|Y - c\|^n .
\end{equation}
We apply \eqref{eqn:cumulant-moment} with $Y \sim \mathsf P_{u/\sigma_\xi^2}$, $c = u$, and $n = k+1$. Writing $\mathfrak m_n(u):=\mathbb E[\|u-X\|^n\mid U=u]$ for the posterior moment, \eqref{eqn:bayes-map-cumulant} gives
\begin{equation}\label{eqn:derivative-moment}
    |\partial^\alpha r_j(u)| \le \sigma_\xi^{-2k}\,\varpi_{k+1}\, \mathfrak m_{k+1}(u).
\end{equation}

\paragraph{Step 4: Posterior moments are controlled by the normalizing constant.}
Let $Z(u) := \int e^{-\|u-x\|^2/(2\sigma_\xi^2)}\mathsf P_X(dx) \in (0,1]$ be the normalizing constant of the posterior. For every $t \ge 0$,
\[
    \mathbb P\big(\|u-X\|>t\mid U=u\big) = \frac{1}{Z(u)}\int_{\|u-x\|>t} e^{-\|u-x\|^2/(2\sigma_\xi^2)}\mathsf P_X(dx) \le \min\Big\{1,\, \frac{e^{-t^2/(2\sigma_\xi^2)}}{Z(u)}\Big\}.
\]
Let $t_u := \sigma_\xi\sqrt{2\log(1/Z(u))}$, so that $Z(u)^{-1}e^{-t^2/(2\sigma_\xi^2)}=e^{-(t^2-t_u^2)/(2\sigma_\xi^2)}$. The layer-cake identity $\mathbb EV^n=\int_0^\infty nt^{n-1}\mathbb P(V>t)\,dt$ for $V\ge0$ and the preceding tail bound give
\[
    \mathfrak m_n(u)
    \le \int_0^{t_u}nt^{n-1}\,dt
    + \int_{t_u}^{\infty}nt^{n-1}e^{-(t^2-t_u^2)/(2\sigma_\xi^2)}\,dt.
\]
The first integral equals $t_u^n$. In the second integral, write $t=t_u+s$ with $s\ge0$. Then $t^2-t_u^2=2t_us+s^2\ge s^2$, and $(t_u+s)^{n-1}\le2^{(n-2)_+}(t_u^{n-1}+s^{n-1})$. Hence
\begin{align*}
    \mathfrak m_n(u)
    &\le t_u^n+n\,2^{(n-2)_+}\int_0^\infty\big(t_u^{n-1}+s^{n-1}\big)e^{-s^2/(2\sigma_\xi^2)}\,ds \\
    &= t_u^n+n\,2^{(n-2)_+}\Big(t_u^{n-1}\sigma_\xi\sqrt{\pi/2}+\sigma_\xi^n2^{n/2-1}\Gamma(n/2)\Big).
\end{align*}
The second equality uses $\int_0^\infty e^{-s^2/(2\sigma_\xi^2)}ds=\sigma_\xi\sqrt{\pi/2}$ and, after the substitution $v=s^2/(2\sigma_\xi^2)$, $\int_0^\infty s^{n-1}e^{-s^2/(2\sigma_\xi^2)}ds=\sigma_\xi^n2^{n/2-1}\Gamma(n/2)$. Each of $t_u^n$, $t_u^{n-1}\sigma_\xi$, and $\sigma_\xi^n$ is at most $(t_u^2+\sigma_\xi^2)^{n/2}$, so
\begin{equation}\label{eqn:posterior-moment}
    \mathfrak m_n(u) \le \gamma_n \big(t_u^2 + \sigma_\xi^2\big)^{n/2}.
\end{equation}

\paragraph{Step 5: Lower bound on the normalizing constant.}
It remains to show that $Z(u)$ is not too small, that is, that the prior puts some mass near $u$. Let $\varrho_0 := \mathbb P(|z| \le 1) \ge 0.68$. On $\{|z|\le1\}$, $\|P\bar z\| \le \|\bar z\| \le c_f$, and hence $\|u - P\bar z\|^2 \le 2\|u\|^2 + 2c_f^2$. Therefore
\[
    Z(u) \ge \mathbb E\Big[\mathbb I_{\{|z|\le1\}}\, e^{-\|u-P\bar z\|^2/(2\sigma_\xi^2)}\Big] \ge \varrho_0\, e^{-(\|u\|^2 + c_f^2)/\sigma_\xi^2}.
\]
Taking logarithms in the preceding lower bound gives
\[
    \log\frac{1}{Z(u)}
    \le \log\frac{1}{\varrho_0}
    + \frac{\|u\|^2+c_f^2}{\sigma_\xi^2},
\]
and hence
\[
    t_u^2
    \le 2\sigma_\xi^2\log(1/\varrho_0)
    + 2(\|u\|^2+c_f^2).
\]
Since $\varrho_0=\mathbb P(|z|\le1)>0.68$ and $1+2\log(1/\varrho_0)<1.78<2$,
\[
    t_u^2+\sigma_\xi^2
    \le 2\big(\sigma_\xi^2+c_f^2+\|u\|^2\big)
    =2\Upsilon(u).
\]

\paragraph{Step 6: Conclusion.}
Substituting Step~5 into \eqref{eqn:posterior-moment} gives $\mathfrak m_n(u) \le 2^{n/2}\gamma_n\Upsilon(u)^{n/2}$ for every $n \ge 1$. Taking $n=k+1$ in \eqref{eqn:derivative-moment} proves \eqref{eqn:bayes-map-derivatives}. For \eqref{eqn:bayes-map-growth}, Jensen's inequality gives $\|r(u)-u\|=\|\mathbb E[X-u\mid U=u]\|\le\mathbb E[\|X-u\|\mid U=u]=\mathfrak m_1(u)$. Applying the $n=1$ posterior-moment bound yields $\mathfrak m_1(u)\le\sqrt2\gamma_1\Upsilon(u)^{1/2}$ and completes the proof.
\end{proof}

\paragraph{Random-feature approximation.}
We now combine the two lemmas. We use a smooth cutoff to localize $r_Q$ to a ball.

\begin{lemma}[Smooth cutoff]\label{lem:cutoff}
    Fix $\chi \in C^\infty(\mathbb R)$ with $0 \le \chi \le 1$, $\chi = 1$ on $(-\infty,1]$, and $\chi = 0$ on $[2,\infty)$, and let $\chi_R(u) := \chi(\|u\|/R)$. Then $\chi_R \in C^\infty(\mathbb R^2)$, $\chi_R = 1$ on $B_R$, $\chi_R = 0$ outside $B_{2R}$, and there is a constant $c_\chi \ge 1$, depending only on $\chi$, such that $|\partial^\beta\chi_R(u)| \le c_\chi$ for all $u$, all $|\beta| \le 3$, and all $R \ge 1$.
\end{lemma}

\begin{proof}
$\chi_R$ is constant on $B_R$, so it is smooth near the origin, where $\|u\|$ is not differentiable. Away from the origin, the chain rule writes $\partial^\beta\chi_R$ as a finite sum of products of $R^{-l}\chi^{(l)}(\|u\|/R)$, $1 \le l \le |\beta|$, and partial derivatives of $u \mapsto \|u\|$ of order at most $|\beta|$. Each such product vanishes unless $R \le \|u\| \le 2R$. On this annulus, $|\partial^\gamma\|u\|| \le c_\gamma\|u\|^{1-|\gamma|} \le c_\gamma$ for $1\le|\gamma| \le 3$ because $\|u\| \ge R \ge 1$, and $R^{-l} \le 1$. The number of terms depends only on $|\beta|$, which gives the claim.
\end{proof}

\begin{proposition}[Random-feature approximation of the latent Bayes map]\label{prop:manifold-Am-direct}
    Fix any $Q$ with $QQ^\top = I_2$, and draw the Phase~2 features $(W,b)$ independently of $Q$. Let $C_0$ and $c_0$ be the constants of \Cref{lem:manifold-tail}. Let $R \ge 1$, $B_b \ge 4R$, and $\delta_{\mathrm{rf}} \in (0,1)$, and define
    \[
        m_I:=e^{-1/4}-e^{-4},\qquad
        C_\star:=2\cdot(16\pi/m_I)\cdot108\pi\cdot(8\cdot5520\,c_\chi)^2,
    \]
    where $c_\chi$ is from \Cref{lem:cutoff}. Set
    \[
    \begin{aligned}
        K_R^2 &:= C_\star\, B_b\, R^2\, \Lambda_{\mathrm{RF}}^2\, \Upsilon_R^4, \\
        \omega &:= 1 + \sqrt{m/2} + \sqrt{\log(3/\delta_{\mathrm{rf}})}.
    \end{aligned}
    \]
    If $B_A^2 \ge 3K_R^2/(\delta_{\mathrm{rf}} m)$, then with probability at least $1 - \delta_{\mathrm{rf}}$ over $(W,b)$,
    \begin{equation}\label{eqn:Am-direct}
    \begin{split}
        \mathcal A_m(Q,W,b;B_A)
        &\le \frac{3(2R+B_b)^2 K_R^2}{\delta_{\mathrm{rf}}\, m} \\
        &\quad + 2C_0 e^{-c_0 R^{2/p}} \bigg[ 1 + \frac{6K_R^2}{\delta_{\mathrm{rf}}}\Big( \frac{\omega^2}{m} + B_b^2 \Big) \bigg].
    \end{split}
    \end{equation}
    The right-hand side depends neither on the ambient dimension $d$ nor on $Q$.
\end{proposition}

\begin{corollary}[Rate in the width]\label{cor:manifold-Am-rate}
    In the setting of \Cref{prop:manifold-Am-direct}, let $R_m := \max\{1, (c_0^{-1}\log m)^{p/2}\}$, $B_b = 4R_m$, and $B_A^2 \ge 3K_{R_m}^2/(\delta_{\mathrm{rf}} m)$. There is an absolute constant $C$ such that, with probability at least $1-\delta_{\mathrm{rf}}$,
    \begin{equation}\label{eqn:Am-rate}
    \begin{split}
        &\mathcal A_m(Q,W,b;B_A) \\
        &\le \frac{C\, C_0\, \Lambda_{\mathrm{RF}}^2 (1 + \sigma_\xi^2 + c_f^2)^4\, R_m^{13}}{\delta_{\mathrm{rf}}\, m}\Big(1 + \frac{\log(3/\delta_{\mathrm{rf}})}{m}\Big).
    \end{split}
    \end{equation}
    In particular, for fixed $f^\ast$ and $\sigma_\xi$, $\mathcal A_m = \mathcal O\big((\log m)^{13p/2}/(\delta_{\mathrm{rf}}m)\big)$.
\end{corollary}

\begin{proof}[Proof of \Cref{prop:manifold-Am-direct}]
Fix an output coordinate $j \in \{1,2\}$.

\paragraph{Step 1: Localization.}
We first replace $r_{Q,j}$ by a smooth function with compact support that agrees with it on $B_R$. Let $g := \chi_R\, r_{Q,j}$ with $\chi_R$ from \Cref{lem:cutoff}. Then $g \in C_c^\infty(\mathbb R^2)$, $g = 0$ outside $B_{2R}$, and $g = r_{Q,j}$ on $B_R$. On $B_{2R}$ we have $\Upsilon \le \Upsilon_R$, and $\Upsilon_R \ge 4$. \Cref{lem:bayes-map-derivatives} gives, for $u \in B_{2R}$ and $|\gamma| = k \in \{0,1,2,3\}$, the bounds $|r_{Q,j}(u)| \le 5.96\,\Upsilon_R^{1/2}$ (using $\|u\| \le \Upsilon_R^{1/2}$), $|\partial^\gamma r_{Q,j}(u)| \le 22.1\,\sigma_\xi^{-2}\Upsilon_R$ for $k=1$, $272.3\,\sigma_\xi^{-4}\Upsilon_R^{3/2}$ for $k=2$, and $5517.6\,\sigma_\xi^{-6}\Upsilon_R^{2}$ for $k=3$. Since $\Upsilon_R \ge 1$ and $\sigma_\xi^{-2k} \le \Lambda_{\mathrm{RF}}$ for $k \le 3$, all four are at most $5520\,\Lambda_{\mathrm{RF}}\Upsilon_R^2$. By the Leibniz rule $\partial^\beta(\chi_R r_{Q,j}) = \sum_{\gamma\le\beta}\binom{\beta}{\gamma}\partial^{\beta-\gamma}\chi_R\,\partial^\gamma r_{Q,j}$ and $\sum_{\gamma\le\beta}\binom{\beta}{\gamma} = 2^{|\beta|} \le 8$,
\[
    D := \max_{|\beta| \le 3}\ \sup_{u\in\mathbb R^2} |\partial^\beta g(u)| \le 8\,c_\chi\cdot 5520\,\Lambda_{\mathrm{RF}}\,\Upsilon_R^2 .
\]

\paragraph{Step 2: A Sobolev-type size of $g$.}
The size of the representing weight will be controlled by
\[
    \mathcal N(g)^2 := \|g\|_{L^2}^2 + 3\|\nabla g\|_{L^2}^2 + 3\|\Delta g\|_{L^2}^2 + \|\nabla\Delta g\|_{L^2}^2 ,
\]
where $\Delta g = \partial_1^2 g + \partial_2^2 g$. By (E2), multiplication by $i\xi_k$ in the Fourier domain corresponds to $\partial_k$. In particular, Plancherel gives $\int\|\xi\|^2|\hat g|^2=(2\pi)^2\|\nabla g\|_2^2$, $\int\|\xi\|^4|\hat g|^2=(2\pi)^2\|\Delta g\|_2^2$, and $\int\|\xi\|^6|\hat g|^2=(2\pi)^2\|\nabla\Delta g\|_2^2$. Expanding $(1+\|\xi\|^2)^3=1+3\|\xi\|^2+3\|\xi\|^4+\|\xi\|^6$ therefore gives
\begin{equation*}
    \int_{\mathbb R^2}(1+\|\xi\|^2)^3\,|\hat g(\xi)|^2\,d\xi = (2\pi)^2\,\mathcal N(g)^2 .
\end{equation*}
Pointwise, $\|\nabla g\|^2 \le 2D^2$, $|\Delta g| \le 2D$, and $\|\nabla\Delta g\|^2 \le 8D^2$. Since $g$ vanishes outside $B_{2R}$, whose area is $4\pi R^2$,
\[
    \mathcal N(g)^2 \le 4\pi R^2\,(1 + 3\cdot 2 + 3\cdot 4 + 8)\,D^2 = 108\pi R^2 D^2 .
\]

\paragraph{Step 3: An integral representation by ReLU ridge functions.}
We now write $g$ on $B_R$ as an affine function plus a continuous superposition of ReLU ridge functions $u \mapsto \sigma(\langle\theta,u\rangle - t)$. A related Fourier-to-ReLU identity appears in \citet[proof of Theorem~2, Eq.~(19)]{klusowski2018approximation}. Write each frequency as $\xi = \rho\theta$ with $\rho = \|\xi\| > 0$ and $\theta \in S^1$, so that $d\xi = \rho\,d\rho\,d\theta$. For $u \in B_R$ and fixed $\xi$, apply (E1) with base point $-R$ to $h(s) := e^{i\rho s}$ at $s := \langle\theta,u\rangle \in [-R,R]$. Since $h''(t) = -\rho^2 e^{i\rho t}$,
\[
    e^{i\langle\xi,u\rangle} = e^{-i\rho R}\big(1 + i\rho R\big) + i\rho\,e^{-i\rho R}\langle\theta,u\rangle - \rho^2\int_{-R}^{R} e^{i\rho t}\,\sigma(\langle\theta,u\rangle - t)\,dt .
\]
Multiply by $(2\pi)^{-2}\hat g(\xi)$ and integrate over $\xi$. The left-hand side becomes $g(u)$ by (E2). On the right-hand side, the last term is absolutely integrable because $|\sigma(\langle\theta,u\rangle - t)| \le 2R$ and $\int\|\xi\|^2|\hat g(\xi)|\,d\xi < \infty$, so Fubini's theorem allows us to integrate in $\rho$ before $t$ and $\theta$. Taking real parts, which is allowed because $g$ and $\sigma$ are real, we obtain for every $u \in B_R$
\begin{equation}\label{eqn:relu-taylor}
    g(u) = a_0 + \langle a_1, u\rangle + \int_{S^1}\int_{-R}^{R} \nu(\theta,t)\,\sigma(\langle\theta,u\rangle - t)\,dt\,d\theta,
\end{equation}
where
\[
    \nu(\theta,t) := -\frac{1}{(2\pi)^2}\,\mathrm{Re}\int_0^\infty \rho^3\, \hat g(\rho\theta)\, e^{i\rho t}\,d\rho,
\]
\[
\begin{aligned}
    a_0 &:= \frac{1}{(2\pi)^2}\,\mathrm{Re}\int_{\mathbb R^2}\hat g(\xi)e^{-i\rho R}(1+i\rho R)\,d\xi, \\
    a_1 &:= \frac{1}{(2\pi)^2}\,\mathrm{Re}\int_{\mathbb R^2}\hat g(\xi)i\rho e^{-i\rho R}\theta\,d\xi.
\end{aligned}
\]

We bound these three objects by $\mathcal N(g)$. For fixed $\theta$, apply the one-dimensional Plancherel identity in (E2) to $k_\theta(\rho) := \rho^3\hat g(\rho\theta)\mathbb I_{\{\rho>0\}}$. Since $|\mathrm{Re}\,z| \le |z|$,
\[
    \int_{-R}^{R}\nu(\theta,t)^2\,dt \le \frac{1}{(2\pi)^4}\cdot 2\pi\int_0^\infty \rho^6\,|\hat g(\rho\theta)|^2\,d\rho .
\]
Integrating over $\theta$ and using $\rho^6\,d\rho\,d\theta = \|\xi\|^5\,d\xi$ and $\|\xi\|^5 \le (1+\|\xi\|^2)^3$,
\begin{equation}\label{eqn:nu-L2}
    \|\nu\|_{L^2(S^1\times[-R,R])}^2 \le \frac{1}{(2\pi)^3}\int \|\xi\|^5\,|\hat g(\xi)|^2\,d\xi \le \frac{\mathcal N(g)^2}{2\pi}.
\end{equation}
For the affine coefficients, $|1 + i\rho R| \le 1 + \rho R \le (1+R)(1+\rho)$. The Cauchy--Schwarz inequality with the weight $(1+\|\xi\|^2)^3$ gives
\[
    \int (1+\|\xi\|)\,|\hat g(\xi)|\,d\xi \le \Big(\int\frac{(1+\|\xi\|)^2}{(1+\|\xi\|^2)^3}\,d\xi\Big)^{1/2}\,2\pi\,\mathcal N(g) \le \sqrt{2\pi}\cdot 2\pi\,\mathcal N(g),
\]
where we used $(1+\rho)^2 \le 2(1+\rho^2)$ and $\int_{\mathbb R^2}2(1+\|\xi\|^2)^{-2}d\xi = 4\pi\int_0^\infty \rho(1+\rho^2)^{-2}d\rho = 2\pi$. Therefore
\begin{equation}\label{eqn:affine-coef}
\begin{aligned}
    |a_0| &\le \frac{(1+R)\,\mathcal N(g)}{\sqrt{2\pi}}, \\
    \|a_1\| &\le \frac{\mathcal N(g)}{\sqrt{2\pi}}.
\end{aligned}
\end{equation}

\paragraph{Step 4: Absorbing the affine part.}
A single random neuron has a direction distributed with a density on $S^1$, so an affine function, which corresponds to a single direction, must be spread over directions and offsets before it can be represented. For $|s| \le R$ and $t \in [-2R,-R]$ we have $s - t \ge 0$, hence $\sigma(s-t) = s - t$ and
\[
    \int_{-2R}^{-R}\sigma(s-t)\,dt = Rs + \frac{3R^2}{2} .
\]
Apply this with $s=\langle\theta,u\rangle$ and $u\in B_R$, and define $\nu_0:=a_0/(3\pi R^2)$ and $\nu_1(\theta):=\langle a_1,\theta\rangle/(\pi R)$. The constant part satisfies
\[
    \int_{S^1}\int_{-2R}^{-R}\nu_0\,\sigma(\langle\theta,u\rangle-t)\,dt\,d\theta
    =\nu_0\frac{3R^2}{2}(2\pi)
    =a_0,
\]
because $\int_{S^1}\theta\,d\theta=0$. The linear part satisfies
\[
    \int_{S^1}\int_{-2R}^{-R}\nu_1(\theta)\,\sigma(\langle\theta,u\rangle-t)\,dt\,d\theta
    =\frac{1}{\pi}\int_{S^1}\langle a_1,\theta\rangle\langle\theta,u\rangle\,d\theta
    =\langle a_1,u\rangle,
\]
where the offset term vanishes by symmetry and $\int_{S^1}\theta\theta^\top d\theta=\pi I_2$. Therefore
\begin{equation}\label{eqn:smear}
    a_0 + \langle a_1,u\rangle
    = \int_{S^1}\int_{-2R}^{-R}\big(\nu_0+\nu_1(\theta)\big)\sigma(\langle\theta,u\rangle-t)\,dt\,d\theta,
    \quad u \in B_R.
\end{equation}
Define $\nu_{\mathrm{tot}}(\theta,t) := \nu(\theta,t)\,\mathbb I_{[-R,R]}(t) + \big(\nu_0+\nu_1(\theta)\big)\,\mathbb I_{[-2R,-R)}(t)$. By \eqref{eqn:relu-taylor} and \eqref{eqn:smear},
\[
    g(u) = \int_{S^1}\int_{-2R}^{R}\nu_{\mathrm{tot}}(\theta,t)\sigma(\langle\theta,u\rangle-t)\,dt\,d\theta,
    \quad u \in B_R.
\]
The two pieces of $\nu_{\mathrm{tot}}$ have disjoint supports in $t$, and direct computation gives $\|\nu_0\|_{L^2}^2 = 2a_0^2/(9\pi R^3)$ and $\|\nu_1\|_{L^2}^2 = \|a_1\|^2/(\pi R)$. Using $(x+y)^2 \le 2x^2+2y^2$, \eqref{eqn:nu-L2}, \eqref{eqn:affine-coef}, $1+R \le 2R$, and $R \ge 1$,
\[
    \|\nu_{\mathrm{tot}}\|_{L^2}^2 \le \|\nu\|^2 + 2\|\nu_0\|^2 + 2\|\nu_1\|^2 \le \Big( \frac{1}{2\pi} + \frac{8}{9\pi^2} + \frac{1}{\pi^2} \Big)\mathcal N(g)^2 \le \frac{\mathcal N(g)^2}{2} .
\]

\paragraph{Step 5: From directions and offsets to random neurons.}
We now express the integral over $(\theta,t)$ as an expectation over one random neuron $(w,b)$ with the Phase~2 distribution. Set $\rho_w:=\|w\|$, define $\theta_w:=w/\|w\|$ on $\{w\neq0\}$, and let $t_{w,b}:=-b/\rho_w$. The value of $\theta_w$ on $\{w=0\}$ may be chosen arbitrarily because this event has probability zero. By positive homogeneity of the ReLU,
\[
    \sigma(\langle w,u\rangle + b) = \rho_w\,\sigma(\langle\theta_w,u\rangle - t_{w,b}).
\]
By (E3) and the independence of $w$ and $b$, $\theta_w$ is uniform on $S^1$ and independent of $(\rho_w, b)$, and, conditionally on $\rho_w = \rho$, $t_{w,b}$ is uniform on $[-B_b/\rho,\, B_b/\rho]$ with density $\rho/(2B_b)$. Let $I := [1/2, 2]$. Then $\mathbb P(\rho_w\in I)=m_I\ge0.76$ by the definition in the proposition. Define the weight
\[
    a_j(w,b) := \mathbb I_{\{\rho_w \in I\}}\,\frac{4\pi B_b}{\rho_w^2\, m_I}\,\nu_{\mathrm{tot}}(\theta_w, t_{w,b}) .
\]
For $\rho_w\in I$, $B_b/\rho_w\ge B_b/2\ge2R$, so the conditional law of $t_{w,b}$ covers the support $[-2R,R]$ of $\nu_{\mathrm{tot}}$. Conditional on $\rho_w=\rho\in I$, the pair $(\theta_w,t_{w,b})$ has density $\rho/(4\pi B_b)$ with respect to $d\theta\,dt$. Hence, for $u\in B_R$,
\begin{align*}
    &\mathbb E\big[a_j(w,b)\,\sigma(\langle w,u\rangle+b)\mid\rho_w=\rho\big] \\
    &=\int_{S^1}\int_{-B_b/\rho}^{B_b/\rho}\frac{4\pi B_b}{\rho^2m_I}\nu_{\mathrm{tot}}(\theta,t)\,\rho\sigma(\langle\theta,u\rangle-t)\,\frac{\rho}{4\pi B_b}\,dt\,d\theta \\
    &=\frac{1}{m_I}\int_{S^1}\int_{-2R}^{R}\nu_{\mathrm{tot}}(\theta,t)\sigma(\langle\theta,u\rangle-t)\,dt\,d\theta \\
    &=\frac{g(u)}{m_I}.
\end{align*}
The integrand vanishes outside $[-2R,R]$ by construction of $\nu_{\mathrm{tot}}$. Averaging over $\rho_w$ and using $\mathbb P(\rho_w\in I)=m_I$ gives
\[
    \mathbb E\big[a_j(w,b)\sigma(\langle w,u\rangle+b)\big] = g(u) = r_{Q,j}(u),
    \quad u \in B_R.
\]
The same conditional density gives
\begin{align*}
    \mathbb E[a_j(w,b)^2\mid\rho_w=\rho]
    &=\mathbb I_{\{\rho\in I\}}\int_{S^1}\int_{-2R}^{R}\Big(\frac{4\pi B_b}{\rho^2m_I}\Big)^2\nu_{\mathrm{tot}}(\theta,t)^2\frac{\rho}{4\pi B_b}\,dt\,d\theta \\
    &=\mathbb I_{\{\rho\in I\}}\frac{4\pi B_b}{\rho^3m_I^2}\|\nu_{\mathrm{tot}}\|_{L^2}^2.
\end{align*}
Therefore
\begin{equation}\label{eqn:second-moment}
    \mathbb E[a_j(w,b)^2]
    =\frac{4\pi B_b}{m_I^2}\mathbb E\big[\rho_w^{-3}\mathbb I_{\{\rho_w\in I\}}\big]\|\nu_{\mathrm{tot}}\|_{L^2}^2
    \le\frac{16\pi B_b}{m_I}\mathcal N(g)^2.
\end{equation}
Indeed, $\rho_w^{-3}\le8$ on $I$, so $\mathbb E[\rho_w^{-3}\mathbb I_{\{\rho_w\in I\}}]\le8m_I$, and then \eqref{eqn:second-moment} follows from $\|\nu_{\mathrm{tot}}\|_{L^2}^2\le\mathcal N(g)^2/2$. Combining \eqref{eqn:second-moment} with Steps~1--2 and summing over the two coordinates,
\[
    K^2 := \sum_{j=1}^2 \mathbb E[a_j(w,b)^2] \le 2\cdot\frac{16\pi}{m_I}\cdot 108\pi R^2\,(8\cdot 5520\,c_\chi)^2\,B_b\,\Lambda_{\mathrm{RF}}^2\Upsilon_R^4 = K_R^2 .
\]

\paragraph{Step 6: The Monte Carlo average on $B_R$.}
Define $\hat A\in\mathbb R^{m\times2}$ by $\hat A_{ij}:=a_j(w_i,b_i)/m$. For fixed $u\in B_R$ and output coordinate $j$, let $Z_{i,j}(u):=a_j(w_i,b_i)\sigma(\langle w_i,u\rangle+b_i)$. By Step~5, the variables $Z_{i,j}(u)$ are i.i.d. with mean $r_{Q,j}(u)$, and therefore
\[
    \mathbb E_{W,b}\big|r_{Q,j}(u)-(\hat A^\top\phi(u))_j\big|^2
    =\frac{1}{m}\operatorname{Var}(Z_{1,j}(u))
    \le\frac{1}{m}\mathbb E[Z_{1,j}(u)^2].
\]
The coefficient $a_j(w,b)$ vanishes unless $\rho_w\in I$. On this event, for $u\in B_R$, $|\langle w,u\rangle+b|\le\rho_w\|u\|+|b|\le2R+B_b$, and hence $\sigma(\langle w,u\rangle+b)^2\le(2R+B_b)^2$. Summing over $j=1,2$ and applying Tonelli's theorem gives
\[
\begin{aligned}
    \mathbb E_{W,b}\int_{B_R}\|r_Q(u)-\hat A^\top\phi(u)\|^2\,\mu_Q(du)
    &\le \frac{(2R+B_b)^2K_R^2}{m}, \\
    \mathbb E_{W,b}\|\hat A\|_F^2
    &= \frac{K^2}{m}
    \le \frac{K_R^2}{m}.
\end{aligned}
\]
By Markov's inequality, each of the two nonnegative random variables on the left exceeds $3/\delta_{\mathrm{rf}}$ times its bound with probability at most $\delta_{\mathrm{rf}}/3$. Outside these two events, $\|\hat A\|_F^2 \le 3K_R^2/(\delta_{\mathrm{rf}} m) \le B_A^2$, so $\hat A$ is feasible in the definition of $\mathcal A_m$.

\paragraph{Step 7: Outside $B_R$.}
Outside $B_R$ the representation of Step~5 is not available, so we use \Cref{lem:manifold-tail}. Since $W=G/\sqrt2$ with $G$ as in (E4), taking $t=\sqrt{2\log(3/\delta_{\mathrm{rf}})}$ gives $\|G\|\le\sqrt m+\sqrt2+\sqrt{2\log(3/\delta_{\mathrm{rf}})}$ with probability at least $1-\delta_{\mathrm{rf}}/3$. Dividing by $\sqrt2$ gives $\|W\|\le\sqrt{m/2}+1+\sqrt{\log(3/\delta_{\mathrm{rf}})}=\omega$. On this event, because $\sigma(s)^2 \le s^2$ and $(x+y)^2 \le 2x^2+2y^2$,
\[
    \|\phi(u)\|^2 \le 2\|Wu\|^2 + 2\|b\|^2 \le 2\big(\omega^2\|u\|^2 + mB_b^2\big) \le 2(\omega^2 + mB_b^2)(1 + \|u\|^2).
\]
The conditional Jensen inequality gives $\|r_Q(u)\|^2\le\mathbb E[\|Qx\|^2\mid Q\tilde x=u]$, and therefore
\[
    \int_{\|u\|>R}\|r_Q(u)\|^2\,\mu_Q(du)
    \le\mathbb E\big[\|Qx\|^2\mathbb I_{\{\|Q\tilde x\|>R\}}\big]
    \le C_0e^{-c_0R^{2/p}}.
\]
On the feature-envelope event, $\|\hat A^\top\phi(u)\|^2\le\|\hat A\|_F^2\|\phi(u)\|^2$, so \eqref{eqn:manifold-rf-tail} also gives
\[
    \int_{\|u\|>R}\|\hat A^\top\phi(u)\|^2\,\mu_Q(du)
    \le2\|\hat A\|_F^2(\omega^2+mB_b^2)C_0e^{-c_0R^{2/p}}.
\]
Using $\|a-b\|^2\le2\|a\|^2+2\|b\|^2$ and combining the last two displays yields
\[
    \int_{\|u\|>R}\|r_Q(u) - \hat A^\top\phi(u)\|^2\,\mu_Q(du)
    \le 2C_0e^{-c_0R^{2/p}}\Big[ 1 + 2\|\hat A\|_F^2(\omega^2 + mB_b^2) \Big].
\]

\emph{Conclusion.}
Outside the three exceptional events of Steps~6--7, whose total probability is at most $\delta_{\mathrm{rf}}$, the matrix $\hat A$ is feasible and $\|\hat A\|_F^2 \le 3K_R^2/(\delta_{\mathrm{rf}}m)$. Adding the bounds on $B_R$ and on its complement gives
\[
    \mathcal A_m(Q,W,b;B_A) \le \int \|r_Q(u) - \hat A^\top\phi(u)\|^2\,\mu_Q(du),
\]
which is at most the right-hand side of \eqref{eqn:Am-direct}. All constants are uniform over the ambient dimension $d$ and over row-orthonormal $Q$, because the proof uses $Q$ only through $P=QV$ with $\|P\|\le1$ and through $Q\xi\sim\mathcal N(0,\sigma_\xi^2I_2)$.
\end{proof}

\begin{proof}[Proof of \Cref{cor:manifold-Am-rate}]
Write $R=R_m\ge1$ and $B_b=4R$. Since $R\ge1$,
\[
    \Upsilon_R
    =\sigma_\xi^2+c_f^2+4R^2
    \le4R^2(1+\sigma_\xi^2+c_f^2).
\]
Consequently,
\[
    K_R^2
    \le4^5C_\star R^{11}\Lambda_{\mathrm{RF}}^2(1+\sigma_\xi^2+c_f^2)^4.
\]
Since $(2R+B_b)^2=36R^2$, the first term of \eqref{eqn:Am-direct} is at most
\[
    \frac{3\cdot36\cdot4^5C_\star\Lambda_{\mathrm{RF}}^2(1+\sigma_\xi^2+c_f^2)^4R^{13}}{\delta_{\mathrm{rf}}m}.
\]
If $R_m>1$, then $c_0R_m^{2/p}=\log m$. If $R_m=1$, then $\log m\le c_0$. Thus in both cases
\[
    e^{-c_0R_m^{2/p}}\le\frac{1}{m}.
\]
Moreover, $(a+b+c)^2\le3(a^2+b^2+c^2)$ gives
\[
    \omega^2
    \le3\Big(1+\frac{m}{2}+\log(3/\delta_{\mathrm{rf}})\Big),
\]
and hence
\[
    \frac{\omega^2}{m}+B_b^2
    \le3\Big(1+\frac{\log(3/\delta_{\mathrm{rf}})}{m}\Big)+16R^2.
\]
Substituting these bounds into the second term of \eqref{eqn:Am-direct}, using $R\ge1$, and absorbing universal numerical factors into $C$ yields \eqref{eqn:Am-rate}. Since $C_0\ge1$, the same constant can absorb the first term.
\end{proof}

\begin{remark}[On the constants]
The constant $C_\star$ comes from bounding $\mathcal N(g)$ by derivative suprema and the area of $B_{2R}$. The factor $\Lambda_{\mathrm{RF}}^2=\max\{1,\sigma_\xi^{-12}\}$ reflects the third derivatives of $r_Q$ used in this bound. The proof does not establish that the noise exponent is sharp.
\end{remark}

\subsection{Finite-sample random-feature regression}\label{sec:proof-manifold-rf-regression}

Conditional on $Q$, learning the link $g_{\theta}$ is a squared-loss regression problem in two dimensions. We establish an oracle inequality for the projected-SGD iterate and then verify its tail assumption under the curved manifold model.

The following proposition isolates the statistical and optimization errors of Phase~2. Its proof uses only the squared-loss structure, a weighted-tail bound for the latent regression pair, and a high-probability envelope for the frozen features.
Fix a row-orthonormal encoder $Q$ and write $Y=Qx$ and $U=Q\tilde x$ as in Section~A. In the generic regression result, the update \eqref{eqn:manifold-rf-sgd} is read with $u_i=Q\tilde x_i$ and $y_i=Qx_i$. The trained procedure is its specialization $Q=\hat Q$. We use the following weighted-tail condition, with constants $C_0\ge1$, $c_0>0$, and $p\ge1$:
\begin{equation}\label{eqn:manifold-rf-tail}
    \mathbb E\!\left[ (1+\|Y\|^2+\|U\|^2) \mathbb I_{\{\|Y\|>s\ \mathrm{or}\ \|U\|>s\}} \right]
    \le C_0 e^{-c_0s^{2/p}}, 
    \qquad s\ge1.
\end{equation}
For $\delta\in(0,1/2)$, set \[
    s_n:=\max\left\{1, \left(\frac{\log(6C_0n/\delta)}{c_0}\right)^{p/2}\right\}, 
    \qquad
    \omega_m(\delta):=1+\sqrt{m/2}+\sqrt{\log(6/\delta)},
\] and \[
    K_n:=\omega_m(\delta)s_n+\sqrt m B_b,
    \quad
    M_n:=s_n+B_AK_n,
    \quad
    G_n:=2K_nM_n+\lambda B_A.
\]

\begin{proposition}[Random-feature regression oracle bound]\label{prop:manifold-rf-regression}
    Assume \eqref{eqn:manifold-rf-tail}. If the Phase~2 sample is independent of $(Q,W,b)$, $n\ge2$, and $T\ge2$, then the iterate
    of \eqref{eqn:manifold-rf-sgd} satisfies, with probability at least $1-\delta$,
    \[
    \begin{split}
        & \mathbb{E}\big[\|Y-A_T^\top\phi(U)\|^2\big] - \inf_{A\in\mathbb B_A}\mathbb{E}\big[\|Y-A^\top\phi(U)\|^2\big] \\
        \le \, & CM_n^2\frac{m\log(17n)+\log(6/\delta)}{n}+C\lambda B_A^2+C\frac{G_n^2\log(eT)\log(6/\delta)}{\lambda T},
    \end{split}    
    \]
    where $C>0$ is universal.
\end{proposition}

\begin{proof}

Throughout the proof, condition on the encoder $Q$ and on a realization of the random-feature layer satisfying
\[
    \mathcal E_W:=\{\|W\|_{\mathrm{op}}\le\omega_m(\delta)\}.
\] Since $W = G/\sqrt{2}$ for an $m\times2$ standard Gaussian matrix $G$, the Gaussian operator-norm inequality gives 
\[
    \mathbb P(\mathcal E_W^c) \le \frac{\delta}{6}.
\]
Since the Phase~2 sample is independent of $(Q,W,b)$, the latent pairs $(y_i,u_i)_{i=1}^n$ remain i.i.d.\ under this conditioning.

\textbf{Step 1: Bounded surrogate regression problem.} 
Let
\begin{gather*}
    D_n:=\{(a,v)\in\mathbb R^2\times\mathbb R^2: \|a\|\le s_n,\ \|v\|\le s_n\},
    \qquad \Omega_n:=\{\|Y\|\le s_n,\ \|U\|\le s_n\}, \\
    Y^{(n)}:=Y\mathbb I_{\Omega_n},
    \quad \Phi^{(n)}:=\phi(U)\mathbb I_{\Omega_n}.
\end{gather*}
The truncation is used only for the analysis; the estimator is trained on the original sample. Define
\[
    R_n^{\mathrm{tr}}(A):=\mathbb E\|Y^{(n)}-A^\top\Phi^{(n)}\|^2,\qquad A_\star^{\mathrm{tr}}\in\arg\min_{A\in\mathbb B_A}R_n^{\mathrm{tr}}(A).
\]
The minimizer exists because $\mathbb B_A$ is compact and $R_n^{\mathrm{tr}}$ is continuous.

For $A\in\mathbb B_A$, let
\[
    Z_A^{\mathrm{tr}}:=\|Y^{(n)}-A^\top\Phi^{(n)}\|^2-\|Y^{(n)}-(A_\star^{\mathrm{tr}})^\top\Phi^{(n)}\|^2,\qquad e_A^{\mathrm{tr}}:=\mathbb E [Z_A^{\mathrm{tr}}].
\]
Since $A_\star^{\mathrm{tr}}$ minimizes a differentiable convex function over the convex set $\mathbb B_A$, the first-order optimality condition gives
\[
    \langle\nabla R_n^{\mathrm{tr}}(A_\star^{\mathrm{tr}}),A-A_\star^{\mathrm{tr}}\rangle_F\ge0 
    \quad\text{for all }A\in\mathbb B_A.
\] Expanding the squared loss then yields \[
    e_A^{\mathrm{tr}}\ge\mathbb E\|(A-A_\star^{\mathrm{tr}})^\top\Phi^{(n)}\|^2.
\]
On $\mathcal E_W$, the boundedness of the biases implies, for all $A \in \mathbb B_A$
\begin{gather*}
    \|\Phi^{(n)}\| \le \|WU+b\| \le \omega_m(\delta)s_n + \sqrt{m} B_b = K_n, \\
    \|Y^{(n)}-A^\top\Phi^{(n)}\| \le s_n + B_A K_n = M_n.
\end{gather*}
It follows that $|Z_A^{\mathrm{tr}}|\le M_n^2$. By the difference-of-squares identity, \[
    |Z_A^{\rm tr}| \le \bigl(\|Y^{(n)}-A^\top\Phi^{(n)}\| + \|Y^{(n)}-(A_\star^{\rm tr})^\top\Phi^{(n)}\|\bigr) \|(A-A_\star^{\rm tr})^\top\Phi^{(n)}\|
    \le 2M_n\|(A-A_\star^{\rm tr})^\top\Phi^{(n)}\|.
\]
Hence, we obtain \[
    \mathbb E[(Z_A^{\rm tr})^2] \le 4M_n^2 \mathbb E\|(A-A_\star^{\rm tr})^\top\Phi^{(n)}\|^2 \le 4M_n^2e_A^{\rm tr}.
\]
Moreover, by triangle inequality, $|Z_A^{\mathrm{tr}}-e_A^{\mathrm{tr}}|\le2M_n^2$.

\textbf{Step 2: Relative deviation over the readout ball.} 
For a measurable function $f$ of the truncated pair, write \[
    \mathbb E_n f:=\frac1n\sum_{i=1}^n f(Y_i^{(n)},\Phi_i^{(n)}),
\] where $Y_i^{(n)}:=y_i \mathbb I_{(y_i,u_i)\in D_n}$ and $\Phi_i^{(n)}:=\phi(u_i)\mathbb I_{(y_i,u_i) \in D_n}$. For a fixed $A \in \mathbb B_A$, Bernstein's inequality applied to $Z_A^{\mathrm{tr}}-e_A^{\mathrm{tr}}$ gives, with probability at least $1-e^{-t}$,
\[
    \mathbb EZ_A^{\mathrm{tr}} -\mathbb E_n Z_A^{\mathrm{tr}}\le\frac14e_A^{\mathrm{tr}}+CM_n^2\frac{t}{n}.
\]
Let $\mathcal N_\eta$ be a Frobenius $\eta$-net of $\mathbb B_A\subset\mathbb R^{m\times2}$ with $\eta:=M_n/(8K_nn)$. The standard volumetric bound gives \[
    |\mathcal N_\eta|\le\left(1+\frac{2B_A}{\eta}\right)^{2m}\le(17n)^{2m},
\] where the second inequality follows from $M_n\ge B_AK_n$.

On the truncated sample space, the squared loss $\ell_A := \|Y^{(n)}-A^\top\Phi^{(n)}\|^2$ satisfies $|\ell_A-\ell_{A'}|\le2M_nK_n\|A-A'\|_F$. Consequently, \[
    |Z_A^{\mathrm{tr}}-Z_{A'}^{\mathrm{tr}}|\le2M_nK_n\|A-A'\|_F, 
    \quad |e_A^{\mathrm{tr}}-e_{A'}^{\mathrm{tr}}|\le2M_nK_n\|A-A'\|_F.
\]
Applying the fixed-$A$ Bernstein bound to every point of $\mathcal N_\eta$, taking a union bound, and extending from the net to the whole ball therefore yields, with probability at least $1-\delta/3$,
\begin{equation}\label{eqn:rf-proof-relative}
    \mathbb E[Z_A^{\mathrm{tr}}] - \mathbb E_n[Z_A^{\mathrm{tr}}] \le \frac14e_A^{\mathrm{tr}}+CM_n^2\frac{m\log(17n)+\log(6/\delta)}{n}
    \qquad \text{for all }A\in\mathbb B_A.
\end{equation}

\textbf{Step 3: Return to the original unbounded regression problem.} 
Let \[
    R(A):=\mathbb E\|Y-A^\top\phi(U)\|^2.
\] Recall that $\Omega_n^c=\{\|Y\|>s_n\ \mathrm{or}\ \|U\|>s_n\}$. By the weighted-tail assumption \eqref{eqn:manifold-rf-tail}, \[
    \mathbb E\!\left[(1+\|Y\|^2+\|U\|^2)\mathbb I_{\Omega_n^c}\right]
    \le C_0e^{-c_0s_n^{2/p}}.
\]
On $\mathcal E_W$, we have \[
    \|A^\top\phi(U)\|^2\le2B_A^2\big(\{\omega_m(\delta)\}^2\|U\|^2+mB_b^2\big)
\] for every $A\in\mathbb B_A$. It follows that \[
    \|Y-A^\top\phi(U)\|^2\mathbb I_{\Omega_n^c} \le C \left( \|Y\|^2 + B_A^2 \omega_m(\delta)^2 \|U\|^2 + B_A^2mB_b^2\right) \mathbb I_{\Omega_n^c}.
\] Combining this inequality with the weighted-tail assumption, $M_n = s_n + B_AK_n$ and $s_n\ge1$ yields
\begin{equation}\label{eqn:rf-proof-tail-risk}
    \sup_{A\in\mathbb B_A} \mathbb E\!\left[ \|Y-A^\top\phi(U)\|^2\mathbb I_{\Omega_n^c} \right]
    \le C\bigl(1+B_A^2\omega_m^2+B_A^2mB_b^2\bigr) C_0e^{-c_0s_n^{2/p}} 
    \le C M_n^2 \times C_0e^{-c_0s_n^{2/p}} \le C M_n^2 \frac{\delta}{6n}.
\end{equation}
By the definition of $s_n$, $n\mathbb P(\Omega_n^c)\le\delta/6$. Thus the event \[
    \mathcal E_{\mathrm{samp}}:=\bigcap_{i=1}^n\{(y_i,u_i)\in D_n\}
\] has probability at least $1-\delta/6$. On $\mathcal E_{\mathrm{samp}}$, the original and truncated empirical squared losses coincide for every $A\in\mathbb B_A$.

Suppose $\hat A\in\mathbb B_A$ satisfies \[
    \hat{\mathcal L}_n(\hat A;\lambda)\le\inf_{A\in\mathbb B_A}\hat{\mathcal L}_n(A;\lambda)+\varepsilon_{\mathrm{opt}}.
\] On $\mathcal E_{\mathrm{samp}}$, the original and truncated empirical squared losses coincide. Hence, by the $\varepsilon_{\mathrm{opt}}$-optimality of $\hat A$ and comparison with $A_\star^{\mathrm{tr}}$, \[
    \mathbb E_n Z_{\hat A}^{\mathrm{tr}} \le \frac{\lambda}{2} \bigl( \|A_\star^{\mathrm{tr}}\|_F^2-\|\hat A\|_F^2 \bigr) + \varepsilon_{\mathrm{opt}}
    \le \frac{\lambda}{2}B_A^2+\varepsilon_{\mathrm{opt}}.
\]
Applying \eqref{eqn:rf-proof-relative} at $A=\hat A$ gives \[
    e_{\hat A}^{\mathrm{tr}} \le \mathbb E_n Z_{\hat A}^{\mathrm{tr}} + \frac14 e_{\hat A}^{\mathrm{tr}} + CM_n^2\frac{m\log(17n)+\log(6/\delta)}{n}.
\] Using the bound on $\mathbb E_n Z_{\hat A}^{\mathrm{tr}}$ and rearranging yields \[
    e_{\hat A}^{\mathrm{tr}} \le C\left[ M_n^2\frac{m\log(17n)+\log(6/\delta)}{n} +\lambda B_A^2 +\varepsilon_{\mathrm{opt}} \right].
\]
Since $e_{\hat A}^{\mathrm{tr}} = R_n^{\mathrm{tr}}(\hat A)-\inf_{A\in\mathbb B_A}R_n^{\mathrm{tr}}(A)$, \[
    R_n^{\mathrm{tr}}(\widehat A)\le\inf_{A\in\mathbb B_A}R_n^{\mathrm{tr}}(A)+C\left[M_n^2\frac{m\log(17n)+\log(6/\delta)}{n} + \lambda B_A^2+\varepsilon_{\mathrm{opt}}\right].
\] For every comparator $A^\circ\in\mathbb B_A$, \[
    \inf_{A\in\mathbb B_A}R_n^{\mathrm{tr}}(A)\le R_n^{\mathrm{tr}}(A^\circ)\le R(A^\circ).
\] Restoring the population tail by \eqref{eqn:rf-proof-tail-risk} and taking the infimum over $A^\circ$ gives
\begin{equation}\label{eqn:rf-proof-unbounded-oracle}
    R(\widehat A)\le\inf_{A\in\mathbb B_A}R(A)+C\left[M_n^2\frac{m\log(17n)+\log(6/\delta)}{n}+\lambda B_A^2+\varepsilon_{\mathrm{opt}}\right].
\end{equation}
Since $\delta<1/2$, $\delta/6\le\log(6/\delta)$, so the tail contribution $CM_n^2\delta/(6n)$ is absorbed into $CM_n^2\log(6/\delta)/n$.

\textbf{Step 4: Last-iterate projected SGD.} 
Condition further on $\mathcal E_{\mathrm{samp}}$. At iteration $t$, projected SGD draws $i_t$ uniformly from
$\{1,\ldots,n\}$ and uses \[
    \hat g_t := 2\phi(u_{i_t}) \bigl(A_{t-1}^\top\phi(u_{i_t})-y_{i_t}\bigr)^\top + \lambda A_{t-1}.
\] Since the projection step guarantees $A_{t-1}\in\mathbb B_A$, we have \[
\begin{aligned}
    \|\hat g_t\|_F
    &\le 2\|\phi(u_{i_t})\| \|A_{t-1}^\top\phi(u_{i_t})-y_{i_t}\| + \lambda\|A_{t-1}\|_F\\
    &\le 2 K_n M_n + \lambda B_A = G_n.
\end{aligned}
\]
Let $\mathcal F_{t-1}$ denote the sigma-field generated by the fixed training sample, the random-feature layer, and the SGD indices up to iteration $t-1$. Since $i_t$ is sampled uniformly and independently of the past, \[
    \mathbb E[\hat g_t\mid\mathcal F_{t-1}]=\nabla\hat{\mathcal L}_n(A_{t-1};\lambda).
\] Thus $\hat g_t$ is an unbiased stochastic gradient of the fixed empirical objective. Moreover, \[
    \| \hat g_t - \nabla\hat{\mathcal L}_n(A_{t-1};\lambda) \|_F \le 2G_n,
\] because both $\hat g_t$ and its conditional expectation have norm at most $G_n$.
The ridge term makes $\hat{\mathcal L}_n(\cdot;\lambda)$ $\lambda$-strongly convex on $\mathbb B_A$. Applying the high-probability last-iterate bound for
projected SGD on strongly convex objectives \citep[Theorem~F.1]{harvey2019tight} with step size $1/(\lambda t)$ gives, with conditional probability at least $1-\delta/3$,
\[
    \hat{\mathcal L}_n(A_T;\lambda)-\min_{A\in\mathbb B_A}\hat{\mathcal L}_n(A;\lambda)
    \le C\frac{G_n^2\log(eT)\log(6/\delta)}{\lambda T}=:\varepsilon_{\mathrm{sgd}}.
\]
Thus $A_T$ satisfies the near-optimality condition of Step~3 with $\varepsilon_{\mathrm{opt}} = \varepsilon_{\mathrm{sgd}}$. Substituting $\hat A=A_T$ into \eqref{eqn:rf-proof-unbounded-oracle} proves
\[
\begin{aligned}
    R(A_T)\le{}&\inf_{A\in\mathbb B_A}R(A)+CM_n^2\frac{m\log(17n)+\log(6/\delta)}{n}+C\lambda B_A^2\\
    &+C\frac{G_n^2\log(eT)\log(6/\delta)}{\lambda T}.
\end{aligned}
\]

Finally, the feature-envelope, sample-truncation, relative-deviation, and SGD events have failure probabilities at most $\delta/6$, $\delta/6$, $\delta/3$, and $\delta/3$, respectively. A union bound therefore gives an overall Phase~2 failure probability at most $\delta$.

\end{proof}

\paragraph{Verification of the weighted-tail condition.}
For the curved-manifold model, \Cref{lem:manifold-tail} supplies
\eqref{eqn:manifold-rf-tail} for $Y=Qx$ and $U=Q\tilde x$ with
constants uniform over row-orthonormal $Q$. This verifies the
weighted-tail assumption of \Cref{prop:manifold-rf-regression}.

\subsection{Proof of Theorem~\ref{thm:manifold}}\label{sec:proof-manifold}

The representation-gap bound and the conditional regression oracle inequality now give the stated excess-risk bound.
\Cref{thm:manifold} is the following result with the constants suppressed.
 
\begin{theorem}[Explicit form of \Cref{thm:manifold}]\label{thm:manifold-full}
    Fix $\delta_1\in(0,1/2)$ and set $\delta_{\mathrm{init}}=\delta_B=\delta_{\mathrm{data}}=\delta_1/3$. 
    Let $m$ be even and use the bias range $B_b$ specified in \eqref{eqn:manifold-phase2-choice} in both phases.
    Assume the conditions of \Cref{lem:sample-sub-align-full} with $(m,n) = (m,n_1)$, form $\hat Q$ according to \eqref{eqn:manifold-row-orth}, let $r_1$ denote the right-hand side of \eqref{eqn:sample-alignment-stmt}, and suppose $r_1 < 1$ and $0<\sigma_\xi \le 1$. Let $C_0 \ge 1$ and $c_0 > 0$ be the noise-uniform constants for \eqref{eqn:manifold-rf-tail} supplied by \Cref{lem:manifold-tail}. They depend only on $f^\ast$. Fix $\delta_2 \in (0,1/2)$ and let
    \[
    \begin{aligned}
        L &:= \max\Big\{1,\ \Big(\frac{\log(12C_0n_2m/\delta_2)}{c_0}\Big)^{p/2}\Big\}, \\
        \tau_T &:= \sqrt{\log(eT)\log(12/\delta_2)/T} .
    \end{aligned}
    \]
    Run Phase~2 with $n_2 \ge 2$, $m \ge \log(12/\delta_2)$, $T\ge2$ large enough that $\tau_T \le 1$, and
    \begin{equation}\label{eqn:manifold-phase2-choice}
        B_b = 4R_{m},
        \quad
        B_A^2 = \frac{6K_{R_{m}}^2}{\delta_2 m},
        \quad
        \lambda = mL^2\tau_T ,
    \end{equation}
    where $R_{m}$ and $K_{R}$ are as in \Cref{prop:manifold-Am-direct,cor:manifold-Am-rate}. Then there is a constant $C_f$, depending only on $f^\ast$, such that with probability at least $1-\delta_1-\delta_2$,
    \begin{equation}\label{eqn:manifold-rate-full}
        \mathbb E_{x,\xi}\big[\|x - h_T(\tilde x)\|^2\big] - \mathcal R^\ast
        \le \Big(\mu_2 + \frac{\mu_4}{\sigma_\xi^2}\Big) r_1^2
        + \frac{C_f L^{13}}{\delta_2\,\sigma_\xi^{12}}
        \bigg[ \frac{1}{m} + \frac{m\log(17n_2) + \log(12/\delta_2)}{n_2} + \tau_T \bigg].
    \end{equation}
\end{theorem}

\begin{proof}
On the Phase~1 success event, $\hat Q$ is row orthonormal. Set $Q=\hat Q$ when applying the generic Phase~2 bounds, so
$\rho:=d_{\mathrm{sub}}(Q^\top,V)\le r_1<1$. The Phase~2 sample and the fresh features are independent
of this event. Set the failure budgets in
\Cref{cor:manifold-Am-rate,prop:manifold-rf-regression} to $\delta_2/2$ each.
The risk identity \eqref{eqn:appendix-risk-roadmap} and
\Cref{lem:manifold-representation-gap} then give, with conditional
probability at least $1-\delta_2$,
\[
\begin{aligned}
\mathbb E_{x,\xi}\|x-h_T(\tilde x)\|^2-\mathcal R^\ast
\le{}&\Big(\mu_2+\frac{\mu_4}{\sigma_\xi^2}\Big)r_1^2
+\mathcal A_m(Q,W,b;B_A)\\
&+C M_{n_2}^2\frac{m\log(17n_2)+\log(12/\delta_2)}{n_2}
+C\lambda B_A^2
+C\frac{G_{n_2}^2\log(eT)\log(12/\delta_2)}{\lambda T}.
\end{aligned}
\]
Here the random-feature event and the regression event use separate
conditional failure budgets. The choice of $B_A$ in
\eqref{eqn:manifold-phase2-choice} is exactly the radius required by
\Cref{cor:manifold-Am-rate} at budget $\delta_2/2$.

We verify the parameter substitution. By the definitions of $R_m$ and
$s_{n_2}$, $R_m\le L$ and $s_{n_2}\le L$. Since
$m\ge\log(12/\delta_2)$, the feature envelope satisfies
$\omega_m(\delta_2/2)\le C\sqrt m$. The definition of $K_{R_m}$ in
\Cref{prop:manifold-Am-direct}, with $B_b=4R_m$, gives
\[
K_{R_m}^2\le C_f\sigma_\xi^{-12}L^{11},\qquad
B_A^2\le\frac{C_f L^{11}}{\delta_2\sigma_\xi^{12}m}.
\]
Consequently, the quantities in \Cref{prop:manifold-rf-regression},
evaluated at budget $\delta_2/2$, obey
\[
K_{n_2}\le C\sqrt m L,\qquad
M_{n_2}^2\le\frac{C_f L^{13}}{\delta_2\sigma_\xi^{12}},\qquad
G_{n_2}^2\le\frac{C_f mL^{15}}{\delta_2\sigma_\xi^{12}}.
\]
The last inequality uses $\lambda=mL^2\tau_T$ and $\tau_T\le1$.
\Cref{cor:manifold-Am-rate} also gives
$\mathcal A_m(Q,W,b;B_A)\le C_f L^{13}/(\delta_2\sigma_\xi^{12}m)$.
Substituting these bounds and
$\tau_T^2=\log(eT)\log(12/\delta_2)/T$ into the preceding oracle inequality
proves \eqref{eqn:manifold-rate-full}.

The Phase~1 event has probability at least $1-\delta_1$ by
\Cref{lem:sample-sub-align-full}. Conditioning on its sigma-field and
integrating the Phase~2 failure probability gives joint success
probability at least $1-\delta_1-\delta_2$. Finally,
\eqref{eqn:sample-alignment-stmt} with the stated confidence allocation
implies that $r_1^2$ is bounded by a constant depending only on
$(f^\ast,\delta_1,\eta_0)$ times
$\varepsilon d/m^2+\sigma_\xi^2d/n_1$.
Using $\sigma_\xi\le1$ yields the
suppressed form \eqref{eqn:manifold-rate}.
\end{proof}

\subsection{Bayes Consistency}\label{sec:manifold-consistency}

The fixed-parameter thresholds in \Cref{lem:sample-sub-align-full} are imposed by first fixing $m$, $d$, and $B_b$, then choosing $\varepsilon$ sufficiently small, and finally increasing $n$.
For the joint scaling in \Cref{cor:manifold-bayes}, we verify the estimates behind those thresholds along the sequence. The width condition controls the Phase~1 link Jacobian, the dimension condition controls encoder initialization, and \eqref{eqn:sample-n-cond} controls the aligned stochastic perturbation. The initialization and population remainder conditions control the initial encoder term, the quartic term, and the truncation tail. The empirical moment condition \eqref{eqn:sample-moment-reg} keeps the aligned sample matrix nonsingular.

\begin{proof}[Proof of \Cref{cor:manifold-bayes}]
Set $\delta_{\mathrm{init}}=\delta_B=\delta_{\mathrm{data}}=\delta_1/3$. Keep $f^\ast$, $p$, $\sigma_\xi$, $\eta_0$, and both confidence levels fixed. 
Along the joint sequence, set $B_b=B_{b,n}=4R_{m_n}$ in both phases and choose $B_A=B_{A,n}$ and $\lambda=\lambda_n$ according to \eqref{eqn:manifold-phase2-choice} with $(m,n_2,T)=(m_n,n,n)$.
The width and dimension requirements of Proposition~\ref{thm:pop_alignment-full} hold eventually. With this choice of $B_b$, \eqref{eqn:rmin} gives $r_{\min}\gtrsim m_n^{-1}$ because $R_{m_n}\asymp(\log m_n)^{p/2}$ and $p\ge2$. The condition on $\beta$ implies $\beta>\alpha+\gamma/2$, so $r_{\min}/\varepsilon_n\gg\sqrt{d_n}$. From \eqref{eqn:ptail}, for some fixed $c>0$ and all sufficiently large $n$,
\[
    q_{\varepsilon_n}\le C\exp\!\left(-c n^{2(\beta-\alpha)/p}\right).
\]
Hence $\pi_{\varepsilon_n}=q_{\varepsilon_n}^{1/4}$ is smaller than every inverse power of $n$.

The population quartic term in Step~5 of Proposition~\ref{thm:pop_alignment-full}, divided by $\varepsilon_n$, is bounded by a constant times
\[
    m_n^2(1+d_n\sigma_\xi^2)\varepsilon_n^{3/2}
    =O\!\left(n^{2\alpha+\gamma-3\beta/2}\right)=o(1).
\]
The truncation terms in that step are $o(\varepsilon_n)$ by the bound on $q_{\varepsilon_n}$. Thus the population inequality $\|E\|_F\le2\varepsilon_n$ holds eventually by its displayed estimate, without invoking the fixed-parameter threshold $\varepsilon_{\mathrm{rem}}$. The conditions defining $\varepsilon_{\mathrm{cond}}$ and $\varepsilon_{\mathrm{gap}}$ hold eventually because their right-hand sides have orders $m_n^2$ and $m_n^2/d_n$, and $\beta>\gamma-2\alpha$.

For the empirical second moment, \eqref{eqn:lambda-conc} gives $\Delta_n^0(\delta_{\mathrm{data}}/4)=o(1)$ because $\tau_n^\star=O((\log n)^p/n)$ and $\pi_{\varepsilon_n}=o(n^{-a})$ for every fixed $a>0$. Thus \eqref{eqn:sample-moment-reg} holds eventually. Dividing \eqref{eqn:rn} by the signal scale $m_n\sqrt{\varepsilon_n/d_n}$ yields
\[
    \frac{\mathfrak r_n}{m_n\sqrt{\varepsilon_n/d_n}}
    \lesssim \sqrt{d_n}(\pi_{\varepsilon_n}+\tau_n^\star)
    +m_n\varepsilon_n^2d_n^{3/2}
       \bigl(1+\pi_{\varepsilon_n}+\tau_n^\star+\rho_n(\delta_{\mathrm{data}}/4)\bigr).
\]
The first term is $o(1)$ since $d_n=o(n)$ and the second is $o(1)$ since
\[
    m_n\varepsilon_n^2d_n^{3/2}
    =\frac{\sqrt{\varepsilon_nd_n}}{m_n}\,
      m_n^2d_n\varepsilon_n^{3/2},
\]
where both factors tend to zero. Also $\rho_n(\delta_{\mathrm{data}}/4)=o(1)$. The sample condition \eqref{eqn:sample-n-cond} follows from $d_n=o(n)$.

We now use the comparisons in Step~4 of \Cref{lem:sample-sub-align-full}. The leading term of \eqref{eqn:aligned-pert} is below the stated fraction of the signal by \eqref{eqn:sample-n-cond}, while $\mathfrak r_n=o(m_n\sqrt{\varepsilon_n/d_n})$. Thus \eqref{eqn:aligned-reg} holds eventually, and \eqref{eqn:Mn-lower} gives full row rank. Dividing \eqref{eqn:Eperp-bound} by \eqref{eqn:Mn-lower}, the quartic part of $\mathfrak r_n$ is $o(\sqrt{\varepsilon_nd_n}/m_n)$. The truncation part is $O(\sqrt{d_n}(\pi_{\varepsilon_n}+\tau_n^\star))=o(\sqrt{d_n/n})$. Consequently,
\[
    d_{\mathrm{sub}}(\hat Q^\top,V)
    \lesssim \frac{\sqrt{\varepsilon_nd_n}}{m_n}
    +\sigma_\xi\sqrt{\frac{d_n+\log(e/\delta_{\mathrm{data}})}{n}}
    =o(1).
\]
This direct comparison does not require the stronger intermediate absorption $\mathfrak r_n\le\varepsilon_n/2$ used to simplify the fixed-parameter lemma. The initialization and sample events have total failure probability at most $\delta_1$.

Conditional on this Phase~1 event, the representation-gap bound, random-feature approximation, and regression oracle used in the proof of \Cref{thm:manifold-full} apply with failure budget $\delta_2$. For fixed $f^\ast$ and $\sigma_\xi$, their factor $L^{13}$ is $O((\log n)^{13p/2})$. The terms $m_n^{-1}$, $m_n\log n/n$, and $\tau_T=O(\sqrt{\log n/n})$ all vanish because $0<\alpha<1$. The conditional Phase~2 probability and the Phase~1 probability give joint success probability at least $1-\delta_1-\delta_2$. For fixed $d_n=d$ and $\varepsilon_n=m_n^{-2}$, take $\gamma=0$ and $\beta=2\alpha$. Then $2\alpha>4\alpha/3$, so the displayed joint conditions hold.
\end{proof}

\section{Low-dimensional Sphere}\label{sec:app-sphere}

This section proves the results of \Cref{sec:sphere}. The argument follows the curved-manifold analysis of \Cref{sec:app-curved-phase1,sec:app-curved-phase2} and changes it in three places. First, the clean latent vector satisfies $\|z\|=1$, so the Phase~1 concentration estimates are driven only by the Gaussian noise and use sub-exponential rather than sub-Weibull$(1/p)$ tools. Second, the posterior distribution of the clean code $Y=Qx$ given the noisy code $U=Q\tilde x$ is supported in the unit ball, which yields derivative bounds for the latent Bayes map that hold uniformly over $\mathbb R^k$. Third, the latent observation has Gaussian tails, so the truncation radius in the random-feature analysis grows as $\sqrt{\log m}$ instead of $(\log m)^{p/2}$.

Throughout this section the latent dimension $k\ge2$, which is the dimension of the signal subspace and of the bottleneck, is fixed. We write
\[
    s_k:=\Big\lceil\frac{k+3}{2}\Big\rceil,
    \qquad
    \Lambda_k:=\max\{1,\sigma_\xi^{-2s_k}\},
\]
and $|\mathbb S^{k-1}|=2\pi^{k/2}/\Gamma(k/2)$ for the surface area of the unit sphere in $\mathbb R^k$. The letter $C_k$ denotes a constant depending only on $k$, whose value may change between displays.

\subsection{Ambient Bayes Risk and the Spherical Observation Model}\label{sec:bayes-sphere}

The Bayes-optimal estimator under squared loss is the conditional expectation $\mathbb{E}[x\mid\tilde{x}]$. We show that the ambient Bayes risk coincides with the Bayes risk of estimating $z$ from $V^\top\tilde x$.

Write $\xi_\parallel := V^\top \xi$ and $\xi_\perp := (I_d - VV^\top)\xi$. Then \[
    \tilde x = V(z + \xi_\parallel) + \xi_\perp,
    \qquad
    \xi_\parallel \sim \mathcal N(0, \sigma_\xi^2 I_k).
\] The Gaussian vectors $\xi_\parallel$ and $\xi_\perp$ are independent, and $\xi_\perp$ is independent of $z$. Hence $V^\top \tilde x = z + \xi_\parallel$ is sufficient for estimating $x=Vz$, and since $V^\top V = I_k$,
\[
    \mathcal R^\ast = \mathbb E\|x - \mathbb E[x\mid\tilde{x}]\|^2 = \mathbb E\|z - \mathbb E[z \mid z + \xi_\parallel]\|^2
    = \mathbb E\|z - f_k^\ast(z+\xi_\parallel)\|^2 .
\]
Here $f_k^\ast$ is the Bayes denoiser based on the exactly aligned observation $\tilde z=z+\xi_\parallel$. Since the prior of $z$ is uniform on $\mathbb S^{k-1}$ and $\|\tilde z-z\|^2=\|\tilde z\|^2+1-2\langle z,\tilde z\rangle$, Bayes' rule gives \[
    p(z \mid \tilde{z}) \propto \exp\!\left( \frac{\langle z, \tilde{z} \rangle}{\sigma_\xi^2} \right),
    \qquad z \in \mathbb S^{k-1}.
\] The posterior is therefore the von Mises--Fisher law on $\mathbb{S}^{k-1}$ with mean direction $\tilde{z}/\|\tilde{z}\|$ and concentration $\|\tilde{z}\|/\sigma_{\xi}^2$, and \[
    f_k^\ast(\tilde z)=\mathbb{E}[z \mid \tilde{z}] = \frac{I_{k/2}(\|\tilde z\|/\sigma_\xi^2)}{I_{k/2-1}(\|\tilde z\|/\sigma_\xi^2)}\,\frac{\tilde z}{\|\tilde z\|},
\] where $I_{\nu}$ is the modified Bessel function of the first kind. Consequently $\mathbb E[x\mid\tilde x]=Vf_k^\ast(V^\top\tilde x)$. If $Q_\ast = RV^\top$ for some $R \in O(k)$, rotational equivariance of $f_k^\ast$ gives $r_{Q_\ast}=f_k^\ast$ and $\mathcal R_{Q_\ast}=\mathcal R^\ast$. For the learned encoder $\hat Q$ with $\hat QV\notin O(k)$, the clean code $\hat QVz$ is supported on an ellipsoid, and $r_{\hat Q}$ is in general not a radial map. The analysis below does not use the explicit form of $f_k^\ast$.

For the concentration estimates of Phase~1 we also record the law of the ambient noisy observation. Conditionally on $x$, $\tilde{x}/\sigma_{\xi}\sim\mathcal{N}(x/\sigma_{\xi}, I_d)$, and since $\|x\|=1$ almost surely,
\[
    \frac{\|\tilde x\|^2}{\sigma_\xi^2} \sim \chi_d^2\!\left(\frac{1}{\sigma_\xi^2}\right).
\]
In particular $\|\tilde x\|\le1+\|\xi\|$, and Gaussian concentration of $\|\xi\|/\sigma_\xi$ gives, for every $a\ge0$,
\begin{equation}\label{eqn:sph-xtilde-tail}
    \mathbb P(\|\tilde x\|>a)\le\exp\!\left[-\frac12\Big(\frac{a-1}{\sigma_\xi}-\sqrt d\Big)_+^2\right].
\end{equation}

\subsection{Phase 1: Subspace Alignment}\label{sec:proof-sphere-alignment}

Recall that $x = Vz$ with $z\sim\operatorname{Unif}(\mathbb S^{k-1})$. Then $\|z\|=1$ almost surely and
\begin{equation}\label{eqn:sph-cov}
    \Lambda_{\mathrm{sph}}:=\mathbb E[zz^\top]=\frac1kI_k,\qquad S_x=\mathbb E[xx^\top]=\frac1kVV^\top .
\end{equation}
The Phase~1 network is the weight-tied link of \Cref{sec:model} with encoder $B\in\mathbb R^{k\times d}$. For an even width $m$, the first $m/2$ neurons are $w_i=g_i/\sqrt k$ with $g_i\overset{\mathrm{i.i.d.}}{\sim}\mathcal N(0,I_k)$ and $b_i\overset{\mathrm{i.i.d.}}{\sim}\operatorname{Unif}([-B_b,B_b])$, and the remaining neurons are paired as $w_{i+m/2}=-w_i$, $b_{i+m/2}=b_i$. The encoder is initialized as $B^{(0)}=\varepsilon B_d/\|B_d\|_F$ with $B_d\in\mathbb R^{k\times d}$ having i.i.d.\ $\mathcal N(0,1)$ entries, and $\eta=\eta_0\varepsilon^{-1/2}$.

\begin{lemma}[One-step population alignment for spherical data]\label{lem:sph-pop-align}
    Fix $\delta_{\mathrm{init}},\delta_B\in(0,1)$, and suppose
    \begin{equation}\label{eqn:sph-width-cond}
        m\ge128\big(k+\log(6/\delta_{\mathrm{init}})\big),
        \qquad
        d\ge\max\{k,8\log(3/\delta_B)\}.
    \end{equation}
    There exist a constant $c_{Z,k}>0$ depending only on $k$ and a deterministic threshold $\varepsilon_{\mathrm{align}}^{\mathrm{sph}}>0$ such that the following holds. Set
    \[
        \kappa_{B,k}:=\frac{\eta_0mc_{Z,k}\delta_B}{8\sqrt2\,k^{5/2}}.
    \]
    For every $0<\varepsilon\le\varepsilon_{\mathrm{align}}^{\mathrm{sph}}$, with probability at least $1-\delta_{\mathrm{init}}-\delta_B$ over $(W,b,B_d)$, the population update satisfies $B^{(1)}=M_{\mathrm{sph}}V^\top+E_{\mathrm{sph}}$ with
    \[
        M_{\mathrm{sph}}:=B^{(0)}V+\frac{4\eta}{k}\mathcal JB^{(0)}V,
        \qquad
        \sigma_{\min}(M_{\mathrm{sph}})\ge\kappa_{B,k}\sqrt{\frac{\varepsilon}{d}},
    \]
    and $\|E_{\mathrm{sph}}\|_F\le2\varepsilon\le\sigma_{\min}(M_{\mathrm{sph}})/2$.
    Consequently, $B^{(1)}$ has full row rank, and every $\widehat V\in\mathbb R^{d\times k}$ with orthonormal columns spanning its row space satisfies
    \[
        d_{\mathrm{sub}}(\widehat V,V)\le\frac{2\sqrt{\varepsilon d}}{\kappa_{B,k}}=\frac{16\sqrt2\,k^{5/2}}{\eta_0mc_{Z,k}\delta_B}\sqrt{\varepsilon d}.
    \]
\end{lemma}

\begin{proof}
\textbf{Step 1: Initialization event in dimension $k$.}
The construction of \Cref{sec:proof_Eloc} and of Step~2 in the proof of Proposition~\ref{thm:pop_alignment-full} uses the latent dimension only through the law of $\|w_i\|$ and through Gaussian singular-value bounds. We record the changes.

The bias event \eqref{eqn:local-bias-event} does not depend on $k$. For the row norms, $k\|w_i\|^2\sim\chi^2_k$, so Fact~\ref{fact:chisq-concentration} with $\lambda=0$ and $t=\log(3m/\delta_{\mathrm{init}})$, together with $2\sqrt{kt}\le k+t$ and a union bound over the $m/2$ distinct rows, gives
\[
    \mathbb P\Big(\gamma_W^2>\Gamma_{\mathrm{init}}^2\Big)\le\frac{\delta_{\mathrm{init}}}{6},
    \qquad
    \Gamma_{\mathrm{init}}^2:=2+\frac{3}{k}\log\frac{3m}{\delta_{\mathrm{init}}}.
\]
On the intersection of the two events, the argument following \eqref{eqn:rmin} shows that $g_\theta(y)=\mathcal Jy$ for all $\|y\|\le r_{\min}^{\mathrm{sph}}$, where
\begin{equation}\label{eqn:sph-rmin}
    r_{\min}^{\mathrm{sph}}:=\frac{\delta_{\mathrm{init}}B_b}{3m\,\Gamma_{\mathrm{init}}}.
\end{equation}

For the Jacobian, write $G_0\in\mathbb R^{(m/2)\times k}$ for the matrix with rows $g_i^\top$. The pairing gives
\[
    W^\top W=2\sum_{i=1}^{m/2}w_iw_i^\top=\frac2kG_0^\top G_0,
    \qquad
    \mathcal J=\frac2k\sum_{i\in\mathcal A}g_ig_i^\top=\frac2k\tilde G^\top\tilde G,
\]
where $\mathcal A:=\{i\le m/2:b_i>0\}$ and $\tilde G\in\mathbb R^{N\times k}$ has rows $g_i^\top$, $i\in\mathcal A$. The width condition \eqref{eqn:sph-width-cond} gives $\sqrt k+\sqrt{2\log(6/\delta_{\mathrm{init}})}\le\sqrt{2k+4\log(6/\delta_{\mathrm{init}})}\le\sqrt{m/32}$. The Gaussian operator-norm bound $\mathbb P(\|G_0\|>\sqrt{m/2}+\sqrt k+t)\le e^{-t^2/2}$ with $t=\sqrt{2\log(6/\delta_{\mathrm{init}})}$ then yields, with probability at least $1-\delta_{\mathrm{init}}/6$,
\[
    L_g=\|W\|^2=\frac2k\|G_0\|^2\le\frac2k\Big(5\sqrt{\frac m{32}}\Big)^2=\frac{25m}{16k}=:C_{L,k}\,m .
\]
As in the manifold case, $N\sim\operatorname{Bin}(m/2,1/2)$ satisfies $N\ge m/8$ with probability at least $1-e^{-m/16}\ge1-\delta_{\mathrm{init}}/6$, and, conditionally on the biases, the Gaussian least-singular-value bound $\mathbb P(\sigma_{\min}(\tilde G)<\sqrt N-\sqrt k-t)\le e^{-t^2/2}$ \citep{vershynin2018high} gives $\sigma_{\min}(\tilde G)\ge\sqrt{m/8}-\sqrt{m/32}=\sqrt{m/32}$ with conditional probability at least $1-\delta_{\mathrm{init}}/6$. Hence
\begin{equation}\label{eqn:sph-Einit}
    \lambda_{\min}(\mathcal J)\ge\frac2k\cdot\frac m{32}=\frac{m}{16k},
    \qquad
    L_g\le C_{L,k}\,m,
\end{equation}
on an event $\mathcal E_{\mathrm{init}}^{\mathrm{sph}}$ with $\mathbb P(\mathcal E_{\mathrm{init}}^{\mathrm{sph}})\ge1-\delta_{\mathrm{init}}$, on which the local linearity of $g_\theta$ on the ball of radius $r_{\min}^{\mathrm{sph}}$ also holds.

\textbf{Step 2: Encoder event.}
Since $V^\top V=I_k$, the matrix $Z:=B_dV\in\mathbb R^{k\times k}$ has i.i.d.\ $\mathcal N(0,1)$ entries. The smallest singular value of a square Gaussian matrix has a bounded density \citep{edelman1988eigenvalues}, so there is $C_{\mathrm{sb},k}>0$ with $\mathbb P(\sigma_{\min}(Z)\le s)\le C_{\mathrm{sb},k}\,s$ for all $s>0$. Set $c_{Z,k}:=(3C_{\mathrm{sb},k})^{-1}$. The operator-norm bound gives $\sigma_{\max}(Z)\le2\sqrt k+\sqrt{2\log(3/\delta_B)}\le C_{Z,k}\sqrt{\log(3e/\delta_B)}$ with probability at least $1-\delta_B/3$, where $C_{Z,k}:=2\sqrt k+\sqrt2$. Finally $\|B_d\|_F^2\sim\chi^2_{kd}$. With $t=\log(6/\delta_B)\le d/4$, which follows from \eqref{eqn:sph-width-cond}, and $k\ge2$,
\[
    kd-2\sqrt{kdt}\ge d(k-\sqrt k)\ge\frac{kd}{4},
    \qquad
    kd+2\sqrt{kdt}+2t\le d\Big(k+\sqrt k+\frac12\Big)\le2kd .
\]
Fact~\ref{fact:chisq-concentration} applied to both tails and a union bound give the event
\begin{equation}\label{eqn:sph-EB}
\begin{split}
    \mathcal E_B^{\mathrm{sph}}:=\Big\{&\sigma_{\min}(Z)\ge c_{Z,k}\delta_B,\ \ \sigma_{\max}(Z)\le C_{Z,k}\sqrt{\log(3e/\delta_B)}, \\
    &\tfrac12\sqrt{kd}\le\|B_d\|_F\le\sqrt{2kd}\Big\},
\end{split}
\end{equation}
with $\mathbb P(\mathcal E_B^{\mathrm{sph}})\ge1-\delta_B$.

\textbf{Step 3: One-step decomposition.}
Condition on $\mathcal E_{\mathrm{init}}^{\mathrm{sph}}\cap\mathcal E_B^{\mathrm{sph}}$. The proof of \Cref{lem:pop_dynamics} uses the encoder dimension only through $\|B\|_F$ and uses the data law only through $S_x$, the moments $\mu_2$, $M_1$, $M_2$, and the tail probability of $\|\tilde x\|$. Let $\Omega_0$ be the truncation event of that proof, defined through the local-linearity radius, which is at least $r_{\min}^{\mathrm{sph}}$ on $\mathcal E_{\mathrm{init}}^{\mathrm{sph}}$. Then \eqref{eqn:sph-xtilde-tail} gives $\mathbb P(\Omega_0^c)\le q_\varepsilon^{\mathrm{sph}}$, where
\begin{equation}\label{eqn:sph-qeps}
    q_\varepsilon^{\mathrm{sph}}:=\min\left\{1,\ \exp\!\left[-\frac12\Big(\frac{r_{\min}^{\mathrm{sph}}/(2\varepsilon)-1}{\sigma_\xi}-\sqrt d\Big)_+^2\right]\right\}.
\end{equation}
Since $\|x\|=1$, the moment quantities are $\mu_2=1$, $M_1=1+d\sigma_\xi^2$, and $M_2=1+(2d+4)\sigma_\xi^2+d(d+2)\sigma_\xi^4$. Substituting \eqref{eqn:sph-cov} into the leading term $4\eta\mathcal JB^{(0)}S_x$ gives $B^{(1)}=M_{\mathrm{sph}}V^\top+E_{\mathrm{sph}}$ with
\[
\begin{split}
    \|E_{\mathrm{sph}}\|_F \le{}& \varepsilon + 4\eta_0C_{L,k}^2m^2(1+d\sigma_\xi^2)\varepsilon^{5/2} \\
    &+ \eta_0\Big(10C_{L,k}m\,M_1^{1/2}\varepsilon^{1/2}+\tfrac{27}{2}C_{L,k}^2m^2M_2^{1/2}\varepsilon^{5/2}\Big)\big(q_\varepsilon^{\mathrm{sph}}\big)^{1/2}.
\end{split}
\]
For fixed $m$, $d$, $\sigma_\xi$, $\delta_{\mathrm{init}}$, and $B_b$, the quantity $q_\varepsilon^{\mathrm{sph}}$ decays as $\exp(-c\,\varepsilon^{-2})$. Hence there is a threshold $\varepsilon_{\mathrm{rem}}^{\mathrm{sph}}>0$ such that $\|E_{\mathrm{sph}}\|_F\le2\varepsilon$ whenever $\varepsilon\le\varepsilon_{\mathrm{rem}}^{\mathrm{sph}}$.

\textbf{Step 4: Signal lower bound and subspace alignment.}
Recall that $B^{(0)}V=\varepsilon Z/\|B_d\|_F$. The smallest singular value is super-multiplicative for square factors, so \eqref{eqn:sph-Einit} gives
\[
\begin{split}
    \sigma_{\min}(M_{\mathrm{sph}})
    &\ge\frac{\varepsilon^{1/2}}{\|B_d\|_F}\Big(\frac{4\eta_0}{k}\lambda_{\min}(\mathcal J)\sigma_{\min}(Z)-\varepsilon^{1/2}\sigma_{\max}(Z)\Big) \\
    &\ge\frac{\varepsilon^{1/2}}{\|B_d\|_F}\Big(\frac{\eta_0mc_{Z,k}\delta_B}{4k^2}-\varepsilon^{1/2}C_{Z,k}\sqrt{\log(3e/\delta_B)}\Big).
\end{split}
\]
If
\[
    \varepsilon\le\varepsilon_{\mathrm{cond}}^{\mathrm{sph}}:=\left(\frac{\eta_0mc_{Z,k}\delta_B}{8k^2C_{Z,k}\sqrt{\log(3e/\delta_B)}}\right)^2,
\]
the term in parentheses is at least $\eta_0mc_{Z,k}\delta_B/(8k^2)$, and $\|B_d\|_F\le\sqrt{2kd}$ yields $\sigma_{\min}(M_{\mathrm{sph}})\ge\kappa_{B,k}\sqrt{\varepsilon/d}$. Define
\begin{equation}\label{eqn:sph-align-thresholds}
    \varepsilon_{\mathrm{gap}}^{\mathrm{sph}}:=\frac{\kappa_{B,k}^2}{16d},
    \qquad
    \varepsilon_{\mathrm{align}}^{\mathrm{sph}}:=\min\{\varepsilon_{\mathrm{cond}}^{\mathrm{sph}},\varepsilon_{\mathrm{rem}}^{\mathrm{sph}},\varepsilon_{\mathrm{gap}}^{\mathrm{sph}}\}.
\end{equation}
If $\varepsilon\le\varepsilon_{\mathrm{gap}}^{\mathrm{sph}}$, then $4\varepsilon\le\kappa_{B,k}\sqrt{\varepsilon/d}$. Under $\varepsilon\le\varepsilon_{\mathrm{align}}^{\mathrm{sph}}$, we therefore have $\|E_{\mathrm{sph}}\|_F\le2\varepsilon\le\sigma_{\min}(M_{\mathrm{sph}})/2$. The full-row-rank argument and the row-space identity \eqref{eqn:Vcross} of Step~7 in the proof of Proposition~\ref{thm:pop_alignment-full} apply verbatim with $k\times k$ signal matrices, and give $d_{\mathrm{sub}}(\widehat V,V)\le\|E_{\mathrm{sph}}\|_F/\sigma_{\min}(M_{\mathrm{sph}})\le2\sqrt{\varepsilon d}/\kappa_{B,k}$.
\end{proof}

We next replace the population gradient by the empirical gradient computed from the Phase~1 sample of size $n$.

\begin{lemma}[Finite-sample alignment for spherical data]\label{lem:sph-sample-align}
    Assume the setting of \Cref{lem:sph-pop-align} and fix $\delta_{\mathrm{data}}\in(0,1)$. There exist a constant $C_k>0$ and thresholds $\varepsilon_{\mathrm{fs}}^{\mathrm{sph}}>0$ and $n_{\mathrm{fs}}^{\mathrm{sph}}(\varepsilon,\delta_{\mathrm{data}})<\infty$ such that the following holds whenever $\varepsilon\le\min\{\varepsilon_{\mathrm{align}}^{\mathrm{sph}},\varepsilon_{\mathrm{fs}}^{\mathrm{sph}}\}$, $n\ge n_{\mathrm{fs}}^{\mathrm{sph}}(\varepsilon,\delta_{\mathrm{data}})$, and
    \begin{equation}\label{eqn:sph-sample-n-cond}
        n\ge\frac{C_k\sigma_\xi^2d}{\delta_B^2}\log\frac{e}{\delta_B}\log\frac{e}{\delta_{\mathrm{data}}}.
    \end{equation}
    With probability at least $1-\delta_{\mathrm{init}}-\delta_B-\delta_{\mathrm{data}}$, the empirical update $\hat B^{(1)}:=B^{(0)}-\eta\nabla_B\tilde{\mathcal L}_n(B^{(0)})$ has full row rank and satisfies $\hat B^{(1)}=M_{\mathrm{sph}}V^\top+\hat E_{\mathrm{sph}}$ with
    \begin{equation}\label{eqn:sph-Ehat}
        \|\hat E_{\mathrm{sph}}\|_F\le2\varepsilon+C_k\eta_0m(1+\sigma_\xi)\sqrt{\frac{\varepsilon\log(e/\delta_B)\log(e/\delta_{\mathrm{data}})}{n}} .
    \end{equation}
    For $\hat Q$ defined by \eqref{eqn:manifold-row-orth},
    \begin{equation}\label{eqn:sph-sample-align-rate}
        d_{\mathrm{sub}}(\hat Q^\top,V)\le\frac{C_k}{\delta_B}\left[\frac{\sqrt{\varepsilon d}}{\eta_0m}+\sigma_\xi\sqrt{\frac{\log(e/\delta_B)\big(d+\log(e/\delta_{\mathrm{data}})\big)}{n}}\right].
    \end{equation}
\end{lemma}

\begin{proof}
We use the projected gradient decomposition of \Cref{lem:sample-sub-align-full} with the same allocation $\delta_1=\dots=\delta_4=\delta_{\mathrm{data}}/4$. The concentration estimates and constants needed for the spherical model are given below.

\textbf{Step 1: Initialization and truncation.}
Let $\mathcal E_0:=\mathcal E_{\mathrm{init}}^{\mathrm{sph}}\cap\mathcal E_B^{\mathrm{sph}}$, so that $\mathbb P(\mathcal E_0)\ge1-\delta_{\mathrm{init}}-\delta_B$. By \eqref{eqn:sph-EB},
\begin{equation}\label{eqn:sph-B0V}
    \|B^{(0)}V\|\le\frac{\varepsilon\vartheta_{B,k}}{\sqrt d},
    \qquad
    \vartheta_{B,k}:=2C_{Z,k}\sqrt{\frac{\log(3e/\delta_B)}{k}} .
\end{equation}
We use $\Omega_{0,i}:=\{\|\tilde x_i\|\le r_{\min}^{\mathrm{sph}}/(2\varepsilon)\}$, $\pi_\varepsilon:=(q_\varepsilon^{\mathrm{sph}})^{1/4}$, and, since every truncated variable below is sub-exponential, \Cref{lem:trunc-avg} with $\alpha=1$. Its remainder is
\[
    \tau_n(\delta):=\frac{\log(n+1)\log(2/\delta)}{n}.
\]

\textbf{Step 2: Gradient of the locally affine part.}
\emph{Quartic remainder.} Since $\|x_i\|=1$ and $\sigma_\xi^{-2}\sum_i\|\xi_i\|^2\sim\chi^2_{nd}$, the bound of Fact~\ref{fact:chisq-concentration} used in the manifold proof gives, with probability at least $1-\delta_1$, $\frac1n\sum_i\|\tilde x_i\|^2\le2+2\sigma_\xi^2\big(2d+3\log(2/\delta_1)/n\big)$. Using $\sigma_\xi^2\le(1+d\sigma_\xi^2)/d$,
\[
    \|Q_n\|_F\le24\,C_{L,k}^2m^2\varepsilon^3(1+d\sigma_\xi^2)\Big(1+\frac{\log(2/\delta_1)}{nd}\Big).
\]
This is \eqref{eqn:Qn} with $\rho_n\equiv0$.

\emph{Empirical second moment.} The summands $z_iz_i^\top-I_k/k$ are independent, centered, and bounded in operator norm by one, and $\|\mathbb E(zz^\top-I_k/k)^2\|=1/k-1/k^2\le1/k$. The matrix Bernstein inequality \citep[Thm.~6.1.1]{tropp2015introduction} therefore gives, with probability at least $1-\delta_2/2$,
\begin{equation}\label{eqn:sph-Lambda-n}
    \Big\|\hat\Lambda_n-\frac1kI_k\Big\|\le\Delta_n^{\mathrm{sph}}(\delta_2):=\sqrt{\frac{2\log(4k/\delta_2)}{kn}}+\frac{2\log(4k/\delta_2)}{3n}.
\end{equation}
This replaces \eqref{eqn:Lambda-n}. For the truncation bias, $\|T_n\|\le\operatorname{tr}(T_n)=\frac1n\sum_i\mathbb I_{\Omega_{0,i}^c}$, and \Cref{lem:trunc-avg} with $\Upsilon\equiv1$, $a=1$, and $\alpha=1$ gives $\|T_n\|\le C(\pi_\varepsilon+\tau_n(\delta_2/2))$ with probability at least $1-\delta_2/2$. Hence, with probability at least $1-\delta_2$,
\begin{equation}\label{eqn:sph-lambda-conc}
    \Big\|\hat\Lambda_0-\frac1kI_k\Big\|\le\Delta_n^{\mathrm{sph}}(\delta_2)+C\big(\pi_\varepsilon+\tau_n(\delta_2/2)\big)=:\Delta_n^{0,\mathrm{sph}}(\delta_2).
\end{equation}

\emph{Signal--noise cross terms.} The conditional Gaussian representation \eqref{eqn:gaussian-cross-repr} holds with $\bar Z$ replaced by $Z_n:=[z_1,\dots,z_n]\in\mathbb R^{k\times n}$ and $H\in\mathbb R^{k\times d}$. Now $\|H\|_F^2\sim\chi^2_{kd}$ and $\|HW_0\|_F^2\sim\chi^2_{k^2}$, and the inequality $\chi^2_\ell\le2\ell+3t$ with $\ell$ degrees of freedom on the event of Fact~\ref{fact:chisq-concentration} replaces $3d+4\log(4/\delta_3)$ in \eqref{eqn:cross-A} by $3kd+4\log(4/\delta_3)$, and $6+4\log(4/\delta_3)$ in \eqref{eqn:cross-B} by $3k^2+4\log(4/\delta_3)$. For the truncated remainders, $\|R_n\|_F\le\frac1n\sum_i\|\xi_i\|\mathbb I_{\Omega_{0,i}^c}$ and $\|R_n'\|_F\le\frac1n\sum_i\|B^{(0)}\xi_i\|\mathbb I_{\Omega_{0,i}^c}$, because $\|z_i\|=1$. By \Cref{lem:orlicz-basic}(ii),(iii), $\|\,\|\xi\|\,\|_{\psi_1}\le C\sigma_\xi\sqrt d$ and $\|\,\|B^{(0)}\xi\|\,\|_{\psi_1}\le C\sigma_\xi\varepsilon\sqrt k$, and the corresponding fourth moments are of the same order. \Cref{lem:trunc-avg} with $\alpha=1$ therefore gives
\[
    \|R_n\|_F\le C\sigma_\xi\sqrt d\,\big(\pi_\varepsilon+\tau_n(\delta_3/4)\big),
    \qquad
    S_3:=\frac1n\sum_i\|B^{(0)}\xi_i\|\mathbb I_{\Omega_{0,i}^c}
    \le C_k\sigma_\xi\varepsilon\,\big(\pi_\varepsilon+\tau_n(\delta_3/4)\big),
    \qquad \|R_n'\|_F\le S_3.
\]
With $K_{\Lambda,n}^{\mathrm{sph}}:=1/k+\Delta_n^{\mathrm{sph}}(\delta_2)$, the combined cross-term bounds become
\begin{align}
    \big\|\mathcal JB^{(0)}\hat\Sigma_{x\xi}^0\big\|_F
    &\le C_{L,k}\vartheta_{B,k}m\varepsilon\sigma_\xi\left[\sqrt{\frac{K_{\Lambda,n}^{\mathrm{sph}}\big(3k+\frac4d\log\frac4{\delta_3}\big)}{n}}+C\big(\pi_\varepsilon+\tau_n(\tfrac{\delta_3}4)\big)\right], \label{eqn:sph-cross-perp}\\
    \big\|\mathcal JB^{(0)}(\hat\Sigma_{x\xi}^0)^\top V\big\|_F
    &\le C_{L,k}m\varepsilon\sigma_\xi\left[\sqrt{\frac{K_{\Lambda,n}^{\mathrm{sph}}\big(3k^2+4\log\frac4{\delta_3}\big)}{n}}+C_k\big(\pi_\varepsilon+\tau_n(\tfrac{\delta_3}4)\big)\right]. \label{eqn:sph-cross-par}
\end{align}

\textbf{Step 3: Tail gradient.}
The envelopes \eqref{eqn:envelope-perp} and \eqref{eqn:envelope-par} hold with $\bar z$ replaced by $z$, so $\|\bar z\|$ is replaced by one. Hence $S_0=\frac1n\sum_i\mathbb I_{\Omega_{0,i}^c}$, $S_1=\frac1n\sum_i\|\tilde x_i\|\mathbb I_{\Omega_{0,i}^c}$, and $S_2=\frac1n\sum_i\|\tilde x_i\|^2\mathbb I_{\Omega_{0,i}^c}$. The Step~2 truncation-bias event already bounds $S_0$, and the quantity $S_3$ and its bound are given there as well. Since $\|\tilde x\|\le1+\|\xi\|$, \Cref{lem:orlicz-basic} gives $\|\,\|\tilde x\|\,\|_{\psi_1}\le C\sqrt{1+d\sigma_\xi^2}$ and $\|\,\|\tilde x\|^2\|_{\psi_1}\le C(1+d\sigma_\xi^2)$, with fourth moments of the same order. Applying \Cref{lem:trunc-avg} with $\alpha=1$ to $S_1$ and $S_2$ at level $\delta_4/2$ each, then substituting the bounds on $S_0,S_1,S_2,S_3$ into \eqref{eqn:envelope-perp} and \eqref{eqn:envelope-par}, gives the spherical versions of \eqref{eqn:tail-perp} and \eqref{eqn:tail-par}. In these bounds $C_{f^\ast,p}$ is replaced by $C_k$, $C_L$ by $C_{L,k}$, $\vartheta_B$ by $\vartheta_{B,k}$, and $\tau_n^\star$ by
\[
    \tau_n^{\star,\mathrm{sph}}:=\frac{\log(2n)\log(96/\delta_{\mathrm{data}})}{n}.
\]

\textbf{Step 4: Assembly.}
The projected decomposition \eqref{eqn:Mn-decomp} holds with $k\times k$ signal matrices. The spherical remainder $\mathfrak r_n^{\mathrm{sph}}$ specializes \eqref{eqn:rn} with $\rho_n\equiv0$ and $\tau_n^\star$ replaced by $\tau_n^{\star,\mathrm{sph}}$. Enlarging $C_k$ if necessary, set
\begin{equation}\label{eqn:sph-rn}
\begin{split}
    \mathfrak r_n^{\mathrm{sph}}:=C_k\eta_0\sqrt\varepsilon\Big[&
    C_{L,k}\vartheta_{B,k}m(1+\sigma_\xi)
    \big(\pi_\varepsilon+\tau_n^{\star,\mathrm{sph}}\big)\\
    &+C_{L,k}^2m^2\varepsilon^2(1+d\sigma_\xi^2)
    \Big(1+\frac{\log(8/\delta_{\mathrm{data}})}{nd}
    +\pi_\varepsilon+\tau_n^{\star,\mathrm{sph}}\Big)\Big].
\end{split}
\end{equation}
The first line bounds the truncated cross terms, the tail gradient, and the truncation part of $\hat\Lambda_0-\Lambda_{\mathrm{sph}}$. The second line bounds the local quartic gradient and its tail contribution. The bounds of Steps~2--3 therefore give, with the same $C_k$ chosen to dominate their sum,
\[
\begin{split}
    \eta\|D_n\|_F
    &\le C_k\eta_0\vartheta_{B,k}m\sqrt\varepsilon\,\sigma_\xi
       \sqrt{\frac{\log(e/\delta_{\mathrm{data}})}{n}}+\mathfrak r_n^{\mathrm{sph}},\\
    \|E_{\perp,n}\|_F
    &\le\varepsilon+C_k\eta_0\vartheta_{B,k}m\sqrt\varepsilon\,\sigma_\xi
       \sqrt{\frac{d+\log(e/\delta_{\mathrm{data}})}{dn}}+\mathfrak r_n^{\mathrm{sph}} .
\end{split}
\]
The nondegeneracy requirement \eqref{eqn:sample-moment-reg} becomes $\Delta_n^{0,\mathrm{sph}}(\delta_{\mathrm{data}}/4)\le1/(4k)$, which gives $\lambda_{\min}(\hat\Lambda_0)\ge3/(4k)$ and $K_{\Lambda,n}^{\mathrm{sph}}\le5/(4k)$. With $S_n:=B^{(0)}V+4\eta\mathcal JB^{(0)}V\hat\Lambda_0$, the bounds \eqref{eqn:sph-Einit} and \eqref{eqn:sph-EB} give
\[
    \sigma_{\min}(S_n)\ge\frac{\varepsilon^{1/2}}{\|B_d\|_F}\Big(\frac{3\eta_0mc_{Z,k}\delta_B}{16k^2}-\varepsilon^{1/2}C_{Z,k}\sqrt{\log(3e/\delta_B)}\Big)\ge\frac{\kappa_{B,k}}{2}\sqrt{\frac{\varepsilon}{d}},
\]
where the last inequality uses $\varepsilon\le\varepsilon_{\mathrm{cond}}^{\mathrm{sph}}$ and $\|B_d\|_F\le\sqrt{2kd}$.

We verify the three remainder requirements together. For fixed $m,d,\sigma_\xi,B_b$ and confidence parameters, \eqref{eqn:sph-qeps} gives $\pi_\varepsilon/\sqrt\varepsilon\to0$ as $\varepsilon\downarrow0$. The second line of \eqref{eqn:sph-rn}, divided by $\varepsilon$, is of order $\varepsilon^{3/2}$ uniformly in $n\ge2$, since $\tau_n^{\star,\mathrm{sph}}\le\tau_2^{\star,\mathrm{sph}}$. Choose $\varepsilon_{\mathrm{fs}}^{\mathrm{sph}}>0$ so that these two contributions to $\mathfrak r_n^{\mathrm{sph}}/\varepsilon$ are at most $1/4$ together and the term $C\pi_\varepsilon$ in $\Delta_n^{0,\mathrm{sph}}(\delta_{\mathrm{data}}/4)$ is at most $1/(8k)$. For each such fixed $\varepsilon$, choose $n_{\mathrm{fs}}^{\mathrm{sph}}(\varepsilon,\delta_{\mathrm{data}})<\infty$ large enough that the remaining $\tau_n^{\star,\mathrm{sph}}/\sqrt\varepsilon$ contribution to $\mathfrak r_n^{\mathrm{sph}}/\varepsilon$ is at most $1/4$ and $\Delta_n^{\mathrm{sph}}(\delta_{\mathrm{data}}/4)+C\tau_n(\delta_{\mathrm{data}}/8)\le1/(8k)$. Thus $\mathfrak r_n^{\mathrm{sph}}\le\varepsilon/2$ and $\Delta_n^{0,\mathrm{sph}}(\delta_{\mathrm{data}}/4)\le1/(4k)$. Moreover, the definition \eqref{eqn:sph-align-thresholds} and the assumption $\varepsilon\le\varepsilon_{\mathrm{align}}^{\mathrm{sph}}$ imply $\varepsilon\le\varepsilon_{\mathrm{gap}}^{\mathrm{sph}}=\kappa_{B,k}^2/(16d)$ and hence
\[
    \mathfrak r_n^{\mathrm{sph}}\le\frac{\varepsilon}{2}
    \le\frac{\kappa_{B,k}}8\sqrt{\frac{\varepsilon}{d}} .
\]
By \eqref{eqn:sph-cross-perp} and \eqref{eqn:sph-cross-par}, the aligned stochastic term is the first term in the displayed bound on $\eta\|D_n\|_F$. Condition \eqref{eqn:sph-sample-n-cond}, with $C_k$ large enough, bounds it by $(\kappa_{B,k}/8)\sqrt{\varepsilon/d}$. Hence $\eta\|D_n\|_F\le(\kappa_{B,k}/4)\sqrt{\varepsilon/d}$, and Weyl's inequality gives
\[
    \sigma_{\min}(M_n)\ge\frac{\kappa_{B,k}}{4}\sqrt{\frac{\varepsilon}{d}},
\]
so $\hat B^{(1)}$ has full row rank. The row-space identity \eqref{eqn:dsub-direct} gives $d_{\mathrm{sub}}(\hat Q^\top,V)\le\|E_{\perp,n}\|_F/\sigma_{\min}(M_n)$. Substituting the bounds above, $\mathfrak r_n^{\mathrm{sph}}\le\varepsilon/2$, the definition of $\kappa_{B,k}$, and $\vartheta_{B,k}\le C_k\sqrt{\log(e/\delta_B)}$ proves \eqref{eqn:sph-sample-align-rate}.

Finally, $M_n-M_{\mathrm{sph}}=4\eta\mathcal JB^{(0)}V(\hat\Lambda_0-I_k/k)+\eta D_n$ and $\hat E_{\mathrm{sph}}=(M_n-M_{\mathrm{sph}})V^\top+E_{\perp,n}$. For $n\ge n_{\mathrm{fs}}^{\mathrm{sph}}$, \eqref{eqn:sph-lambda-conc} and \eqref{eqn:sph-Lambda-n} give $\Delta_n^{\mathrm{sph}}(\delta_{\mathrm{data}}/4)\le C_k\sqrt{\log(e/\delta_{\mathrm{data}})/n}$. Using \eqref{eqn:sph-B0V} and the constant in \eqref{eqn:sph-rn} chosen to absorb the truncation parts of the three terms together yields
\[
    \|\hat E_{\mathrm{sph}}\|_F
    \le\varepsilon+C_k\eta_0\vartheta_{B,k}m\sqrt\varepsilon\,(1+\sigma_\xi)
       \sqrt{\frac{\log(e/\delta_{\mathrm{data}})}{n}}+\mathfrak r_n^{\mathrm{sph}} .
\]
Now $\mathfrak r_n^{\mathrm{sph}}\le\varepsilon/2$ and $\vartheta_{B,k}\le C_k\sqrt{\log(e/\delta_B)}$ imply \eqref{eqn:sph-Ehat}. The conditional failure probability of the concentration events is at most $\delta_{\mathrm{data}}$ for every initialization in $\mathcal E_0$, so the tower property gives the stated probability.
\end{proof}

As in the curved-manifold analysis, after fixing the model and confidence parameters, we choose a sufficiently large even width $m$ and a bias range $B_b>0$, followed by $\varepsilon\le\min\{\varepsilon_{\mathrm{align}}^{\mathrm{sph}},\varepsilon_{\mathrm{fs}}^{\mathrm{sph}}\}$. The sample size $n$ is then chosen to satisfy \eqref{eqn:sph-sample-n-cond} and $n\ge n_{\mathrm{fs}}^{\mathrm{sph}}(\varepsilon,\delta_{\mathrm{data}})$.

For the confidence level $\delta_1$ in \Cref{thm:sphere}, take $\delta_{\mathrm{init}}=\delta_B=\delta_{\mathrm{data}}=\delta_1/3$
in \Cref{lem:sph-pop-align,lem:sph-sample-align}. Then \eqref{eqn:sph-width-cond} requires $d\ge\max\{k,8\log(9/\delta_1)\}$, the failure probability in \Cref{lem:sph-sample-align} is at most $\delta_1$, and \eqref{eqn:sph-sample-align-rate} has the rate $\sqrt{\varepsilon d}/m+\sigma_\xi\sqrt{d/n}$ with constants depending on $(k,\delta_1,\eta_0)$.

\subsection{Representation Gap}\label{sec:sphere-representation-gap}

\begin{lemma}[Representation gap for the spherical code]\label{lem:sphere-representation-gap}
    Let $QQ^\top=I_k$ and $\rho:=d_{\mathrm{sub}}(Q^\top,V)<1$. Then
    \[
        0\le\mathcal R_Q-\mathcal R^\ast\le\Big(\frac1k+\frac{1}{\sigma_\xi^2}\Big)\rho^2 .
    \]
\end{lemma}

\begin{proof}
Write $H:=QV\in\mathbb R^{k\times k}$ and $c:=\sigma_{\min}(H)$. The singular values of $H$ are the cosines of the principal angles between the row space of $Q$ and the column space of $V$, so $\rho^2=\operatorname{tr}(I_k-H^\top H)$ and $1-c^2\le\rho^2<1$. Since $x=Vz$ and $\mathbb E[zz^\top]=I_k/k$, the projection leakage is
\[
    \mathbb E\|(I_d-P_Q)x\|^2=\operatorname{tr}\Big((I_k-H^\top H)\frac{I_k}{k}\Big)=\frac{\rho^2}{k}.
\]
The comparison of noisy observations in the proof of \Cref{lem:manifold-representation-gap} uses the latent dimension only through the invertibility of $H$, and applies verbatim in dimension $k$. It gives $\operatorname{mmse}(Y\mid U)\le\operatorname{mmse}(z\mid cz+\sigma_\xi g)$ with $g\sim\mathcal N(0,I_k)$. Since $\mathbb E\|z\|^4=1$, \Cref{lem:gaussian-mmse-sensitivity} gives $0\le-m_z'(t)\le1$, and integrating from $c^2/\sigma_\xi^2$ to $1/\sigma_\xi^2$ yields $\operatorname{mmse}(Y\mid U)-\mathcal R^\ast\le(1-c^2)/\sigma_\xi^2\le\rho^2/\sigma_\xi^2$. Adding the leakage proves the upper bound. The lower bound holds because predictors of the form $Q^\top a(Q\tilde x)$ form a subclass of all measurable functions of $\tilde x$.
\end{proof}

\subsection{Regularity and Tails of the Spherical Latent Pair}\label{sec:sphere-latent-pair}

Fix $Q$ with $QQ^\top=I_k$. The codes $Y,U$ and their regression target $r_Q$ are defined in \Cref{sec:app-outline}. Here $Y=QVz$ and $U=Y+Q\xi$, where $\|QV\|\le1$ and $Q\xi\sim\mathcal N(0,\sigma_\xi^2I_k)$ is independent of $z$.
The clean code $Y$ lies in the unit ball. This replaces the polynomial growth controls of \Cref{lem:manifold-tail,lem:bayes-map-derivatives} by uniform ones.

\begin{lemma}[Uniform regularity of the spherical latent Bayes map]\label{lem:sphere-bayes-map}
    Let $QQ^\top=I_k$. Then $r_Q$ belongs to $C^\infty(\mathbb R^k;\mathbb R^k)$, $\|r_Q(u)\|\le1$ for every $u$, and for every multi-index $\alpha$ with $|\alpha|=\ell\ge1$ and every $j\in\{1,\dots,k\}$,
    \begin{equation}\label{eqn:sphere-bayes-derivative}
        \sup_{u\in\mathbb R^k}\big|\partial^\alpha r_{Q,j}(u)\big|\le\varpi_{\ell+1}\,\sigma_\xi^{-2\ell},
    \end{equation}
    where $\varpi_n$ is defined in \Cref{lem:bayes-map-derivatives}. The bound does not depend on $Q$ or $d$.
\end{lemma}

\begin{proof}
Define the finite measure $\mathsf H(dx):=e^{-\|x\|^2/(2\sigma_\xi^2)}\mathsf P_Y(dx)$, and let $\Psi(\lambda):=\log\int e^{\langle\lambda,x\rangle}\mathsf H(dx)$ and $\mathsf P_\lambda(dx):=e^{\langle\lambda,x\rangle-\Psi(\lambda)}\mathsf H(dx)$ for $\lambda\in\mathbb R^k$. Since $\mathsf P_Y$ is supported in the unit ball, every monomial in the coordinates of $x$ multiplied by $e^{\langle\lambda,x\rangle}$ is bounded by $e^{\|\lambda\|}$ on its support, so dominated differentiation applies to every order and $\Psi\in C^\infty(\mathbb R^k)$. Steps~1 and~2 in the proof of \Cref{lem:bayes-map-derivatives} do not use the dimension. They show that the conditional law of $Y$ given $U=u$ is $\mathsf P_{u/\sigma_\xi^2}$ and that
\[
    \partial^\alpha r_{Q,j}(u)=\sigma_\xi^{-2|\alpha|}\kappa_{\alpha+e_j}\big(\mathsf P_{u/\sigma_\xi^2}\big).
\]
The posterior distribution $\mathsf P_{u/\sigma_\xi^2}$ is supported in the unit ball. For $n=\ell+1$, every block moment in \eqref{eqn:moment-cumulant} has absolute value at most one, so the cumulant has absolute value at most $\sum_{\mathcal P}(|\mathcal P|-1)!=\varpi_n$. This proves \eqref{eqn:sphere-bayes-derivative}. Finally, $\|r_Q(u)\|\le\mathbb E[\|Y\|\mid U=u]\le1$.
\end{proof}

Compared with \Cref{lem:bayes-map-derivatives}, the posterior moments here are bounded without the normalizing-constant argument of its Steps~4--5, and the growth factor $\Upsilon(u)$ does not appear.

\begin{lemma}[Weighted tail of the spherical latent pair]\label{lem:sphere-tail}
    Let $QQ^\top=I_k$ and
    \[
        C_{0,k}:=\big(32+8k(k+2)\sigma_\xi^4\big)^{1/2}.
    \]
    For every $s\ge1+\sigma_\xi\sqrt k$,
    \[
        \mathbb E\big[(1+\|Y\|^2+\|U\|^2)\,\mathbb I_{\{\|Y\|>s\ \mathrm{or}\ \|U\|>s\}}\big]\le C_{0,k}\exp\!\left(-\frac{(s-1-\sigma_\xi\sqrt k)^2}{4\sigma_\xi^2}\right).
    \]
    If $\sigma_\xi\le1$, then $C_{0,k}\le(32+8k(k+2))^{1/2}$ depends only on $k$.
\end{lemma}

\begin{proof}
Since $\|Y\|\le1<s$, the event on the left equals $\{\|U\|>s\}\subseteq\{\|Q\xi\|>s-1\}$. The map $g\mapsto\|g\|$ is $1$-Lipschitz and $\mathbb E\|Q\xi\|\le\sigma_\xi\sqrt k$, so Gaussian concentration gives $\mathbb P(\|Q\xi\|>s-1)\le\exp\{-(s-1-\sigma_\xi\sqrt k)^2/(2\sigma_\xi^2)\}$ for $s-1\ge\sigma_\xi\sqrt k$. Moreover, $\|U\|^2\le2+2\|Q\xi\|^2$, so $1+\|Y\|^2+\|U\|^2\le4+2\|Q\xi\|^2$, and $\mathbb E\|Q\xi\|^4=k(k+2)\sigma_\xi^4$ gives $\mathbb E(4+2\|Q\xi\|^2)^2\le32+8k(k+2)\sigma_\xi^4$. The Cauchy--Schwarz inequality completes the proof.
\end{proof}

\subsection{Random-Feature Approximation for the Learned Code}\label{sec:sphere-rf-approx}

We now bound the approximation term $\mathcal A_m(Q,W,b;B_A)$ for the spherical learned code. The argument is the localized Fourier--ReLU construction of \Cref{prop:manifold-Am-direct}, carried out in dimension $k$ with the inputs of \Cref{lem:sphere-bayes-map,lem:sphere-tail}. It approximates $r_Q$ directly and does not pass through the exactly aligned map $f_k^\ast$. The Phase~2 features are $\phi(u)=\sigma(Wu+b)$ with i.i.d.\ rows $w_i\sim\mathcal N(0,I_k/k)$ and i.i.d.\ $b_i\sim\operatorname{Unif}([-B_b,B_b])$, independent of $Q$, and $\mu_Q$ denotes the law of $U=Q\tilde x$.
For their operator-norm envelope, define
\[
    \omega_{m,k}(\delta):=1+\sqrt{\frac{m}{k}}+\sqrt{\frac{2\log(1/\delta)}{k}},
    \qquad 0<\delta<1.
\]

We use the following $k$-dimensional versions of the facts (E1)--(E5) in \Cref{sec:app-tools}. (E1) is unchanged. For (E2), if $g\in C_c^\infty(\mathbb R^k)$ and $\hat g(\xi):=\int g(u)e^{-i\langle\xi,u\rangle}du$, then $\hat g$ decays faster than any polynomial, $g(u)=(2\pi)^{-k}\int\hat g(\xi)e^{i\langle\xi,u\rangle}d\xi$, $\widehat{\partial_jg}(\xi)=i\xi_j\hat g(\xi)$, and $\int|\hat g|^2d\xi=(2\pi)^k\int|g|^2du$. The one-dimensional Plancherel identity is unchanged. For (E3), if $w\sim\mathcal N(0,I_k/k)$, then $\rho_w:=\|w\|$ and $\theta_w:=w/\|w\|$ are independent, $\theta_w$ has density $1/|\mathbb S^{k-1}|$ with respect to the surface measure $d\theta$ on $\mathbb S^{k-1}$, and $k\rho_w^2\sim\chi^2_k$. For (E4), an $m\times k$ standard Gaussian matrix $G$ satisfies $\mathbb P(\|G\|\ge\sqrt m+\sqrt k+t)\le e^{-t^2/2}$. We also use $\int_{\mathbb S^{k-1}}\theta\,d\theta=0$ and $\int_{\mathbb S^{k-1}}\theta\theta^\top d\theta=(|\mathbb S^{k-1}|/k)I_k$. The proof of \Cref{lem:cutoff} uses only the chain rule and $|\partial^\gamma\|u\||\le c_\gamma\|u\|^{1-|\gamma|}$, so it holds in $\mathbb R^k$ for derivatives of order at most $s_k$. We write $c_{\chi,k}\ge1$ for the resulting constant.

Define the dimension-dependent constants
\[
\begin{aligned}
    \mathcal I_k&:=\int_{\mathbb R^k}(1+\|\xi\|^2)^{1-s_k}d\xi=|\mathbb S^{k-1}|\int_0^\infty\rho^{k-1}(1+\rho^2)^{1-s_k}d\rho, \\
    \kappa_k&:=(2\pi)^{-k/2}(2\mathcal I_k)^{1/2},
    \qquad
    \upsilon_k:=(2\pi)^{1-k}+\frac{\kappa_k^2(32/9+2k)}{|\mathbb S^{k-1}|}, \\
    m_{I,k}&:=\mathbb P\big(k/4\le\chi^2_k\le4k\big),
    \qquad
    C_k^\star:=\frac{16\,\upsilon_k(1+k)^{s_k}2^k|\mathbb S^{k-1}|^2\big(2^{s_k}c_{\chi,k}\varpi_{s_k+1}\big)^2}{m_{I,k}} .
\end{aligned}
\]
The integral $\mathcal I_k$ is finite because $2s_k-2>k$. For $k=2$, $s_2=3$, $\kappa_2=(2\pi)^{-1/2}$, and $\upsilon_2\le1/2$, which are the constants of the proof of \Cref{prop:manifold-Am-direct}.

\begin{proposition}[Random-feature approximation of the spherical latent Bayes map]\label{prop:sphere-Am}
    Fix any $Q$ with $QQ^\top=I_k$, and draw the Phase~2 features $(W,b)$ independently of $Q$. Let $R\ge1+\sigma_\xi\sqrt k$, $B_b\ge4R$, and $\delta_{\mathrm{rf}}\in(0,1)$, and define
    \[
        K_R^2:=C_k^\star B_bR^k\Lambda_k^2.
    \]
    If $B_A^2\ge3K_R^2/(\delta_{\mathrm{rf}}m)$, then with probability at least $1-\delta_{\mathrm{rf}}$ over $(W,b)$,
    \begin{equation}\label{eqn:sphere-Am-bound}
    \begin{split}
        \mathcal A_m(Q,W,b;B_A)
        &\le\frac{3(2R+B_b)^2K_R^2}{\delta_{\mathrm{rf}}\,m} \\
        &\quad+2C_{0,k}\exp\!\left(-\frac{(R-1-\sigma_\xi\sqrt k)^2}{4\sigma_\xi^2}\right)\left[1+\frac{6K_R^2}{\delta_{\mathrm{rf}}}\Big(\frac{\omega_{m,k}(\delta_{\mathrm{rf}}/3)^2}{m}+B_b^2\Big)\right].
    \end{split}
    \end{equation}
    The right-hand side depends neither on $d$ nor on $Q$.
\end{proposition}
The bound applies conditionally to the trained encoder by setting $Q=\hat Q$ after Phase~1.

\begin{corollary}[Rate in the width for the spherical code]\label{cor:sphere-Am-rate}
    In the setting of \Cref{prop:sphere-Am}, let
    \[
        R_m:=1+\sigma_\xi\sqrt k+2\sigma_\xi\sqrt{\log m},
        \qquad
        B_b=4R_m,
    \]
    and suppose $m\ge\log(3/\delta_{\mathrm{rf}})$ and $B_A^2\ge3K_{R_m}^2/(\delta_{\mathrm{rf}}m)$. Then, with probability at least $1-\delta_{\mathrm{rf}}$,
    \begin{equation}\label{eqn:sphere-Am-rate}
        \mathcal A_m(Q,W,b;B_A)\le\frac{1634\max\{1,C_k^\star\}\,C_{0,k}\,\Lambda_k^2\,R_m^{\,k+3}}{\delta_{\mathrm{rf}}\,m}.
    \end{equation}
    In particular, for $0<\sigma_\xi\le1$ and fixed $k$, $\mathcal A_m=\mathcal O\big(\sigma_\xi^{-4s_k}(1+\sigma_\xi^2\log m)^{(k+3)/2}/(\delta_{\mathrm{rf}}m)\big)$.
\end{corollary}

\begin{proof}[Proof of \Cref{prop:sphere-Am}]
Fix an output coordinate $j\in\{1,\dots,k\}$. We follow the steps of the proof of \Cref{prop:manifold-Am-direct}.

\paragraph{Step 1: Localization.}
Let $g:=\chi_R\,r_{Q,j}$. Then $g\in C_c^\infty(\mathbb R^k)$, $g=0$ outside $B_{2R}$, and $g=r_{Q,j}$ on $B_R$. By \Cref{lem:sphere-bayes-map}, $\sup_u|\partial^\gamma r_{Q,j}(u)|\le\varpi_{|\gamma|+1}\sigma_\xi^{-2|\gamma|}\le\varpi_{s_k+1}\Lambda_k$ for $1\le|\gamma|\le s_k$, and $|r_{Q,j}|\le1\le\varpi_{s_k+1}\Lambda_k$, since $\varpi_n$ is nondecreasing in $n$. The Leibniz rule and $\sum_{\gamma\le\beta}\binom\beta\gamma=2^{|\beta|}$ give
\[
    D:=\max_{|\beta|\le s_k}\sup_{u\in\mathbb R^k}|\partial^\beta g(u)|\le2^{s_k}c_{\chi,k}\varpi_{s_k+1}\Lambda_k .
\]
Unlike the manifold case, $D$ does not grow with $R$.

\paragraph{Step 2: A Sobolev-type size of $g$.}
Define
\[
    \mathcal N(g)^2:=\sum_{\ell=0}^{s_k}\binom{s_k}{\ell}\sum_{|\beta|=\ell}\frac{\ell!}{\beta!}\,\|\partial^\beta g\|_{L^2}^2 .
\]
Since $(1+\|\xi\|^2)^{s_k}=\sum_{\ell}\binom{s_k}{\ell}\sum_{|\beta|=\ell}\frac{\ell!}{\beta!}\xi^{2\beta}$ and (E2) gives $\int\xi^{2\beta}|\hat g|^2d\xi=(2\pi)^k\|\partial^\beta g\|_{L^2}^2$,
\[
    \int_{\mathbb R^k}(1+\|\xi\|^2)^{s_k}|\hat g(\xi)|^2d\xi=(2\pi)^k\,\mathcal N(g)^2 .
\]
Each $\|\partial^\beta g\|_{L^2}^2$ is at most $D^2$ times the volume $(2R)^k|\mathbb S^{k-1}|/k$ of $B_{2R}$, and $\sum_{|\beta|=\ell}\ell!/\beta!=k^\ell$. Therefore
\[
    \mathcal N(g)^2\le(1+k)^{s_k}\,\frac{2^k|\mathbb S^{k-1}|}{k}\,R^k\,D^2 .
\]

\paragraph{Step 3: An integral representation by ReLU ridge functions.}
Write $\xi=\rho\theta$ with $\rho=\|\xi\|>0$ and $\theta\in\mathbb S^{k-1}$, so that $d\xi=\rho^{k-1}d\rho\,d\theta$. For $u\in B_R$, (E1) applied to $h(s)=e^{i\rho s}$ at $s=\langle\theta,u\rangle$ gives the identity of Step~3 in the proof of \Cref{prop:manifold-Am-direct}. Multiplying by $(2\pi)^{-k}\hat g(\xi)$, integrating over $\xi$, using Fubini's theorem as there, and taking real parts, we obtain for every $u\in B_R$
\begin{equation}\label{eqn:sph-relu-taylor}
    g(u)=a_0+\langle a_1,u\rangle+\int_{\mathbb S^{k-1}}\int_{-R}^R\nu(\theta,t)\,\sigma(\langle\theta,u\rangle-t)\,dt\,d\theta,
\end{equation}
where
\[
    \nu(\theta,t):=-\frac{1}{(2\pi)^k}\,\mathrm{Re}\int_0^\infty\rho^{k+1}\hat g(\rho\theta)e^{i\rho t}\,d\rho,
\]
\[
\begin{aligned}
    a_0&:=\frac{1}{(2\pi)^k}\,\mathrm{Re}\int_{\mathbb R^k}\hat g(\xi)e^{-i\rho R}(1+i\rho R)\,d\xi, \\
    a_1&:=\frac{1}{(2\pi)^k}\,\mathrm{Re}\int_{\mathbb R^k}\hat g(\xi)\,i\rho e^{-i\rho R}\theta\,d\xi .
\end{aligned}
\]
For fixed $\theta$, we apply the one-dimensional Plancherel identity to the function $\rho\mapsto\rho^{k+1}\hat g(\rho\theta)\mathbb I_{\{\rho>0\}}$. This gives
\[
    \int_{-R}^R\nu(\theta,t)^2dt\le(2\pi)^{1-2k}\int_0^\infty\rho^{2k+2}|\hat g(\rho\theta)|^2d\rho .
\]
Integrating over $\theta$, using $\rho^{2k+2}d\rho\,d\theta=\|\xi\|^{k+3}d\xi$ and $\|\xi\|^{k+3}\le(1+\|\xi\|^2)^{s_k}$,
\begin{equation}\label{eqn:sph-nu-L2}
    \|\nu\|_{L^2(\mathbb S^{k-1}\times[-R,R])}^2\le(2\pi)^{1-2k}\int\|\xi\|^{k+3}|\hat g(\xi)|^2d\xi\le(2\pi)^{1-k}\mathcal N(g)^2 .
\end{equation}
For the affine coefficients, $|1+i\rho R|\le(1+R)(1+\rho)$, and the Cauchy--Schwarz inequality with the weight $(1+\|\xi\|^2)^{s_k}$, together with $(1+\rho)^2\le2(1+\rho^2)$, gives
\[
    \int(1+\|\xi\|)|\hat g(\xi)|\,d\xi\le(2\mathcal I_k)^{1/2}(2\pi)^{k/2}\mathcal N(g).
\]
Therefore
\begin{equation}\label{eqn:sph-affine-coef}
    |a_0|\le\kappa_k(1+R)\,\mathcal N(g),
    \qquad
    \|a_1\|\le\kappa_k\,\mathcal N(g).
\end{equation}

\paragraph{Step 4: Absorbing the affine part.}
For $|s|\le R$ and $t\in[-2R,-R]$, $\int_{-2R}^{-R}\sigma(s-t)\,dt=Rs+3R^2/2$. Define
\[
    \nu_0:=\frac{2a_0}{3R^2|\mathbb S^{k-1}|},
    \qquad
    \nu_1(\theta):=\frac{k\langle a_1,\theta\rangle}{R\,|\mathbb S^{k-1}|}.
\]
Using $\int_{\mathbb S^{k-1}}\theta\,d\theta=0$ and $\int_{\mathbb S^{k-1}}\theta\theta^\top d\theta=(|\mathbb S^{k-1}|/k)I_k$, for every $u\in B_R$,
\[
\begin{split}
    \int_{\mathbb S^{k-1}}\int_{-2R}^{-R}\big(\nu_0+\nu_1(\theta)\big)\sigma(\langle\theta,u\rangle-t)\,dt\,d\theta
    &=\nu_0\frac{3R^2}{2}|\mathbb S^{k-1}|+\frac{k}{|\mathbb S^{k-1}|}\int_{\mathbb S^{k-1}}\langle a_1,\theta\rangle\langle\theta,u\rangle\,d\theta \\
    &=a_0+\langle a_1,u\rangle .
\end{split}
\]
Let $\nu_{\mathrm{tot}}(\theta,t):=\nu(\theta,t)\mathbb I_{[-R,R]}(t)+(\nu_0+\nu_1(\theta))\mathbb I_{[-2R,-R)}(t)$. By \eqref{eqn:sph-relu-taylor},
\[
    g(u)=\int_{\mathbb S^{k-1}}\int_{-2R}^{R}\nu_{\mathrm{tot}}(\theta,t)\,\sigma(\langle\theta,u\rangle-t)\,dt\,d\theta,
    \qquad u\in B_R .
\]
Direct computation gives $\|\nu_0\|_{L^2}^2=4a_0^2/(9R^3|\mathbb S^{k-1}|)$ and $\|\nu_1\|_{L^2}^2=k\|a_1\|^2/(R|\mathbb S^{k-1}|)$. The two pieces of $\nu_{\mathrm{tot}}$ have disjoint supports in $t$. Using \eqref{eqn:sph-nu-L2}, \eqref{eqn:sph-affine-coef}, $(1+R)^2\le4R^2$, and $R\ge1$,
\[
    \|\nu_{\mathrm{tot}}\|_{L^2}^2\le\|\nu\|^2+2\|\nu_0\|^2+2\|\nu_1\|^2\le\upsilon_k\,\mathcal N(g)^2 .
\]

\paragraph{Step 5: From directions and offsets to random neurons.}
With $\rho_w:=\|w\|$, $\theta_w:=w/\|w\|$, and $t_{w,b}:=-b/\rho_w$, positive homogeneity gives $\sigma(\langle w,u\rangle+b)=\rho_w\sigma(\langle\theta_w,u\rangle-t_{w,b})$. By (E3), conditionally on $\rho_w=\rho$, the pair $(\theta_w,t_{w,b})$ has density $\rho/(2B_b|\mathbb S^{k-1}|)$ on $\mathbb S^{k-1}\times[-B_b/\rho,B_b/\rho]$. Let $I:=[1/2,2]$, so that $\mathbb P(\rho_w\in I)=m_{I,k}$, and define
\[
    a_j(w,b):=\mathbb I_{\{\rho_w\in I\}}\,\frac{2B_b|\mathbb S^{k-1}|}{\rho_w^2\,m_{I,k}}\,\nu_{\mathrm{tot}}(\theta_w,t_{w,b}).
\]
For $\rho_w\in I$, $B_b/\rho_w\ge2R$, so the conditional law of $t_{w,b}$ covers $[-2R,R]$. The computation of Step~5 in the proof of \Cref{prop:manifold-Am-direct} gives $\mathbb E[a_j(w,b)\sigma(\langle w,u\rangle+b)]=r_{Q,j}(u)$ for $u\in B_R$ and
\[
    \mathbb E[a_j(w,b)^2]=\frac{2B_b|\mathbb S^{k-1}|}{m_{I,k}^2}\,\mathbb E\big[\rho_w^{-3}\mathbb I_{\{\rho_w\in I\}}\big]\,\|\nu_{\mathrm{tot}}\|_{L^2}^2\le\frac{16B_b|\mathbb S^{k-1}|}{m_{I,k}}\,\upsilon_k\,\mathcal N(g)^2 .
\]
Combining with Steps~1--2 and summing over the $k$ coordinates,
\[
    K^2:=\sum_{j=1}^k\mathbb E[a_j(w,b)^2]\le\frac{16\,\upsilon_k(1+k)^{s_k}2^k|\mathbb S^{k-1}|^2}{m_{I,k}}\,B_bR^kD^2\le K_R^2 .
\]

\paragraph{Step 6: The Monte Carlo average on $B_R$.}
Define $\hat A\in\mathbb R^{m\times k}$ by $\hat A_{ij}:=a_j(w_i,b_i)/m$. On $\{\rho_w\in I\}$ and for $u\in B_R$, $|\langle w,u\rangle+b|\le2R+B_b$. The argument of Step~6 in the proof of \Cref{prop:manifold-Am-direct} gives
\[
    \mathbb E_{W,b}\int_{B_R}\|r_Q(u)-\hat A^\top\phi(u)\|^2\mu_Q(du)\le\frac{(2R+B_b)^2K_R^2}{m},
    \qquad
    \mathbb E_{W,b}\|\hat A\|_F^2\le\frac{K_R^2}{m},
\]
and Markov's inequality gives, outside two events of probability at most $\delta_{\mathrm{rf}}/3$ each, the bound $3/\delta_{\mathrm{rf}}$ times these expectations. In particular $\|\hat A\|_F^2\le3K_R^2/(\delta_{\mathrm{rf}}m)\le B_A^2$.

\paragraph{Step 7: Outside $B_R$.}
Since $W=G/\sqrt k$, (E4) with $t=\sqrt{2\log(3/\delta_{\mathrm{rf}})}$ gives $\|W\|\le\omega_{m,k}(\delta_{\mathrm{rf}}/3)$ with probability at least $1-\delta_{\mathrm{rf}}/3$. On this event, $\|\phi(u)\|^2\le2(\omega_{m,k}(\delta_{\mathrm{rf}}/3)^2+mB_b^2)(1+\|u\|^2)$. The conditional Jensen inequality and \Cref{lem:sphere-tail} give
\[
    \int_{\|u\|>R}\|r_Q(u)\|^2\mu_Q(du)\le\mathbb E\big[\|Y\|^2\mathbb I_{\{\|U\|>R\}}\big]\le C_{0,k}e^{-(R-1-\sigma_\xi\sqrt k)^2/(4\sigma_\xi^2)},
\]
and, in the same way,
\[
    \int_{\|u\|>R}\|\hat A^\top\phi(u)\|^2\mu_Q(du)\le2\|\hat A\|_F^2(\omega_{m,k}(\delta_{\mathrm{rf}}/3)^2+mB_b^2)\,C_{0,k}e^{-(R-1-\sigma_\xi\sqrt k)^2/(4\sigma_\xi^2)} .
\]
Using $\|a-b\|^2\le2\|a\|^2+2\|b\|^2$ and $\|\hat A\|_F^2\le3K_R^2/(\delta_{\mathrm{rf}}m)$, the contribution of $\{\|u\|>R\}$ is at most the second term of \eqref{eqn:sphere-Am-bound}.

\emph{Conclusion.}
Outside the three exceptional events of Steps~6--7, whose total probability is at most $\delta_{\mathrm{rf}}$, $\hat A$ is feasible in the definition of $\mathcal A_m$. Adding the contributions of $B_R$ and its complement proves \eqref{eqn:sphere-Am-bound}. The proof uses $Q$ only through $H=QV$ with $\|H\|\le1$ and through $Q\xi\sim\mathcal N(0,\sigma_\xi^2I_k)$, so the bound is uniform over row-orthonormal $Q$ and over $d$.
\end{proof}

\begin{proof}[Proof of \Cref{cor:sphere-Am-rate}]
Write $R=R_m$. Then $R\ge1+\sigma_\xi\sqrt k$, $(R-1-\sigma_\xi\sqrt k)^2/(4\sigma_\xi^2)=\log m$, $(2R+B_b)^2=36R^2$, and $K_R^2=4C_k^\star R^{k+1}\Lambda_k^2$. The first term of \eqref{eqn:sphere-Am-bound} equals $432\,C_k^\star R^{k+3}\Lambda_k^2/(\delta_{\mathrm{rf}}m)$. The condition $m\ge\log(3/\delta_{\mathrm{rf}})$ and $k\ge2$ give $\omega_{m,k}(\delta_{\mathrm{rf}}/3)\le3\sqrt m$, so $\omega_{m,k}(\delta_{\mathrm{rf}}/3)^2/m+B_b^2\le9+16R^2\le25R^2$. The second term is therefore at most
\[
    \frac{2C_{0,k}}{m}\Big(1+\frac{600\,C_k^\star R^{k+3}\Lambda_k^2}{\delta_{\mathrm{rf}}}\Big).
\]
Adding the two terms and using $C_{0,k}\ge1$, $R\ge1$, $\Lambda_k\ge1$, and $\delta_{\mathrm{rf}}<1$ proves \eqref{eqn:sphere-Am-rate}. For $\sigma_\xi\le1$, $\Lambda_k=\sigma_\xi^{-2s_k}$, $C_{0,k}$ depends only on $k$, and $R_m\le(1+\sqrt k)(1+2\sigma_\xi\sqrt{\log m})$.
\end{proof}

\subsection{Phase 2: Finite-Sample Random-Feature Regression}\label{sec:sphere-rf-regression}

Conditional on $Q$, Phase~2 is the $k$-dimensional latent regression problem of \eqref{eqn:manifold-rf-objective} with $(Y,U)=(Qx,Q\tilde x)$ and $\mathbb B_A=\{A\in\mathbb R^{m\times k}\mid\|A\|_F\le B_A\}$. For $\delta\in(0,1/2)$, define
\[
    s_n^{\mathrm{sph}}:=1+\sigma_\xi\sqrt k+2\sigma_\xi\sqrt{\log\frac{6C_{0,k}n}{\delta}},
\]
and
\[
    K_n:=\omega_{m,k}(\delta/6)\,s_n^{\mathrm{sph}}+\sqrt mB_b,
    \qquad
    M_n:=1+B_AK_n,
    \qquad
    G_n:=2K_nM_n+\lambda B_A .
\]

\begin{proposition}[Finite-sample random-feature regression for the spherical code]\label{prop:sphere-rf-regression}
    Condition on any Phase~1 outcome with $QQ^\top=I_k$. Suppose the Phase~2 sample of size $n\ge2$ is independent of $(Q,W,b)$, the features are fresh and independent of $Q$, $\lambda>0$, and $T\ge2$. Then with conditional probability at least $1-\delta$,
    \begin{equation}\label{eqn:sphere-rf-oracle}
    \begin{split}
        \mathbb E\|r_Q(U)-A_T^\top\phi(U)\|^2
        \le{}&\mathcal A_m(Q,W,b;B_A)+CM_n^2\frac{km\log(17n)+\log(6/\delta)}{n} \\
        &+C\lambda B_A^2+C\frac{G_n^2\log(eT)\log(6/\delta)}{\lambda T},
    \end{split}
    \end{equation}
    where $C>0$ is universal.
\end{proposition}

\begin{proof}
The proof of \Cref{prop:manifold-rf-regression} uses the latent dimension and the data law only at four places, and we record the changes. First, $W=G/\sqrt k$ for an $m\times k$ standard Gaussian matrix $G$, so (E4) with $t=\sqrt{2\log(6/\delta)}$ gives $\mathbb P(\|W\|>\omega_{m,k}(\delta/6))\le\delta/6$. Second, the Frobenius net of $\mathbb B_A\subset\mathbb R^{m\times k}$ has cardinality at most $(17n)^{km}$, which replaces $m\log(17n)$ by $km\log(17n)$ in \eqref{eqn:rf-proof-relative}. Third, since $\|Y\|\le1$, the truncated responses satisfy $\|Y^{(n)}\|\le1$, so the bounded-loss envelope is $M_n=1+B_AK_n$. Fourth, the weighted-tail condition is used only at $s=s_n^{\mathrm{sph}}$, where \Cref{lem:sphere-tail} gives
\[
    \mathbb E\big[(1+\|Y\|^2+\|U\|^2)\mathbb I_{\{\|U\|>s_n^{\mathrm{sph}}\}}\big]\le C_{0,k}\exp\Big(-\log\frac{6C_{0,k}n}{\delta}\Big)=\frac{\delta}{6n}.
\]
Since the weight is at least one, this also gives $n\mathbb P(\|U\|>s_n^{\mathrm{sph}})\le\delta/6$. Thus the bounded-surrogate and relative-deviation steps of \Cref{prop:manifold-rf-regression} apply with a net in $\mathbb R^{m\times k}$. The same weighted-tail bound controls the population risk outside the truncation event, while the sample-truncation event has failure probability at most $\delta/6$. On that event, the original empirical objective has stochastic gradients bounded by $G_n$, and its ridge term is $\lambda$-strongly convex. The last-iterate argument of Step~4 therefore applies with its original $\delta/3$ budget. Together with the feature-envelope and relative-deviation budgets $\delta/6$ and $\delta/3$, these events have total failure probability at most $\delta$ and yield
\[
\begin{split}
        R(A_T)\le{}&\inf_{A\in\mathbb B_A}R(A)+CM_n^2\frac{km\log(17n)+\log(6/\delta)}{n} \\
    &+C\lambda B_A^2+C\frac{G_n^2\log(eT)\log(6/\delta)}{\lambda T},
\end{split}
\]
with $R(A):=\mathbb E\|Y-A^\top\phi(U)\|^2$. Conditional-expectation orthogonality gives $R(A)=\mathbb E\|Y-r_Q(U)\|^2+\mathbb E\|r_Q(U)-A^\top\phi(U)\|^2$, and subtracting the common first term proves \eqref{eqn:sphere-rf-oracle}.
\end{proof}

\subsection{Proof of Theorem~\ref{thm:sphere}}\label{sec:proof-sphere}

\Cref{thm:sphere} is the following result with the constants suppressed.

\begin{theorem}[Explicit form of \Cref{thm:sphere}]\label{thm:sphere-full}
    Fix $\delta_1\in(0,1/2)$ and set $\delta_{\mathrm{init}}=\delta_B=\delta_{\mathrm{data}}=\delta_1/3$. 
    Let $m$ be even and use the bias range $B_b$ specified in \eqref{eqn:sphere-phase2-choice} in both phases.
    Assume the conditions of \Cref{lem:sph-sample-align} with sample size $n_1$, form $\hat Q$ according to \eqref{eqn:manifold-row-orth}, let $r_1$ denote the right-hand side of \eqref{eqn:sph-sample-align-rate}, and suppose $r_1<1$ and $0<\sigma_\xi\le1$. Fix $\delta_2\in(0,1/2)$ and let
    \[
        L:=1+\sigma_\xi\sqrt k+2\sigma_\xi\sqrt{\log\frac{12C_{0,k}n_2m}{\delta_2}},
        \qquad
        \tau_T:=\sqrt{\frac{\log(eT)\log(12/\delta_2)}{T}} .
    \]
    Run Phase~2 with $n_2\ge2$, $m\ge\log(12/\delta_2)$, $T$ large enough that $\tau_T\le1$, and
    \begin{equation}\label{eqn:sphere-phase2-choice}
        B_b=4R_m,
        \qquad
        B_A^2=\frac{6K_{R_m}^2}{\delta_2 m},
        \qquad
        \lambda=mL^2\tau_T,
    \end{equation}
    where $R_m$ and $K_R$ are as in \Cref{prop:sphere-Am,cor:sphere-Am-rate}. Then there is a constant $C_k$, depending only on $k$ and on the cutoff $\chi$, such that, with probability at least $1-\delta_1-\delta_2$,
    \begin{equation}\label{eqn:sphere-rate-full}
    \begin{split}
        \mathbb E\|x-h_T(\tilde x)\|^2-\mathcal R^\ast
        \le{}&\Big(\frac1k+\frac{1}{\sigma_\xi^2}\Big)r_1^2 \\
        &+\frac{C_k\,L^{k+3}}{\delta_2\,\sigma_\xi^{4s_k}}\left[\frac1m+\frac{m\log(17n_2)+\log(12/\delta_2)}{n_2}+\tau_T\right].
    \end{split}
    \end{equation}
\end{theorem}

\begin{proof}
Let $\mathcal E_1$ be the Phase~1 success event of \Cref{lem:sph-sample-align}. With the stated confidence allocation, $\mathbb P(\mathcal E_1^c)\le\delta_1$. On $\mathcal E_1$, $\hat Q$ is well defined and $\hat Q\hat Q^\top=I_k$. Set $Q=\hat Q$ when applying the generic Phase~2 bounds. Then $\rho:=d_{\mathrm{sub}}(Q^\top,V)\le r_1<1$. Conditional on this encoder, the Phase~2 sample and features retain their stated distributions. The risk identity \eqref{eqn:appendix-risk-roadmap} with $a(U)=A_T^\top\phi(U)$ and \Cref{lem:sphere-representation-gap} give
\[
    \mathbb E\|x-h_T(\tilde x)\|^2-\mathcal R^\ast\le\Big(\frac1k+\frac1{\sigma_\xi^2}\Big)r_1^2+\mathbb E\|r_Q(U)-A_T^\top\phi(U)\|^2 .
\]
We apply \Cref{prop:sphere-rf-regression} at confidence $\delta_2/2$ and \Cref{cor:sphere-Am-rate} with $\delta_{\mathrm{rf}}=\delta_2/2$. The choice of $B_A$ in \eqref{eqn:sphere-phase2-choice} is feasible for \Cref{cor:sphere-Am-rate}. Since $\sigma_\xi\le1$, we have $\Lambda_k=\sigma_\xi^{-2s_k}$ and $C_{0,k}\le C_k$. By the definition of $L$, $R_m\le L$ and $s_{n_2}^{\mathrm{sph}}\le L$ at confidence $\delta_2/2$, so $B_b\le4L$. The condition $m\ge\log(12/\delta_2)$ gives $\omega_{m,k}(\delta_2/12)\le3\sqrt m$, hence $K_{n_2}\le7\sqrt mL$. Since $K_{R_m}^2\le4C_k^\star L^{k+1}\Lambda_k^2$,
\[
    B_A^2\le\frac{24C_k^\star L^{k+1}\Lambda_k^2}{\delta_2 m},
    \qquad
    B_AK_{n_2}\le7\sqrt{24C_k^\star}\,\frac{L^{(k+3)/2}\Lambda_k}{\sqrt\delta_2},
\]
and therefore $M_{n_2}^2\le C_kL^{k+3}\Lambda_k^2/\delta_2$.
\Cref{cor:sphere-Am-rate} gives $\mathcal A_m\le C_kL^{k+3}\Lambda_k^2/(\delta_2 m)$, and the estimation term of \eqref{eqn:sphere-rf-oracle} is at most $C_kL^{k+3}\Lambda_k^2\{m\log(17n_2)+\log(12/\delta_2)\}/(\delta_2 n_2)$, with the fixed dimension factor $k$ absorbed into $C_k$. For the optimization terms, $\lambda B_A^2\le24C_k^\star L^{k+3}\Lambda_k^2\tau_T/\delta_2$. Moreover, $2K_{n_2}M_{n_2}\le C_k\sqrt mL^{(k+5)/2}\Lambda_k/\sqrt\delta_2$ and $\lambda B_A\le\sqrt{24C_k^\star}\sqrt mL^{(k+5)/2}\Lambda_k\tau_T/\sqrt\delta_2$, so $\tau_T\le1$ gives $G_{n_2}^2\le C_kmL^{k+5}\Lambda_k^2/\delta_2$. Since $\log(eT)\log(12/\delta_2)=\tau_T^2T$,
\[
    \frac{G_{n_2}^2\log(eT)\log(12/\delta_2)}{\lambda T}\le\frac{C_kmL^{k+5}\Lambda_k^2}{\delta_2}\cdot\frac{\tau_T^2T}{mL^2\tau_TT}=C_k\frac{L^{k+3}\Lambda_k^2\tau_T}{\delta_2}.
\]
Collecting these bounds and using $\Lambda_k^2=\sigma_\xi^{-4s_k}$ proves \eqref{eqn:sphere-rate-full} on the intersection of $\mathcal E_1$ with the Phase~2 events. Conditional on the Phase~1 sigma-field, the Phase~2 failure probability is at most $\delta_2/2+\delta_2/2=\delta_2$ for every realization in $\mathcal E_1$. The tower property gives the stated probability.
\end{proof}

\subsection{Bayes Consistency}\label{sec:sphere-consistency}

The thresholds of \Cref{lem:sph-pop-align,lem:sph-sample-align} have distinct roles. The lower bound on $m$ in \eqref{eqn:sph-width-cond} controls the random-feature Jacobian and its smallest singular value. The lower bound on $d$ controls the encoder initialization event. The threshold $\varepsilon_{\mathrm{cond}}^{\mathrm{sph}}$ keeps the initial encoder term below the aligned update, $\varepsilon_{\mathrm{rem}}^{\mathrm{sph}}$ controls the population quartic and truncation remainders, and $\varepsilon_{\mathrm{gap}}^{\mathrm{sph}}$ makes $2\varepsilon$ smaller than half the signal singular value. In the finite-sample lemma, $\varepsilon_{\mathrm{fs}}^{\mathrm{sph}}$ controls the parts of \eqref{eqn:sph-rn} and \eqref{eqn:sph-lambda-conc} that remain after $n$ grows. The threshold $n_{\mathrm{fs}}^{\mathrm{sph}}$ controls their sample-dependent parts and ensures nondegeneracy of the empirical second moment. The explicit condition \eqref{eqn:sph-sample-n-cond} controls the aligned stochastic perturbation at the signal scale.

\begin{corollary}[High-probability Bayes consistency for spherical data]\label{cor:sphere-bayes-joint}
Fix $k\ge2$, $0<\sigma_\xi\le1$, $\eta_0>0$, and $\delta_1,\delta_2\in(0,1/2)$. Let $n_1=n_2=T=n$, let $m_n$ be even with $m_n=\Theta(n^\alpha)$, let $d_n=O(n^\gamma)$ with $d_n\ge\max\{k,8\log(9/\delta_1)\}$, and let $\varepsilon_n=\Theta(n^{-\beta})$. Suppose
\[
    0<\alpha<1,
    \qquad
    0\le\gamma<1,
    \qquad
    \beta>\max\left\{\frac{4\alpha+2\gamma}{3},\,\gamma-2\alpha\right\}.
\]
Use $B_b=B_{b,n}=4R_{m_n}$ in both phases and choose $B_A=B_{A,n}$ and $\lambda=\lambda_n$ according to \eqref{eqn:sphere-phase2-choice} with $(m,n_2,T)=(m_n,n,n)$.
Then, for all sufficiently large $n$, the estimator satisfies, with probability at least $1-\delta_1-\delta_2$,
\[
    \mathbb E_{x,\xi}\|x-h_T(\tilde x)\|^2-\mathcal R^\ast=o(1).
\]
In particular, for fixed $d_n=d$ satisfying the displayed dimension lower bound, any $0<\alpha<1$ is admissible with $\varepsilon_n=m_n^{-2}$.
\end{corollary}

\begin{proof}
Set $\delta_{\mathrm{init}}=\delta_B=\delta_{\mathrm{data}}=\delta_1/3$. The width and dimension conditions of \eqref{eqn:sph-width-cond} hold eventually. With $B_b=4R_{m_n}$, the ratio $B_b/\Gamma_{\mathrm{init}}$ is bounded below by a positive constant for fixed $(k,\sigma_\xi,\delta_1)$. Consequently \eqref{eqn:sph-rmin} gives $r_{\min}^{\mathrm{sph}}\gtrsim m_n^{-1}$. The bound on $\beta$ implies $\beta>\alpha+\gamma/2$, so $r_{\min}^{\mathrm{sph}}/\varepsilon_n\gg\sqrt{d_n}$. Equation \eqref{eqn:sph-qeps} therefore gives $q_{\varepsilon_n}^{\mathrm{sph}}\le\exp(-c n^{2(\beta-\alpha)})$ for some fixed $c>0$. In particular, $\pi_{\varepsilon_n}$ is smaller than every inverse power of $n$.

The remaining exponent comparisons are the same as in the proof of \Cref{cor:manifold-bayes}. Indeed, the spherical population quartic term divided by $\varepsilon_n$ is $O(m_n^2(1+d_n\sigma_\xi^2)\varepsilon_n^{3/2})=o(1)$, and the preceding spherical tail bound makes its truncation term $o(\varepsilon_n)$. The explicit conditioning and signal-gap thresholds have orders $m_n^2$ and $m_n^2/d_n$, respectively. Thus the population inequalities used in \Cref{lem:sph-pop-align} hold along the sequence.

For the empirical comparison, \eqref{eqn:sph-lambda-conc} gives $\Delta_n^{0,\mathrm{sph}}(\delta_{\mathrm{data}}/4)=o(1)$. The spherical counterpart of the normalized remainder calculation in \Cref{sec:manifold-consistency} is
\[
    \frac{\mathfrak r_n^{\mathrm{sph}}}{\kappa_{B,k}\sqrt{\varepsilon_n/d_n}}
    \lesssim \sqrt{d_n}(\pi_{\varepsilon_n}+\tau_n^{\star,\mathrm{sph}})
    +m_n\varepsilon_n^2d_n^{3/2}
       \bigl(1+\pi_{\varepsilon_n}+\tau_n^{\star,\mathrm{sph}}+n^{-1}\bigr).
\]
Here $\tau_n^{\star,\mathrm{sph}}=O(\log n/n)$, so the first term is $o(\sqrt{d_n/n})$. The second is $o(\sqrt{\varepsilon_nd_n}/m_n)$ by the same factorization $m_n\varepsilon_n^2d_n^{3/2}=(\sqrt{\varepsilon_nd_n}/m_n)(m_n^2d_n\varepsilon_n^{3/2})$ used for the curved manifold. Since $d_n=o(n)$, \eqref{eqn:sph-sample-n-cond} also holds eventually. The signal comparison in Step~4 of \Cref{lem:sph-sample-align} therefore gives full row rank and the alignment rate \eqref{eqn:sph-sample-align-rate} on an event of probability at least $1-\delta_1$. As in the curved-manifold proof, this comparison uses the remainder at the signal scale and does not require $\mathfrak r_n^{\mathrm{sph}}\le\varepsilon_n/2$.

Conditional on this Phase~1 event, apply the generic $Q$-uniform representation-gap, approximation, and regression bounds in the proof of \Cref{thm:sphere-full} at $Q=\hat Q$ with failure budget $\delta_2$. For fixed $k$ and $\sigma_\xi$, $L^{k+3}=O((\log n)^{(k+3)/2})$, and the Phase~2 terms vanish by $0<\alpha<1$. The two phase budgets give probability at least $1-\delta_1-\delta_2$. If $d_n=d$ and $\varepsilon_n=m_n^{-2}$, take $\gamma=0$ and $\beta=2\alpha$ as in \Cref{cor:manifold-bayes}.
\end{proof}

\section{Shared Technical Tools}\label{sec:app-tools}

\paragraph{Analytic and Probabilistic Facts.}
The following identities and bounds are used in the Phase~1 concentration arguments and the Phase~2 random-feature approximation and regression proofs.

\begin{enumerate}
    \renewcommand{\theenumi}{E\arabic{enumi}}
    \renewcommand{\labelenumi}{(\theenumi)}
    \renewcommand{\theHenumi}{E.\arabic{enumi}}
    \item\label{fact:taylor} \emph{Taylor's formula with integral remainder.} If $h \in C^2(\mathbb R;\mathbb C)$ and $|s| \le R$, then
    \[
        h(s) = h(-R) + h'(-R)(s+R) + \int_{-R}^{R} h''(t)\,\sigma(s-t)\,dt,
    \]
    because $\int_{-R}^{s}h''(t)(s-t)\,dt = \int_{-R}^{R}h''(t)\,\sigma(s-t)\,dt$.
    \item\label{fact:plancherel} \emph{Fourier inversion and Plancherel.} If $g \in C_c^\infty(\mathbb R^2)$, then $\hat g$ is integrable and decays faster than any polynomial, $g(u) = (2\pi)^{-2}\int \hat g(\xi)e^{i\langle\xi,u\rangle}d\xi$ for every $u$, $\widehat{\partial_k g}(\xi) = i\xi_k \hat g(\xi)$, and $\int|\hat g|^2 d\xi = (2\pi)^2\int|g|^2du$. In one dimension, if $k \in L^1(\mathbb R)\cap L^2(\mathbb R)$ and $F(t) := \int k(\rho)e^{i\rho t}d\rho$, then $\int |F(t)|^2 dt = 2\pi\int |k(\rho)|^2 d\rho$.
    \item\label{fact:polar} \emph{Polar decomposition of a Gaussian vector.} If $w \sim \mathcal N(0, I_2/2)$, then $\rho_w := \|w\|$ and $\theta_w := w/\|w\|$ are independent, $\theta_w$ is uniform on $S^1$ (density $1/(2\pi)$ with respect to $d\theta$), and $\rho_w^2 \sim \mathrm{Exp}(1)$, since $2\rho_w^2 \sim \chi^2_2$.
    \item\label{fact:opnorm} \emph{Operator norm of a Gaussian matrix} \citep[see, e.g.,][]{vershynin2018high}. If $G \in \mathbb R^{m\times 2}$ has i.i.d.\ $\mathcal N(0,1)$ entries, then $\mathbb P(\|G\| \ge \sqrt m + \sqrt 2 + t) \le e^{-t^2/2}$ for every $t \ge 0$.
    \item\label{fact:gauss-tail} \emph{Gaussian tails.} If $z \sim \mathcal N(0,1)$, then $\mathbb P(|z| > v) \le 2e^{-v^2/2}$ for $v \ge 0$. If $\zeta \sim \mathcal N(0,\sigma_\xi^2 I_2)$, then $\|\zeta\|^2/\sigma_\xi^2 \sim \chi^2_2$, which is the exponential law with mean $2$. Hence $\mathbb P(\|\zeta\| > t) = e^{-t^2/(2\sigma_\xi^2)}$ for $t \ge 0$ and $\mathbb E\|\zeta\|^4 = 8\sigma_\xi^4$.
    \item\label{fact:chisq-concentration} \emph{Chi-squared concentration} \citep{laurent2000adaptive}. Let $X$ follow a noncentral chi-squared distribution $\chi^2_d(\lambda)$. Then for every $t\ge0$,
    \[
        \mathbb{P} \left( X \geq d + \lambda + 2\sqrt{(d + 2\lambda)t} + 2t \right) \leq e^{-t},
    \] and \[
        \mathbb{P} \left( X \leq d + \lambda - 2\sqrt{(d + 2\lambda)t} \right) \leq e^{-t}.
    \]
\end{enumerate}

\begin{lemma}[Sensitivity of the Gaussian-channel MMSE]\label{lem:gaussian-mmse-sensitivity}
Let $X \in \mathbb R^k$ satisfy $\mathbb E\|X\|^4<\infty$, let $G\sim\mathcal N(0,I_k)$ be independent of $X$, and define \[
    Y_t:=\sqrt t\,X+G, \quad
    m_X(t):=\mathbb E\|X-\mathbb E[X\mid Y_t]\|^2.
\] Then $m_X$ is differentiable for $t>0$ and \[
    -m_X'(t) = \mathbb E\left\| \operatorname{Cov}(X\mid Y_t) \right\|_F^2.
\] Consequently, \[
    0 \le -m_X'(t)\le\mathbb E\|X\|^4.
\]
\end{lemma}

\begin{proof}
It is convenient to use the equivalent observation $R_t:=tX+\sqrt t\,G=\sqrt t\,Y_t$, which generates the same $\sigma$-field as $Y_t$.  
Conditional on $X=x$, its density is given by \[
    p(r|X=x) = \frac{1}{\sqrt{2\pi t}} \, \exp\left\{ -\frac{\|r - tx\|^2}{2t} \right\}.
\] Hence, if $\eta_t(r):=\mathbb E[X\mid R_t=r]$, differentiation of the posterior ratio gives \[
    \nabla_r\eta_t(r) = \operatorname{Cov}(X\mid R_t=r).
\] Moreover, conditional-expectation orthogonality gives \[
    m_X(t)=\mathbb{E}\|X\|^2-\mathbb{E}\|\eta_t(R_t)\|^2,
\] and, due to \citet{guo2011estimation,payaro2009hessian}, $m_X$ is differentiable on $(0,\infty)$ with \[
    -m_X'(t)=\mathbb{E}\operatorname{tr}\big(\operatorname{Cov}(X\mid Y_t)^2\big).
\] Since the conditional covariance is symmetric, $\operatorname{tr}(\operatorname{Cov}^2)=\|\operatorname{Cov}\|_F^2$.
Combining the preceding two equalities yields \[
    -m_X'(t) = \mathbb E\left\| \operatorname{Cov}(X\mid R_t) \right\|_F^2
    = \mathbb E\left\| \operatorname{Cov}(X\mid Y_t) \right\|_F^2.
\]
Finally, since the conditional covariance is positive semidefinite, \[
    \|\operatorname{Cov}(X\mid Y_t)\|_F
    \le \operatorname{tr}\operatorname{Cov}(X\mid Y_t)
    \le \mathbb E[\|X\|^2\mid Y_t].
\] Therefore, Jensen inequality for conditional expectation gives \[
    -m_X'(t) \le \mathbb E\left[ \mathbb E[\|X\|^2\mid Y_t]^2 \right] \le \mathbb E\|X\|^4.
\]
\end{proof}

\subsection{Sub-Weibull Concentration}\label{sec:subweibull}

This section collects the concentration tools invoked in the proof of \Cref{lem:sample-sub-align}. The definitions, \Cref{lem:orlicz-product}, \Cref{thm:scalar-bernstein} and \Cref{thm:kc-cov} are due to \cite{kuchibhotla2022moving}, and the remaining two lemmas are elementary consequences.
Throughout, $\|X\|_r := (\mathbb{E}|X|^r)^{1/r}$.

\begin{definition}[Orlicz norm; {\citealp[Def.~2.1]{kuchibhotla2022moving}}]
    For a non-decreasing $g:[0,\infty)\to[0,\infty)$ with $g(0)=0$, the $g$-Orlicz norm of a real-valued random variable $X$ is
    \[
        \|X\|_g := \inf\{\eta>0 : \mathbb{E}[g(|X|/\eta)] \le 1\},
    \]
    and, for continuous $g$, it satisfies $\mathbb{P}\big(|X|\ge \|X\|_g\,g^{-1}(t)\big)\le 1/t$ for all $t>0$.
\end{definition}

\begin{definition}[Sub-Weibull variable; {\citealp[Def.~2.2]{kuchibhotla2022moving}}]
    For $\alpha>0$ let $\psi_\alpha(x):=\exp(x^\alpha)-1$. 
    A random variable $X$ is sub-Weibull$(\alpha)$ if $\|X\|_{\psi_\alpha}<\infty$, in which case
    \[
        \mathbb{P}(|X|\ge t)\le 2\exp\!\big(-t^\alpha/\|X\|_{\psi_\alpha}^\alpha\big)\qquad\forall t\ge0.
    \]
    Conversely, if $\mathbb{P}(|X|\ge t)\le 2\exp(-t^\alpha/K^\alpha)$ for all $t\ge0$, then $\|X\|_{\psi_\alpha}\le 3^{1/\alpha}K$.
    Sub-exponential and sub-Gaussian variables correspond to $\alpha=1$ and $\alpha=2$; a smaller $\alpha$ is heavier-tailed.
\end{definition}

\begin{lemma}[Orlicz norm of products; {\citealp[Prop.~D.2]{kuchibhotla2022moving}}]\label{lem:orlicz-product}
    If $W_1, W_2$ satisfy $\|W_i\|_{\psi_{\alpha_i}}<\infty$ for $i=1,2$, then
    \[
        \| W_1 W_2 \|_{\psi_\beta} \le \|W_1\|_{\psi_{\alpha_1}} \|W_2\|_{\psi_{\alpha_2}},
    \] where $1/\beta = 1/\alpha_1 + 1/\alpha_2$.
\end{lemma}

\begin{lemma}[Elementary Orlicz estimates]\label{lem:orlicz-basic}
    Let $X, Y$ be real random variables and $0 < \alpha \le \beta$.
    \begin{enumerate}
        \item[(i)] For a constant $c \in \mathbb{R}$, $\ \|c\|_{\psi_\alpha} = |c|/(\log 2)^{1/\alpha}$.
        \item[(ii)] $\displaystyle \|X\|_{\psi_\alpha} \le \Big( \frac{1+\log 2}{\log 2} \Big)^{1/\alpha} \|X\|_{\psi_\beta}$. That is, a sub-Weibull$(\beta)$ variable is sub-Weibull$(\alpha)$ for every $\alpha \le \beta$.
        \item[(iii)] If $g \sim \mathcal{N}(0, I_d)$, then $\ \big\| \|g\| \big\|_{\psi_2} \le \sqrt{6} + \sqrt{d/\log 2}$. Consequently $\|\xi\| = \sigma_\xi\|g\|$ satisfies $\big\| \|\xi\| \big\|_{\psi_2} = \mathcal{O}(\sigma_\xi\sqrt{d})$.
        \item[(iv)] For $0 < \alpha \le 1$, %
        \[
            \|X+Y\|_{\psi_\alpha} \le 2^{1/\alpha}\max\big\{ \|X\|_{\psi_\alpha}, \|Y\|_{\psi_\alpha} \big\} ,
            \quad
            \big\| X - \mathbb{E}X \big\|_{\psi_\alpha} \le c_\alpha \|X\|_{\psi_\alpha} ,
        \] where $c_\alpha := 2^{1/\alpha}(k!)^{1/(\alpha k)}(\log 2)^{-1/\alpha}$ with $k := \lceil 1/\alpha \rceil$.
    \end{enumerate}
\end{lemma}

\begin{proof}
    (i) $\mathbb{E}[\psi_\alpha(|c|/\eta)] \le 1$ reads $\exp((|c|/\eta)^\alpha) \le 2$, i.e.\ $\eta \ge |c|/(\log 2)^{1/\alpha}$.
    
    (ii) Set $\eta := \|X\|_{\psi_\beta}$ and $U := |X|/\eta$, so $\mathbb{E}[\exp(U^\beta)] \le 2$. Since $u^\alpha \le \max\{1, u^\beta\} \le 1 + u^\beta$ for $u \ge 0$, for any $\lambda \ge 1$ Jensen's inequality applied with the exponent $\lambda^{-\alpha} \le 1$ gives \[
        \mathbb{E}\big[ \exp\big( (U/\lambda)^{\alpha} \big) \big]
        \le e^{\lambda^{-\alpha}}\, \mathbb{E}\big[ \exp(U^\beta) \big]^{\lambda^{-\alpha}}
        \le (2e)^{\lambda^{-\alpha}} ,
    \] which is at most $2$ when $\lambda^\alpha \ge (1+\log 2)/\log 2$. Hence $\|X\|_{\psi_\alpha} \le \lambda\eta$ for that $\lambda$.
    
    (iii) The map $g \mapsto \|g\|$ is $1$-Lipschitz, so Gaussian concentration gives $\mathbb{P}(|\,\|g\| - \mathbb{E}\|g\|\,| \ge t) \le 2e^{-t^2/2}$. A variable $Y$ with this tail satisfies, for $\eta^2 > 2$, \[
        \mathbb{E}\big[ e^{Y^2/\eta^2} \big]
        = 1 + \int_0^\infty \frac{2t}{\eta^2} e^{t^2/\eta^2}\, \mathbb{P}(|Y| \ge t)\, \mathrm{d}t
        \le 1 + \frac{2}{\eta^2/2 - 1},
    \] which is at most $2$ for $\eta^2 \ge 6$. Thus $\|\,\|g\| - \mathbb{E}\|g\|\,\|_{\psi_2} \le \sqrt{6}$. Combining with (i), $\mathbb{E}\|g\| \le (\mathbb{E}\|g\|^2)^{1/2} = \sqrt{d}$, and the triangle inequality for $\|\cdot\|_{\psi_2}$ (a norm, as $2 \ge 1$) yields the claim.
    
    (iv) Put $\eta := 2^{1/\alpha}\max\{\|X\|_{\psi_\alpha}, \|Y\|_{\psi_\alpha}\}$, the infimum being attained by monotone convergence. Since $\alpha \le 1$ the map $u \mapsto u^\alpha$ is subadditive, so $(|X+Y|/\eta)^\alpha \le (|X|/\eta)^\alpha + (|Y|/\eta)^\alpha$, and $ab \le (a^2+b^2)/2$ gives \[
        \mathbb{E}\Big[ e^{(|X+Y|/\eta)^\alpha} \Big]
        \le \tfrac12 \mathbb{E}\Big[ e^{2(|X|/\eta)^\alpha} \Big] + \tfrac12 \mathbb{E}\Big[ e^{2(|Y|/\eta)^\alpha} \Big] \le 2,
    \] because $2(|X|/\eta)^\alpha = \big(|X|/(2^{-1/\alpha}\eta)\big)^\alpha$ and $2^{-1/\alpha}\eta \ge \|X\|_{\psi_\alpha}$, and likewise for $Y$. This is the first bound.

    For the second, $e^t - 1 \ge t^k/k!$ for $t \ge 0$ applied with $t = (|X|/\eta_0)^\alpha$ and $\eta_0 := \|X\|_{\psi_\alpha}$ gives $\mathbb{E}[(|X|/\eta_0)^{\alpha k}] \le k!$, and $\alpha k \ge 1$, so Jensen's inequality yields $\mathbb{E}|X| \le (k!)^{1/(\alpha k)}\eta_0$. By (i), $\|\mathbb{E}X\|_{\psi_\alpha} \le (k!)^{1/(\alpha k)}(\log 2)^{-1/\alpha}\|X\|_{\psi_\alpha}$, and the first bound applied to $X$ and $-\mathbb{E}X$ completes the proof, since $(\log 2)^{-1/\alpha} > 1$.
\end{proof}

\begin{theorem}[Scalar sub-Weibull Bernstein; {\citealp[Thm.~3.2 and Prop.~A.3]{kuchibhotla2022moving}}]\label{thm:scalar-bernstein}
    Let $X_1,\dots,X_n$ be independent mean-zero random variables with $\|X_1\|_{\psi_\alpha} \le K$ and $\operatorname{Var}(X_1)\le\varsigma^2$ for some $0 < \alpha \le 1$. Then for any $\delta \in (0,1)$, with probability at least $1-\delta$,
    \[
        \left|\frac1n\sum_{i=1}^n X_i\right|
        \le 2e\sqrt6\,\varsigma\sqrt{\frac{\log(2/\delta)}{n}}
        + C_\alpha\, K\,\frac{(\log(n+1))^{1/\alpha}\,(\log(2/\delta))^{1/\alpha}}{n},
    \] where $C_\alpha>0$ depends only on $\alpha$.
\end{theorem}

\begin{lemma}[Averages of truncated sub-Weibull variables]\label{lem:trunc-avg}
    Let $(\Upsilon_i, A_i)_{i \le n}$ be i.i.d.\ copies of $(\Upsilon, A)$, where $\Upsilon \ge 0$ is a random variable and $A$ an event with $\mathbb{P}(A) \le \pi^4$ for some $\pi \in (0, a]$, $a > 0$. Suppose $\|\Upsilon\|_{\psi_\alpha} \le K$ for some $0 < \alpha \le 1$ and $\max\{(\mathbb{E}\Upsilon^2)^{1/2}, (\mathbb{E}\Upsilon^4)^{1/4}\} \le M$. Then for every $n \ge 2$ and $\delta \in (0,1)$, with probability at least $1-\delta$,
    \[
        \frac1n \sum_{i=1}^n \Upsilon_i \mathbb{I}_{A_i}
        \le C_\alpha(1+a) \left[ M\pi + K\,\frac{(\log(n+1))^{1/\alpha}\,(\log(2/\delta))^{1/\alpha}}{n} \right] ,
    \]
    where $C_\alpha$ depends only on $\alpha$.
\end{lemma}

\begin{proof}
    Let $Y_i := \Upsilon_i \mathbb{I}_{A_i}$ and $\tau := (\log(n+1))^{1/\alpha}(\log(2/\delta))^{1/\alpha}/n$. Since $0 \le Y \le \Upsilon$ pointwise and $\psi_{\alpha}$ is non-decreasing, $\|Y\|_{\psi_\alpha} \le \|\Upsilon\|_{\psi_\alpha} \le K$. 
    Set $M_0:=\max\{(\mathbb{E}\Upsilon^2)^{1/2},(\mathbb{E}\Upsilon^4)^{1/4}\}$, so that $M_0\le M$. Applying the argument of \Cref{lem:orlicz-basic}(iv) with $k := \lceil 4/\alpha \rceil$, so that $\alpha k \ge 4$, gives \[
        M_0\le(\mathbb{E}\Upsilon^{\alpha k})^{1/(\alpha k)}\le(k!)^{1/(\alpha k)}K.
    \] By Cauchy--Schwarz, \[
        \mathbb{E}Y\le M_0\pi^2, \quad \text{and}\quad \operatorname{Var}(Y)\le M_0^2\pi^2.
    \] Since $Y$ is non-negative, \Cref{lem:orlicz-basic}(iv) gives $\|Y - \mathbb{E}Y\|_{\psi_\alpha} \le c_\alpha K$, so \Cref{thm:scalar-bernstein} applied to $Y_i - \mathbb{E}Y$ yields, with probability at least $1-\delta$,
    \[
        \frac1n\sum_{i=1}^n Y_i
        \le M_0\pi^2 + 2e\sqrt6\,M_0\pi\sqrt{\frac{\log(2/\delta)}{n}} + C_\alpha c_\alpha K \tau .
    \]
    It remains to reduce the middle term. By $\sqrt{uv} \le (u+v)/2$ and $\pi \le a$,
    \[
        \pi\sqrt{\frac{\log(2/\delta)}{n}} \le \frac{\pi}{2} + \frac{a}{2}\,\frac{\log(2/\delta)}{n},
        \quad\text{and}\quad
        \frac{\log(2/\delta)}{n} \le (\log 2)^{-1/\alpha}\,\tau .
    \]
    For the second inequality, if $\log(2/\delta) \ge 1$ then $(\log(2/\delta))^{1/\alpha} \ge \log(2/\delta)$ and $(\log(n+1))^{1/\alpha} \ge 1$ for $n \ge 2$; otherwise $\log(2/\delta) < 1$ while $(\log(n+1))^{1/\alpha}(\log(2/\delta))^{1/\alpha} \ge (\log 2)^{1/\alpha}$, since $\delta < 1$.
    Combining, the middle term contributes at most $e\sqrt6\,M_0\pi+e\sqrt6\,a(\log2)^{-1/\alpha}M_0\tau$. Bounding $M_0\pi\le M\pi$ in the first part and $M_0\le(k!)^{1/(\alpha k)}K$ in the second, and using $\pi^2\le a\pi$, completes the proof.
\end{proof}

\begin{theorem}[Elementwise second-moment matrix bound; {\citealp[Thm.~4.1]{kuchibhotla2022moving}}]\label{thm:kc-cov}
    Let $X_1,\dots,X_n$ be independent random vectors in $\mathbb{R}^q$ with $\max_i\|X_i\|_{M,\psi_\alpha}\le K$ for some $0<\alpha\le2$, where $\|X\|_{M,\psi_\alpha}:=\max_{1\le j\le q}\|X(j)\|_{\psi_\alpha}$ is the marginal sub-Weibull norm. With $\hat\Sigma_n:=\frac1n\sum_i X_iX_i^\top$, $\Sigma_n:=\frac1n\sum_i\mathbb{E}[X_iX_i^\top]$, and $A^2:=\max_{j,k}\frac1n\sum_i\operatorname{Var}(X_i(j)X_i(k))$, for any $t\ge0$, with probability at least $1-3e^{-t}$,
    \[
        \big|\!\big\| \hat{\Sigma}_n - \Sigma_n \big\|\!\big|_\infty
        \le 7A\sqrt{\frac{t+2\log q}{n}}
        + \frac{C_\alpha K^2\,(\log(2n))^{2/\alpha}\,(t+2\log q)^{2/\alpha}}{n},
    \] where $|\!\| \cdot \|\!|_\infty$ is the elementwise maximum norm and $C_\alpha>0$ depends only on $\alpha$.
\end{theorem}

\section{Lower Bound for Underspecified Bottlenecks}\label{sec:bottleneck-lower-bound}

In \Cref{sec:setup}, we choose the bottleneck dimension to coincide with the dimension of the signal subspace. We show that this choice is necessary for attaining the ambient Bayes risk within the considered architecture. In particular, when the bottleneck dimension is smaller than the rank of the second-moment matrix, the restriction imposed by the linear decoder gives rise to an irreducible excess risk, regardless of the expressivity of the nonlinear link.

\begin{proposition}[Excess-risk lower bound for underspecified bottlenecks]
\label{prop:bottleneck-lower-bound}
    Let $x\in\mathbb R^d$ satisfy $\mathbb E\|x\|^2<\infty$, and suppose that $S_x=\mathbb E[xx^\top]$ has rank $k\ge2$.
    Let $\tilde x=x+\xi$, where $\xi\sim\mathcal N(0,\sigma_\xi^2I_d)$ is independent of $x$ and $\sigma_\xi>0$.
    Fix $1\le r<k$. For any measurable denoiser $h$ with finite denoising risk whose output lies in a fixed linear subspace of dimension at most $r$, we have
    \begin{equation}\label{eqn:bottleneck-lower-bound}
        \mathcal L(h)-\mathcal R^\ast \ge \sum_{j=r+1}^{k} \frac{\lambda_j(S_x)^2}{\lambda_j(S_x)+\sigma_\xi^2}>0,
    \end{equation}
    where $\lambda_j(S_x)$ denotes the $j$-th largest eigenvalue of $S_x$. In particular, the bound holds for any autoencoder of the form $h(\tilde x)=B^\top g(B\tilde x)$ with $B\in\mathbb R^{r\times d}$.
\end{proposition}

\begin{proof}

\textbf{Step 1: Excess-risk decomposition.}
Write $h^\ast(\tilde x):=\mathbb E[x\mid\tilde x]$. Since $\mathbb E\|x\|^2<\infty$ and $\mathcal L(h)<\infty$, both $h^\ast(\tilde x)$ and $h(\tilde x)$ are square-integrable. Conditional-expectation orthogonality gives 
\begin{equation}\label{eqn:bottleneck-risk-identity}
    \mathcal L(h)-\mathcal R^\ast = \mathbb E\|h^\ast(\tilde x)-h(\tilde x)\|^2.
\end{equation}

\textbf{Step 2: Restriction of the output subspace.}
Let $P_Q$ denote the orthogonal projector onto an $r$-dimensional subspace containing the output space of $h$, so that $P_Qh(\tilde x)=h(\tilde x)$ almost surely. We decompose the difference as \[
    h^\ast(\tilde x)-h(\tilde x) = (I_d-P_Q)h^\ast(\tilde x) + (P_Qh^\ast(\tilde x)-h(\tilde x)).
\]
The two terms on the right-hand side are orthogonal. Consequently, by \eqref{eqn:bottleneck-risk-identity}, 
\[
    \mathcal L(h)-\mathcal R^\ast \ge \mathbb E\|(I_d-P_Q)h^\ast(\tilde x)\|^2 = \operatorname{tr}\!\big[(I_d-P_Q)M\big],
\] where $M:=\mathbb E[h^\ast(\tilde x)h^\ast(\tilde x)^\top]$. Note that $M$ is positive semidefinite and $\operatorname{tr}(M)\le\mathbb E\|x\|^2$. 
Let $u_1,\ldots,u_d$ be orthonormal eigenvectors of $M$ associated with eigenvalues $\lambda_1(M)\ge\cdots\ge\lambda_d(M)\ge0$. By the spectral decomposition, \[
    \operatorname{tr}(P_QM)=\sum_{j=1}^{d}\lambda_j(M)\|P_Qu_j\|^2.
\] Since $P_Q$ is an orthogonal projector of rank $r$, we have $0\le\|P_Qu_j\|^2\le1$ and $\sum_{j=1}^{d}\|P_Qu_j\|^2=\operatorname{tr}(P_Q)=r$. It follows that \[
    \operatorname{tr}(P_QM)\le\sum_{j=1}^{r}\lambda_j(M).
\] Therefore,
\begin{equation}\label{eqn:bottleneck-spectral-tail}
    \mathcal L(h)-\mathcal R^\ast \ge \operatorname{tr}(M) - \operatorname{tr}(P_Q M) \ge \operatorname{tr}(M) -\sum_{j=1}^{r}\lambda_j(M) = \sum_{j=r+1}^{d}\lambda_j(M).
\end{equation}

\textbf{Step 3: Second moment of the Bayes denoiser.}
By independence of $x$ and $\xi$ and the zero mean of $\xi$, \[
    H:=\mathbb E[\tilde x\tilde x^\top]=S_x+\sigma_\xi^2I_d.
\] Moreover, the tower property gives \[
    \mathbb E[h^\ast(\tilde x)\tilde x^\top]=\mathbb E[x\tilde x^\top]=S_x.
\] Since $\sigma_\xi>0$, $H$ is positive definite. Define \[
    C:=S_xH^{-1}, 
    \qquad
    e(\tilde x):=h^\ast(\tilde x)-C\tilde x.
\] The preceding identities imply \[
    \mathbb E[e(\tilde x)\tilde x^\top]=S_x-CH=0.
\] This yields
\begin{align*}
    M
    &=CHC^\top
      +\mathbb E[e(\tilde x)e(\tilde x)^\top]\\
    &=S_x(S_x+\sigma_\xi^2I_d)^{-1}S_x
      +\mathbb E[e(\tilde x)e(\tilde x)^\top],
\end{align*}
hence,
\begin{equation}\label{eqn:bottleneck-bayes-moment}
    M\succeq S_x(S_x+\sigma_\xi^2I_d)^{-1}S_x.
\end{equation}

\textbf{Step 4: Spectral comparison.}
Write $\lambda_j=\lambda_j(S_x)$ and consider the spectral decomposition \[
    S_x=U\operatorname{diag}
    (\lambda_1,\ldots,\lambda_k,0,\ldots,0)U^\top.
\]
Then
\begin{align*}
    S_x(S_x+\sigma_\xi^2I_d)^{-1}S_x
    = U\operatorname{diag}\left(
        \frac{\lambda_1^2}{\lambda_1+\sigma_\xi^2},
        \ldots,
        \frac{\lambda_k^2}{\lambda_k+\sigma_\xi^2},
        0,\ldots,0
    \right)U^\top.
\end{align*}
Since $t\mapsto t^2/(t+\sigma_\xi^2)$ is increasing on $[0,\infty)$, eigenvalue monotonicity applied to \eqref{eqn:bottleneck-bayes-moment} gives \[
    \lambda_j(M)\ge\frac{\lambda_j(S_x)^2}{\lambda_j(S_x)+\sigma_\xi^2},
    \qquad 1\le j\le k.
\]
Substituting this bound into \eqref{eqn:bottleneck-spectral-tail} and using $\lambda_j(M)\ge0$ for all $j$ proves
\eqref{eqn:bottleneck-lower-bound}. The strict positivity follows from $r<k$ and $\lambda_k(S_x)>0$.
\end{proof}

\paragraph{Application to the spherical model.}
In the spherical model of \Cref{sec:sphere}, $S_x=VV^\top/k$, so all its nonzero eigenvalues are equal to $1/k$.
Thus \Cref{prop:bottleneck-lower-bound} gives \[
    \mathcal L(h)-\mathcal R^\ast\ge\frac{k-r}{k(1+k\sigma_\xi^2)}.
\]
In particular, even a bottleneck of dimension $k-1$ incurs a strictly positive excess risk.

A sharper bound follows from the rotational symmetry of the spherical model. The Bayes denoiser $h^\ast(\tilde x)$ lies almost surely in the signal subspace spanned by the columns of $V$. Its rotational equivalence implies that its second-moment matrix is isotropic within the subspace. Using $\mathbb E\|x\|^2=1$ and conditional-expectation orthogonality, we have \[
    M=\frac{\mathbb E\|h^\ast(\tilde x)\|^2}{k}VV^\top=\frac{1-\mathcal R^\ast}{k}VV^\top.
\] Applying \eqref{eqn:bottleneck-spectral-tail} yields \[
    \mathcal L(h)-\mathcal R^\ast\ge\frac{k-r}{k}(1-\mathcal R^\ast).
\]

\paragraph{Implications for the bottleneck dimension.}
For a fixed row-orthonormal encoder $Q\in\mathbb R^{r\times d}$, the optimal latent map under squared loss is \[
    r_Q(u):=\mathbb E[Qx\mid Q\tilde x=u],
\] as in \Cref{sec:app-outline}. The resulting denoiser $Q^\top r_Q(Q\tilde x)$ generally differs from the projected Bayes denoiser $P_Qh^\ast(\tilde x)$, because $r_Q$ conditions only on $Q\tilde x$ rather than the full noisy observation $\tilde x$. Nevertheless, the lower bound in \eqref{eqn:bottleneck-lower-bound} applies to both.

In contrast, when $r=k$ and $Q=V^\top$, the sufficiency identity in \Cref{sec:setup} gives \[
    Q^\top r_Q(Q\tilde x)=V\mathbb E[V^\top x\mid V^\top\tilde x]=h^\ast(\tilde x).
\] Combining this identity with \Cref{prop:bottleneck-lower-bound} shows that $k$ is the smallest bottleneck dimension that can achieve Bayes-optimal denoising with a linear decoder and an arbitrary latent map on the bottleneck space. %

Finally, the bound also applies to data-dependent encoders and latent maps. %
If we condition on the training data and any algorithmic randomness, the learned denoiser maps into a fixed subspace of dimension at most $r$. For a test pair independent of the training and algorithmic randomness, \eqref{eqn:bottleneck-lower-bound} therefore holds for the conditional test risk, and taking expectations yields the same bound on average.

\section{Related Works}\label{sec:app-related}

\paragraph{Autoencoders, PCA, and linear baselines.}
Autoencoders were popularized as flexible tools for nonlinear dimensionality reduction and representation learning by the empirical success of deep autoencoders \citep{hinton2006reducing}. At the same time, the classical theory of linear autoencoders established that, in the absence of nonlinear structure, the learned representation is fundamentally tied to principal component analysis (PCA): linear autoencoders recover the principal subspace, and therefore provide the natural baseline against which nonlinear improvements must be judged \citep{bourlard1988auto,baldi1989neural}. Later work refined this connection and showed that with suitable regularization, linear autoencoders can recover ordered principal components rather than only the principal subspace \citep{bao2020regularized}. This line of work is important conceptually because it clarifies that any rigorous advantage of nonlinear autoencoders should be understood not merely relative to a generic linear method, but relative to the strongest PCA-like baseline.

\paragraph{Learning dynamics and high-dimensional theory of shallow autoencoders.}
A recent body of theory has made this comparison between autoencoders and PCA increasingly precise. Early analyses studied the dynamics of gradient descent in shallow or weight-shared autoencoders \citep{nguyen2019dynamics,nguyen2021meanfield}. \cite{refinetti2022dynamics} derived asymptotically exact equations for the learning dynamics of shallow nonlinear autoencoders in a high-dimensional regime and showed that, in many cases, the network learns leading principal directions sequentially. \cite{shevchenko2023fundamental} extended this perspective to the proportional high-dimensional limit, characterized the population minimizers of two-layer autoencoders, and related their performance to lossy compression limits. Taken together, these works deliver a consistent message: in many solvable shallow settings with fixed nonlinearities, autoencoders remain strongly PCA-like despite their nonlinear parametrization.
Dynamical analyses of shallow autoencoders have also been extended to generative models on low-dimensional manifolds. In particular, \citet{cui2025solvable} analyze a two-layer denoising autoencoder used to parameterize the velocity field of a flow-based generative model, deriving asymptotically exact descriptions of its online SGD dynamics and generated distribution. While their analysis characterizes the generative process in the high-dimensional limit, ours establishes non-asymptotic bounds on the denoising excess risk under gradient-based training.

\paragraph{When autoencoders provably go beyond PCA.}
At the same time, several recent papers identify concrete mechanisms through which autoencoders can outperform PCA. \cite{cui2023high} proved that skip connections in denoising autoencoders yield a genuine advantage over PCA-like bottleneck-only denoisers in a Gaussian-mixture setting. \cite{koglercompression} showed that for structured sparse data, shallow gradient descent can entirely miss the latent structure and behave as if the data were Gaussian, while denoising and deeper decoders can recover part of the lost advantage. \cite{conde2026solvable} introduced a solvable model in which nonlinear autoencoders recover latent factors encoded only in higher-order statistics and therefore invisible to covariance-based methods such as PCA. Closely related progress outside the strict autoencoder setting has shown that neural networks can efficiently exploit higher-order and non-Gaussian structure in spiked cumulant and independent-component models \citep{bardone2024stairs,szekely2024higherorder,ricci2025ica}. Our work is complementary to this literature: instead of asking only when autoencoders can beat PCA qualitatively, we ask when a deterministic bottleneck autoencoder can attain the Bayes-optimal reconstruction benchmark on nonlinear latent-manifold data.
Detailed comparison with our work is presented in \Cref{tab:theory-comparison-full}.

\paragraph{Optimality, generative viewpoints, and distributional reconstruction.}
The closest prior works to our goal are those that connect autoencoder-like architectures to optimal reconstruction or compression. In Gaussian models, \cite{shevchenko2023fundamental} sharply characterize the best achievable performance of two-layer autoencoders, but also show that these models do not in general attain the full information-theoretic rate-distortion limit. 
\citet{cui2024flow} analyze a flow-based generative model parameterized by a shallow denoising autoencoder for high-dimensional Gaussian mixtures, showing that the estimated mixture means achieve the Bayes-optimal rate of convergence. \citet{chen2023score} establish finite-sample guarantees for score estimation and subspace recovery using a closely related encoder--decoder architecture. While their analysis assumes a smooth latent density, we study singular latent distributions and explicitly analyze gradient-based subspace recovery and subsequent nonlinear denoising.
A different line of work, introduced by Distributional Principal Autoencoders \citep[DPAs,][]{shen2024dpa} and refined in follow-up analysis \citep{leban2025score}, provides exact guarantees for distributionally correct reconstructions and score-aligned latent geometry. 
There is also a broader theoretical literature on the finite-sample behavior and generalization properties of autoencoders, often motivated by generic complexity control or semi-supervised learning rather than by structural optimality \citep{epstein2019generalization}.
In contrast, our analysis centers on deterministic bottleneck autoencoders under a specified gradient-based training procedure, establishing finite-sample bounds on the excess risk relative to the Bayes denoiser.

\paragraph{Manifold-aware autoencoding.}
The idea that autoencoders should reflect local manifold geometry has a long history. Denoising autoencoders were motivated in part from a manifold-learning perspective \citep{vincent2008extracting,vincent2010stacked}, and contractive autoencoders explicitly regularize the encoder Jacobian to encourage invariance to nuisance perturbations while preserving tangent information near the data manifold \citep{rifai2011contractive}. More recent manifold-aware objectives, such as neighborhood reconstructing autoencoders \citep{lee2021nrae}, also regularize local connectivity and geometry in the learned representation. These works strongly support the intuition that nonlinear and geometric structure matter for representation learning. However, they do not provide a rigorous Bayes-optimal reconstruction result for deterministic bottleneck autoencoders on latent-manifold models, nor do they explain the role of a learnable activation family in achieving such optimality.

\paragraph{Trainable activation functions.}
On the architectural side, there is a large empirical literature on trainable or adaptive activation functions. Representative examples include parametric rectifiers such as PReLU \citep{he2015prelu}, adaptive piecewise-linear activations \citep{agostinelli2014apl}, and broader taxonomic overviews of learnable activation families \citep{apicella2021survey}. These works show that allowing the activation to adapt can improve optimization and empirical performance in deep networks. 
In the denoising setting, the choice of nonlinearity is closely related to the form of the Bayes denoiser. For instance, in Gaussian-mixture analyses such as \citet{cui2023high,cui2024flow}, the oracle denoiser takes the form of a linear term plus a scaled hyperbolic tangent along the mixture-mean direction. By contrast, the Bayes denoiser under our spherical model involves a radial shrinkage factor governed by a ratio of modified Bessel functions. Rather than fixing either functional form a priori, our architecture learns the latent denoising map directly from samples. Furthermore, unlike conventional trainable scalar activations, this multivariate latent mapping captures nonlinear interactions across latent coordinates.

\begin{table}[t]
    \centering
    \caption{Extended comparison of the theoretical results summarized in \Cref{tab:theory-comparison}. The terms ``Replica'' and ``heuristic'' mark results derived without a rigorous proof.}
    \label{tab:theory-comparison-full}
    \footnotesize
    \renewcommand{\arraystretch}{1.2}
    \setlength{\tabcolsep}{4pt}
    \begin{tabular}{@{}>{\raggedright\arraybackslash}p{0.11\textwidth}
                      >{\raggedright\arraybackslash}p{0.13\textwidth}
                      >{\raggedright\arraybackslash}p{0.28\textwidth}
                      >{\raggedright\arraybackslash}p{0.44\textwidth}@{}}
        \toprule
        \textbf{Work} & \textbf{Data} & \textbf{Model and regime} & \textbf{Results} \\
        \midrule
        \citet{refinetti2022dynamics}
            & Spiked Wishart, Gaussian inputs
            & Two-layer untied AE with fixed $g$. Online SGD, $D\to\infty$
            & Heuristic ODEs for the SGD error. Principal components are learned sequentially up to the PCA error. Exactness is conjectured. \\
        \citet{cui2023high}
            & Gaussian mixture
            & Two-layer tied DAE with fixed $\sigma$ and a trainable skip scalar. ERM, $n/d$ fixed
            & Replica-method test MSE. The full DAE beats the bottleneck-only (PCA-like) AE by $\Theta(d)$. The results concern global minimizers, not gradient dynamics. \\
        \citet{shevchenko2023fundamental}
            & Gaussian source
            & Two-layer AE $A\sigma(Bx)$ with fixed odd $\sigma$. Population risk, $d\to\infty$
            & Tight risk lower bound and the tied minimizers that attain it. Gradient methods reach a global minimizer in the isotropic case. The rate--distortion limit is not reached. \\
        \citet{koglercompression}
            & Sparse Gaussian
            & Two-layer AE with sign encoder and linear or nonlinear decoder. Population MSE, $d\to\infty$
            & Gradient descent follows the non-sparse Gaussian trajectory. A nonlinear decoder on a Haar encoder provably lowers the MSE, and deeper decoders help in simulations. \\
        \citet{conde2026solvable}
            & Spiked cumulant
            & Two-layer tied AE with one hidden unit and fixed, various activations. Population gradient flow, $d\to\infty$
            & Rigorous result. Gradient flow weakly recovers a spike invisible to PCA in $\Theta(\log d)$ time under conditions on the activation and the latent distribution. ERM and Bayes baselines are replica-based. Linear AEs reach lower reconstruction loss. \\
        \midrule
        \textbf{Ours}
            & Noisy polynomial curve in a 2D subspace, noisy sphere in a $k$-dimensional subspace
            & Bottleneck DAE $B^\top g_\theta(B\tilde x)$ with a learned two-layer ReLU link. One encoder gradient step, then projected SGD with fresh random features and an independent Phase~2 sample
            & High-probability excess-risk bounds for the trained two-phase estimator. The learned encoder satisfies $d_{\mathrm{sub}}(\hat Q^\top,V)\lesssim\sqrt{\varepsilon d}/m+\sigma_\xi\sqrt{d/n_1}$ for fixed model and confidence parameters. Both data models admit Bayes consistency when $n_1=n_2=T=n$ and $(m,d,\varepsilon)$ scale jointly. \\
        \bottomrule
    \end{tabular}
\end{table}

\section{Additional Experimentals and Implementation Details}\label{sec:additional-exp}

The code for reproducing our experiments is publicly available in our \href{https://github.com/LeeHyunJong/layerwise-dae}{GitHub repository}.

\subsection{Synthetic Experiments}\label{sec:additional-synthetic}

\paragraph{Synthetic benchmark setup.}
In every independent trial, we draw a new matrix $V\in\mathbb R^{d\times k}$ with orthonormal columns, where $d=100$ and $k=2$. We generate clean signals $x=V\bar z$ and corrupt them with independent Gaussian noise $\xi\sim\mathcal N(0,\sigma_\xi^2 I_d)$. The latent variable $\bar z$ follows a standard Gaussian distribution (linear subspace), the uniform distribution on the unit circle $\mathbb S^1$, or the polynomial curves $\bar z=(z, \mathrm{He}_2(z)/\sqrt2)$ and $\bar z=(z, \mathrm{He}_5(z)/\sqrt{120})$ with $z\sim\mathcal N(0,1)$. The linear model and both polynomial curves possess identity latent second-moment matrix $I_2$, whereas the circle has second-moment matrix $I_2/2$. The noise level is parameterized by the noise-to-signal ratio $\tau=k\sigma_\xi^2/\mathbb E[\|x\|^2]$, evaluated on the grid $\{0.05, 0.1, 0.2, 0.5, 1, 2\}$. For the circle, the Bayes denoiser is given analytically by the ratio of modified Bessel functions. For the polynomial curves, the posterior mean is computed via numerical quadrature over a uniform grid of $40{,}001$ points on $[-10,10]$. %
We verify its numerical accuracy against a finer grid over a wider interval and adaptive Gauss--Kronrod quadrature. The resulting posterior mean estimates differ by at most $10^{-10}$ in mean squared distance across the evaluated noise levels.
Each trial uses $n_1=n_2=2\cdot10^4$ Phase~1 and Phase~2 samples alongside independent validation and test sets of 5{,}000 and 20{,}000 pairs, with every configuration repeated across five random seeds. Unless explicitly varied, Phase~1 uses $m=512$ symmetrically paired features, $\varepsilon=10^{-3}$, $\eta_0=1$, and the step size $\eta = \eta_0\varepsilon^{-1/2}$; Phase~2 draws $m=512$ fresh features, executes $T=4\cdot10^6$ single-sample projected SGD iterations initialized from $A_0=0$ with schedule $\eta_t = 1/(\lambda t)$, and returns the final iterate. The oracle-encoder control substitutes $Q$ with $V^\top$ and runs an identical Phase~2 protocol on the same data and features. All baselines are trained on the pooled training set $\mathcal D_1 \cup \mathcal D_2$. We consider rank-$k$ PCA projection, the affine least-squares linear denoiser, bottleneck autoencoders of width $k$ with fixed ReLU or $\tanh$ activations, and the weight-tied skip-connection DAE of \citet{cui2023high} with $p$ hidden units. The fixed-activation autoencoders are trained using Adam with mini-batch size $512$ for up to $400$ epochs, learning rate in $\{10^{-3}, 3\cdot10^{-3}, 10^{-2}\}$, trained for up to 400 epochs with early stopping based on validation MSE and learning rates selected from $\{10^{-3},3\cdot10^{-3},10^{-2}\}$. The skip-connection DAE follows the same optimization protocol, with learning rate in $\{10^{-3},10^{-2}\}$ and input scale $\Delta\in\{1,1/3,1/10,1/30\}$ selected on validation. 
These comparisons assess different denoising architectures rather than models with matched parameter counts.

\paragraph{Hyperparameter selection and computational environment.}
The feature-bias scale is set to $B_b=c_b\sqrt{2\log 2m}\,R/\sqrt{k}$, where $R$ denotes the $99.5\%$ quantile of the norms of the noisy validation inputs projected onto their leading $k$ principal components. We select $c_b$ from $\{0.1, 0.25\}$. The ridge parameter is calibrated relative to the empirical feature scale via $\lambda=\lambda_{\mathrm{rel}}\cdot n_2^{-1}\sum_{i}\|\phi(u_i)\|^2$, with $\lambda_{\mathrm{rel}}\in\{10^{-3},10^{-4},10^{-5}\}$. For each candidate pair $(c_b,\lambda_{\mathrm{rel}})$, we evaluate the final projected SGD iterate on the validation set and select the model with the lowest validation MSE. 
For the Phase~2 objective \[
    \hat L(A)=\frac{1}{n_2}\sum_{i=1}^{n_2}\|y_i-A^\top\phi(u_i)\|^2
    +\frac{\lambda}{2}\|A\|_F^2,
\] where $u_i=Q\tilde x_i$ and $y_i=Qx_i$, we set the projection radius to \[
    B_A=\left( \frac{2}{\lambda n_2}\sum_{i=1}^{n_2}\|y_i\|^2 \right)^{1/2}.
\] This choice ensures that the constraint set $\{A:\|A\|_F\le B_A\}$ contains the unconstrained ridge minimizer $A^\star$, since $\frac{\lambda}{2}\|A^\star\|_F^2\le\hat L(A^\star)\le\hat L(0)$.
Within each trial, all methods use the same underlying training, validation, and test samples and the same noise realizations. The two-phase estimator partitions the training samples as described above.
Computations were executed on NVIDIA TITAN~V GPUs. Phase~2 projected SGD was implemented via a multithreaded C/OpenMP routine, except for the MNIST experiments and 49 out of the 120 synthetic benchmark trials, which utilized an equivalent CUDA implementation. The experimental software stack was built on Python 3.10, PyTorch 2.1, and SciPy 1.15.

\paragraph{Encoder ablation.}

We compare four encoders followed by the same Phase~2 regression protocol: the one-step gradient encoder, PCA encoders computed from noisy and clean Phase~1 samples, and the oracle encoder $Q=V^\top$. We consider the four geometries of \Cref{sec:exp} with $d=100$, $k=2$, $\tau\in\{0.1,0.5,2\}$, $n_1\in\{2{,}000,20{,}000\}$, and $n_2=20{,}000$. Both phases use $m=512$ features, with $\varepsilon=10^{-3}$, $\eta_0=1$, and $T=4\cdot10^6$. For each of the ten independent runs, the encoders share the same training and validation samples, Phase~2 random feature draws, hyperparameter grid, and SGD index sequence.

\begin{figure}[t]
    \centering
    \includegraphics[width=0.8\linewidth]{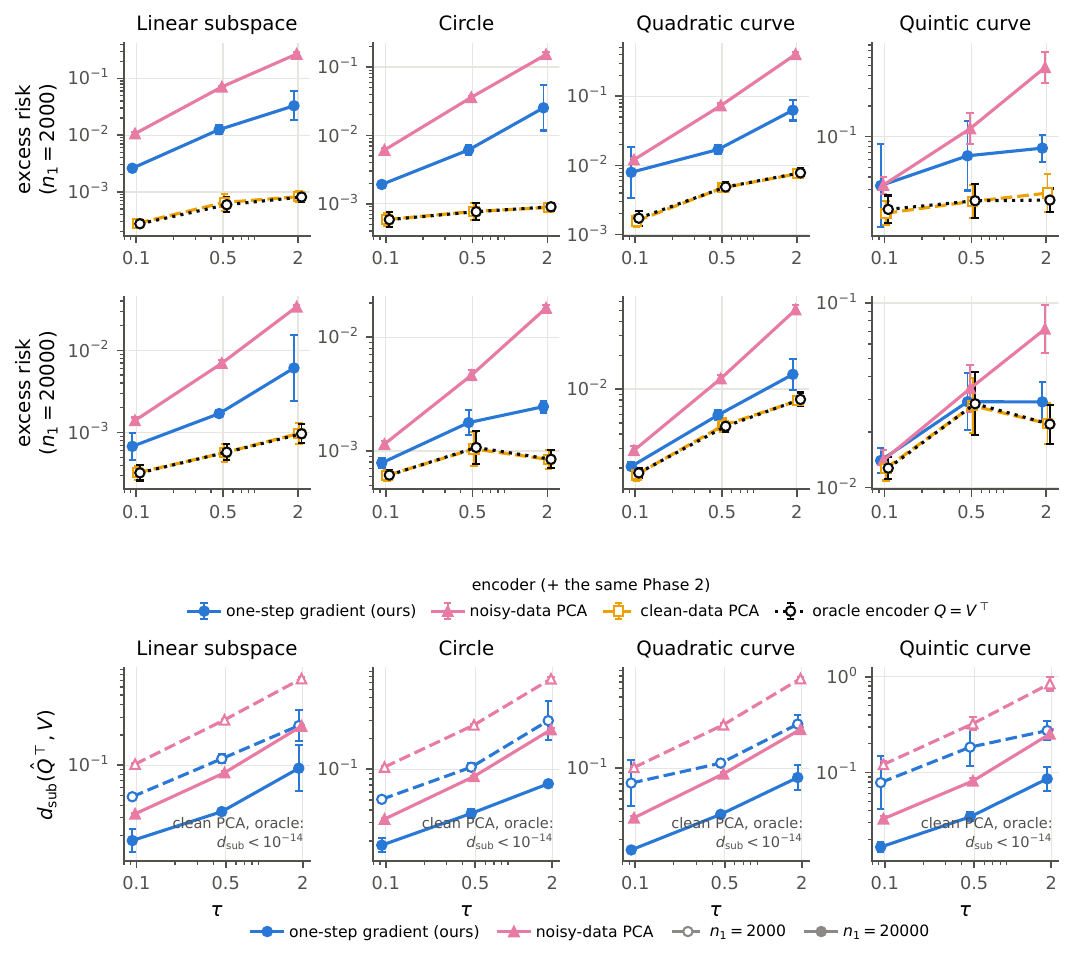}
    \caption{Comparison of encoder choices under the same Phase~2 regression protocol across four signal
    geometries. The first two rows show Bayes excess risk for $n_1=2{,}000$ and $n_1=20{,}000$, respectively. The bottom row shows subspace estimation error $d_{\mathrm{sub}}(\hat Q^\top,V)$ for the one-step encoder and noisy-data PCA. Dashed lines with open markers correspond to $n_1=2{,}000$, and solid lines with filled markers to $n_1=20{,}000$. Clean-data PCA and the oracle encoder are omitted from the bottom row since $d_{\mathrm{sub}}<10^{-14}$. Markers denote geometric means over ten independent runs with 95\% confidence intervals computed on the log scale using the $t$-distribution.}
    \label{fig:encoder-ablation}
\end{figure}

As shown in \Cref{fig:encoder-ablation}, clean-data PCA recovers the signal subspace to numerical precision. After Phase~2, the geometric mean of its paired excess-risk ratios relative to the oracle encoder is $0.997$. The one-step gradient encoder generally improves upon noisy-data PCA, with a median subspace-error ratio of $0.43$ relative to the PCA encoder and lower excess risks in most configurations. Both subspace estimators have the same leading $n_1^{-1/2}$ dependence. The observed improvement therefore concerns finite-sample performance rather than a faster asymptotic rate.

\Cref{tab:encoder-ablation} compares the excess risks of PCA projection and the three data-driven encoders followed by Phase~2 regression at $n_1=2{,}000$. Across all $240$ paired runs at both sample sizes, adding Phase~2 to noisy-data PCA reduces the excess risk of PCA projection by a geometric-mean factor of approximately $16$. Thus, even when the signal subspace is estimated by PCA, learning the latent denoising map substantially improves reconstruction. Our analysis connects these two learning stages by characterizing subspace recovery through the autoencoder's gradient dynamics and controlling the subsequent latent regression error.

\begin{table}[t]
    \centering
    \small
    \caption{Bayes excess risk for PCA projection and different encoder choices followed by Phase~2 regression at $n_1=2{,}000$. Each entry aggregates three noise-to-signal ratios $\tau\in\{0.1,0.5,2\}$ and ten independent runs per noise level.}
    \label{tab:encoder-ablation}
    \begin{tabular}{lcccc}
        \toprule
        & PCA & Noisy PCA & One-step encoder & Clean PCA \\
        Geometry & projection & + Phase~2 & + Phase~2 & + Phase~2 \\
        \midrule
        Linear Gaussian & 0.363 & 0.0588 & 0.0103 & 0.00053 \\
        Circle          & 0.296 & 0.0323 & 0.0067 & 0.00074 \\
        Quadratic       & 0.665 & 0.0709 & 0.0204 & 0.0039 \\
        Quintic         & 0.685 & 0.124  & 0.0548 & 0.0224 \\
        \bottomrule
    \end{tabular}
\end{table}

\begin{figure}[t]
    \centering
    \includegraphics[width=0.87\textwidth]{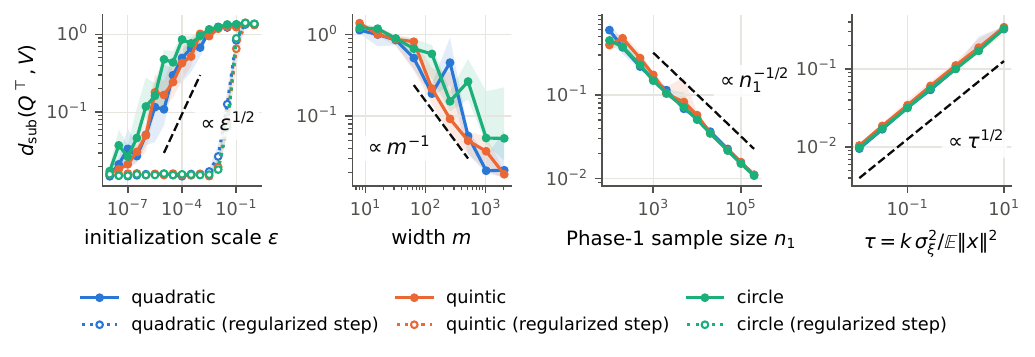}
    \caption{Subspace estimation error $d_{\mathrm{sub}}(Q^\top,V)$ after a single Phase~1 step as a function of initialization scale $\varepsilon$, feature width $m$, Phase~1 sample size $n_1$, and noise level $\tau=k\sigma_\xi^2/\mathbb E[\|x\|^2]$, varying one parameter at a time with $d=100$. Solid curves denote the standard update, and dotted curves (first panel) denote the regularized update $B^{(1)}=-\eta\nabla\tilde{\mathcal L}_{n_1}(B^{(0)})$ from the same initialization. Lines denote medians over ten independent runs, and shaded bands indicate interquartile ranges. Dashed lines show the theoretical reference slopes with arbitrary vertical offsets.}
    \label{fig:align-full}
\end{figure}

\paragraph{Further alignment sweeps.}
\Cref{fig:align-full} depicts the subspace distance after the single Phase~1 update as a function of the initialization scale $\varepsilon$, random-feature width $m$, Phase~1 sample size $n_1$, and noise level $\tau$, varying one parameter at a time while fixing $d=100$ and $\tau=0.5$ by default. The remaining parameters are chosen to emphasize the contribution of the varied parameter in the theoretical bound: $m=64$, $n_1=10^5$, and $\eta_0=0.01$ for the $\varepsilon$ sweep; $\varepsilon=10^{-4}$, $n_1=10^5$, and $\eta_0=0.01$ for the $m$ sweep; and $\varepsilon=10^{-6}$, $m=512$, and $\eta_0=1$ for the $n_1$ and $\tau$ sweeps ($n_1=5{,}000$ for the latter). 
The observed subspace errors exhibit scaling consistent with $n_1^{-1/2}$ and $\tau^{1/2}\propto\sigma_\xi$, as predicted by \Cref{lem:sample-sub-align}. The $\varepsilon$ and $m$ sweeps also exhibit the reference scalings $\varepsilon^{1/2}$ and $m^{-1}$ in regimes where the initialization-dependent term dominates.
The dotted curves in the first panel display the regularized update described below, which removes the initial $B^{(0)}$ term to retain solely the gradient component $B^{(1)}=-\eta\nabla\tilde{\mathcal L}_{n_1}(B^{(0)})$ from the same initialization. Under this formulation, the initialization residual is eliminated: the subspace error reaches the finite-sample floor $\approx 0.016$ (of order $\sigma_\xi\sqrt{d/n_1}$) across all $\varepsilon\le3\cdot10^{-3}$, whereas the unregularized update attains this threshold only at $\varepsilon=10^{-8}$. For $\varepsilon\gtrsim10^{-2}$, higher-order remainders dominate and both updates degrade. All trajectories reflect medians over ten independent runs per configuration.

\paragraph{Regularized update.} The dominant structural residual in \Cref{thm:pop_alignment-full} is given by $B^{(0)}(I_d - V V^\top)$. Performing a gradient step on the regularized empirical objective $\tilde{\mathcal L}_n(B) + \frac{1}{2\eta}\|B\|_F^2$ cancels $B^{(0)}$ exactly, leaving $4\eta\mathcal J B^{(0)}V\Lambda V^\top$ as the leading population component \citep{damian2022neural}. Although nonlinear and finite-sample perturbations persist, this cancellation removes the need to amplify the gradient component relative to the initial encoder term. Empirically, the regularized update reaches the finite-sample alignment plateau over a wider range of initialization scales.

\begin{figure}[t]
    \centering
    \includegraphics[width=0.87\textwidth]{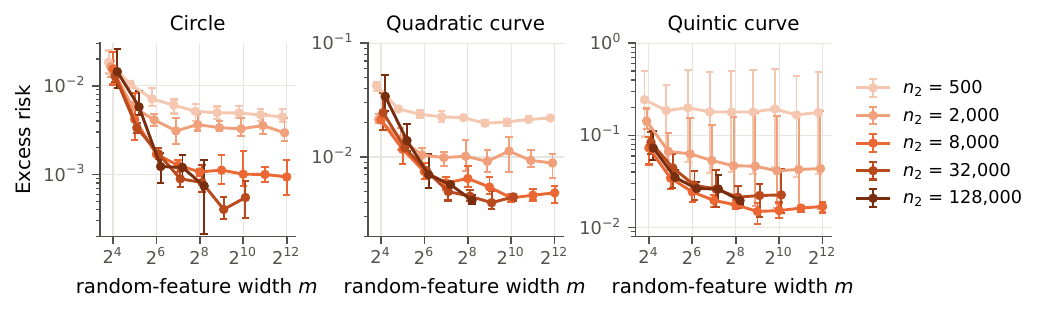}
    \caption{Excess denoising risk versus Phase~2 feature width $m_2$ for different sample sizes $n_2$, using the oracle encoder $Q=V^\top$ ($\tau=0.5$). Points and error bars denote geometric means and min--max intervals across three independent runs.}
    \label{fig:tradeoff}
\end{figure}

\paragraph{Phase~2 width and sample size tradeoffs.}
Using the oracle encoder $Q=V^\top$, we isolate the effect of the Phase~2 feature width, denoted by $m_2$, on the excess risk. \Cref{fig:tradeoff} reports results for $m_2\in\{2^4,\dots,2^{12}\}$ and $n_2\in\{500,2000,8000,32000,128000\}$ at $\tau=0.5$, with $(c_b,\lambda_{\mathrm{rel}})$ selected on validation. %
For each run, we draw a common sequence of random features and take its first $m_2$ features for each width. The excess risk generally decreases with $m_2$ before reaching a sample-size-dependent plateau, consistent with the diminishing random-feature approximation error.
Configurations satisfying $m_2 n_2>3.3\cdot10^7$ were omitted due to GPU memory constraints. Reported values represent geometric means across three independent seeds.

\paragraph{Joint scaling of the learning procedure.}

To examine the end-to-end convergence predicted by \Cref{cor:manifold-bayes,cor:sphere-bayes-joint}, we jointly scale $(n,m,\varepsilon,T)$ according to \[
    n_1=n_2=T=n,\qquad
    m\approx2\sqrt n,\qquad
    \varepsilon=20/n.
\] We fix $d=100$, $k=2$, and $\tau=0.5$, and consider the circle, quadratic curve, and quintic curve. The sample size ranges from $10^3$ to $2\cdot10^5$ over eight configurations, each repeated across ten independent runs. The hyperparameters $c_b$ and $\lambda_{\mathrm{rel}}$ are selected on an independent validation set of $5{,}000$ pairs. %
We estimate the total excess risk and the representation gap by averaging $\|h_T(\tilde x)-h^\ast(\tilde x)\|^2$ and $\|h_{\hat Q}^\ast(\tilde x)-h^\ast(\tilde x)\|^2$, respectively, over $20{,}000$ independent test points, where $h^\ast(\tilde x)=\mathbb E[x\mid\tilde x]$ and $h_{\hat Q}^\ast(\tilde x)=\hat Q^\top r_{\hat Q}(\hat Q\tilde x)$. The conditional means are evaluated numerically, by a Bessel-function ratio for $h^\ast$ on the circle and by quadrature over the latent variable otherwise.

The polynomial exponents in this configuration yield the theoretical scalings $\mathcal O(n^{-1/2})$ for subspace alignment and $\mathcal O(n^{-1})$ for the representation gap, with an end-to-end excess-risk bound of order $\widetilde{\mathcal O}(n^{-1/2})$ under the conditions of the corollaries. \Cref{fig:joint-scaling} exhibits comparable empirical decay for the subspace estimation error and the total excess risk.

\begin{table}[t]
    \centering\small
    \setlength{\tabcolsep}{3.5pt}
    \caption{Observed representation gaps $\mathcal R_{\hat Q}-\mathcal R^\ast$ and their explicit upper bounds under the joint scaling in \Cref{fig:joint-scaling}. The bounds are evaluated at the measured subspace error $d_{\mathrm{sub}}$, using $(\mu_2+\mu_4/\sigma_\xi^2)d_{\mathrm{sub}}^2$ for the polynomial curves and $(1/k+1/\sigma_\xi^2)d_{\mathrm{sub}}^2$ for the circle. Entries denote medians of the gaps, bounds, and paired bound-to-gap ratios over ten independent runs at each $n$. Log--log slopes are estimated across all runs, with 95\% bootstrap confidence intervals obtained by resampling seeds.}
    \label{tab:joint-gap}
    \resizebox{\textwidth}{!}{
    \begin{tabular}{rrrrrrrrrr}
    \toprule
     & \multicolumn{3}{c}{quadratic} & \multicolumn{3}{c}{quintic} & \multicolumn{3}{c}{circle}\\
    \cmidrule(lr){2-4}\cmidrule(lr){5-7}\cmidrule(lr){8-10}
    $n$ & gap & bound & ratio & gap & bound & ratio & gap & bound & ratio\\
    \midrule
    $10^3$ & $0.0302$ & $1.83$ & 61.0 & $0.0415$ & $495$ & 9567 & $0.0261$ & $0.242$ & 9.2\\
    $2\cdot10^3$ & $0.0123$ & $0.717$ & 59.4 & $0.0157$ & $149$ & 10501 & $8.4\!\times\!10^{-3}$ & $0.0773$ & 9.2\\
    $5\cdot10^3$ & $5.1\!\times\!10^{-3}$ & $0.315$ & 60.7 & $5.3\!\times\!10^{-3}$ & $58.1$ & 10377 & $2.8\!\times\!10^{-3}$ & $0.0261$ & 9.2\\
    $10^4$ & $2.7\!\times\!10^{-3}$ & $0.164$ & 60.8 & $2.4\!\times\!10^{-3}$ & $22.1$ & 10413 & $2.0\!\times\!10^{-3}$ & $0.0185$ & 9.2\\
    $2\cdot10^4$ & $1.2\!\times\!10^{-3}$ & $0.074$ & 60.4 & $1.3\!\times\!10^{-3}$ & $12.8$ & 10270 & $6.0\!\times\!10^{-4}$ & $5.5\!\times\!10^{-3}$ & 9.2\\
    $5\cdot10^4$ & $4.8\!\times\!10^{-4}$ & $0.0289$ & 60.2 & $4.8\!\times\!10^{-4}$ & $4.84$ & 10564 & $2.5\!\times\!10^{-4}$ & $2.3\!\times\!10^{-3}$ & 9.2\\
    $10^5$ & $2.4\!\times\!10^{-4}$ & $0.0144$ & 59.6 & $2.2\!\times\!10^{-4}$ & $2.36$ & 10193 & $1.1\!\times\!10^{-4}$ & $1.1\!\times\!10^{-3}$ & 9.2\\
    $2\cdot10^5$ & $1.2\!\times\!10^{-4}$ & $7.0\!\times\!10^{-3}$ & 60.3 & $1.4\!\times\!10^{-4}$ & $1.23$ & 8866 & $6.3\!\times\!10^{-5}$ & $5.8\!\times\!10^{-4}$ & 9.2\\
    \midrule
    slope & $-1.10$ & $-1.10$ &  & $-1.11$ & $-1.12$ &  & $-1.14$ & $-1.15$ & \\
     & \scriptsize$[-1.18,-1.02]$ & \scriptsize$[-1.19,-1.02]$ &  & \scriptsize$[-1.19,-1.04]$ & \scriptsize$[-1.20,-1.05]$ &  & \scriptsize$[-1.23,-1.08]$ & \scriptsize$[-1.24,-1.08]$ & \\
    \bottomrule
    \end{tabular}}
\end{table}

\Cref{tab:joint-gap} compares the observed representation gaps with the explicit upper bounds in \Cref{lem:manifold-representation-gap,lem:sphere-representation-gap}. Although the bounds are conservative, particularly for the quintic curve, their fitted log--log slopes closely match those of the observed gaps across all three geometries. This agreement supports the quadratic dependence of the representation gap on the subspace error.

\paragraph{Mismatched bottleneck dimension.}

We examine the effect of misspecifying the bottleneck dimension $r$ on the quadratic and quintic curves ($k=2$) and the sphere $\mathbb S^2$ ($k=3$). We vary $r$ from $1$ to $k+2$, with $d=100$, $n_1=n_2=20{,}000$, $m=512$, and $\tau\in\{0.1,0.5,2\}$. For each $r$, we also consider an oracle encoder constructed by retaining $r$ validation-selected latent coordinates when $r<k$, using $V^\top$ when $r=k$, and augmenting $V^\top$ with orthonormal directions outside the signal subspace when $r>k$.

To evaluate the two error components in \eqref{eqn:appendix-risk-roadmap}, we compute the optimal tied-decoder predictor $h_{\hat Q}^\ast(\tilde x)=\hat Q^\top r_{\hat Q}(\hat Q\tilde x)$, where $r_{\hat Q}(\hat Q\tilde x)=\hat Q\mathbb E[x\mid\hat Q\tilde x]$. The conditional expectation is computed via numerical quadrature using a grid of $40{,}001$ points for the polynomial curves and a Fibonacci lattice of $200{,}000$ points for $\mathbb S^2$. We estimate the total excess risk, representation gap, and latent regression error by empirically averaging $\Vert{}h_T(\tilde x)-h^\ast(\tilde x)\Vert{}^2$, $\Vert{}h_{\hat Q}^\ast(\tilde x)-h^\ast(\tilde x)\Vert{}^2$, and $\Vert{}h_T(\tilde x)-h_{\hat Q}^\ast(\tilde x)\Vert{}^2$, respectively, over the same $20{,}000$ test points. All results are averaged over ten independent runs.

\begin{figure}[htbp]
    \centering
    \includegraphics[width=0.8\linewidth]{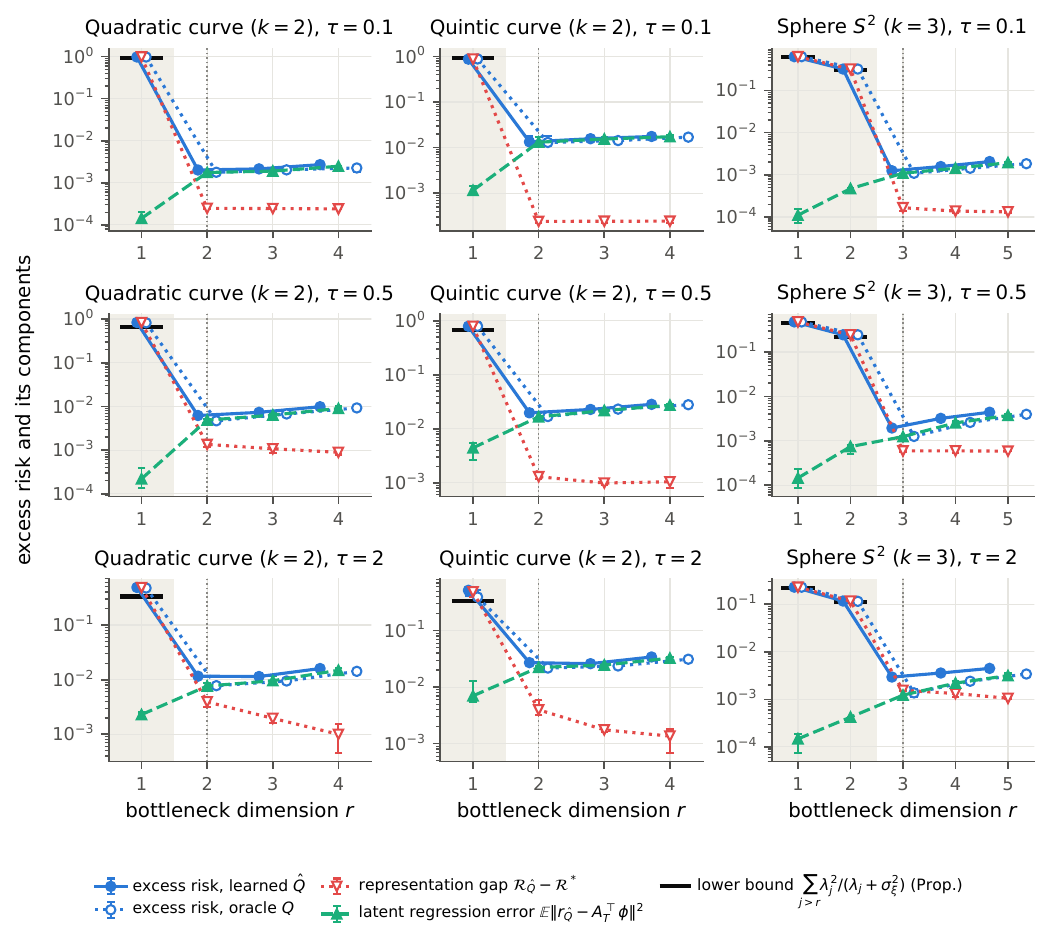}
    
    \vspace{-4mm}
    \caption{Effect of bottleneck dimension $r$ for the quadratic and quintic curves ($k=2$) and the sphere $\mathbb S^2$ ($k=3$). Rows correspond to $\tau\in\{0.1,0.5,2\}$. Shaded regions indicate underspecified bottlenecks ($r<k$), and vertical dotted lines mark the signal subspace dimension $k$. We report the Bayes excess risk for the learned and oracle encoders, together with the representation gap $\mathcal R_{\hat Q}-\mathcal R^\ast$ and latent regression error $\mathcal L(h_T)-\mathcal R_{\hat Q}$ for the learned encoder. Black horizontal segments indicate the population lower bound in \Cref{prop:bottleneck-lower-bound}. Markers denote medians over ten independent runs, with error bars indicating interquartile ranges.}
    \label{fig:bottleneck-all-tau}
\end{figure}

As shown in \Cref{fig:bottleneck-all-tau}, the excess risk for $r<k$ is largely attributable to the representation gap, consistent with the structural lower bound in \Cref{prop:bottleneck-lower-bound}. At $r=k$, the representation gap decreases substantially and latent regression becomes the dominant source of error. For $r>k$, the representation gap remains small, while the additional noisy coordinates can increase the latent regression error. A similar increase in excess risk is observed with the oracle encoder.

These experiments support the choice of $r=k$ in our analysis and illustrate the behavior of the two-phase estimator under bottleneck misspecification.

\begin{figure}[t]
  \centering
  \includegraphics[width=0.87\textwidth]{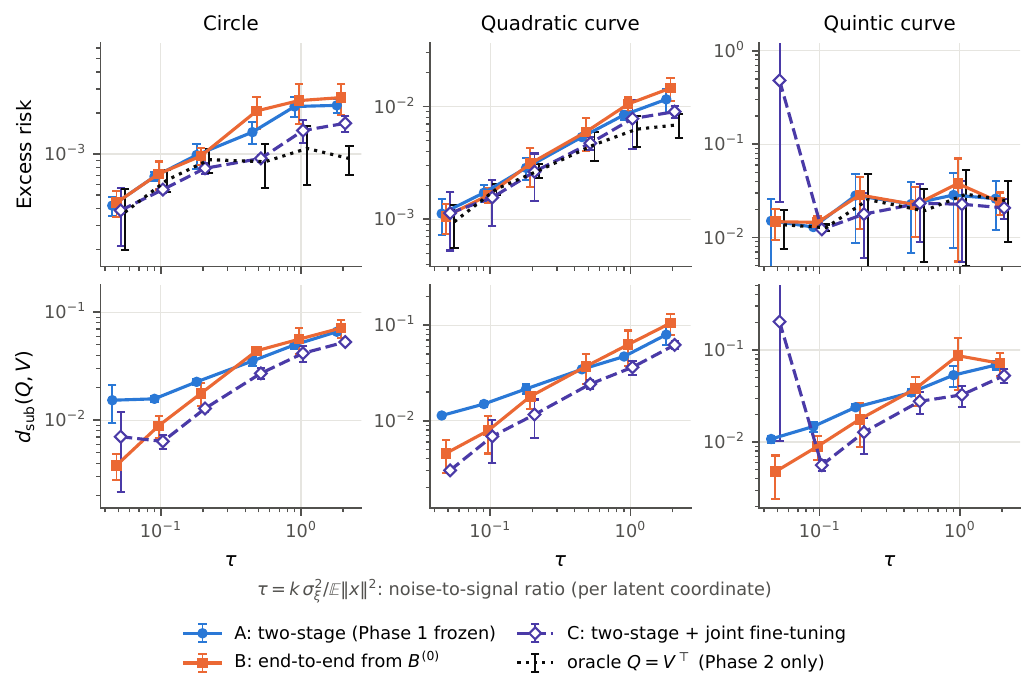}
  \caption{Final excess denoising risk and subspace estimation error under two-phase estimation (A), end-to-end joint optimization (B), and joint fine-tuning of the two-phase solution (C), alongside the oracle encoder $Q=V^\top$. Points and error bars denote empirical means and 95\% confidence intervals across five independent runs.}
  \label{fig:joint}
\end{figure}

\paragraph{Comparison with joint end-to-end training.}
\Cref{fig:joint} compares three optimization protocols using the same model width and training data. Protocol~(A) is the proposed two-phase estimator, with $\varepsilon\in\{10^{-3},10^{-4}\}$ tuned alongside $(c_b,\lambda_{\mathrm{rel}})$ on the validation set. Protocol~(B) performs joint end-to-end SGD optimizing $(Q,A)$ from $(B^{(0)}, A_0=0)$ on $\mathcal D_1\cup\mathcal D_2$, with the same total number of per-sample gradient evaluations $n_1+T$ as Protocol~A; here, $A$ follows a $1/(\lambda t)$ decay schedule and $Q$ takes SGD steps with learning rate $\eta_Q\in\{10^{-5},10^{-4}\}$. Protocol~(C) initialize Protocol~A and runs $10^6$ joint fine-tuning steps with $\eta_{\mathrm{FT}}\in\{10^{-7},10^{-6},10^{-5}\}$. The encoder is constrained to remain row-orthonormal via a polar retraction after each joint update. Protocols~A and~B select among twelve validation configurations, whereas Protocol~C evaluates three additional fine-tuning schedules. Learning-rate grids for B and C were determined on a separate holdout seed. %
End-to-end joint training achieves excess risk comparable to that of the two-phase estimator. Joint fine-tuning moderately reduces the subspace distance across most configurations, although numerical instability occurs in one low-noise quintic run. These results suggest that freezing the encoder is not essential for comparable empirical performance. The two-phase procedure instead allows us to establish separate finite-sample guarantees for subspace recovery and latent regression.

\begin{figure}[t]
  \centering
  \includegraphics[width=0.87\textwidth]{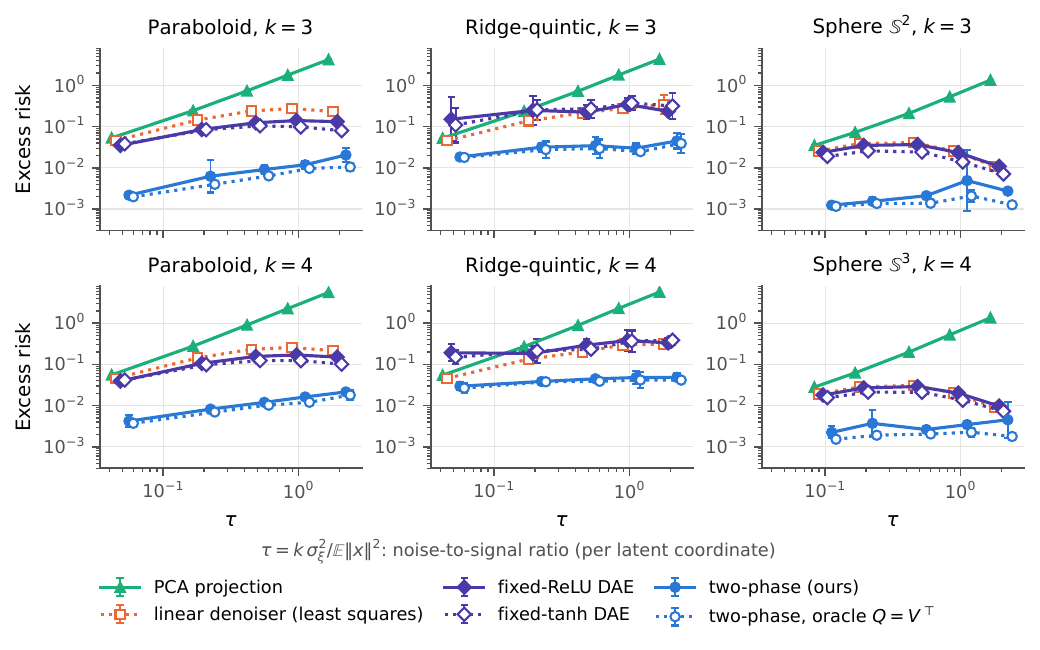}
  \caption{Excess denoising risk for signal subspace dimensions $k=3$ and $k=4$. Points denote geometric means across five independent runs, and error bars indicate 95\% confidence intervals computed on a logarithmic scale.}
  \label{fig:highdim}
\end{figure}

\paragraph{Extension to high-dimensional signal subspaces.}
We consider additional nonlinear geometries supported on signal subspaces of dimension $k\in\{3,4\}$ in ambient dimension $d=100$, covering paraboloids $\bar z=(z, (k-1)^{-1/2}\sum_j \mathrm{He}_2(z_j)/\sqrt2)$, ridge-quintic hypersurfaces $\bar z=(z, \mathrm{He}_5(\beta^\top z)/\sqrt{120})$ with $\beta=\mathbf 1/\sqrt{k-1}$ and $z\sim\mathcal N(0,I_{k-1})$ (both with identity latent covariances), and spheres $\mathbb S^{k-1}$. The noise grid spans $\tau\in\{0.05, 0.2, 0.5, 1, 2\}$ for the hypersurfaces and $\tau\in\{0.1, 0.2, 0.5, 1, 2\}$ for the spherical geometries. All configurations adhere to the identical training and validation protocol with bottleneck dimension $k$, random features $w\sim\mathcal N(0,I_k/k)$, and bias scale $B_b=c_b\sqrt{2\log 2m}\,R/\sqrt k$. The Bayes denoiser is evaluated analytically for the spheres and via self-normalized importance sampling with a defensive Gaussian-mixture proposal for the hypersurfaces. As demonstrated in \Cref{fig:highdim}, our learned-link estimator consistently outperforms all competing baselines across every tested configuration. %
The spherical models are covered by \Cref{thm:sphere}, whereas the polynomial hypersurfaces extend beyond the setting of \Cref{thm:manifold}. The latter experiments suggest that the two-phase estimator can also learn nonlinear denoising maps on higher-dimensional signal subspaces.

\subsection{MNIST Denoising}\label{sec:additional-mnist}

\paragraph{MNIST evaluation protocol.}
Following the experimental protocol of \citet{cui2023high}, images of digits 1 and 7 are flattened, centered by the empirical mean of the balanced training pool, normalized by 400, and corrupted via $y=\sqrt{1-\Delta}\,x+\sqrt\Delta\,\xi$ with $\xi\sim\mathcal N(0,I_d)$ across corruption levels $\Delta\in\{0.01, 0.02, 0.04, 0.05, 0.1, 0.2, 0.4\}$. %
PCA projection, fixed-activation DAEs, and our two-phase estimator receive the normalized input $\tilde x=y/\sqrt{1-\Delta}$ to match the additive noise model in \Cref{sec:setup}, whereas the skip-connection DAE receives $y$ as in the original protocol of \citet{cui2023high}. Training the capacity-tuned skip-connection DAE with $\tilde x$ instead of $y$ yields paired test MSE ratios between $0.997$ and $1.016$ relative to the original input convention, indicating little sensitivity to input scaling.

Each run draws 784 class-balanced training images alongside disjoint balanced validation and test sets of 1{,}000 images each. Our estimator splits the training set into two balanced subsets of $392$ images for Phase~1 and Phase~2. We use $m=2048$ in both phases, $\varepsilon=10^{-4}$, $\eta_0=1$, and $T=10^6$ SGD iterations. The bottleneck dimension $k\in\{16,32,64,128,256\}$, $c_b\in\{0.1,0.25\}$, and $\lambda_{\mathrm{rel}}\in\{10^{-2},\dots,10^{-5}\}$ are selected on validation. For the encoder ablation, we replace the one-step gradient encoder with a rank-$k$ PCA encoder computed from the noisy Phase~1 images and apply the same Phase~2 regression protocol with $m=2048$. 

For the fixed-activation DAEs, we select the activation (ReLU or $\tanh$), learning rate in $\{10^{-3},10^{-2}\}$, and bottleneck dimension in $\{8,32,128,256\}$ on validation. These models are trained using Adam with mini-batch size $128$ for up to $3{,}000$ epochs with early stopping. The PCA baseline selects its rank from $\{2^j:j=0,\dots,9\}$. The original skip-connection DAE has a width-one nonlinear branch and follows the training protocol of \citet{cui2023high}: full-batch Adam with learning rate $0.05$, weight decay $0.1$, and $2{,}000$ epochs.
All models are evaluated via per-pixel test MSE against clean ground-truth images across five independent runs.

\paragraph{Effect of the feature width.}
We increase the common feature width from $512$ to $2048$ to mitigate rank deficiency of the Phase~1 link Jacobian $\mathcal J$. Under the symmetric paired initialization, $\mathcal J=2\sum_{i=1}^{m/2}\mathbb I_{\{b_i>0\}}w_iw_i^\top$. Since the active Gaussian feature vectors are almost surely in general position, $\operatorname{rank}(\mathcal J)=\min\{k,N_{\mathrm{act}}\}$ almost surely, where $N_{\mathrm{act}}\sim\operatorname{Bin}(m/2,1/2)$ is the number of pairs with positive biases. At $m=512$, the expected number of active feature pairs is $128$. In our sensitivity experiment, rank deficiency occurs in approximately $50\%$ of the initializations for $k=128$ and in all initializations for $k=256$. No rank deficiency is observed at $m=2048$ for the bottleneck dimensions considered.

In a separate sensitivity experiment, increasing only the Phase~1 width has a modest effect on test MSE. As shown in \Cref{tab:mnist-width}, increasing the width in both phases reduces the test MSE in all $35$ paired runs, with relative improvements ranging from $1.3\%$ to $14.8\%$ across noise levels. Validation also selects $m=2048$ in all $35$ runs. The larger common width tends to favor larger bottleneck dimensions at lower noise levels. We therefore use $m=2048$ in both phases for the MNIST experiments in \Cref{fig:mnist}.

\begin{table}[t]
    \centering\small
    \setlength{\tabcolsep}{4pt}
    \caption{Effect of the random-feature width on MNIST denoising.  Per-pixel test MSE ($\times10^{-3}$) is summarized by means and 95\% $t$-based confidence intervals over five independent runs. MSE ratios are relative to $m=512$, with numbers in parentheses indicating the number of paired runs in which $m=2048$ achieves lower test MSE. The last column lists the distinct selected values of $k$ across the five runs.}
    \label{tab:mnist-width}
    \begin{tabular}{lcccc}
        \toprule
         & \multicolumn{2}{c}{test MSE ($\times10^{-3}$)} & & \\
        \cmidrule(lr){2-3}
        $\Delta$ & $m=512$ & $m=2048$ & MSE ratio to $m=512$ (wins) & selected $k$ ($512\to2048$)\\
        \midrule
        0.01 & 3.74 $\pm$ 0.06 & 3.19 $\pm$ 0.05 & 0.852 (5/5) & 128 $\to$ 256\\
        0.02 & 4.39 $\pm$ 0.08 & 3.88 $\pm$ 0.06 & 0.885 (5/5) & 128 $\to$ 256\\
        0.04 & 5.46 $\pm$ 0.09 & 4.96 $\pm$ 0.07 & 0.909 (5/5) & 64/128 $\to$ 128\\
        0.05 & 5.78 $\pm$ 0.07 & 5.32 $\pm$ 0.08 & 0.920 (5/5) & 64/128 $\to$ 128\\
        0.1 & 7.20 $\pm$ 0.11 & 6.82 $\pm$ 0.09 & 0.948 (5/5) & 64 $\to$ 128\\
        0.2 & 9.00 $\pm$ 0.03 & 8.72 $\pm$ 0.05 & 0.969 (5/5) & 64 $\to$ 64\\
        0.4 & 11.98 $\pm$ 0.13 & 11.82 $\pm$ 0.08 & 0.987 (5/5) & 32/64 $\to$ 64\\
        \bottomrule
    \end{tabular}
\end{table}

\begin{figure}[t]
    \centering
    \includegraphics[width=0.45\linewidth]{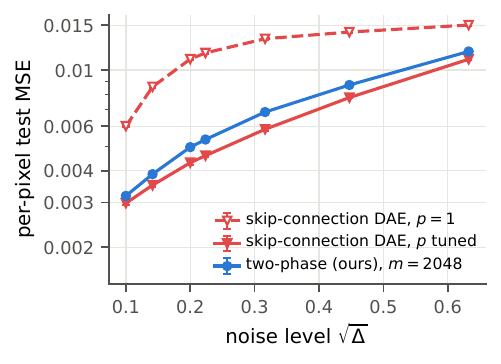}

    \vspace{-4mm}
    \caption{Per-pixel test MSE on MNIST for the original width-one skip-connection DAE, its capacity-tuned variant, and our two-phase estimator with $m=2048$. Points denote means over five independent runs, and error bars indicate 95\% confidence intervals.}
    \label{fig:mnist-skip-tuned}
\end{figure}

\paragraph{Capacity-tuned skip-connection DAE.}
While \Cref{fig:mnist} follows the original width-one skip-connection architecture of \citet{cui2023high}, we also evaluate wider variants by selecting the nonlinear-branch width $p$ and the learning rate on the validation set. As shown in \Cref{fig:mnist-skip-tuned}, capacity tuning improves the denoising performance of the skip-connection DAE, which achieves lower test MSE than our two-phase estimator across the evaluated noise levels. Unlike our architecture, the skip connection bypasses the bottleneck and thus does not restrict reconstruction to a low-dimensional linear subspace.

Validation selects $p=256$ for most noise levels in the skip-connection DAE, whereas the selected bottleneck dimension of our estimator ranges from $64$ to $256$. These dimensions play different roles. In our architecture, $k$ determines the dimension of the linear subspace containing all reconstructions, whereas the skip connection bypasses the nonlinear branch of width $p$ and removes the restriction of reconstructions to a low-dimensional linear subspace.

\end{document}